\documentclass{article}

\usepackage[utf8]{inputenc}
\usepackage[T1]{fontenc}
\usepackage{amsmath}
\usepackage{amsfonts}
\usepackage{amssymb}
\usepackage{amsthm}
\usepackage{graphicx}
\usepackage{fullpage}
\usepackage{color}
\usepackage{comment}
\usepackage[sort&compress,numbers]{natbib}
\usepackage{todonotes}
\usepackage{booktabs}
\usepackage{algorithm}
\usepackage{algpseudocode}
\usepackage{enumitem}

\usepackage{tabularx}     
\usepackage{caption}      
\usepackage{subcaption}
\usepackage{etoolbox}     

\usepackage[pdftex]{hyperref}  

\theoremstyle{definition}
\newtheorem{definition}{Definition}[section]

\newtheorem{corollary}{Corollary}[section]
\newtheorem{lemma}{Lemma}[section]
\newtheorem{proposition}{Proposition}[section]
\newtheorem{remark}{Remark}[section]

\title{A Pareto Front of Control Targets for the Learning Dynamics of Recurrent Neural Networks}

\author{
Lorenzo Livi\thanks{
OPIT -- Open Institute of Technology, Msida, MSD 9021, Malta.
\href{mailto:lorenz.livi@gmail.com}{lorenz.livi@gmail.com}.
ORCID: \href{https://orcid.org/0000-0001-6384-4743}{0000-0001-6384-4743}
}
\quad
Filippo Maria Bianchi\thanks{
UiT The Arctic University of Norway \& NORCE Norwegian Research Centre.
\href{mailto:filippo.m.bianchi@uit.no}{filippo.m.bianchi@uit.no}.
ORCID: \href{https://orcid.org/0000-0002-7145-3846}{0000-0002-7145-3846}
}
}
\date{\today}

\begin{document}
\maketitle

\begin{abstract}
Controlling the learning dynamics of recurrent neural networks requires knowing which dynamical regimes to target and how to preserve them while the task is learned.
We develop a theoretical framework that turns the selection of such targets into a multi-objective optimization problem with an explicit Pareto front.
The front balances temporal reach---how far into the past dependencies can be learned with a given sample budget---against the stability of the modeled time-scale spectrum, while requiring sufficient responsiveness to the available controls.
The construction rests on a reach--sensitivity trade-off: under stated late-training assumptions, broadening the spectrum of effective time scales extends temporal reach but weakens control responsiveness and increases the sensitivity of the modeled spectrum.
The front quantifies how much stability must be surrendered for a desired increase in temporal reach.
Requirements on reach and stability select a target regime; a second stage chooses its most responsive available realization.
Experiments on trained gated recurrent networks support the predicted trade-off and demonstrate that selected regimes can be acquired through feedback and maintained while task learning continues.
Under the same control budget, balancing these demands significantly improves timely acquisition and maintenance compared with choosing regimes solely to maximize the sensitivity of the modeled spectrum.
These results establish dynamical regimes as explicit control targets and provide a foundation for developing reliable and controllable learning with formal guarantees.
\end{abstract}

\tableofcontents

\section{Introduction}
\label{sec:introduction}

Training a recurrent neural network (RNN) changes both its task performance and its dynamical organization.
As the network and optimizer interact, they generate a population of effective time scales that determines how information from the past contributes to learning~\cite{livi2026learnability}.
A useful dynamical regime must provide the temporal capabilities required by the task, but controlling that regime also requires sufficient responsiveness to available adjustments and sufficient stability of its time-scale statistics.
The question addressed here is how to turn these demands into explicit control targets that can be selected and pursued while task learning continues.

We develop a theoretical framework that organizes these targets on a Pareto front.
The front compares temporal reach---how far into the past a dependence can be learned with a given sample budget~$N$---with the stability of the modeled time-scale spectrum.
Each point represents a compromise at which improving one objective requires sacrificing the other.
Sufficient responsiveness to the controls is enforced as a feasibility condition.
The resulting construction quantifies the stability cost of extending temporal reach and determines whether prescribed requirements can be met.
When they can, a target regime is selected from the front, followed by a choice of control configuration that realizes it with the greatest available responsiveness.

The dynamical description builds on the anti-collapse and learnability frameworks \citep{livi_anticollapse,livi2026learnability}.
These frameworks connect the coupled architecture--optimizer dynamics to the distribution of effective time scales generated during late training.
The tail exponent of this distribution, denoted by~$\beta$, provides an order parameter for the learning dynamics: smaller values describe broader spectra and, under the learnability model, longer temporal reach.
However, different control configurations can realize the same exponent~$\beta$, so selecting a target dynamical regime and choosing a control configuration that realizes it are distinct problems.

Our analysis identifies the cost of choosing a regime with a broader time-scale spectrum.
We show that approaching the broadening limit $\beta\downarrow0$ separates two responses.
The order parameter $\beta$ becomes less responsive to changes in the control parameters, while the modeled spectral shape becomes more sensitive to changes in the order parameter itself.
We call the first response steerability, denoted by~$\mathcal G$, and quantify the second through Fisher information with respect to~$\beta$. Its reciprocal defines Fisher stability, denoted by~$\mathcal S_{\mathrm F}$.
Thus, extending temporal reach (denoted by~$\mathcal R_N$ on a logarithmic scale) through spectral broadening carries both a loss of steerability and a loss of Fisher stability.
This is the reach--sensitivity trade-off.

\begin{figure}[tp!]
\centering
\begin{subfigure}[t]{0.44\linewidth}
\centering
\includegraphics[height=5.2cm]{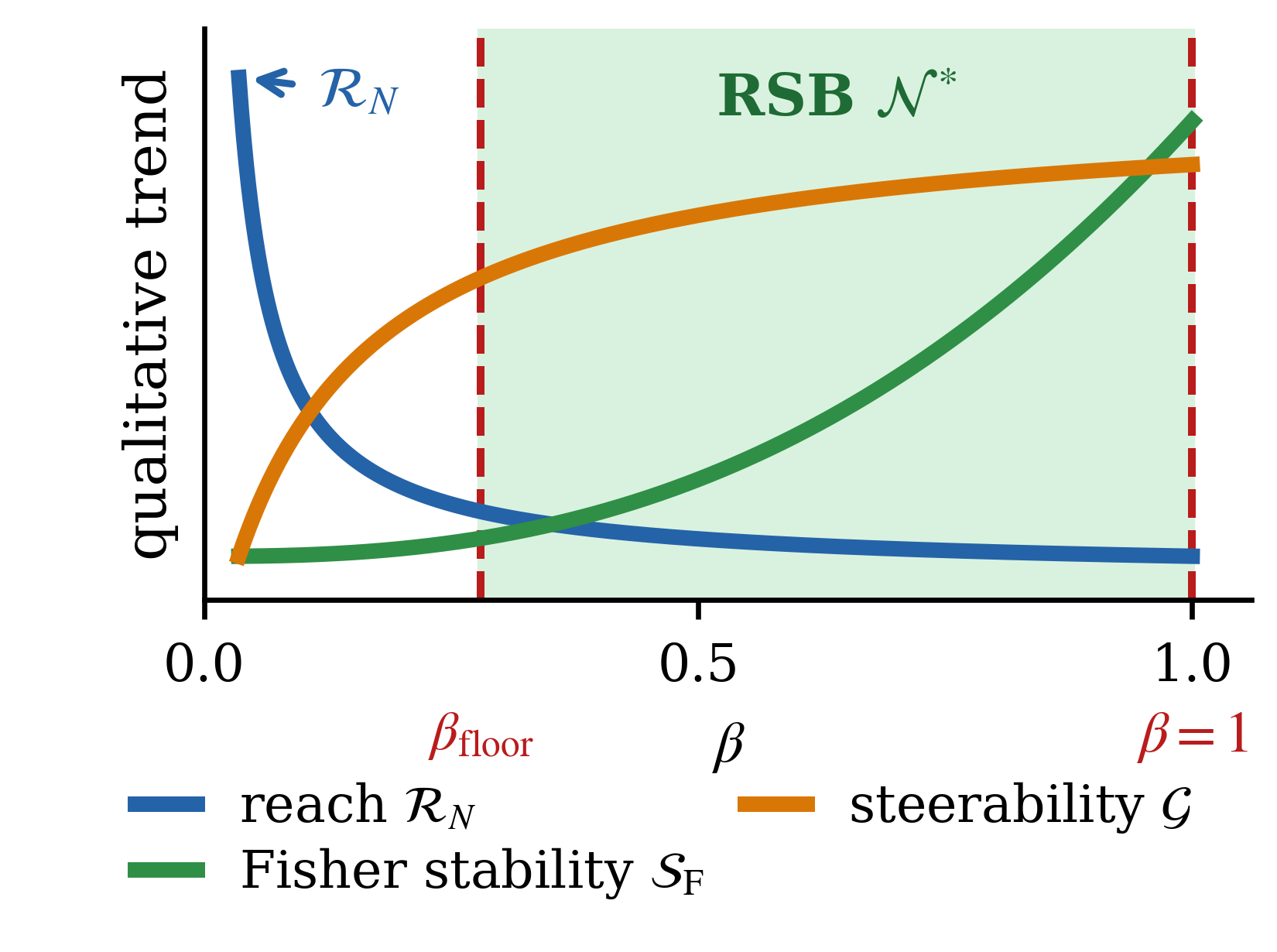}
\caption{}
\label{fig:tradeoff_curves_band}
\end{subfigure}\hfill
\begin{subfigure}[t]{0.54\linewidth}
\centering
\includegraphics[height=5.2cm]{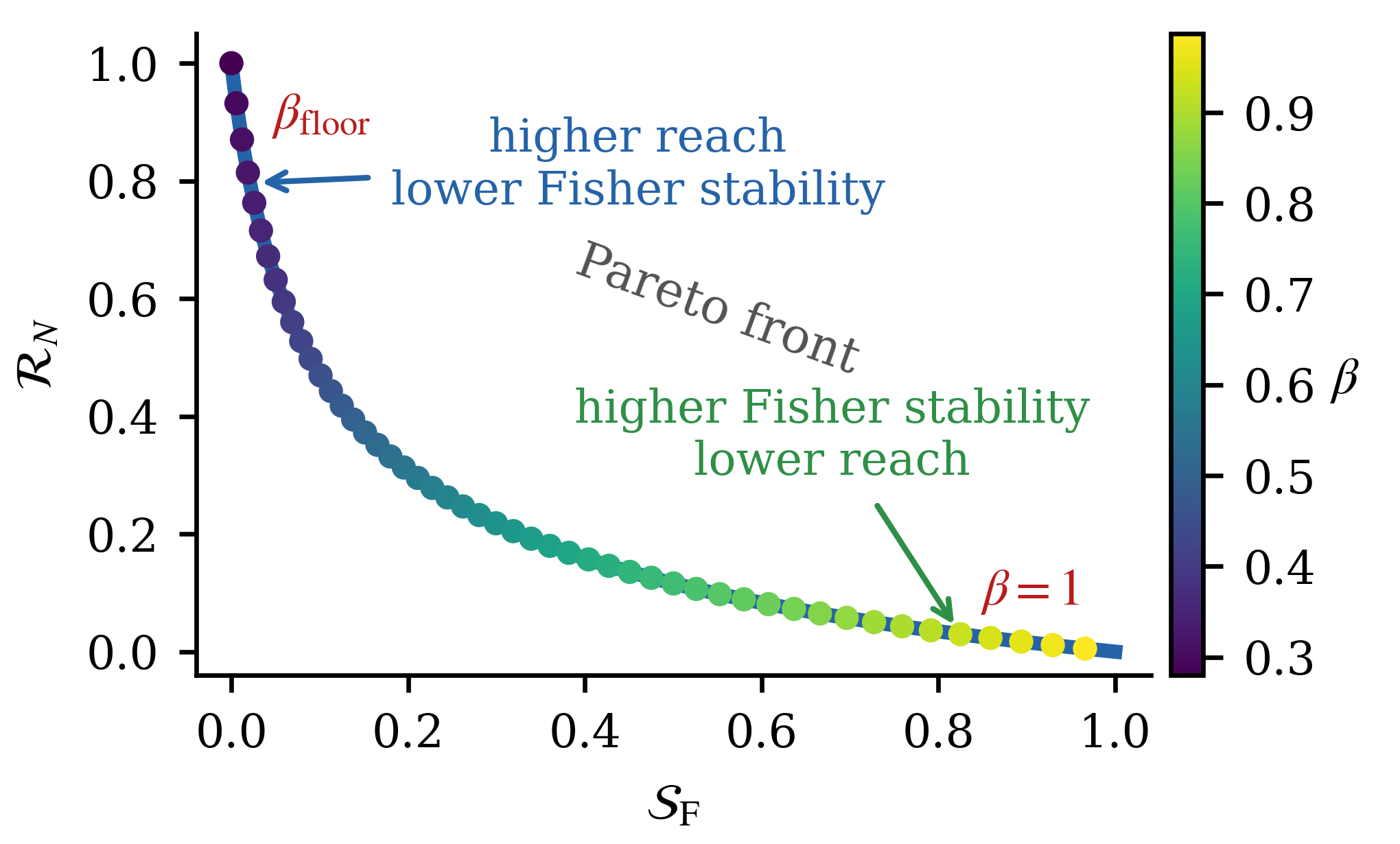}
\caption{}
\label{fig:tradeoff_curves_front}
\end{subfigure}
\caption{Schematic reach--sensitivity trade-off and the Pareto front.
\subref{fig:tradeoff_curves_band}~Broader time-scale spectra, corresponding to smaller~$\beta$, increase logarithmic reach~$\mathcal{R}_N$; toward the broadening edge this gain is accompanied by vanishing Fisher stability~$\mathcal{S}_{\mathrm{F}}$ and loss of steerability~$\mathcal{G}$.
The shaded RSB contains the dynamical regimes for which all three remain feasible.
\subref{fig:tradeoff_curves_front}~The same feasible points compared by logarithmic reach and Fisher stability form a Pareto front.
The lower boundary~$\beta_{\mathrm{floor}}$ is imposed by the minimum Fisher stability; $\beta=1$ is the upper boundary.
Because both objectives are functions of the scalar coordinate~$\beta$, the Pareto front is a curve even though the band has positive volume in control-parameter space; steerability and the remaining margins are enforced by membership in the band before points are compared.
Both panels are qualitative: curves are independently normalized and relative heights, intersections, and the displayed floor carry no quantitative meaning.}
\label{fig:tradeoff_curves}
\end{figure}

Finite margins turn that limitation into a feasible set of control targets.
We retain configurations with sufficient steerability and Fisher stability, defining the reach--sensitivity band (RSB)~$\mathcal N^*$, which has positive volume whenever nonempty.
Comparing logarithmic reach~$\mathcal R_N$ and Fisher stability~$\mathcal S_{\mathrm F}$ within this band gives an explicit Pareto front in the sense of multi-objective optimization~\citep{ehrgott2005multicriteria,emmerich2018tutorial}.
Figure~\ref{fig:tradeoff_curves_band} illustrates how reach, steerability, and Fisher stability vary with the spectral exponent~$\beta$.
Figure~\ref{fig:tradeoff_curves_front} shows the Pareto front, with steerability enforced as a feasibility constraint: moving toward greater reach requires giving up stability.

The proposed theoretical framework defines control targets for steering the learning dynamics while optimization based on stochastic gradient descent (SGD) continues to fit the task.

\paragraph{Contributions.}

\begin{enumerate}[label=(\arabic*)]

\item \emph{A Pareto front of feasible control targets.}
We formulate regime selection as a constrained optimization problem over the RSB.
Its Pareto front gives an explicit exchange between temporal reach and Fisher stability.
Requirements determine which compromises are feasible and select a target regime; a second stage chooses its most steerable realization within the available control set.

\item \emph{A structural limitation on temporal reach.}
We derive sensitivity decoupling along regular broadening limits: the order parameter $\beta$ becomes unresponsive to the controls while the modeled spectral law becomes increasingly sensitive to that parameter.
This establishes the reach--sensitivity trade-off and provides the theoretical basis for imposing finite margins on steerability and Fisher stability.

\item \emph{Experimental support for selecting and maintaining dynamical regimes.}
Experiments on trained gated RNNs support the predicted sensitivity decoupling and the selection of reach--stability compromises in new neural networks.
Under the same control budget, balancing these demands significantly improves timely acquisition followed by maintenance during continued learning, compared with selection based on Fisher information alone.
These results support using the Pareto front to select control targets that balance temporal reach and Fisher stability while retaining the responsiveness needed to steer the learning dynamics.

\end{enumerate}

These results provide a basis for developing control of learning dynamics with guarantees on the acquisition and maintenance of prescribed dynamical regimes.

\paragraph{Paper structure.}
Section~\ref{sec:related_work} places the contribution in the context of existing work.
Section~\ref{sec:setup} introduces the dynamical description and recalled learnability results.
Section~\ref{sec:ift} derives sensitivity decoupling, and Section~\ref{sec:tradeoff} develops the feasible band, Pareto front, and regime-selection rules.
Section~\ref{sec:experiments} presents the experimental tests, and Section~\ref{sec:discussion} discusses implications and future directions.
The appendices provide proofs and complementary theoretical analysis, together with experimental details and extended results.

\section{Related work}
\label{sec:related_work}

Qualitative changes in dynamical behavior provide a common thread linking our contribution to work on criticality, statistical sensitivity, memory, and stochastic optimization.
These connections concern both the computational capabilities of a dynamical regime and its response to perturbations.

Criticality has become a central language for describing adaptive living systems.
Across neural activity, collective animal behavior, and biological organization more broadly, critical regimes are associated with large dynamic range, long correlation lengths, flexible responses, and scale-free fluctuations~\citep{munoz2018colloquium,hengen2025criticality,romanczuk2023phase,sipling2026critical,obyrne2022criticality}.
Self-organized criticality gives a particularly strong version of this idea: critical behavior is a candidate dynamical setpoint maintained by the system itself~\citep{hesse2014self}.
However, the functional regime need not collapse to a single critical locus.
Hierarchical and modular structure can stretch criticality into an extended Griffiths-like region~\citep{moretti2013griffiths}.
Through a different mechanism, the interaction of fast neural activity with slow resource dynamics can sustain a memory-induced phase of long-range correlations over an extended parameter range~\citep{sun2025memory}.

In artificial neural systems, the edge-of-chaos tradition connects useful computation to the onset of chaotic dynamics.
Classical random RNNs exhibit a transition between ordered dynamics, where perturbations contract, and chaotic dynamics, where they amplify~\citep{sompolinsky1988chaos,bertschinger2004edge,landau2018coherent}.
Reservoir computing and deep signal-propagation analyses turned this transition into a design principle, associating useful computation with marginal stability, where perturbations are neither exponentially contracted nor amplified~\citep{poole2016exponential,bianchi2018recurrence,schoenholz2017deep,chen2018dynamical,liu2025chaotic,engelken2023lyapunov,GAO2025117333}.
A complementary perspective concerns transient chaos: complex and sensitive trajectories can eventually converge to stable equilibria, even in dissipative systems without invariant chaotic sets~\citep{motter2013doubly}.
Recent work identifies such transient complexity in recurrent reasoning models, relating difficult tasks to intricate convergence-time geometry~\citep{lai2026fractal}.
Basin entropy~\citep{daza2016basin}, applied there to settling-time labels, quantifies uncertainty in reasoning duration across nearby initial conditions.
These observations highlight computationally relevant transient behavior beyond the late-training description considered here.

Information geometry provides another way to characterize changes in dynamical behavior, through the sensitivity of observed probability laws to control parameters~\citep{prokopenko2011relating,kalloniatis2018fisher,livi2018edge}.
Fisher information measures the local distinguishability of these laws, with divergence indicating increasing sensitivity in control-parameter space~\citep{amari2000methods}.
Near criticality, enhanced susceptibilities can produce large responses to weak inputs, making such regimes attractive for systems that must react to external conditions~\citep{livi2018edge,munoz2018colloquium}.
Trajectory-based information geometry also identifies bifurcation-relevant parameter combinations through the scaling of Fisher-information eigenvalues with observation time~\citep{anderson2023sloppy}.
Related studies of low-dimensional maps examine finite-time scaling of Lyapunov exponents and parameter susceptibility, with the latter admitting a Fisher-information interpretation under Gaussian observation noise~\citep{martin2025finitetime}.
Beyond criticality detection, Fisher information has been used to track how parameter-relevant information passes through trained neural networks and to identify information loss associated with overfitting~\citep{weimar2025fisher}.

Qualitative changes also arise in the dynamics of stochastic optimization.
At large learning rates, stochastic optimization may converge to a low-dimensional random attractor, with generalization bounded through a sharpness dimension derived from the Hessian spectrum along that attractor~\citep{tuci2026generalization}.
\citet{ly2025multifractal} connect a multifractal loss landscape to non-stationary anomalous diffusion and an extended edge of chaos; their fractional-diffusion analysis describes how heavy-tailed optimizer dynamics favor smoother regions with flatter minima.
In a complementary nonequilibrium account, \citet{zhang2025heavytailed} derive heavy-tailed parameter updates from a competition between entropic exploration and a mutual-information constraint that keeps updates relevant to the task.
This randomness--relevance trade-off connects the statistical organization of learning to the demands imposed by the task.
Together, these accounts motivate treating the dynamical regime as a property of the coupled network--optimizer system.

These perspectives also clarify why identifying a critical boundary does not by itself determine which regime should be selected.
The edge-of-chaos and Fisher-information criteria measure different responses: amplification of state perturbations and sensitivity of a statistical law to control parameters.
They need not select the same dynamical regime~\citep{livi2018edge}, and neither alone specifies how computational capability, control responsiveness, and statistical stability should be balanced during training.
For driven systems, useful regimes can also extend beyond the boundaries targeted by these criteria.
Heavy-tailed RNNs can display broadened near-critical regimes or robust critical windows~\citep{xie2025slow,kojima2026robust}, while deep-network phase diagrams can involve multiple response diagnostics~\citep{lesser2026competing}.
In driven random RNNs, memory measures can peak before the edge of chaos~\citep{haruna2019optimal}.
Similarly, \citet{azizpour2026finite} show that finite integration time shifts the sensitivity-optimal regime away from criticality in random networks of probabilistic spiking neurons.
The gain in sensitivity must then be balanced against long time scales and large fluctuations, placing the optimum at a task-dependent distance from the critical point.

The geometry of parameter sensitivity provides a further reason to consider regions of useful behavior.
The sloppy-model literature shows that multi-parameter biological models can be sensitive to only a few parameter combinations, leaving many directions weakly constrained~\citep{daniels2008sloppiness,bauer2025optimization}.
Near-optimal performance can therefore coexist with substantial parameter variability.
This motivates asking which regions satisfy explicit performance and response requirements, and how the remaining freedom can be used to select a suitable realization.

Memory makes the computational consequences of dynamical organization particularly concrete.
At a continuous transition, correlation lengths diverge and, under dynamical scaling, correlation and relaxation times grow through critical slowing down~\citep{munoz2018colloquium}.
In RNNs, this provides a basis for expecting near-critical dynamics to preserve input traces over longer intervals, although the optimum of a particular memory measure need not lie at the critical locus~\citep{bertschinger2004edge,haruna2019optimal}.
Longer retention can also carry costs.
Even in a contractive linear RNN, longer memory can increase hidden-state sensitivity to recurrent weights and sharpen the loss near the optimum~\citep{zucchet2024vanishing}.
For a class of continuous-time nonlinear RNNs, stable approximation of a target input--output map as network width grows requires exponentially decaying memory~\citep{wang2024inverse}.

Other computational trade-offs arise within a fixed dynamical system.
The memory--nonlinearity trade-off in reservoir computing concerns the allocation of bounded information-processing capacity between linear memory and nonlinear transformations~\citep{dambre2012information,inubushi2017reservoir}; recent architectures seek to separate these demands~\citep{xia2023reservoir}.
The trade-off studied here concerns a different combination of properties: temporal reach of learning, responsiveness of the dynamical regime to controls, and stability of its modeled time-scale spectrum.
Our contribution connects these properties through a common order parameter and organizes their feasible compromises on a Pareto front.
This turns the dynamical organization of learning into a basis for selecting control targets according to prescribed requirements.

\section{Setup and recalled results}
\label{sec:setup}

The analysis builds on the stochastic framework of the anti-collapse theory~\citep{livi_anticollapse} and on the finite-sample learnability scaling results~\citep{livi2026learnability}.
The anti-collapse theory provides a mesoscopic model of the late-training dynamics of gated RNNs, with a mechanistic description of how effective time scales emerge and organize under SGD-like optimization.
The vector~$\omega$ introduced below defines a control-parameter space of dynamical regimes.
In our analysis, $\beta(\omega)$ serves both as the exponent of the time-scale tail model and as an order parameter characterizing the learning dynamics.

\subsection{Recurrent neural network model and coupling through effective learning rates}
\label{sec:rnn_sgd}

We consider the multi-gate RNN studied in~\citep{livi2025timescale,livi2026learnability,livi_anticollapse} with $H$ neurons, whose hidden state $h_t\in\mathbb{R}^H$ evolves as
\begin{equation}
\label{eq:multi_gate_update}
h_t = (1-s_t)\odot h_{t-1} + s_t\odot \tanh(W_h x_t + U_h h_{t-1} + b_h),
\end{equation}
where $\odot$ denotes the Hadamard product and
$s_t\in(0,1)^H$ is a vector of neuron-specific gates, parametrized as $s_t=\sigma(z_t),\ z_t=W_s x_t+U_s h_{t-1}+b_s$.
Here, $x_t$ is the input, $W_h,W_s$ are the input weight matrices, $U_h,U_s$ are the recurrent weight matrices, and $b_h,b_s$ are bias vectors.
The logistic function $\sigma(u)=(1+e^{-u})^{-1}$ is applied componentwise.
Each gate determines how much of the previous state is retained and how much of the candidate state is incorporated.

This is the simplest gated RNN model that exhibits the regimes studied here.
Its per-neuron, time-varying time scales have qualitatively similar characteristics, in terms of learnability and of the associated phases, to those of more complex recurrent models such as the LSTM and GRU~\citep{livi2026learnability}. We therefore focus the following analysis on Eq.~\eqref{eq:multi_gate_update}.

At optimization iteration~$r$, the trainable parameter vector~$\theta_r$ follows the SGD-like update
\begin{equation}
\label{eq:sgd_update}
\theta_{r+1}
= \theta_r - \Lambda_r\,\nabla_\theta\mathcal{L}(\theta_r),
\end{equation}
where $\mathcal L$ is the task loss and $\Lambda_r$ is the optimizer preconditioner.
It equals $\eta_{\mathrm{sgd}} I$, with learning rate $\eta_{\mathrm{sgd}}>0$, under plain SGD and contains adaptive per-parameter rates under adaptive optimizers.

During training, the state-space dynamics generated by the recurrent architecture and the parameter-space dynamics generated by the optimizer form a coupled system rather than two independent processes.
As formalized in~\citep{livi2025timescale}, this coupling is mediated by neuron-wise \emph{effective learning rates}: each effective rate quantifies how strongly information transported from a temporal lag by the recurrent dynamics contributes to the parameter update applied by the optimizer.

For neuron~$q$ and lag~$\ell$, the resulting effective learning rate factorizes as
\begin{equation}
\label{eq:GELR}
\mu^{(q)}_{t,\ell}
= \Lambda^{(q)}_{r,\ell}\,\Gamma^{(q)}_{t,\ell},
\end{equation}
where $\Gamma^{(q)}_{t,\ell}$ is the transport factor generated by the gates and recurrent Jacobians, while $\Lambda^{(q)}_{r,\ell}>0$ is the Rayleigh projection~\citep{livi2026learnability} of~$\Lambda_r$ onto the parameter-space direction associated with neuron~$q$ at lag~$\ell$. Under plain SGD, $\Lambda^{(q)}_{r,\ell}=\eta_{\mathrm{sgd}}$; under adaptive optimization it varies across neurons, lags, and training iterations.

The factorization~\eqref{eq:GELR} separates the architectural and optimizer contributions without making their dynamics independent. The architecture determines how a lagged signal is transported and shapes the gradients that update the optimizer state.
The resulting optimizer-scaled update changes the weights and gates, and therefore changes subsequent transport factors. The two dynamics consequently form a feedback loop along the training trajectory, with $\mu^{(q)}_{t,\ell}$ as the local variable mediating their coupling.

At the population level, this coupling strength is summarized by the intensive envelope. Writing $\mu_{t,\ell}=(\mu^{(1)}_{t,\ell},\ldots,\mu^{(H)}_{t,\ell})$, define
\begin{equation}
\label{eq:coupling_envelope}
f(\ell)
=
\frac{1}{H}\,\|\mu_{t,\ell}\|_1
=
\frac{1}{H}\sum_{q=1}^{H}
\bigl|\mu^{(q)}_{t,\ell}\bigr|.
\end{equation}
The value~$f(\ell)$ measures the aggregate strength~\citep{livi2026learnability} of the coupling at lag~$\ell$, but the relevant object is its decay profile as~$\ell\to\infty$.

The envelope links the architecture--optimizer coupling to sample-complexity requirements and learnability windows, as discussed in Section~\ref{sec:phase_learnability}.

\subsection{Stationary spectral closure and the tail exponent $\beta$}
\label{sec:stationary_model}

For each neuron, let~$\bar\mu_q$ denote the asymptotic per-step decay rate extracted from its effective-learning-rate profile, and define the equivalent log-effective learning rate (log rate, for short) and time-scale coordinates $\zeta_q=\log\bar\mu_q$ and $\tau_q=\bar\mu_q^{-1}=e^{-\zeta_q}$.
Throughout, \emph{spectrum} refers to the population distribution of these (effective) time scales across neurons, described by its stationary density in either coordinate; time-scale spectrum and time-scale distribution are used interchangeably, although we use density or distribution when a more precise mathematical terminology is needed.
The anti-collapse theory~\citep{livi_anticollapse} invokes its quasi-stationary population closure only in the late-training regime.
It then replaces the empirical population of log-effective learning rates by a normalized stationary density~$\rho_\infty(\zeta;\omega)$ on~$\mathbb{R}$, generated by restoring drift, Gaussian diffusion, and tempered heavy-tailed jumps.
This density represents the complete stationary law, including its central body and both tails.

\begin{remark}[Scope of the stationarity assumption]
\label{rem:stationarity_scope}
Stationarity enters as a local late-training assumption, not as a property of the transient optimization trajectory: before that regime the empirical log-rate law may evolve with training time, and the closure is not applied.
At the mesoscopic level, we describe the learning dynamics through the time scales of the architecture--optimizer coupling.
Quasi-stationarity means that the distribution of these time scales remains approximately unchanged over an observation window long enough to estimate the statistics of interest.
Individual network parameters and optimizer states may continue to fluctuate; they need not converge to fixed values.
\end{remark}

The vector
\begin{equation}
\label{eq:control_vector}
\omega=(\kappa,\eta_G,\eta_J,\alpha_{\mathrm{jump}},\lambda),
\end{equation}
collects the mesoscopic controls of the anti-collapse model.
The restoring-drift strength~$\kappa$ opposes excursions toward very small effective rates, and hence very long time scales.
The intensities~$\eta_G$ and~$\eta_J$ set the strengths of Gaussian diffusion and jump fluctuations in the log rates, respectively.
The jump tail index~$\alpha_{\mathrm{jump}}$ shapes the relative weight of different jump sizes, while the tempering rate~$\lambda$ suppresses large jumps.

In the regimes studied here, the stationary model gives an exponential far-left tail~\citep{livi_anticollapse},
\begin{equation}
\label{eq:left_tail}
\rho_\infty(\zeta;\omega)\sim C(\omega)\,e^{\beta(\omega)\zeta},
\qquad \zeta\to-\infty,
\end{equation}
where $C(\omega)>0$ is the tail amplitude and the exponent~$\beta(\omega)\in(0,\lambda)$ is determined by the characteristic equation
\begin{equation}
\label{eq:characteristic_equation}
\Phi(\beta;\omega)
=
\eta_G\,\beta^2
\;+\;
\Psi^*(\beta;\omega)
\;-\;
\kappa\,\beta
\;=\; 0,
\end{equation}
where $\Psi^*(\beta;\omega)$ is the adjoint jump symbol; the root $\beta$ is called spectral exponent in \citep{livi_anticollapse}.
We write $\beta(\omega)$ when emphasizing its dependence on the controls $\omega$, and simply $\beta$ otherwise.

Because the jump intensity enters the L\'evy measure linearly, we write
\begin{equation}
\label{eq:normalized_jump_symbol}
\Psi^*(\beta;\omega)
=
\eta_J\,
\bar{\Psi}^*(\beta;\alpha_{\mathrm{jump}},\lambda),
\end{equation}
where $\bar{\Psi}^*$ is the adjoint jump symbol normalized by the intensity~$\eta_J$.
Its integral definition and properties are given in Appendix~\ref{app:proof_spectral_sensitivity}.

The change of variables $\tau=e^{-\zeta}$ gives the time-scale density in terms of the log-rate density.
Applying it to Eq.~\eqref{eq:left_tail} gives the right tail,
\begin{equation}
\label{eq:timescale_pushforward}
p_\infty(\tau;\omega) = \frac{\rho_\infty(-\log\tau;\omega)}{\tau} \sim C(\omega)\,\tau^{-1-\beta(\omega)}, \qquad \tau\to\infty.
\end{equation}

\subsection{Anti-collapsed domain, order parameter, and learnability costs}
\label{sec:phase_learnability}

\paragraph{Anti-collapsed domain.}
\label{par:anticollapsed_domain}

We now identify the control configurations for which this power-law tail description applies.
We consider the jump-active control domain
\begin{equation}
\label{eq:control_domain}
\Omega
=\bigl\{\omega:\ \kappa>0,\ \eta_G\ge0,\ \eta_J>0,\
\alpha_{\mathrm{jump}}\in(0,2),\ \lambda>0\bigr\}.
\end{equation}
We call~$\Omega$ the \emph{full control domain}.
A \emph{restricted control family} confines the available configurations to a subset of~$\Omega$, for example by fixing some controls or limiting their ranges.

We adopt the stationary model described above, with restoring drift tending to~$\kappa>0$ as~$\zeta\to-\infty$.
\begin{definition}[Anti-collapsed domain]
\label{def:anticollapsed_domain}
For the reach--sensitivity analysis, the \emph{anti-collapsed domain}~$\mathcal A$ consists of the configurations~$\omega\in\Omega$ for which the characteristic equation~\eqref{eq:characteristic_equation} has an interior positive root~$\beta(\omega)\in(0,\lambda)$.
Equivalently,
\begin{equation}
\label{eq:anticollapsed_domain}
\mathcal A
=\bigl\{\omega\in\Omega:\ \Phi(\lambda;\omega)>0\bigr\}
=\bigl\{\omega\in\Omega:\ \eta_J>\eta_J^*(\omega)\bigr\}.
\end{equation}
\end{definition}

The existence threshold is
\begin{equation}
\label{eq:threshold_etaJ}
\eta_J^*(\omega)
=\frac{[\kappa\lambda-\eta_G\lambda^2]^+}
       {\psi_0(\alpha_{\mathrm{jump}},\lambda)},
\qquad
\psi_0(\alpha_{\mathrm{jump}},\lambda)
=\bar{\Psi}^*(\lambda;\alpha_{\mathrm{jump}},\lambda)>0.
\end{equation}
If~$\eta_G\lambda\ge\kappa$, this threshold is zero, so every positive jump intensity places the configuration in~$\mathcal A$.

On~$\mathcal A$, the exponent~$\beta(\omega)$ governs the power-law time-scale tail~\eqref{eq:timescale_pushforward} and varies smoothly with the controls.
This allows us to quantify how control adjustments change the spectrum and to formulate regime selection.
For~$0<\eta_J<\eta_J^*$, the stationary model also admits \emph{tempering-controlled anti-collapse}, where~$\lambda$ sets the leading power of the envelope, with a logarithmic correction~\citep{livi_anticollapse}; this case lies outside our analysis.
Table~\ref{tab:phase_taxonomy} compares the scalings on~$\mathcal A$ with those of the collapsed Gaussian benchmark.

\begin{table}[tp!]
\centering
\small
\setlength{\tabcolsep}{4pt}
\begin{tabular}{@{}lllll@{}}
\toprule
\textbf{Regime} & \textbf{Jump intensity} & \textbf{Density tail} $p_\infty(\tau)$ & \textbf{Envelope} $f(\ell)$ & \textbf{Window} $\mathcal{H}_N$ \\
\midrule
Anti-collapsed $\mathcal{A}$ & $\eta_J>\eta_J^*$ & $\tau^{-1-\beta}$ & $\ell^{-\beta}$ & $N^{1/(\kappa_\alpha\beta)}$ \\
Collapsed (Gaussian) & $\eta_J=0$ & lognormal & $e^{-\ell/\tau_*}$ & $\log N$ \\
\bottomrule
\end{tabular}
\caption{Time-scale density, coupling envelope, and learnability window.
The scalings on $\mathcal{A}$ are given at fixed controls, up to multiplicative constants.
The concentration exponent is $\kappa_\alpha=\alpha/(\alpha-1)$ for fluctuation tail index $\alpha\in(1,2]$.
The Gaussian benchmark is an Ornstein--Uhlenbeck process with globally linear restoring drift.
Its exponential envelope and logarithmic window apply over the lag range dominated by the median time scale~$\tau_*$~\citep{livi_anticollapse,livi2026learnability}.}
\label{tab:phase_taxonomy}
\end{table}

\paragraph{Order parameter.}
On $\mathcal{A}$, the exponent~$\beta$ distinguishes broad spectra ($0<\beta<1$) from concentrated spectra ($\beta>1$).
By Eq.~\eqref{eq:timescale_pushforward}, the mean time scale diverges for $\beta\le1$ and is finite for $\beta>1$; we call $\beta=1$ the moment transition.
We will show how varying~$\beta$ leads to qualitatively different learning regimes, which we characterize through the trade-off between temporal reach, steerability, and spectral stability.
We call $\beta$ an \emph{order parameter} because its value, inferred from the time-scale spectrum, helps locate the network's dynamical regime within this trade-off.

We generally use ``order parameter'' when discussing the characterization, selection, and control of dynamical regimes, and ``exponent'' when emphasizing its role in the power-law tail model or its determination by the characteristic equation~\eqref{eq:characteristic_equation}.

\paragraph{Learnability window and temporal reach.}
Within the anti-collapsed domain~$\mathcal A$, the order parameter~$\beta$ links the time-scale spectrum to the sample complexity and learnability window of the learning dynamics.
With the optimizer factors bounded above and away from zero, the power-law spectrum~\eqref{eq:timescale_pushforward} gives an envelope~\eqref{eq:coupling_envelope} that decays as $f(\ell)\asymp\ell^{-\beta}$~\citep{livi_anticollapse,livi2026learnability}.
Under the heavy-tailed finite-sample model of~\citet{livi2026learnability}, this envelope determines the sample requirement for detecting a dependence at lag~$\ell$:
\begin{equation}
\label{eq:envelope_sample_complexity}
N(\ell)\asymp f(\ell)^{-\kappa_\alpha},
\qquad
\kappa_\alpha=\frac{\alpha}{\alpha-1},
\end{equation}
where $\alpha\in(1,2]$ is the tail index of the finite-sample fluctuations, distinct from the jump-process parameter~$\alpha_{\mathrm{jump}}$ of Eq.~\eqref{eq:control_vector}.

Inserting the power-law envelope $f(\ell)\asymp\ell^{-\beta}$ into Eq.~\eqref{eq:envelope_sample_complexity} at a fixed sample budget~$N$ gives the learnability window~$\mathcal{H}_N$~\citep{livi2026learnability}
\begin{equation}
\label{eq:learnability_horizon}
\mathcal{H}_N
\asymp
N^{1/(\kappa_\alpha\beta)},
\qquad
\omega\in\mathcal{A},
\end{equation}
where $\asymp$ denotes equality up to multiplicative constants.
At fixed sample budget~$N$ and fluctuation index~$\alpha$, the power-law factor $N^{1/(\kappa_\alpha\beta)}$ increases monotonically as~$\beta$ decreases.

Because~\eqref{eq:learnability_horizon} is a scaling law rather than an exact finite-sample identity, subsequent calculations isolate its leading $\beta$-dependence through the proxy
\begin{equation}
\label{eq:learnability_proxy}
\widetilde{\mathcal H}_N(\beta) = N^{1/(\kappa_\alpha\beta)}.
\end{equation}
For any two fixed exponents $\beta_1<\beta_2$ at the same fluctuation index~$\alpha$, Eq.~\eqref{eq:learnability_horizon} gives a larger learnability window for~$\beta_1$ once the sample budget is sufficiently large.

We use the learnability window as a quantification for temporal reach of the learning dynamics.
As we defined it, temporal reach is related to memory, but it is not a conventional memory measure such as autocorrelation, auto-mutual information or memory capacity.
Those describe how long the state of a network keeps a trace of its past, whereas reach tells up to which lag a dependence can be learned from $N$~samples.
Both originate in the spectrum of time scales~$\tau_q$, which sets how past information is retained, and each follows from it under its own assumptions (Appendix~\ref{app:memory_reach}).
A longer reach is therefore expected to come with a longer memory, and we use the word memory informally in this sense.

\subsection{Scope of the analysis}
The sensitivity and regime-selection results assume that the architecture--optimizer pair can operate in~$\mathcal{A}$ during late training. The experiments provide empirical evidence of anti-collapse in the trained networks.
Establishing conditions or control mechanisms that guarantee entry into~$\mathcal{A}$ and continued operation within it is outside the scope of this paper and is left to future control-theoretic work.

\section{Sensitivity decoupling at the broadening edge}
\label{sec:ift}

How does $\beta$ change when the mesoscopic controls~$\omega$ are perturbed?
The trade-off analysis requires the gradient $\nabla_\omega\beta$, but the order parameter has no general explicit formula in terms of the controls.
It is specified implicitly by the characteristic equation~\eqref{eq:characteristic_equation}.

The implicit function theorem (IFT)~\citep{krantz2002implicit} supplies the missing link between this implicit description and parametric sensitivity.
If~$\Phi$ is smooth near a root and $\partial_\beta\Phi\ne0$ there, the theorem guarantees that the root is a smooth function of nearby controls.
Differentiating the resulting identity then expresses its sensitivities through the partial derivatives of~$\Phi$.
The following proposition verifies the additional nonzero-derivative condition throughout~$\mathcal{A}$ and uses the IFT to obtain a smooth order parameter and an explicit sensitivity formula.

\begin{proposition}[Smooth dependence of the order parameter on the controls]
\label{prop:spectral_sensitivity}
At every~$\omega\in\mathcal{A}$, the characteristic function~$\Phi$
is jointly smooth near its unique positive root and satisfies
the transversality condition
\begin{equation}
\label{eq:nonzero_derivative}
\partial_\beta\Phi(\beta(\omega);\omega)>0,
\end{equation}
at that root. The IFT therefore gives a unique local $C^\infty$ root function of the controls.
Uniqueness of the positive root makes these local functions agree on overlaps, defining a single $C^\infty$ function
\[
  \beta:\mathcal{A}\longrightarrow(0,\infty),
  \qquad
  \Phi(\beta(\omega);\omega)=0,
  \qquad 0<\beta(\omega)<\lambda.
\]
Differentiating this identity gives, for every control component~$\omega_j$,
\begin{equation}
\label{eq:ift_sensitivity}
\frac{\partial \beta}{\partial \omega_j}
=
-\frac{\partial \Phi / \partial \omega_j}
      {\partial \Phi / \partial \beta}
\bigg|_{\beta=\beta(\omega)},
\end{equation}
where
\begin{equation}
\label{eq:dPhi_dbeta}
\frac{\partial \Phi}{\partial \beta}
=
2\eta_G \beta + \Psi^{*\prime}(\beta) - \kappa
\end{equation}
is strictly positive at the root.
\end{proposition}
The proof is given in Appendix~\ref{app:proof_spectral_sensitivity}.
The nonzero derivative~\eqref{eq:nonzero_derivative} ensures that a small control change can be
matched by a unique nearby change of the root; the IFT makes this
response differentiable, without requiring an explicit solution for~$\beta$.
In Eq.~\eqref{eq:ift_sensitivity}, the numerator measures how the characteristic equation~$\Phi$ changes when the control parameter~$\omega_j$ is perturbed while holding~$\beta$ fixed.
The denominator measures how steeply~$\Phi$ changes in the spectral direction at the root.
The positive denominator makes $\nabla_\omega\beta$ smooth throughout
$\mathcal{A}$, so its components give the local response of the spectral
exponent to each control.

The next subsection (Section~\ref{sec:sensitivity_gradient}) computes the componentwise sensitivities needed in the trade-off analysis. In Section \ref{sec:beta_to_zero} we show the effects of driving $\beta\downarrow0$ and the implications in terms of sensitivity decoupling.

\subsection{Parametric-sensitivity gradient}
\label{sec:sensitivity_gradient}

Collecting the partial derivatives in
Proposition~\ref{prop:spectral_sensitivity} for every component of the control vector $\omega$ yields the parametric-sensitivity gradient
\begin{equation}
\label{eq:parametric-sensitivity_gradient}
\nabla_{\omega}\beta
=
\left(
\frac{\partial\beta}{\partial\kappa},\;
\frac{\partial\beta}{\partial\eta_G},\;
\frac{\partial\beta}{\partial\eta_J},\;
\frac{\partial\beta}{\partial\alpha_{\mathrm{jump}}},\;
\frac{\partial\beta}{\partial\lambda}
\right),
\end{equation}
each component computable from~\eqref{eq:ift_sensitivity} without ambiguity.

For compactness, let
\begin{equation}
\label{eq:sensitivity_denominator}
D(\omega)
=
\partial_\beta\Phi\bigl(\beta(\omega);\omega\bigr)
=
2\eta_G\beta+\Psi^{*\prime}(\beta)-\kappa
>0,
\end{equation}
where every quantity on the right is evaluated at the positive root.
The normalized factorization~\eqref{eq:normalized_jump_symbol} makes the jump-intensity derivative explicit.
Direct differentiation of~\eqref{eq:characteristic_equation} then gives all five components:
\begin{align}
\frac{\partial\beta}{\partial\kappa}
&=\frac{\beta}{D(\omega)}>0,
\label{eq:sensitivity_kappa}\\
\frac{\partial\beta}{\partial\eta_G}
&=-\frac{\beta^2}{D(\omega)}<0,
\label{eq:sensitivity_etaG}\\
\frac{\partial\beta}{\partial\eta_J}
&=-\frac{\bar{\Psi}^*(\beta)}{D(\omega)}<0,
\label{eq:sensitivity_etaJ}\\
\frac{\partial\beta}{\partial\alpha_{\mathrm{jump}}}
&=-\frac{\partial_{\alpha_{\mathrm{jump}}}\Psi^*(\beta)}{D(\omega)},
\label{eq:sensitivity_alpha}\\
\frac{\partial\beta}{\partial\lambda}
&=-\frac{\partial_\lambda\Psi^*(\beta)}{D(\omega)}>0.
\label{eq:sensitivity_lambda}
\end{align}
Appendix~\ref{app:componentwise_sensitivities} derives the five
sensitivity numerators.
The small-$\beta$ expansion~\eqref{eq:appendix_jump_symbol_small_beta},
proved in Appendix~\ref{app:jump_symbol_expansion}, is uniform
on compact subsets of the admissible jump-parameter domain.
It shows that the Gaussian-diffusion and jump-intensity numerators
are both quadratic near the broadening edge.
Their relative magnitude depends on the normalized jump second
moment~\eqref{eq:appendix_normalized_jump_variance} and on the
chosen control parametrization.
Table~\ref{tab:sensitivity_signs} collects the signs and their
interpretation.

\begin{table}[tp!]
\centering
\small
\begin{tabularx}{\textwidth}{@{}lccX@{}}
\toprule
\textbf{Control parameter}
  & \textbf{IFT numerator} $\partial_{\omega_j}\Phi$
  & $\operatorname{sign}(\partial_{\omega_j}\beta)$
  & \textbf{Effect of increasing the control parameter} \\
\midrule
Restoring drift $\kappa$
  & $-\beta<0$ & $+$
  & Raises $\beta$ and concentrates the time-scale spectrum. \\
Gaussian diffusion $\eta_G$
  & $\beta^2>0$ & $-$
  & Lowers $\beta$ and broadens the time-scale spectrum. \\
Jump intensity $\eta_J$
  & $\bar{\Psi}^*(\beta)>0$ & $-$
  & Lowers $\beta$ and broadens the time-scale spectrum. \\
Jump tail index $\alpha_{\mathrm{jump}}$
  & $\partial_{\alpha_{\mathrm{jump}}}\Psi^*$ & indeterminate
  & Reweights the normalized L\'evy density across jump sizes; the net spectral effect is regime-dependent. \\
Tempering rate $\lambda$
  & $\partial_\lambda\Psi^*<0$ & $+$
  & Suppresses large jumps, raises $\beta$, and concentrates the time-scale spectrum. \\
\bottomrule
\end{tabularx}
\caption{Componentwise response of the order parameter~$\beta$.
The positive IFT denominator makes the response sign opposite to the
sign of $\partial_{\omega_j}\Phi$. Restoring drift and tempering
increase~$\beta$ and concentrate the time-scale spectrum, whereas
Gaussian diffusion and jump intensity decrease~$\beta$ and broaden
it. The jump-tail-index response has no parameter-independent sign.
Near $\beta=0$, the Gaussian-diffusion and jump-intensity numerators
are both quadratic in~$\beta$, so the table does not imply a universal
efficiency ordering between these two broadening channels.}
\label{tab:sensitivity_signs}
\end{table}

\subsection{Behavior for $\beta \downarrow 0$}
\label{sec:beta_to_zero}

As $\beta$ decreases toward zero, the reach proxy grows.
To understand the cost of this broadening, we distinguish two kinds of sensitivity.
The first is \emph{parametric sensitivity}, measuring how much the
order parameter~$\beta$ moves when the control vector~$\omega$ is
perturbed. It is governed by the IFT gradient~$\nabla_\omega\beta$;
we call its magnitude~$\mathcal{G}$ the steerability.
The second is \emph{distributional sensitivity}, measuring how much the modeled spectral law changes per unit change in~$\beta$.
It is quantified by the Fisher information~$\mathcal{I}(\beta)$, whose inverse defines the Fisher stability~$\mathcal{S}_{\mathrm{F}}(\beta)$.
Near~$\beta=0$, the two sensitivities move in opposite directions: the
steerability~$\mathcal{G}$ vanishes, whereas the tail-based model developed below gives a diverging distributional sensitivity.

\subsubsection{Parametric sensitivity}
Small values of the order parameter~$\beta$ can arise through different changes in the
controls, with different consequences for steerability. We consider
progressive broadening while the restoring drift remains active and
the jump-law parameters remain away from their boundary values. The
following definition specifies this asymptotic regime; the subsequent
results show that the available parametric response becomes
arbitrarily small within it.
The sequence indexes dynamical regimes with progressively broader time-scale spectra, not successive training steps.

\begin{definition}[Regular broadening limit]
\label{def:regular_broadening}
Let $\{\omega_n\}_{n\ge1}\subset\mathcal{A}$ be a sequence of control vectors, write
$\omega_n=(\kappa_n,\eta_{G,n},\eta_{J,n},
\alpha_{\mathrm{jump},n},\lambda_n)$, and set
$\beta_n=\beta(\omega_n)$. We say that the sequence approaches a regular broadening limit if
\begin{enumerate}[label=(\roman*),leftmargin=2.2em]
\item $\beta_n\to0$;
\item the restoring drift remains active:
      $\kappa_n\ge\kappa_0>0$;
\item the jump-law parameter pair
      $(\alpha_{\mathrm{jump},n},\lambda_n)$ remains in a compact set
      contained in its admissible domain $(0,2)\times(0,\infty)$.
\end{enumerate}
\end{definition}

These assumptions have direct roles.
Condition~(ii) excludes the degenerate route $\kappa\to0$, which switches off the restoring force.
Condition~(iii) keeps the moments of the normalized jump law and their derivatives with respect to the jump-law parameters uniformly bounded; it excludes broadening obtained by removing tempering or approaching an endpoint of the jump family.
It does not prescribe how rapidly the controls vary or whether Gaussian diffusion or jump intensity supplies the broadening.
A regular broadening limit is a device of the analysis: it describes a direction in control-parameter space, not a state that training has to reach.
Its finite counterpart is a \emph{broadening path}, a finite set of dynamical regimes ordered by increasing noise at fixed restoring drift.
The experiments of Section~\ref{sec:experiments} realize such paths in realistic trained networks.

The two noise sources enter the small-$\beta$ behavior through a single quantity, the \emph{broadening coefficient}
\begin{equation}
\label{eq:broadening_coeff}
C_2(\omega)
=\eta_G+\tfrac12\eta_J\,\bar\sigma^2(\alpha_{\mathrm{jump}},\lambda),
\qquad
C_{2,n}=C_2(\omega_n),
\end{equation}
where $\bar\sigma^2$ is the second moment~\eqref{eq:appendix_normalized_jump_variance} of the normalized tempered jump law, bounded above and away from zero under condition~(iii).
It is the coefficient of~$\beta^2$ in the expansion of the characteristic function~\eqref{eq:characteristic_equation} at small~$\beta$.
The following lemma shows that the ratio of the restoring drift to this coefficient bounds the order parameter and determines it at small~$\beta$.

\begin{lemma}[Broadening coefficient and regular broadening limits]
\label{lem:regular_broadening_existence}
\leavevmode
\begin{enumerate}[label=(\alph*),leftmargin=2.2em]
\item \emph{Upper bound.} Every $\omega\in\Omega$ with
$C_2(\omega)>\kappa/\lambda$ belongs to~$\mathcal{A}$, and every
$\omega\in\mathcal{A}$ satisfies $\beta(\omega)\le\frac{\kappa}{C_2(\omega)}$.

\item \emph{Balance.} If $\{\omega_n\}\subset\mathcal{A}$ satisfies conditions (i) and~(iii) of Definition~\ref{def:regular_broadening}, then
\begin{equation}
\label{eq:regular_broadening_balance}
C_{2,n}\beta_n = \kappa_n\bigl(1+o(1)\bigr).
\end{equation}
\end{enumerate}
Consequently, a sequence in~$\mathcal{A}$ satisfying condition~(iii) has $\beta_n\to0$ if and only if $C_{2,n}/\kappa_n\to\infty$.
If the drift floor of condition~(ii) also holds, the sequence then approaches a regular broadening limit and $C_{2,n}\to\infty$.
\end{lemma}

The proof is given in Appendix~\ref{app:proof_regular_broadening_existence}.
Broadening thus depends on the noise strength relative to the restoring drift.
Three consequences matter for what follows.

\emph{Regular broadening limits exist.}
Fix a drift~$\kappa_0>0$ and the jump-law parameters, and let the noise intensities vary so that $C_{2,n}\to\infty$, through Gaussian diffusion, jump intensity, or both.
By part~(a), the controls belong to~$\mathcal{A}$ once $C_{2,n}>\kappa_0/\lambda$, and from then on $\beta_n\le\kappa_0/C_{2,n}\to0$.
The sequence therefore approaches a regular broadening limit, and part~(b) gives $\beta_n=\kappa_0C_{2,n}^{-1}(1+o(1))$.

\emph{They require a diverging broadening coefficient.}
Definition~\ref{def:regular_broadening} does not assume growing noise; under the drift floor, the lemma forces the combined broadening coefficient to diverge, although neither intensity needs to diverge separately.
Each point of a regular broadening sequence has finite controls and a positive~$\beta$, and only the limit $\beta\to0$ requires $C_{2,n}\to\infty$.
If the broadening coefficient is bounded on a restricted control family, with the drift bounded below and the jump-law parameters in a compact set, then $\beta$ is bounded away from zero on its part inside~$\mathcal{A}$, and the family contains no regular broadening sequence.

\emph{Why the drift floor matters.}
The equivalence does not use the drift floor: the ratio $C_{2,n}/\kappa_n$ also diverges when the drift vanishes at fixed noise.
Sending $\kappa_n\to0$ while holding the other controls fixed gives, by the lemma and the IFT formula~\eqref{eq:ift_sensitivity},
\begin{equation}
\beta_n\sim\frac{\kappa_n}{C_2},
\qquad
\partial_\kappa\beta(\omega_n)\longrightarrow\frac{1}{C_2}>0.
\end{equation}
Along this route, which is excluded by condition~(ii), the order parameter~$\beta$ approaches zero without losing its response to the drift.

The same small values of~$\beta$ are thus reached with different responses to the controls, so a small value of~$\beta$ does not by itself tell us how readily it can be adjusted.
To quantify this local response, we introduce the following measure of parametric sensitivity.
\begin{definition}[Steerability]
\label{def:steerability}
The gradient~$\nabla_\omega\beta$ \eqref{eq:parametric-sensitivity_gradient} is the local parametric-sensitivity vector of the order parameter~$\beta$. We define its Euclidean norm as the steerability,
\begin{equation}
\label{eq:steerability}
\mathcal{G}(\omega) = \|\nabla_\omega\beta(\omega)\|_2.
\end{equation}
Thus, $\mathcal{G}$ measures the local first-order response available for moving~$\beta$ per unit perturbation in control-parameter space.
\end{definition}

\begin{proposition}[Vanishing parametric sensitivity near \texorpdfstring{$\beta=0$}{beta=0}]
\label{prop:vanishing_parametric_sensitivity}
For every sequence approaching a regular broadening limit (Definition~\ref{def:regular_broadening}), the order parameter~$\beta$ becomes asymptotically unresponsive to the controls,
\[
  \mathcal{G}(\omega_n) \longrightarrow 0
  \qquad\text{as } \beta_n\to0,
\]
with componentwise rates
\[
  \partial_\kappa\beta = O(\beta_n),\quad
  \partial_{\eta_{G}}\beta = O(\beta_n^2),\quad
  \partial_{\eta_{J}}\beta = O(\beta_n^2),\quad
  \partial_{\lambda}\beta = O(\beta_n),\quad
  \partial_{\alpha_{\mathrm{jump}}}\beta = O(\beta_n),
\]
where all derivatives are evaluated at~$\omega_n$.
\end{proposition}

The proposition describes a loss of local control authority near the broadening edge: in the chosen control coordinates, the largest first-order change in~$\beta$ per unit perturbation tends to zero.
Broad spectra can therefore remain realizable while the order parameter~$\beta$ becomes increasingly difficult to adjust locally.
Appendix~\ref{app:proof_vanishing_parametric_sensitivity} gives the proof and explains how the balance between restoring drift and noise produces the stated rates.

At finite broadening, the corresponding operational question is: how much steerability can be retained if the spectrum is required to have $\beta\le\bar\beta$, for a small but positive~$\bar\beta$?
Different control configurations can realize the same value of~$\beta$, so this question calls for a bound covering all eligible dynamical regimes, rather than an estimate along a chosen sequence.

We therefore fix a common drift floor and a compact set of jump-law parameters, as in the regular broadening conditions, and collect all admissible controls with $0<\beta\le\bar\beta$ into a region $S(\bar\beta)$.
We call this region a broadening region: it groups the dynamical regimes whose spectra are at least as broad as the chosen level~$\bar\beta$.
The region introduces no additional dynamical assumption; it specifies the region over which the next proposition bounds the available steerability.
Decreasing~$\bar\beta$ then asks how much control authority can remain when only broader spectra are allowed.

\begin{proposition}[Uniform vanishing on broadening regions]
\label{prop:uniform_vanishing}
Fix $\kappa_0>0$ and a compact set
$K\subset(0,2)\times(0,\infty)$ of jump-law parameters
$(\alpha_{\mathrm{jump}},\lambda)$, and define the broadening region
\begin{equation}
\label{eq:broadening_region}
S(\bar\beta)
=
\bigl\{\omega\in\mathcal{A}:\ \kappa\ge\kappa_0,\
(\alpha_{\mathrm{jump}},\lambda)\in K,\
\beta(\omega)\le\bar\beta\bigr\}.
\end{equation}
There exist $\bar\beta_0>0$ and $C=C(\kappa_0,K)$ such that, for every $\bar\beta\le\bar\beta_0$,
\begin{equation}
\label{eq:uniform_steerability_upper}
\sup_{\omega\in S(\bar\beta)}\mathcal G(\omega)\le C\bar\beta.
\end{equation}
If in addition $\kappa\le\kappa_{\max}$ on the region, then also $\mathcal{G}(\omega)\ge\beta(\omega)/(2\kappa_{\max})$ for $\bar\beta$ small, so $\mathcal{G}\asymp\beta$ at bounded drift.
\end{proposition}

The proof and the uniform componentwise estimates are given in Appendix~\ref{app:proof_uniform_vanishing}.
The upper bound means that, under the stated control restrictions, choosing a different dynamical regime within the low-$\beta$ region cannot restore a large local response: the bound applies everywhere in the region and in every unit control direction.
Low steerability is therefore a property of this region, not of a particular route into it.
When the drift is also bounded above, the lower bound makes~$\beta$ a quantitative measure of the remaining control authority: the largest first-order response per unit control displacement is of order~$\beta$.
This fixes its scale, not its exact value or its monotonicity along a control path.

The earlier sequential result is recovered directly. Every regular broadening sequence has a common drift floor~$\kappa_0$ and compact set~$K$ by Definition~\ref{def:regular_broadening}.
For all sufficiently large~$n$, taking $\bar\beta=\beta_n$ places $\omega_n$ in~$S(\beta_n)$ and gives
\begin{equation}
\mathcal{G}(\omega_n)\le C(\kappa_0,K)\,\beta_n
\longrightarrow0.
\end{equation}
This is the vanishing-steerability conclusion of Proposition~\ref{prop:vanishing_parametric_sensitivity}; its finer componentwise rates follow from the same uniform estimates in the appendix.

\subsubsection{Distributional sensitivity and tail-channel Fisher information}
\label{sec:distributional_sensitivity}

Even when the controls barely move the order parameter, a small change in~$\beta$ can produce a distinguishable change in the spectral law.
To quantify this second response, we first define Fisher information for a family of densities indexed by~$\beta$ and then apply it to the spectral tail.

\begin{definition}[Distributional sensitivity]
\label{def:distributional_sensitivity}
For a differentiable one-parameter family of normalized spectral densities $\{\rho_\beta : \beta>0\}$, define the distributional sensitivity along the spectral coordinate~$\beta$ by its Fisher information
\begin{equation}
\label{eq:distributional_sensitivity}
\mathcal{I}(\beta)
=
\int_{-\infty}^{\infty}
\!\left(
\frac{\partial}{\partial\beta}
\log\rho_\beta(\zeta)
\right)^{\!2}
\rho_\beta(\zeta)\, d\zeta\,.
\end{equation}
\end{definition}

Under the usual regularity conditions for differentiating under
the integral sign, this equals the variance of the score function $\partial_\beta\log\rho_\beta$.
It is also the metric coefficient of the one-dimensional Fisher--Rao
geometry~\citep{amari2000methods}. Its relation to statistical
distinguishability is made explicit by the local Kullback--Leibler (KL)
expansion
\begin{equation}
\label{eq:fisher_local_kl}
D_{\mathrm{KL}}
\bigl(\rho_\beta\,\|\,\rho_{\beta+\delta\beta}\bigr)
=
\frac12\,\mathcal{I}(\beta)(\delta\beta)^2
+o\!\left((\delta\beta)^2\right).
\end{equation}
Equation~\eqref{eq:fisher_local_kl} is the local KL representation of
the Fisher--Rao metric: the quadratic form
$\mathcal{I}(\beta)(\delta\beta)^2$ is the squared infinitesimal
Fisher--Rao displacement, and the KL divergence equals one half of it
to second order. Thus, $\mathcal{I}(\beta)$ quantifies the local
distributional sensitivity of the spectral law: for a fixed small displacement
$\delta\beta$, a larger value of $\mathcal{I}(\beta)$ produces a larger
KL separation between the neighboring laws $\rho_\beta$ and
$\rho_{\beta+\delta\beta}$. This scalar sensitivity is stated relative
to the chosen spectral coordinate~$\beta$.

Large distributional sensitivity is not intrinsically undesirable.
In Fisher-information-based design, it is often sought because nearby conditions produce sharply distinguishable laws, providing high susceptibility and adaptive responsiveness~\citep{livi2018edge,prokopenko2011relating}.
The present operational question is complementary: once a dynamical regime has been selected, how much displacement of~$\beta$ can it tolerate before its stationary spectral law changes appreciably?
Equation~\eqref{eq:fisher_local_kl} shows that this tolerance decreases as~$\mathcal{I}(\beta)$ grows.
To express this maintenance-oriented tolerance in the larger-is-better convention used for the optimization objectives below, we introduce the reciprocal quantity.

\begin{definition}[Fisher stability]
\label{def:fisher_stability}
Whenever $\mathcal{I}(\beta)>0$, define the Fisher stability of the spectral law along the $\beta$ coordinate by
\begin{equation}
\label{eq:fisher_stability}
\mathcal{S}_{\mathrm{F}}(\beta)
=
\frac{1}{\mathcal{I}(\beta)}.
\end{equation}
\end{definition}

Fix a small distinguishability threshold
$\varepsilon_{\mathrm{KL}}>0$ and let $|\delta\beta|$ be the local
displacement that produces this KL separation. Setting
$D_{\mathrm{KL}}(\rho_\beta\,\|\,\rho_{\beta+\delta\beta})
=\varepsilon_{\mathrm{KL}}$ in the quadratic approximation
of Eq.~\eqref{eq:fisher_local_kl} gives
\begin{equation}
\varepsilon_{\mathrm{KL}}
\simeq
\frac{1}{2}\,\mathcal{I}(\beta)(\delta\beta)^2
\quad\Longrightarrow\quad
|\delta\beta|
\simeq
\sqrt{\frac{2\varepsilon_{\mathrm{KL}}}{\mathcal{I}(\beta)}}
=
\sqrt{2\varepsilon_{\mathrm{KL}}\mathcal{S}_{\mathrm{F}}(\beta)}.
\end{equation}
Thus, $\mathcal{S}_{\mathrm{F}}$ sets the squared local displacement scale required to produce a fixed change in the spectral law.
Larger Fisher stability means that a larger displacement of~$\beta$ is required, whereas $\mathcal{S}_{\mathrm{F}}\to0$ identifies a Fisher-fragile regime in which the same distributional change is produced by an increasingly small displacement.

Our focus on~$\beta$ is motivated by its role in temporal reach.
The time-scale tail in Eq.~\eqref{eq:timescale_pushforward} sets the power-law decay of the coupling envelope, as summarized in Table~\ref{tab:phase_taxonomy}.
Through the sample-complexity relation \eqref{eq:envelope_sample_complexity}, this decay determines the learnability window~\eqref{eq:learnability_horizon}.
We therefore apply Definition~\ref{def:distributional_sensitivity} to a one-parameter family that isolates this broadening mechanism.

The stationary density~$\rho_\infty(\zeta;\omega)$ depends on the full control-parameter vector~$\omega$ and is generally unavailable in closed form.
Equation~\eqref{eq:left_tail} specifies its far-left decay rate~$\beta(\omega)$.
Different controls with the same~$\beta$ can differ in the central body, the right tail, and the tail amplitude~$C(\omega)$, so a displacement in~$\beta$ does not determine a unique change of density.

To isolate the dependence on~$\beta$, we extend the exponential tail form of Eq.~\eqref{eq:left_tail} over the fixed half-line~$\zeta\le0$ and normalize it, obtaining the canonical surrogate
\begin{equation}
\label{eq:canonical_tail_density}
\rho_\beta^{\mathrm{can}}(\zeta)
=
\beta\,e^{\beta\zeta}\,\mathbf{1}_{(-\infty,0]}(\zeta),
\qquad \beta>0.
\end{equation}
This is an exponential density reflected onto the negative half-line,
with unit mass because
\[
\int_{-\infty}^{0}\beta e^{\beta\zeta}\,d\zeta
=\left[e^{\beta\zeta}\right]_{-\infty}^{0}
=1,
\qquad \beta>0.
\]
We call the normalized shape in Eq.~\eqref{eq:canonical_tail_density} the \emph{tail channel}.
As~$\beta$ decreases, this shape spreads toward more negative log rates, or equivalently toward longer time scales.
Normalization isolates the effect of the exponent from changes in the mass carried by the tail.
The canonical law serves as a benchmark for the tail shape.
Reconstructing the full stationary law~$\rho_\infty(\cdot;\omega)$ would also require its tail mass, body, and right tail.
The \emph{tail-channel Fisher information} is the Fisher information of this model with respect to~$\beta$.
By Eq.~\eqref{eq:fisher_local_kl}, it measures how distinguishable two neighboring tail shapes are for a given small absolute change in their exponent~$\beta$.

\begin{proposition}[Canonical Fisher scaling]
\label{prop:fisher_scaling}
For the normalized canonical family~\eqref{eq:canonical_tail_density}, the distributional sensitivity and Fisher stability are, respectively,
\begin{equation}
\label{eq:canonical_fisher_scaling}
  \mathcal{I}_{\mathrm{can}}(\beta)=\frac{1}{\beta^2},
  \qquad
  \mathcal{S}_{\mathrm{F}}^{\mathrm{can}}(\beta)=\beta^2.
\end{equation}
Consequently,
$\mathcal{I}_{\mathrm{can}}(\beta)\to\infty$ and
$\mathcal{S}_{\mathrm{F}}^{\mathrm{can}}(\beta)\to0$ as
$\beta\downarrow0$.
\end{proposition}

The canonical result also has a fluctuation-based interpretation.
For the exponential family~\eqref{eq:canonical_tail_density}, Fisher information equals the variance of the log-effective learning rate~\citep{nielsen2020informationgeometry}.
It also equals the derivative of its mean with respect to~$\beta$ (Appendix~\ref{app:proof_fisher_scaling}).
The divergence in Eq.~\eqref{eq:canonical_fisher_scaling} thus reflects the increasing spread of the canonical law as the spectrum broadens.
This connects the calculation to the fluctuation--response interpretation of Fisher information used by \citet{prokopenko2011relating} for Gibbs distributions in their analysis of phase transitions.

Along a section of control-parameter space, the body, right tail, and tail amplitude can all vary together with~$\beta$.
Since that dependence is not available in closed form, we consider the following \emph{generalized scaling model} for a chosen normalized $\beta$-indexed family:
\begin{equation}
\label{eq:fisher_model_exponent}
  \mathcal{I}(\beta)\asymp \beta^{-\gamma},
  \qquad \gamma\in[2,3].
\end{equation}
The range~$\gamma\in[2,3]$ includes the exact canonical scaling $\gamma=2$ and explores stronger sensitivity, up to one additional inverse power of~$\beta$.
Values~$\gamma>2$ allow us to assess how sensitivity associated with changes in the body or the tail mass, beyond the canonical tail shape, would affect the predicted trade-off.
The upper endpoint~$3$ specifies the extent of this modeling comparison.
Within this model, larger~$\gamma$ means that Fisher stability vanishes faster as the spectrum broadens, increasing the stability cost of extending temporal reach.

Under Eq.~\eqref{eq:fisher_model_exponent}, the associated Fisher stability obeys
\begin{equation}
\label{eq:fisher_model_stability}
\mathcal{S}_{\mathrm{F}}(\beta)\asymp\beta^\gamma\to0
\end{equation}
as~$\beta\downarrow0$. Subsequent formulas retain~$\gamma$ symbolically.

\begin{remark}[Fisher invariance under the time-scale transformation]
\label{rem:fisher_coordinate_invariance}
The same observation can be expressed as a log-effective learning
rate~$\zeta\in\mathbb{R}$ or as a time scale~$\tau=e^{-\zeta}>0$.
The inverse map is $\zeta=-\log\tau$, so its absolute derivative is
$|d\zeta/d\tau|=1/\tau$. This is the Jacobian factor that converts
the log-rate density~$\rho_\beta$ into the time-scale density
$p_\beta(\tau)=\rho_\beta(-\log\tau)/\tau$ in
Eq.~\eqref{eq:timescale_pushforward}.

To compute the score, we vary~$\beta$ while holding the observed
$\tau$ fixed. The factor~$1/\tau$ then contributes the constant
$-\log\tau$ to the log density. Differentiating gives the same score
at corresponding observations,
\begin{equation}
\label{eq:fisher_score_timescale}
\partial_\beta\log p_\beta(\tau)
=\left.\partial_\beta\log\rho_\beta(\zeta)\right|_{\zeta=-\log\tau}.
\end{equation}
Fisher information is the mean squared score. Changing variables
in that mean gives
\begin{equation}
\label{eq:fisher_information_timescale}
\int_0^\infty
  \bigl(\partial_\beta\log p_\beta(\tau)\bigr)^2 p_\beta(\tau)\,d\tau
=\int_{-\infty}^{\infty}
  \bigl(\partial_\beta\log\rho_\beta(\zeta)\bigr)^2\rho_\beta(\zeta)\,d\zeta
=\mathcal{I}(\beta),
\end{equation}
as defined in Eq.~\eqref{eq:distributional_sensitivity}. The two
coordinates therefore give the same Fisher information and the same Fisher stability
$\mathcal{S}_{\mathrm{F}}(\beta)=1/\mathcal{I}(\beta)$ for every~$\beta$.

In particular, the canonical support $(-\infty,0]$ maps to~$[1,\infty)$,
where the surrogate has density $p_\beta^{\mathrm{can}}(\tau)=\beta\tau^{-1-\beta}$.
Its Fisher information is $\beta^{-2}$ in either coordinate and
diverges as~$\beta\downarrow0$. The broadening tail extends
toward~$\zeta\to-\infty$, equivalently~$\tau\to\infty$; these are
observation-space limits, distinct from the divergence limit
in~$\beta$. The invariance does not establish the canonical scaling
for the actual stationary family. It also holds with consistently
mapped finite cutoffs, although truncation can regularize the
divergence. The auxiliary tail integral~\eqref{eq:tail_scaling_integral}
in Appendix~\ref{app:proof_fisher_scaling} is preserved by the same
change-of-variables argument, without becoming the Fisher information
of a normalized law.
\end{remark}

\section{The reach--sensitivity trade-off}
\label{sec:tradeoff}

This section turns the broadening-edge limitation into an operational principle for selecting dynamical regimes. First, sensitivity decoupling yields the reach--sensitivity trade-off: unbounded temporal reach cannot be obtained while keeping the steerability and the Fisher stability bounded away from zero.
Second, finite operational margins convert this asymptotic limitation into the reach--sensitivity band, a feasible region in control-parameter space (Section~\ref{sec:rsb_band}).
Third, the competing objectives over this region define an explicit Pareto front (Section~\ref{sec:pareto_front}).
The section closes with the Fisher reduction and a conjecture relating the moment transition~$\beta=1$ to the edge of chaos (Section~\ref{sec:maintext_reductions}).

The two types of sensitivity (i.e. parametric and distributional sensitivity) share the same broadening coordinate but respond oppositely as~$\beta\downarrow0$.
The characteristic-equation geometry forces the parametric sensitivity, and hence the steerability~$\mathcal{G}$, toward zero along every regular broadening sequence.
Under the generalized scaling model~\eqref{eq:fisher_model_exponent}, the distributional sensitivity~$\mathcal{I}(\beta)$ instead diverges and the Fisher stability~$\mathcal{S}_{\mathrm{F}}(\beta)$ vanishes.
We call this simultaneous separation of parametric and distributional responses sensitivity decoupling; the following corollary states it precisely.

\begin{corollary}[Sensitivity decoupling]
\label{cor:sensitivity_decoupling}
Let $\{\omega_n\}\subset\mathcal{A}$ approach a regular broadening limit (Definition~\ref{def:regular_broadening}) and set $\beta_n=\beta(\omega_n)$. Assume that the distributional sensitivity obeys the generalized scaling model~\eqref{eq:fisher_model_exponent}.
Then, by Propositions~\ref{prop:spectral_sensitivity}, \ref{prop:vanishing_parametric_sensitivity}, and Eq.~\eqref{eq:fisher_model_exponent}, the parametric and distributional sensitivities decouple along the sequence:
\begin{equation}
\label{eq:sensitivity_decoupling}
\mathcal{G}(\omega_n) \;\to\; 0
\qquad \text{and} \qquad
\mathcal{I}(\beta_n) \;\to\; \infty
\qquad \text{as } n\to\infty,
\end{equation}
so the Fisher stability \eqref{eq:fisher_stability} satisfies $\mathcal{S}_{\mathrm{F}}(\beta_n)\to0$.
\end{corollary}

Because the proxy \eqref{eq:learnability_proxy} diverges as $\beta\downarrow0$, the decoupling upgrades at once to the trade-off itself.
\begin{corollary}[Reach--sensitivity trade-off]
\label{cor:reach_sensitivity_tradeoff}
Fix the sample budget $N>1$ and the fluctuation index entering $\kappa_\alpha$.
For any sequence $\{\omega_n\}\subset\mathcal{A}$, the reach proxy~\eqref{eq:learnability_proxy} satisfies
\[
\widetilde{\mathcal H}_N(\beta(\omega_n))\to\infty
\quad\Longleftrightarrow\quad \beta(\omega_n)\to0.
\]
Under the generalized scaling model~\eqref{eq:fisher_model_exponent}, Fisher stability vanishes along every sequence with diverging reach.
If the sequence also satisfies the drift-floor and jump-parameter conditions of Definition~\ref{def:regular_broadening}, vanishing steerability is guaranteed as well by Corollary~\ref{cor:sensitivity_decoupling}.
\end{corollary}

Under the generalized scaling model~\eqref{eq:fisher_model_exponent}, the trade-off between the reach proxy~\eqref{eq:learnability_proxy} and Fisher stability follows from $\beta(\omega_n)\to0$ alone. Whether steerability also vanishes depends on the route through control-parameter space, and regular broadening guarantees that it does.

\subsection{Finite-margin feasibility and the RSB}
\label{sec:rsb_band}

Corollary~\ref{cor:reach_sensitivity_tradeoff} identifies an asymptotic obstruction, but it does not yet specify where a finite system should operate.
A multi-objective optimization problem requires a feasible set over which candidate dynamical regimes can be compared and selected.
We therefore impose finite margins on the two intrinsic losses of broadening---a minimum steerability and a maximum tail-channel Fisher information.
Their intersection, restricted to the reach-targeted range $0<\beta<1$, defines the RSB.

\subsubsection{Finite margins}

\paragraph{Steerability constraint.}
The steerability~$\mathcal{G}$ of Definition~\ref{def:steerability}
is the largest first-order change of~$\beta$ per unit control
adjustment. It vanishes
along every regular broadening route
(Corollary~\ref{cor:sensitivity_decoupling}). To retain a prescribed
local control response, we evaluate~$\mathcal{G}$ in the declared
chart\footnote{A chart is a choice of coordinates used
to represent control configurations in a region of control-parameter
space.}~$\omega$, with fixed units and the Euclidean norm, and require
\begin{equation}
\label{eq:steerability_constraint}
\mathcal{G}(\omega)>\varepsilon,
\end{equation}
where $\varepsilon>0$ is a design tolerance specifying the minimum
acceptable local control response. It is a modeling choice, not a
value determined directly by the task, and its use in practice
requires calibration against the available controls and observed
responses.

The constraint is checked at the operating configuration using the
sensitivity gradient~\eqref{eq:parametric-sensitivity_gradient}.
Configurations with the same order parameter can have different
steerabilities, so this is a condition on~$\omega$, not on~$\beta$
alone. Within the broadening regions of
Proposition~\ref{prop:uniform_vanishing}, a fixed positive tolerance
excludes sufficiently small~$\beta$: retaining control response
limits achievable broadening. Appendix~\ref{app:band_pointwise}
proves the quantitative bounds and explains the dependence on the
available controls and their coordinates.

\paragraph{Distributional-sensitivity bound.}
The second margin protects a different response: how strongly the
tail law changes for a given displacement of~$\beta$. Unlike
steerability, this sensitivity depends on~$\beta$ alone in the
chosen tail model, so its cap yields an explicit scalar floor.
Under the generalized scaling model~\eqref{eq:fisher_model_exponent}, the
distributional sensitivity obeys
$\mathcal{I}(\beta)\asymp\beta^{-\gamma}$ with
$\gamma\in[2,3]$; the normalized canonical benchmark has exactly
$\gamma=2$ by Proposition~\ref{prop:fisher_scaling}.
By Definition~\ref{def:fisher_stability}, the corresponding Fisher
stability scales as
$\mathcal{S}_{\mathrm{F}}(\beta)\asymp\beta^\gamma$ and vanishes at the
broadening edge.
For quantitative bounds, we use the monotone power-law representative
of Eq.~\eqref{eq:fisher_model_exponent},
\begin{equation}
\label{eq:fisher_information_power_model}
\mathcal{I}(\beta)=C_I\beta^{-\gamma},
\qquad C_I>0,\quad \gamma\in[2,3],
\end{equation}
with fixed prefactor and exponent. This is exact for the canonical
family, with $(C_I,\gamma)=(1,2)$, and a modeling choice otherwise.
Let $\mathcal{I}_{\max}$ be the maximum acceptable distributional
sensitivity. Under Eq.~\eqref{eq:fisher_information_power_model}, the
strict cap $\mathcal{I}(\beta)<\mathcal{I}_{\max}$ used in the band
is equivalent to $\beta>\beta_{\mathrm{dist}}$, where
\begin{equation}
\label{eq:distributional_bound}
\beta_{\mathrm{dist}}
=\left(\frac{C_I}{\mathcal{I}_{\max}}\right)^{1/\gamma}.
\end{equation}
The canonical floor is $\mathcal{I}_{\max}^{-1/2}$. For
$\mathcal{I}_{\max}>C_I$, choosing $\gamma=3$ gives the largest floor
within the modeled bracket at the same prefactor and cap; this is
the conservative option within that comparison, not an upper bound
for unknown normalized stationary laws. The exact cap--floor equivalence uses the representative
\eqref{eq:fisher_information_power_model}, not the asymptotic
comparison~\eqref{eq:fisher_model_exponent} alone.
Below this threshold, nearby values of the order parameter~$\beta$ correspond
to stationary densities that are highly distinguishable according to
the local Fisher--Rao geometry represented by
Eq.~\eqref{eq:fisher_local_kl}, for a prescribed displacement
in~$\beta$. The distributional floor and the steerability constraint
are imposed together: the floor limits law-space sensitivity,
while Eq.~\eqref{eq:steerability_constraint} retains the required
response to the controls. Meeting the floor does not replace this
configuration-level check.

\subsubsection{RSB construction}

Throughout the band construction, we restrict the controls to
$\lambda>1$, so that the upper boundary $\beta=1$ lies inside
the admissible root range~$(0,\lambda)$~\citep{livi_anticollapse}.
Combining the distributional floor with this upper boundary and imposing the steerability constraint pointwise defines the feasible band.

\begin{definition}[RSB]
\label{def:rsb}
Given a steerability tolerance $\varepsilon>0$, a
Fisher-information cap $\mathcal{I}_{\max}>0$, and the distributional
floor of Eq.~\eqref{eq:distributional_bound}, define
\begin{equation}
\label{eq:rsb}
\begin{aligned}
\mathcal{N}^*(\varepsilon, \mathcal{I}_{\max})
&= \bigl\{\omega\in\mathcal{A} :
   \lambda>1,\ \beta_{\mathrm{floor}}<\beta(\omega)<1,
\\ &\hspace{4em}\mathcal{G}(\omega)>\varepsilon\bigr\},
\\
\beta_{\mathrm{floor}}&=\beta_{\mathrm{dist}},
\end{aligned}
\end{equation}
with $\beta_{\mathrm{dist}}$ defined in Eq.~\eqref{eq:distributional_bound}.
We call $\mathcal{N}^*$ the reach--sensitivity band (RSB). It is the feasible set of regime selection: its elements are the feasible control configurations.
The sample budget~$N$ and the fluctuation tail index~$\alpha$ enter the reach objective through Eq.~\eqref{eq:learnability_proxy}, not as additional feasibility constraints.
\end{definition}

The two margins can be met jointly. On the full control domain, the RSB is nonempty if and only if $\mathcal{I}_{\max}>C_I$ under Eq.~\eqref{eq:fisher_information_power_model}.
More strongly, every order-parameter value strictly between the distributional floor and~$1$ has a control configuration meeting any prescribed finite steerability tolerance.
Appendix~\ref{app:band_pointwise} gives the explicit construction.
This establishes a continuum of feasible regimes, not merely a formal set of constraints.
When only specified control configurations are available, both margins are applied within that set before regimes are compared.

The term \emph{band} refers to the organization of~$\mathcal{N}^*$ along~$\beta$: its members satisfy $\beta_{\mathrm{floor}}<\beta<1$, and within each $\beta$-level set they are selected by the pointwise steerability constraint~\eqref{eq:steerability_constraint}.
The name thus describes a bounded extent in~$\beta$, not a one-dimensional geometry in control-parameter space $\Omega$.
There, because $\beta$ and~$\mathcal{G}$ are continuous on~$\mathcal{A}$ (Proposition~\ref{prop:spectral_sensitivity}), $\mathcal{N}^*$ is open relative to~$\Omega$ and has positive volume whenever it is nonempty.
Further details on the steerability constraint and the choice of upper boundary are given in Appendix~\ref{app:band_scope}.

The band turns the asymptotic obstruction of Corollary~\ref{cor:reach_sensitivity_tradeoff} into a finite-margin selection problem.
Its regimes retain both margins while offering different balances of reach and Fisher stability.
The Pareto formulation makes the comparison and selection of these regimes explicit.

\subsection{The trade-off as a Pareto front}
\label{sec:pareto_front}

So far, the trade-off has been described as the opposing motion of several quantities as the order parameter~$\beta$ varies.
We now give it an operational form, by casting it as a multi-objective optimization over the band~$\mathcal{N}^{*}$ and reading off the associated Pareto front. Since the competing quantities cannot be made large at once, no single configuration maximizes both objectives; the relevant feasible configurations are the Pareto-efficient ones, i.e. those for which neither objective can be improved without worsening the other.

The rest of this subsection makes the construction precise: we formulate the constrained reach--Fisher problem (Section~\ref{sec:pareto_full}), derive its explicit Pareto front (Section~\ref{sec:pareto_reduction}), and turn reach and stability requirements into a complete two-stage selection rule (Section~\ref{sec:pareto_navigation}).

\subsubsection{The constrained bi-objective formulation}
\label{sec:pareto_full}

The band~$\mathcal{N}^{*}$ is the feasible set of the problem.
As the reach objective, we use the leading scaling proxy~$\widetilde{\mathcal H}_N$ of Eq.~\eqref{eq:learnability_proxy} after a monotone logarithmic transformation.
For a fixed sample budget $N>1$, the logarithmic temporal reach is
\begin{equation}
\label{eq:log_reach_objective}
\mathcal{R}_N(\beta)
=
\log \widetilde{\mathcal H}_N(\beta)
=
\frac{\log N}{\kappa_\alpha\beta}.
\end{equation}
Taking the logarithm preserves the ordering of dynamical regimes by the reach proxy~$\widetilde{\mathcal H}_N$.
At fixed fluctuation index~$\alpha$, a smaller~$\beta$ gives a larger growth exponent for the learnability window as the sample budget increases.
At a given sample budget~$N$, however, the ordering of the windows also depends on the multiplicative constants in Eq.~\eqref{eq:learnability_horizon}, which can vary across regimes.

The optimization separates feasibility from the comparison of configurations.
By Definition~\ref{def:rsb}, a feasible configuration, that is, a feasible solution of the problem, belongs to~$\mathcal{A}$ with $\lambda>1$ and satisfies both $\mathcal{G}(\omega)>\varepsilon$ and $\beta_{\mathrm{floor}}<\beta(\omega)<1$.

At fixed sample budget~$N$, the task is to increase temporal reach and Fisher stability simultaneously, subject to these feasibility conditions.
We collect the two objectives in the objective map
\begin{equation}
\label{eq:constrained_objective_map}
\begin{aligned}
\mathcal{Q}^{R,S}_N &: \mathcal{N}^{*}\longrightarrow\mathbb{R}^2,\\
\mathcal{Q}^{R,S}_N(\omega)
&=
\bigl(
\mathcal{S}_{\mathrm{F}}(\beta(\omega)),\;
\mathcal{R}_N(\beta(\omega))
\bigr).
\end{aligned}
\end{equation}
Its value~$\mathcal{Q}^{R,S}_N(\omega)$ is the objective pair of the configuration~$\omega$, and $\mathcal{Q}^{R,S}_N(\mathcal{N}^{*})$ is the objective image of the feasible set.
The problem is constrained because the comparison is restricted to $\mathcal{N}^{*}$, i.e. no gain in reach or stability can compensate for a violation of feasibility.
Fisher stability has two roles here: the distributional floor enforces its minimum requirement, while its value within the band remains an objective to trade against reach.

A configuration dominates another if its objective pair is at least as large in both components and strictly larger in at least one.
The Pareto front consists of the objective pairs of the feasible configurations that no other feasible configuration dominates:
\begin{equation}
\begin{aligned}
\label{eq:pareto_front}
\mathcal{P}^{R,S}_{N}
&=
\Bigl\{
\mathcal{Q}^{R,S}_N(\omega):\omega\in\mathcal{N}^{*},
\ \nexists\,\omega'\in\mathcal{N}^{*}
\\ &\text{with}\
\mathcal{Q}^{R,S}_N(\omega')\ge \mathcal{Q}^{R,S}_N(\omega)
\ \text{componentwise}
\\ &\text{and strictly in at least one component}
\Bigr\}.
\end{aligned}
\end{equation}
Steerability is therefore enforced as a constraint determining the feasible set $\mathcal{N}^{*}$, not omitted from the formulation.
Once its tolerance is met, configurations are compared by reach and Fisher stability rather than by maximizing steerability as a third objective.

\subsubsection{Explicit form of the reach--Fisher front}
\label{sec:pareto_reduction}

We now ask how much Fisher stability must be given up to gain temporal reach.
Eq.~\eqref{eq:constrained_objective_map} makes this comparison tractable: both objectives depend on the controls only through the order parameter~$\beta$, so feasible configurations with the same~$\beta$ represent the same reach--stability compromise.
We can therefore describe these compromises using only the feasible values of~$\beta$.
Define the \emph{feasible exponent set} as
\begin{equation}
\label{eq:feasible_exponent_set}
\mathcal{B}^{*}
=\beta(\mathcal{N}^{*})
=\bigl\{\beta(\omega):\omega\in\mathcal{N}^{*}\bigr\}
=(\beta_{\mathrm{floor}},1).
\end{equation}
Here, $\beta(\mathcal{N}^{*})$ denotes the image of the feasible set under the map~$\omega\mapsto\beta(\omega)$: the values of the order parameter realized by at least one feasible configuration.
The last equality holds on the full control domain (Appendix~\ref{app:band_pointwise}).

To derive an explicit front, fix~$\gamma$ and use the power-law representative of Eq.~\eqref{eq:fisher_model_stability},
\begin{equation}
\label{eq:fisher_stability_power_model}
\mathcal{S}_{\mathrm{F}}(\beta)=C_{\mathrm{F}}\beta^\gamma,
\end{equation}
with the reciprocal prefactor $C_{\mathrm{F}}=1/C_I$ from Eq.~\eqref{eq:fisher_information_power_model}.
Logarithmic reach from Eq.~\eqref{eq:log_reach_objective} decreases strictly with~$\beta$, whereas Fisher stability increases strictly.
Two feasible configurations therefore either share the same~$\beta$, and with it the same objective pair, or differ in~$\beta$, in which case the one with the smaller~$\beta$ has more reach and less stability.
In neither case does one dominate the other, so the condition in Eq.~\eqref{eq:pareto_front} excludes no feasible configuration: all of them are Pareto efficient, and the front is the whole objective image of the feasible set under the map of Eq.~\eqref{eq:constrained_objective_map}.
That map depends on~$\omega$ only through~$\beta(\omega)$, which takes exactly the values in~$\mathcal{B}^{*}$ as~$\omega$ ranges over~$\mathcal{N}^{*}$.
The front is therefore the curve traced by the feasible values of the order parameter,
\begin{equation}
\label{eq:reach_fisher_projection}
\mathcal{P}^{R,S}_{N}
=
\mathcal{Q}^{R,S}_N(\mathcal{N}^{*})
=
\bigl\{
(\mathcal{S}_{\mathrm{F}}(\beta),\mathcal{R}_N(\beta)):
\beta\in\mathcal{B}^{*}
\bigr\}.
\end{equation}

The scalar representation in Eq.~\eqref{eq:reach_fisher_projection} loses no information about the two objectives.
In fact, the map $\beta \longmapsto \bigl(\mathcal{S}_{\mathrm{F}}(\beta),\mathcal{R}_N(\beta)\bigr)$ is injective, because either coordinate already recovers~$\beta$.
From Fisher stability, $\beta=(\mathcal{S}_{\mathrm{F}}/C_{\mathrm{F}})^{1/\gamma}$, and from reach, $\beta=\log N/(\kappa_\alpha\mathcal{R}_N)$.
Therefore, every point of the front comes from exactly one feasible value of~$\beta$, so~$\mathcal{P}^{R,S}_{N}$ is in bijection with the feasible exponent set~$\mathcal{B}^{*}$ of Eq.~\eqref{eq:feasible_exponent_set}.
This is also why the front is always a curve in the present scalar-order-parameter description, even though each point of it may be realized by many control configurations, a set of positive dimension in control-parameter space $\Omega$.

\begin{remark}[The non-dominated curve continues across $\beta=1$]
\label{rem:front_continuation}
The truncation of the constrained front at $\beta=1$ is a convention,
not a consequence of dominance. Over the entire root
range~$(0,\lambda)$, reach~$\mathcal{R}_N$ is strictly decreasing
in~$\beta$ and Fisher stability~$\mathcal{S}_{\mathrm{F}}$ is strictly
increasing, so every value of~$\beta$ in the range is non-dominated for
the two-objective problem, and the
parametrized curve in Eq.~\eqref{eq:reach_fisher_projection} extends smoothly across
$\beta=1$; the moment transition is not a
feature of the front. The band selects the reach-relevant
arc~$(\beta_{\mathrm{floor}},1)$ because the present framework targets
long-range temporal reach, for which the infinite-mean regime is the
relevant one. The excluded concentrated arc is characterized in
Proposition~\ref{prop:concentrated_side}
(Appendix~\ref{app:band_one_sided}): there, Fisher stability exceeds
its value at~$\beta=1$, increasing the local displacement tolerance
in~$\beta$ at a fixed KL budget (Eq.~\eqref{eq:fisher_local_kl}),
and steerability retains positive
bounds on compact families, at the price of shorter, though still
polynomial, reach. A task whose requirements point to that arc is
thereby flagged as outside the reach-targeted regime rather than
infeasible; the two-sided extension that admits it is described in
Remark~\ref{rem:two_sided}.
\end{remark}

\paragraph{The exchange between temporal reach and Fisher stability.}

To express the cost of gaining reach directly in terms of stability,
set $A_N=\log N/\kappa_\alpha>0$ and invert the stability law in
Eq.~\eqref{eq:fisher_stability_power_model} to obtain
$\beta=(\mathcal{S}_{\mathrm{F}}/C_{\mathrm{F}})^{1/\gamma}$.
Substituting this into~$\mathcal{R}_N=A_N/\beta$ eliminates the order
parameter and yields
\begin{equation}
\label{eq:reach_fisher_front}
\mathcal{R}_N
=
A_N C_{\mathrm{F}}^{1/\gamma}
\mathcal{S}_{\mathrm{F}}^{-1/\gamma}.
\end{equation}
Thus the two objectives cannot be chosen independently. Their relation
can equivalently be written as the constant-product identity
\begin{equation}
\label{eq:reach_fisher_invariant}
\mathcal{R}_N\,
\mathcal{S}_{\mathrm{F}}^{1/\gamma}
=
A_N C_{\mathrm{F}}^{1/\gamma}.
\end{equation}
The power-law graph in Eq.~\eqref{eq:reach_fisher_front} is strictly decreasing and strictly convex.
The front is the part of this curve traced by~$\mathcal{B}^{*}$.
Steerability has already been enforced in forming this set: only feasible configurations contribute objective pairs.
A change of tolerance changes the feasible set before its objective image is formed; it does not change the modeled relation~\eqref{eq:reach_fisher_front}.

\begin{remark}[Finite margins and the broadening edge]
\label{rem:pareto_broadening_edge}
The broadening-edge result describes a limit, not a dynamical regime that must remain feasible.
By Corollary~\ref{cor:reach_sensitivity_tradeoff}, $\beta\downarrow0$ gives diverging reach and vanishing Fisher stability; along regular broadening routes, steerability vanishes as well.
Thus, any such route eventually violates the steerability constraint for any fixed $\varepsilon>0$.
The Fisher cap imposes $\beta>\beta_{\mathrm{dist}}$ through Eq.~\eqref{eq:distributional_bound}.
On the full control domain $\Omega$, the steerability tolerance selects configurations without removing any additional exponent values.
With restricted controls, it can further limit the front.
Neither constraint invalidates the broadening-edge argument that motivates these restrictions.
\end{remark}

The relative exchange rate of the front measures the relative change in logarithmic temporal reach per relative change in Fisher stability.
Taking logarithms and differentiating at fixed~$N$, $\kappa_\alpha$, $C_{\mathrm{F}}$, and~$\gamma$ gives
\begin{equation}
\label{eq:exchange_rate}
\begin{aligned}
\log\mathcal{R}_N
&=\log\!\bigl(A_N C_{\mathrm{F}}^{1/\gamma}\bigr)
  -\frac{1}{\gamma}\log\mathcal{S}_{\mathrm{F}},\\
\frac{\mathrm{d}\log\mathcal{R}_N}
     {\mathrm{d}\log\mathcal{S}_{\mathrm{F}}}
&=-\frac{1}{\gamma}.
\end{aligned}
\end{equation}
The relative exchange rate is therefore constant along the front.
For two points of the front, reducing Fisher stability from~$s$ to~$s/k$, with $k>1$, increases logarithmic temporal reach~$\mathcal{R}_N$ by the factor~$k^{1/\gamma}$.

The prefactor~$C_{\mathrm{F}}$ is part of this quantitative statement and cannot be silently set to one.
It may be estimated for the chosen stationary section or absorbed consistently into the stability requirement; Eq.~\eqref{eq:distributional_bound} keeps its reciprocal explicit in the Fisher cap.
For the canonical normalized-tail family, $C_{\mathrm{F}}=1$ and $\gamma=2$, so Eqs.~\eqref{eq:reach_fisher_front}--\eqref{eq:reach_fisher_invariant} are exact.
For the modeled bracket~$\gamma\in[2,3]$ of Eq.~\eqref{eq:fisher_model_exponent}, they are scaling-level statements evaluated at a fixed~$\gamma$; we retain $\gamma$ explicitly, with $\gamma=3$ the largest exponent considered in this sensitivity analysis.
The cap-floor comparison after Eq.~\eqref{eq:distributional_bound} has its own fixed-prefactor qualification.

\subsubsection{Requirement feasibility and two-stage selection}
\label{sec:pareto_navigation}

A dynamical regime need not be chosen by fixing~$\beta$ in advance. It can be selected through requirements, that is, lower bounds on the two objectives. A reach requirement is a task-level quantity: how far into the past the network has to learn.
A stability requirement is a design margin of the same kind as the band's tolerances: it limits how sharply the time-scale law may respond to a displacement of the order parameter.
The two requirements may conflict, and the front of Eq.~\eqref{eq:reach_fisher_front} makes that conflict quantitative.
When feasible regimes meet both requirements, one can seek the most stable regime with enough reach, or the longest reach with enough stability.
Every point of the front can be selected by a suitable requirement on one objective while maximizing the other.
Finding controls that realize the selected regime is a separate, second-stage problem.
The band's tolerances, the steerability floor~$\varepsilon$ and the information cap~$\mathcal{I}_{\max}$ of Definition~\ref{def:rsb}, play the same role as these requirements: they translate operational demands into feasibility conditions on the regimes, and they enter neither the decoupling of Corollary~\ref{cor:sensitivity_decoupling} nor the relative exchange rate~\eqref{eq:exchange_rate}.

Selecting by a required level of one objective while maximizing the other is a standard method of multi-objective optimization, known as the $\varepsilon$-constraint method~\citep{ehrgott2005multicriteria,emmerich2018tutorial}.
In that name, $\varepsilon$ denotes the required level of the constrained objective, not the steerability tolerance~$\varepsilon$ of the band.
Selection by requirements is preserved under separate strictly increasing transformations of the objectives, with the thresholds transformed accordingly (Appendix~\ref{app:pareto_linear_scalarization}).

\paragraph{First stage: regime selection from requirements.}
Let the requirements be $\mathcal{R}_N\ge r_{\mathrm{req}}>0$ and $\mathcal{S}_{\mathrm{F}}\ge s_{\mathrm{req}}>0$.
Using logarithmic reach~\eqref{eq:log_reach_objective} and the power-law stability model~\eqref{eq:fisher_stability_power_model}, these conditions bound the order parameter from the two sides,
\begin{equation}
\label{eq:pareto_requirement_bounds}
\beta
\le
\beta_R(r_{\mathrm{req}})
=
\frac{A_N}{r_{\mathrm{req}}},
\qquad
\beta
\ge
\beta_S(s_{\mathrm{req}})
=
\left(\frac{s_{\mathrm{req}}}{C_{\mathrm{F}}}\right)^{1/\gamma},
\end{equation}
where $\beta_S(1/\mathcal{I}_{\max})=\beta_{\mathrm{dist}}$ recovers the distributional floor of Eq.~\eqref{eq:distributional_bound}.
The values of~$\beta$ meeting both requirements are those of the feasible exponent set~$\mathcal{B}^{*}$ of Eq.~\eqref{eq:feasible_exponent_set} that fall between the bounds:
\begin{equation}
\label{eq:pareto_requirement_set}
\mathcal{B}^{*}(r_{\mathrm{req}},s_{\mathrm{req}})
=
\mathcal{B}^{*}
\cap
\bigl[\beta_S(s_{\mathrm{req}}),
      \beta_R(r_{\mathrm{req}})\bigr].
\end{equation}

\begin{proposition}[Requirement feasibility and complete front selection]
\label{prop:pareto_requirement_selection}
For logarithmic reach~\eqref{eq:log_reach_objective} and the power-law
stability model~\eqref{eq:fisher_stability_power_model}, with
$A_N>0$, $C_{\mathrm{F}}>0$, and $\gamma>0$ fixed, the reach and
Fisher-stability requirements are jointly realizable in the RSB if and only if
$\mathcal{B}^{*}(r_{\mathrm{req}},s_{\mathrm{req}})$ is nonempty. A
necessary scalar condition is
\begin{equation}
\label{eq:pareto_capability_inequality}
r_{\mathrm{req}}\,
s_{\mathrm{req}}^{1/\gamma}
\le
A_N C_{\mathrm{F}}^{1/\gamma}.
\end{equation}
This scalar condition need not be sufficient: exact sufficiency requires
the interval in Eq.~\eqref{eq:pareto_requirement_set} to
intersect~$\mathcal{B}^{*}$. For a nonempty band on the full domain,
this is equivalent to
\begin{equation}
\label{eq:pareto_full_domain_feasibility}
\beta_S\le\beta_R,\qquad
\beta_S<1,\qquad \beta_R>\beta_{\mathrm{floor}}.
\end{equation}
Moreover, every~$\beta^{\star}\in\mathcal{B}^{*}$ is uniquely selected
by either of the two constrained problems
\begin{equation}
\label{eq:pareto_complete_selection}
\begin{aligned}
\{\beta^{\star}\}
&=
\operatorname*{arg\,max}_{\beta\in\mathcal{B}^{*}}
\bigl\{\mathcal{R}_N(\beta):
\mathcal{S}_{\mathrm{F}}(\beta)
\ge\mathcal{S}_{\mathrm{F}}(\beta^{\star})\bigr\},
\\
\{\beta^{\star}\}
&=
\operatorname*{arg\,max}_{\beta\in\mathcal{B}^{*}}
\bigl\{\mathcal{S}_{\mathrm{F}}(\beta):
\mathcal{R}_N(\beta)
\ge\mathcal{R}_N(\beta^{\star})\bigr\}.
\end{aligned}
\end{equation}
\end{proposition}

The proof is given in Appendix~\ref{app:proof_pareto_requirement_selection}.
In each problem of Eq.~\eqref{eq:pareto_complete_selection}, one objective is maximized while the other is required to be at least its value at the target~$\beta^{\star}$.
Because every point of the front corresponds to exactly one feasible value of~$\beta$, every point of the front can be selected in this way.
The selected $\beta$ is unique, and so is the corresponding point of the front.
The control configuration is not: all feasible configurations with that $\beta$ realize the same point, and choosing among them is the second stage described below.
About the set of exponents, the argument uses only that it contains the target.
It therefore holds unchanged when the available controls are restricted and~$\mathcal{B}^{*}$ is replaced by the set of exponents that the feasible configurations among them realize, even if that set has gaps.

The practical result is that incompatible demands can be ruled out
before searching for controls, while every realizable compromise can
be selected through a requirement.
The capability inequality~\eqref{eq:pareto_capability_inequality}
sets the limit imposed by the modeled trade-off. Satisfying it is
necessary but not sufficient, because the requirement interval must
also contain an exponent realized by the band. Equality recovers the
constant-product identity~\eqref{eq:reach_fisher_invariant}.
These statements are exact for the canonical family
$(C_{\mathrm{F}},\gamma)=(1,2)$ and are evaluated at fixed~$\gamma$
under the modeled bracket of Eq.~\eqref{eq:fisher_model_exponent}.

For a given pair of requirements, one must still specify which objective takes priority once both are met.
Maximizing stability seeks the largest feasible~$\beta$ in Eq.~\eqref{eq:pareto_requirement_set}; maximizing reach seeks the smallest.
The corresponding thresholds~$\beta_R$ and~$\beta_S$ are selected only when they are feasible.
Given joint feasibility on the full domain, the reach maximum is attained exactly when $\beta_S>\beta_{\mathrm{floor}}$, and the stability maximum exactly when~$\beta_R<1$.
Otherwise an excluded endpoint gives only a supremum.
Restricted control families can introduce further failures of attainment, treated in Appendix~\ref{app:pareto_requirement_attainment}.
Giving priority to stability keeps the selected regime as far from the broadening edge as the reach requirement allows.

\paragraph{Second stage: control realization.}
Selecting~$\beta^{\star}$ settles which regime to operate in, not how to reach it.
The second stage is the inverse problem of finding a control configuration that realizes it, a search over the \emph{feasible fiber}
\begin{equation}
\label{eq:pareto_control_fiber}
\mathcal{F}_{\beta^{\star}} = \{\omega\in\mathcal{N}^{*}:\beta(\omega)=\beta^{\star}\}.
\end{equation}
Because the objectives depend on the controls only through~$\beta$, every point of the fiber offers the same reach--stability compromise, and the remaining freedom can be spent on steerability.
On the unrestricted fiber, however, $\mathcal{G}$ is unbounded (Appendix~\ref{app:band_pointwise}).
Thus a most-steerable realization must be sought within a declared operational control set, denoted here by $\mathcal{D}\subset\{\omega\in\mathcal{A}:\lambda>1\}$.
The first stage must then select its target from $\beta(\mathcal{N}^{*}\cap\mathcal{D})$, rather than from the full image~$\mathcal{B}^{*}$.
For such a target, the second stage is
\begin{equation}
\label{eq:pareto_fiber_selection}
\omega^{\star}
\in
\operatorname*{arg\,max}_{\omega\in\mathcal{F}_{\beta^{\star}}\cap\mathcal{D}}
\mathcal{G}(\omega),
\end{equation}
which has a maximizer when~$\mathcal{D}$ is compact.
The strict steerability constraint does not obstruct attainment: the maximum on the closed target-level set exceeds~$\varepsilon$ because that set contains a feasible realization.
The argument is given in Appendix~\ref{app:pareto_control_realization}; for a noncompact searched set, attainment requires a separate check.

This is where the construction meets the experiments.
For a trained network, the fiber is not known in closed form: it has to be measured, by mapping the order parameter, the reach and the control response over a chart of control parameters, and the control selected from that map has then to be shown to deliver the required regime in new neural networks.

\subsection{The Fisher reduction and a conjecture on the edge of chaos}
\label{sec:maintext_reductions}

Broadening the time-scale spectrum extends temporal reach, but it can also make the dynamical regime harder to steer.
Along a regular broadening sequence, the largest first-order change in the order parameter~$\beta$ per unit control-parameter adjustment tends to zero as~$\beta\downarrow0$.
Among regimes satisfying the steerability constraint, the Pareto front quantifies the cost of longer temporal reach in Fisher stability.

Criticality-based prescriptions are often motivated by the enhanced sensitivity of dynamical regimes to perturbations~\citep{munoz2018colloquium,prokopenko2011relating,livi2018edge}.
Whether tuning an RNN toward such a regime favors longer temporal reach, greater Fisher stability, or neither depends on what is perturbed and which response is measured.

The determinant of the full Fisher information matrix summarizes the joint sensitivity of an observed probability law to small changes in the chosen control coordinates~\citep{amari2000methods,nielsen2020informationgeometry}; several criteria have been proposed to detect the onset of criticality based on this sensitivity~\cite{prokopenko2011relating,livi2018edge}.
A criterion based on the onset of chaos asks whether an infinitesimal perturbation of the initial conditions decays or grows~\citep{viana2014lectures,engelken2023lyapunov,haruna2019optimal}.
For a frozen, input-driven network, the maximal \emph{conditional} Lyapunov exponent~$\chi_{\max}$ is the fastest asymptotic logarithmic growth rate of such a perturbation when the reference and perturbed trajectories receive the same input~\citep{pecora1991driving}.
A zero crossing at which~$\chi_{\max}$ changes sign, from contraction to exponential amplification, marks the edge of chaos.

These criteria need not identify the same dynamical regime: sensitivity of a probability law to the controls and amplification of state perturbations are distinct properties \citep{livi2018edge}.
Bifurcation theory~\citep{dakos2024tipping} provides a more basic point of comparison, describing the qualitative changes in dynamics that these indicators seek to detect.
A \emph{bifurcation} occurs when varying a control parameter through a threshold changes which patterns of motion exist or are stable.
For example, a stable equilibrium can disappear and the system can settle at another equilibrium without becoming chaotic.
Whether the observed probability law is most sensitive to the controls at that threshold depends on how the law changes near it.
In echo state networks, peaks of the Fisher determinant serve as empirical indicators of criticality and can occur at different control settings from the estimated edge of chaos~\citep{livi2018edge}.
Therefore, a bifurcation, a peak of the full Fisher determinant, and a Lyapunov zero crossing need not occur at the same control setting.

In this paper, we consider the sensitivity of the tail model to its single scalar parameter~$\beta$, quantified by the tail-channel Fisher information in Eq.~\eqref{eq:canonical_fisher_scaling}.
We call selection of a dynamical regime by maximizing this quantity the \emph{scalar Fisher criterion}.
We use this scalar description because~$\beta$ is the order parameter through which the theory links the controls to temporal reach, and the canonical tail-channel Fisher information is available in closed form.
In the canonical model with unbounded support~\eqref{eq:canonical_tail_density}, this information grows as~$\beta^{-2}$, so removing its cap favors the broadening limit~$\beta\downarrow0$.
We call this recovery of the scalar criterion the \emph{Fisher reduction}.
Whether the full Fisher determinant also grows without bound depends on how the rest of the stationary law responds to the controls (Appendix~\ref{app:fisher_reduction}).

We also seek a connection with the edge of chaos and conjecture that, in some architecture--optimizer families under a fixed driving input, it coincides locally with the moment transition~$\beta=1$.
The motivation is that both involve a loss of a finite characteristic time scale: the spectral mean becomes infinite at~$\beta=1$, while the asymptotic decay time of infinitesimal state perturbations
diverges as~$\chi_{\max}$ approaches zero from below~\citep{vogt2022lyapunov}.
The comparison concerns the same trained realizations, with~$\beta$ describing their late-training time-scale spectra and~$\chi_{\max}$ evaluated after freezing the corresponding networks.
We investigate this conjecture experimentally in Section~\ref{sec:empirical_reductions} by varying the controls independently and estimating~$\chi_{\max}$ and~$\beta$ under the same driving conditions, to determine whether a zero crossing coincides with the moment transition~$\beta=1$.

\section{Experimental validation}
\label{sec:experiments}

The three experiments connect the theory's predictions to measured spectral properties, control responses, and temporal reach in trained networks.
The first, in Section~\ref{sec:empirical_decoupling}, tests the decoupling of Corollary~\ref{cor:sensitivity_decoupling}: along a broadening path the tail law becomes more sensitive to the order parameter~$\beta$, while $\beta$ itself becomes harder to move with the controls.
The second, in Section~\ref{sec:regime_maintenance}, concerns regime selection: the RSB imposes an explicit steerability margin that a sensitivity-only prescription does not, so the two selections should differ in regime acquisition, maintenance, and temporal reach.
The third, in Section~\ref{sec:empirical_pareto_navigation}, concerns the Pareto front and its navigation: a regime selected by the stability-first rule of Section~\ref{sec:pareto_navigation}, in the most steerable realization of Eq.~\eqref{eq:pareto_fiber_selection}, should deliver the requested reach and stability in new neural networks; a requirement predicted unavailable should remain unmet; and the selected realization should be the most responsive at matched reach and stability. Along the empirical Pareto front, longer temporal reach should come with lower stability.
The same experiment examines how the information cap and steerability requirement affect regime selection, and whether the sampled controls span a zero crossing of the maximal conditional Lyapunov exponent.

\subsection{Setup and measurement conventions}
\label{sec:experimental_conventions}
All three experiments use gated RNNs of the form of Eq.~\eqref{eq:multi_gate_update}.
Appendix~\ref{app:common_definitions} gives the common setup and measurement definitions.
A hat marks a measured counterpart, which may be a proxy or a finite-time directional response rather than an estimator of the corresponding theoretical quantity; Table~\ref{tab:experimental_notation} collects the conventions.

\paragraph{Broadening paths and charts.}
The decoupling results are stated for regular broadening limits (Definition~\ref{def:regular_broadening}), which are asymptotic and cannot be realized exactly by an experiment.
The experiments use their finite counterpart, a broadening path.
An \emph{actuator}, a rule applied to the gate biases after every optimizer update, sets a restoring-drift strength~$\kappa_{\mathrm{act}}$ and a diffusion intensity~$\eta_G$ (Eq.~\eqref{eq:actuator_step}).
These settings are the experimental counterparts of the drift and Gaussian-diffusion controls in Eq.~\eqref{eq:control_vector}.
The control path increases diffusion at fixed drift, following the direction used to construct regular broadening limits in Lemma~\ref{lem:regular_broadening_existence}.
We verify empirically that this path also broadens the time-scale spectra of the trained networks.
The experiments thus test finite-range consequences of the theory along such paths; they do not test the existence of the limit.
Control responses are measured per unit change in the logarithm of an actuator setting.
We denote these experimental control coordinates by~$z$.
For example, a ten-percent increase in diffusion counts as the same adjustment whether diffusion starts low or high, so we can compare how much the fitted exponent moves in each case.
For brevity, the finite set of controls sampled by an experiment, together with the quantities measured on it, is also called its \emph{chart}.

\paragraph{Fitting the tail exponent and measuring tail-channel Fisher information.}
In all three experiments, we retain time scales on the same fixed window $\tau_{\min}<\tau<\tau_{\max}$ and write $y=\log(\tau/\tau_{\min})$ and $c=\log(\tau_{\max}/\tau_{\min})$.
Conditioning the canonical tail channel of Section~\ref{sec:distributional_sensitivity} on this window gives the measurement model~\eqref{eq:finite_window_tail_density} for the retained log time scales~$y$.
The fraction of time scales that fall in the window is a separate observable.
For each network, we fit this model by maximum likelihood to estimate the exponent~$\widehat\beta_T$, where $T$ marks the truncated-tail fit (Appendix~\ref{app:fitted_exponent}).
The finite-window tail-channel Fisher information~$\mathcal I_c(\beta)$ equals the variance of~$y$ under the model (Eq.~\eqref{eq:empirical_fisher_variance}).
We obtain the fitted information~$\mathcal I_c(\widehat\beta_T)$ by evaluating the closed-form variance in Eq.~\eqref{eq:finite_window_information} at this exponent.
Figures and tables abbreviate the fitted value as~$\mathcal I_c$.

The first experiment compares the fitted Fisher information $\mathcal I_c(\widehat\beta_T)$ with the empirical tail variance~$\widehat V$, computed directly from the retained values of~$y$.
The second and third experiments use the fitted Fisher information and its reciprocal, $\widehat{\mathcal S}_{\mathrm F,c}=1/\mathcal I_c(\widehat\beta_T)$, to quantify Fisher stability.
Keeping the window fixed gives all controls the same information ceiling~$c^2/12$, approached as $\beta\downarrow0$.

\paragraph{Measuring the pullback response.}
The \emph{pullback response} measures how strongly a small actuator adjustment changes the fitted tail shape in the control direction with the largest local effect (Appendix~\ref{app:scalar_control_response}, Eq.~\eqref{eq:fisher_pullback_eigenvalue}).
It accounts for both how far the adjustment moves the exponent and how distinguishable the resulting tail shapes are.
For each trained network, we perturb one actuator setting at a time in opposite directions and measure the change in fitted exponent per unit adjustment after a fixed number of further training updates.
The resulting signed exponent response is denoted by~$\widehat g_z$ for (log) diffusion alone and by~$\widehat{\boldsymbol g}_z$ when responses to both (log) drift and (log) diffusion are measured (Eq.~\eqref{eq:response_main}, applied componentwise).
An overline denotes the componentwise mean over networks at the same control.
In the unbounded canonical model, declining steerability offsets the divergence of Fisher information, keeping the pullback response bounded along regular broadening (Proposition~\ref{prop:fisher_pullback_balance}).
On a fixed observation window, the attenuation is stronger: Fisher information reaches a finite ceiling, so the pullback response tends to zero under the stated control-response bound (Appendix~\ref{app:pullback_response_finite-window}, Eq.~\eqref{eq:finite_support_pullback_attenuation}).

\paragraph{Temporal reach.}
In the second and third experiments, temporal reach is assessed through the memory of the trained network: a linear readout of the state reconstructs the input filtered over a prescribed time constant, and a network that reconstructs longer time constants keeps a longer trace of its input.
This is a proxy, because temporal reach and memory follow different definitions.
In practice, the two go together: networks whose time-scale spectra extend further have longer measured learnability windows~\citep{livi2026learnability} and retain their input for longer.
Appendix~\ref{app:memory_reach} makes this connection explicit in a solvable case and states the limits of the proxy.
We therefore read a longer memory as an indication of a longer reach and use it to order the dynamical regimes by reach.

\paragraph{Maximal conditional Lyapunov exponent.}
In the third experiment, we freeze the trained weights and measure how a small perturbation of the recurrent state evolves under the same input sequence.
At each step, we apply the full state Jacobian to a unit perturbation, record the logarithm of its new length, and restore it to unit length.
Averaging the recorded growth per step gives the estimate~$\widehat\chi_{\max}$ used to test for a zero crossing (Appendix~\ref{app:lyapunov_estimation}).

\subsection{Sensitivity decoupling in trained recurrent networks}
\label{sec:empirical_decoupling}

The first experiment asks whether broadening the time-scale spectrum separates distributional sensitivity from control responsiveness in trained RNNs.
Corollary~\ref{cor:sensitivity_decoupling} predicts this separation asymptotically; over the measured range, we expect greater tail spread to accompany a weaker response of the order parameter.
We also ask whether a weaker response is visible directly in the empirical tail law, without relying on a fitted exponent.

We train gated RNNs to predict a filtered input signal with short memory, broaden their time-scale spectra by increasing gate diffusion at fixed restoring drift, and compare their responses to small control-parameter changes.
Networks at different controls are paired by random seed, sharing the same initialization and input sequences.
The paired comparisons below match each network at the narrowest control with its counterpart at the broadest, so that control effects are compared under matched training conditions.
The setup, measurement definitions, and statistical procedures are given in Appendix~\ref{app:decoupling_details}.
Figure~\ref{fig:empirical_decoupling} presents the four aspects of the comparison.

\begin{figure}[!tbp]
\centering
\includegraphics[width=0.97\linewidth]{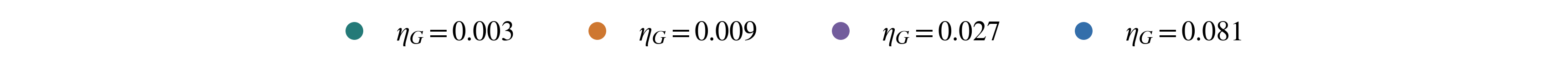}
\par\smallskip
\begin{subfigure}[t]{0.485\linewidth}
\centering
\includegraphics[width=\linewidth]{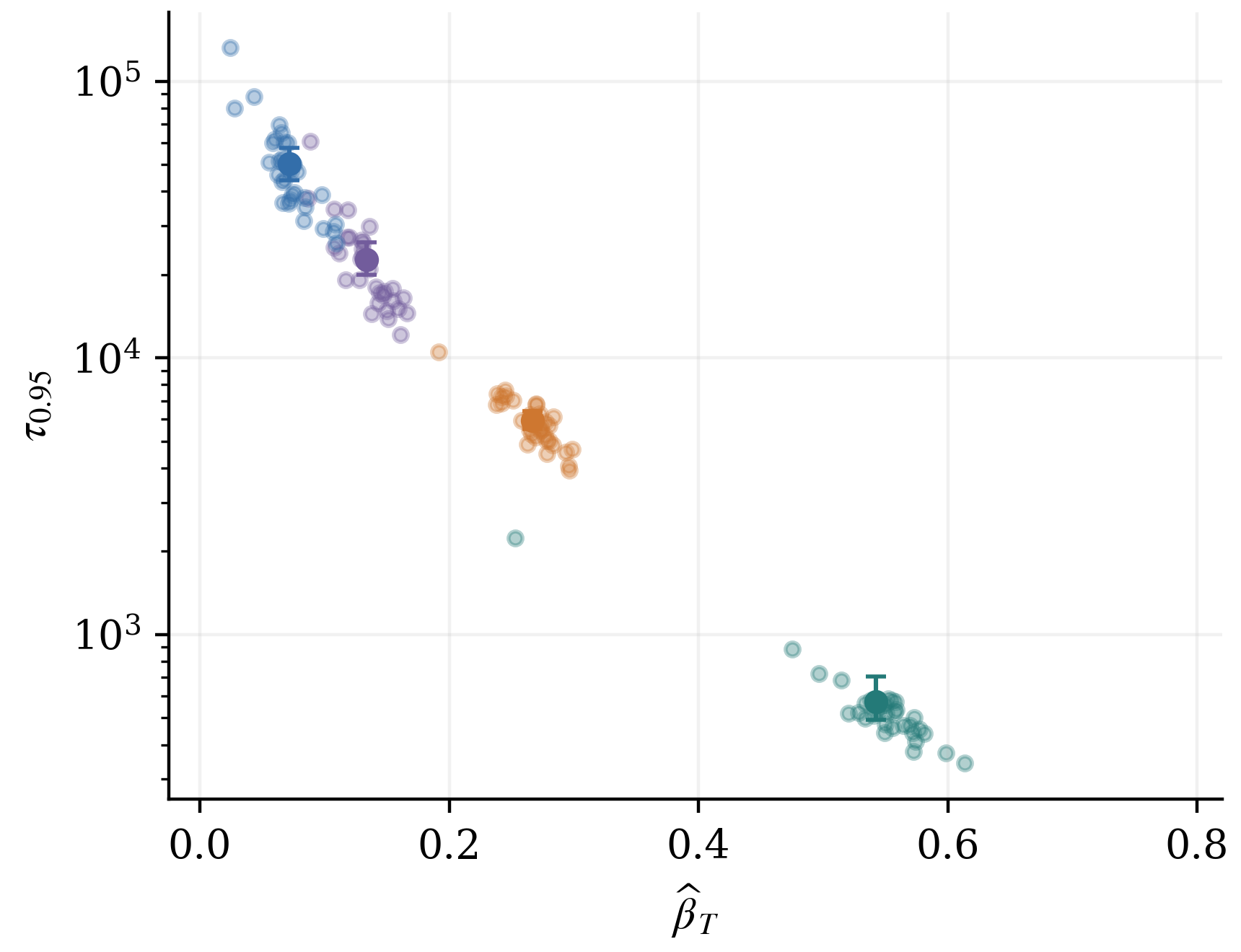}
\caption{Broadening of the spectrum.}
\label{fig:decoupling_spectrum}
\end{subfigure}\hfill
\begin{subfigure}[t]{0.485\linewidth}
\centering
\includegraphics[width=\linewidth]{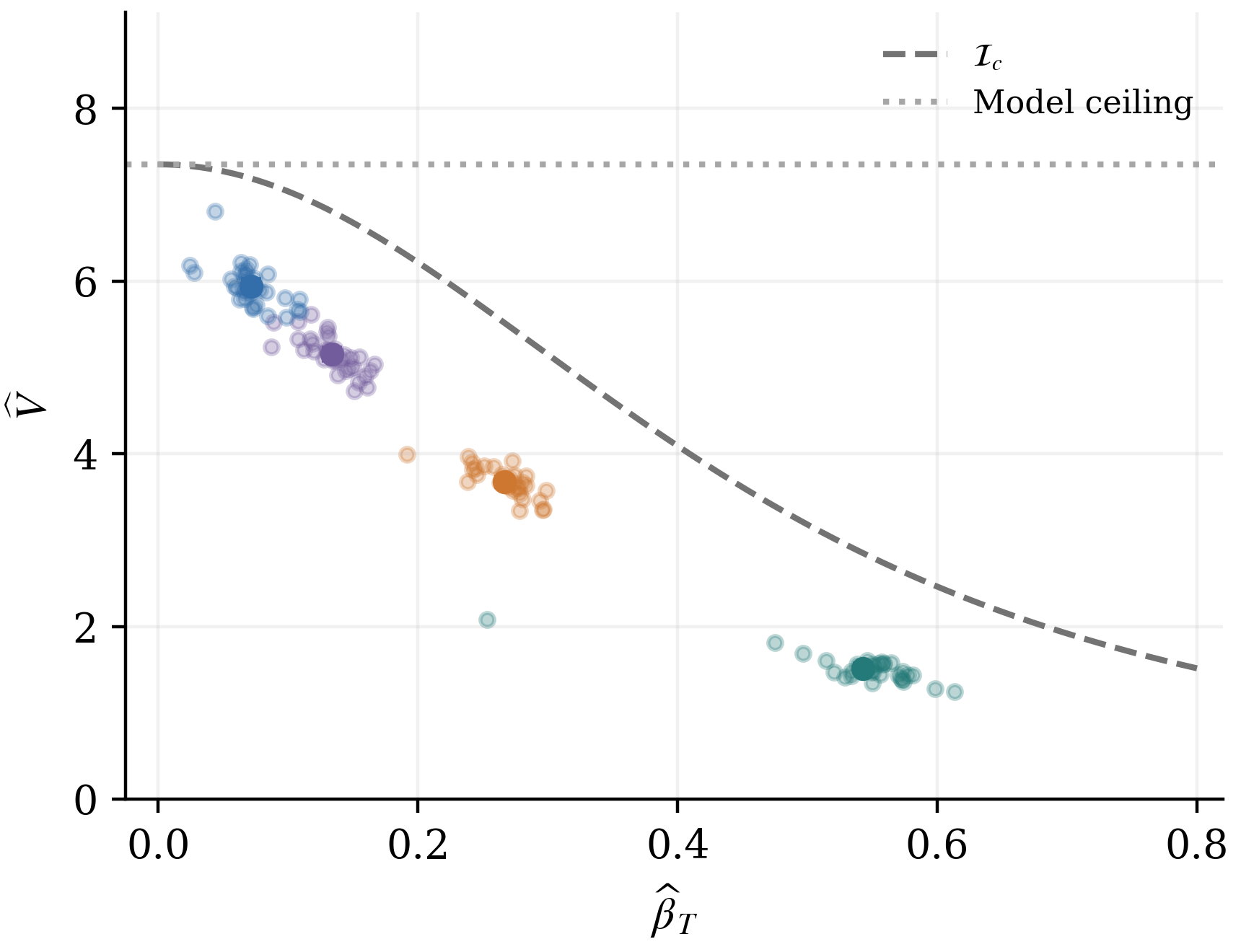}
\caption{Tail variance and fitted Fisher information.}
\label{fig:decoupling_information}
\end{subfigure}
\par\medskip
\begin{subfigure}[t]{0.485\linewidth}
\centering
\includegraphics[width=\linewidth]{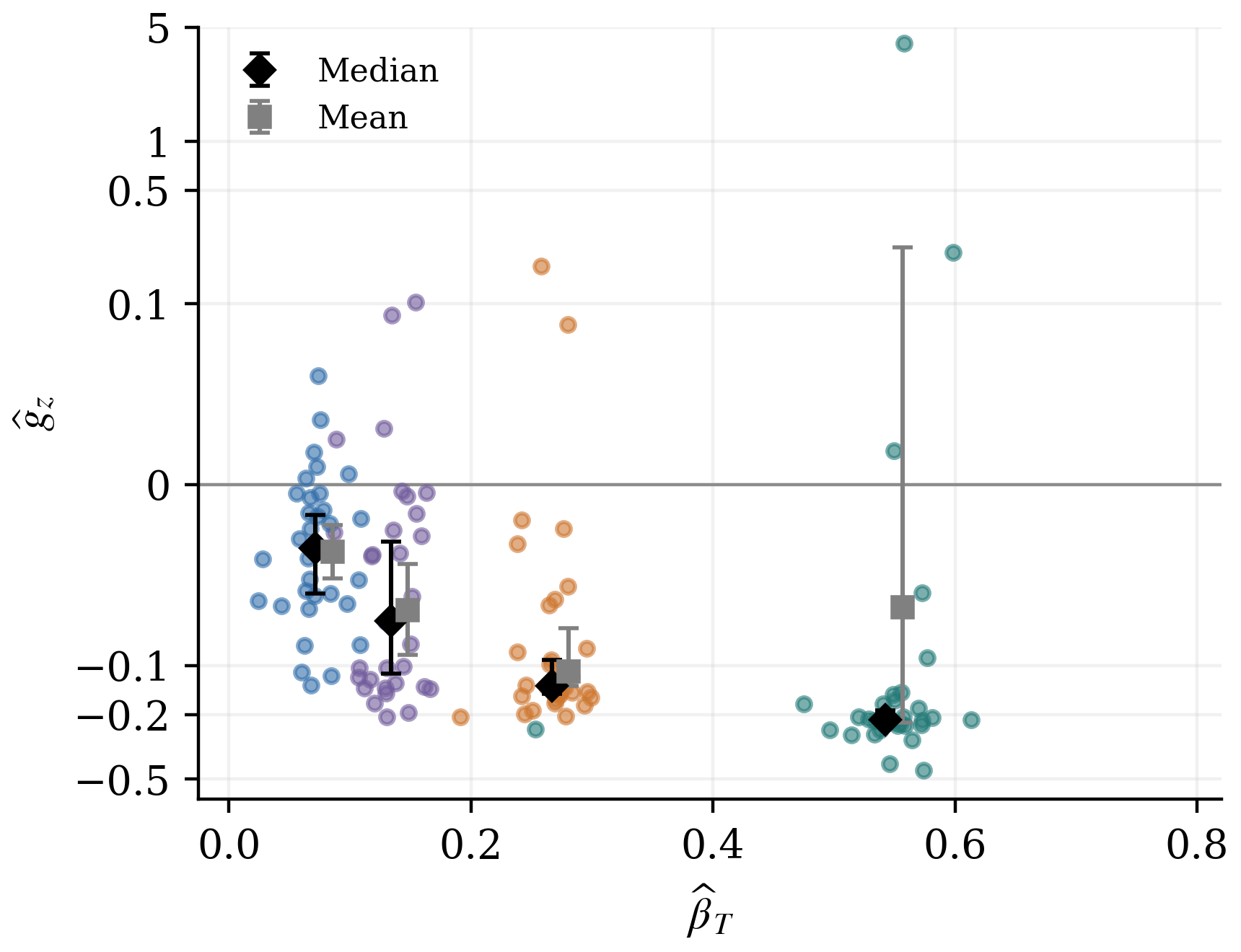}
\caption{Response of the estimated order parameter.}
\label{fig:decoupling_response}
\end{subfigure}\hfill
\begin{subfigure}[t]{0.485\linewidth}
\centering
\includegraphics[width=\linewidth]{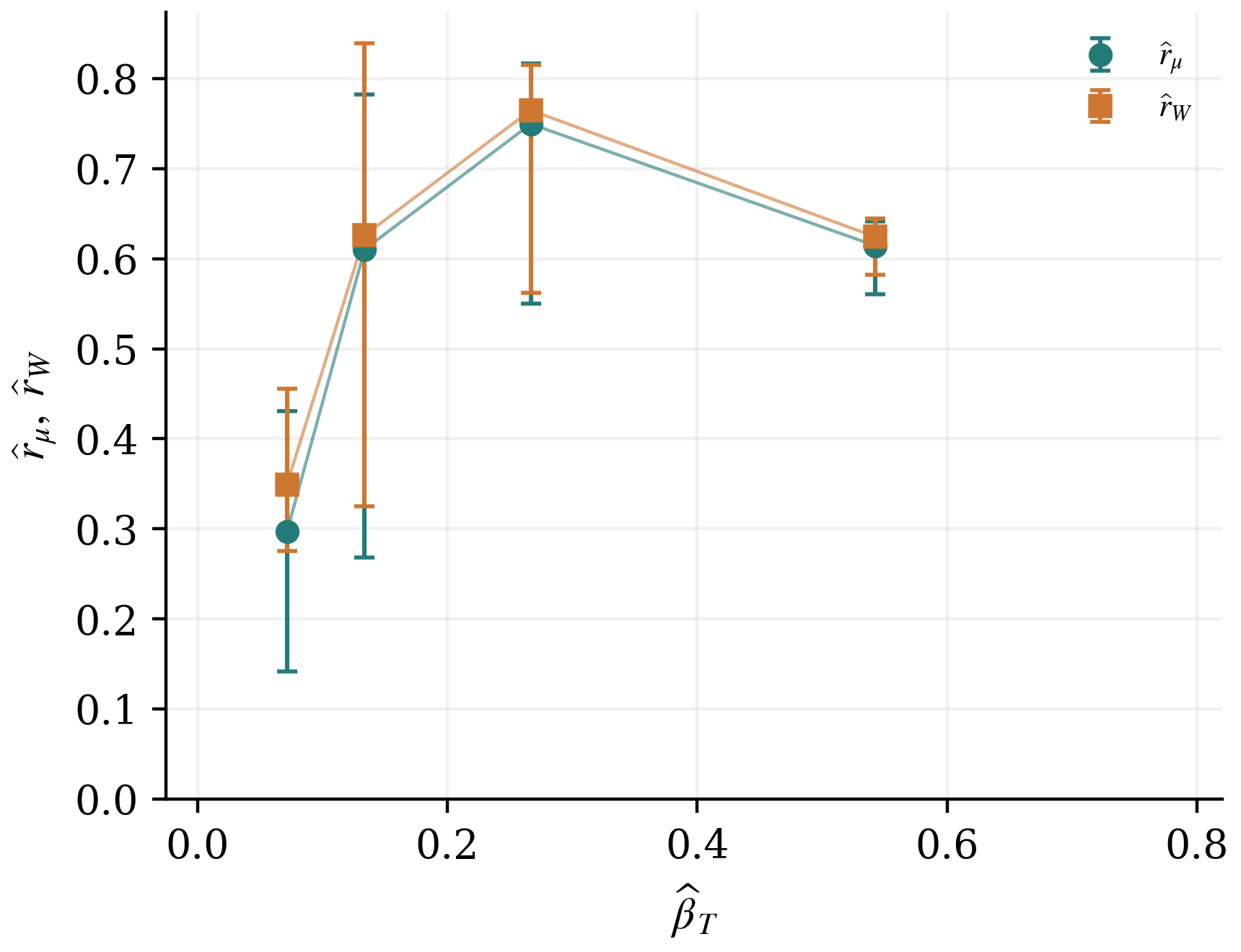}
\caption{Fit-free responses of the tail.}
\label{fig:decoupling_law_motion}
\end{subfigure}
\captionsetup{width=\linewidth}
\caption{Sensitivity decoupling along the broadening path.
(a)~Spectral breadth $\tau_{0.95}$.
(b)~Tail variance $\widehat V$; dashed, fitted Fisher information $\mathcal I_c(\widehat\beta_T)$; dotted, its finite-window ceiling $c^2/12$.
(c)~Order-parameter response $\widehat g_z$; values nearer zero indicate weaker response. The vertical axis is symmetric-log, linear within $\pm0.1$.
(d)~Mean-shift and Wasserstein responses $\widehat r_\mu$ and $\widehat r_W$. Small points represent networks; large symbols show means in (a,b), medians and offset means in (c), and medians in (d), with 95\% bootstrap intervals over seeds. The legend identifies gate diffusion $\eta_G$ in (a--c). Broadening runs right to left.}
\label{fig:empirical_decoupling}
\end{figure}

The spectrum broadens as expected (Fig.~\ref{fig:decoupling_spectrum}).
Its breadth, the 95th percentile $\tau_{0.95}$, grows on average from $5.7\times10^2$ to $5.0\times10^4$, with a paired increase by a factor 88.1 [77.6, 99.9]; brackets denote 95\% bootstrap intervals.
The mean fitted exponent $\widehat\beta_T$ falls from 0.54 to 0.07.
The full time-scale spectra provide empirical evidence of anti-collapse at all four diffusion settings (Appendix~\ref{app:decoupling_details}, Fig.~\ref{fig:exp1_spectral_ccdf}).
The tail variance $\widehat V$, measuring spread in log time scale, rises from 1.51 to 5.94.
Both breadth and variance increase in all 32 paired comparisons (adjusted $p=1.4\times10^{-9}$ for each).
Within the finite-window canonical model, this variance estimates Fisher information~\eqref{eq:empirical_fisher_variance}, so its increase corresponds to reduced Fisher stability.
The empirical variance approaches the model curve from below as the spectrum broadens (Fig.~\ref{fig:decoupling_information}); the two agree in trend but remain different in magnitude.

At the same time, the fitted exponent becomes less responsive to log diffusion (Fig.~\ref{fig:decoupling_response}).
Its signed finite-time response~$\widehat g_z$, defined in Eq.~\eqref{eq:response_main}, is usually negative, as expected when increasing diffusion lowers~$\widehat\beta_T$.
Its median changes from $-0.215$ to $-0.035$, a 6.1-fold fall in magnitude.
Descriptively, $|\widehat g_z|$ is smaller at the broadest control in all 32 paired comparisons.
The pre-specified signed contrast is positive in 29 of 32 pairs (adjusted $p=2.6\times10^{-6}$), supporting the predicted ordering.

The attenuation is also visible without fitting an exponent (Fig.~\ref{fig:decoupling_law_motion}).
The mean-shift response $\widehat r_\mu$ and the Wasserstein response $\widehat r_W$ measure, respectively, the displacement of the mean log time scale and of the empirical tail law per unit control.
From the narrowest to the broadest control, their medians fall by factors 2.07 [1.37, 4.39] and 1.79 [1.36, 2.25]; each decrease occurs in 26 of 32 pairs (adjusted $p=0.0011$ for each). Both responses first rise at an intermediate control, so the observed attenuation is an endpoint comparison rather than a monotone decline.
For each network, the measured pullback response is the fitted tail-channel Fisher information multiplied by the squared exponent response~$\widehat g_z^{\,2}$ (Table~\ref{tab:experimental_notation}).
From the narrowest to the broadest control, the weaker exponent response more than offsets the higher fitted information.
The median pullback response falls by about a factor of ten, consistent with the finite-window attenuation in Eq.~\eqref{eq:finite_support_pullback_attenuation}.

At the broadest control, greater tail spread and fitted Fisher information coexist with weaker control responses,
providing experimental support for the predicted sensitivity decoupling.

\subsection{Regime acquisition and maintenance}
\label{sec:regime_maintenance}

The decoupling experiment confirmed that broader spectra have weaker typical order-parameter responses.
On a fixed observation window, Eq.~\eqref{eq:finite_support_pullback_attenuation} explains why a small corrective adjustment can have little effect on the fitted tail law when it barely moves~$\beta$.
Here we ask what this costs when a dynamical regime must be changed and maintained while learning continues.
To this end, we compare the selection of a dynamical regime based only on Fisher information maximization (in the following, denoted as Fisher-only) with the RSB prescription; the full experimental protocol is given in Appendix~\ref{app:regime_maintenance_details}.

Both prescriptions use the same fitted tail-channel Fisher information~$\mathcal I_c(\widehat\beta_T)$.
Fisher-only selection applies the scalar Fisher criterion, choosing the control with the largest average fitted information over the selection networks.
In the canonical tail model, Fisher information increases as~$\beta$ decreases, so this prescription favors broader spectra and longer predicted temporal reach.
The finite observation window replaces the divergence at~$\beta\downarrow0$ with a finite ceiling, while retaining this preference for broadening (Eq.~\eqref{eq:finite_window_information}).
The RSB defines the feasible set underlying the Pareto front.
Here, the RSB prescription selects the initial regime with the greatest predicted reach among those satisfying the measured Fisher-stability and steerability requirements on the tested control grid.
The comparison therefore tests the control cost of favoring spectral broadening without these constraints.
We expect band-selected networks to reach a commanded regime more quickly and maintain it within a common control budget, while Fisher-selected networks retain longer temporal reach.

We reuse the gated architecture and paired comparisons of Section~\ref{sec:empirical_decoupling}, with the prediction task extended to fast and slow filtered-input targets.
Control selections and acquisition-time forecasts are fixed on separate training runs before evaluation on new neural networks.
Each network is assigned a narrower target tail law at the same prescribed distance from its initial fitted law, measured by the symmetric KL divergence~$D_{\mathrm{sym}}$ of Eq.~\eqref{eq:exp1_symmetric_kl}.
At the start of each training block, indexed by~$b$, a common feedback rule adjusts gate diffusion toward the target; the spectrum is measured at the end of the block.
The control budget limits the magnitude of each adjustment in~$z=\log\eta_G$ and the sum of squared adjustments over the run.
Acquisition means reaching the target within the divergence tolerance~$\varepsilon_{\mathrm{KL}}$ by the deadline; maintenance means remaining within tolerance during the subsequent hold while retaining task performance.
Keeping the block duration and deadline fixed, we repeat the comparison with twice the maximum control adjustment per block to test whether larger adjustments compensate for the weaker response.

\begin{figure}[!tbp]
\centering
\includegraphics[width=0.97\linewidth]{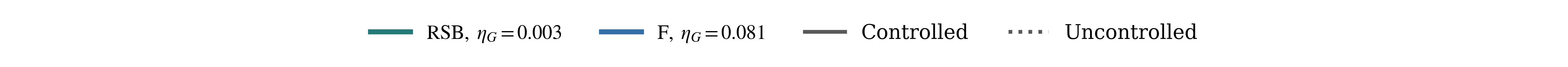}
\par\smallskip
\begin{subfigure}[t]{0.485\linewidth}
\centering
\includegraphics[width=\linewidth]{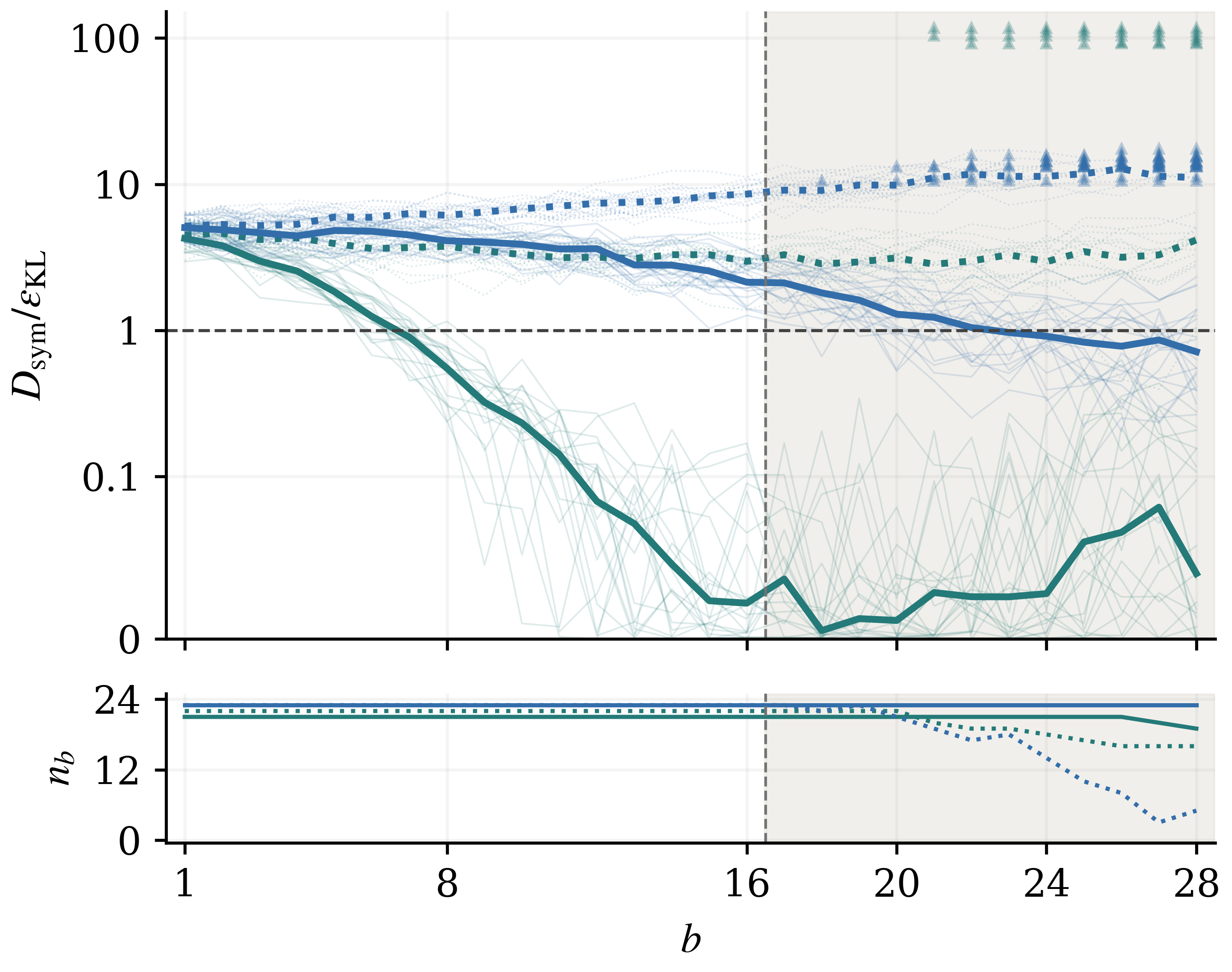}
\caption{Primary control budget.}
\label{fig:exp2_primary_tracking}
\end{subfigure}\hfill
\begin{subfigure}[t]{0.485\linewidth}
\centering
\includegraphics[width=\linewidth]{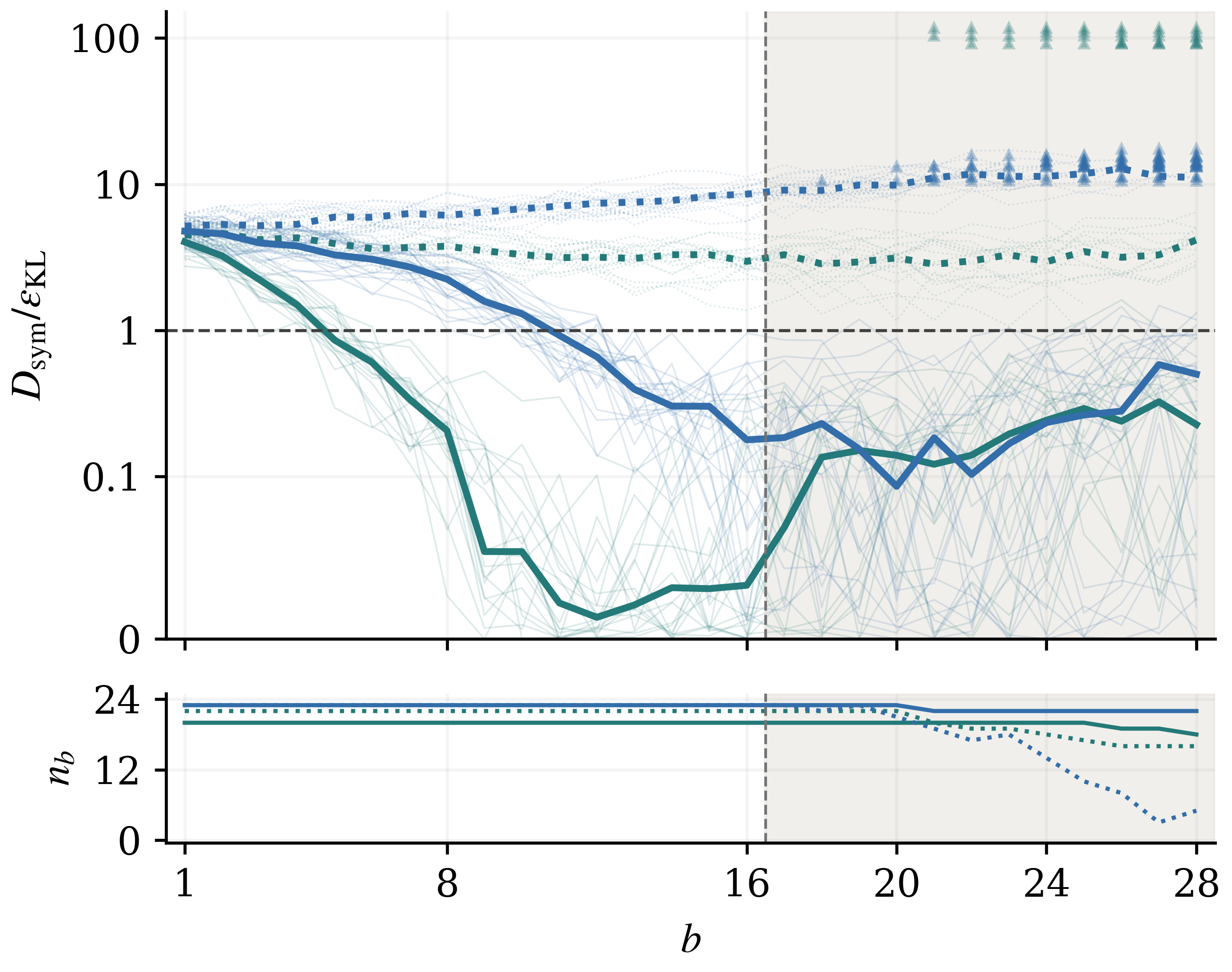}
\caption{Secondary control budget.}
\label{fig:exp2_secondary_tracking}
\end{subfigure}
\par\medskip
\begin{subfigure}[t]{0.485\linewidth}
\centering
\includegraphics[width=\linewidth]{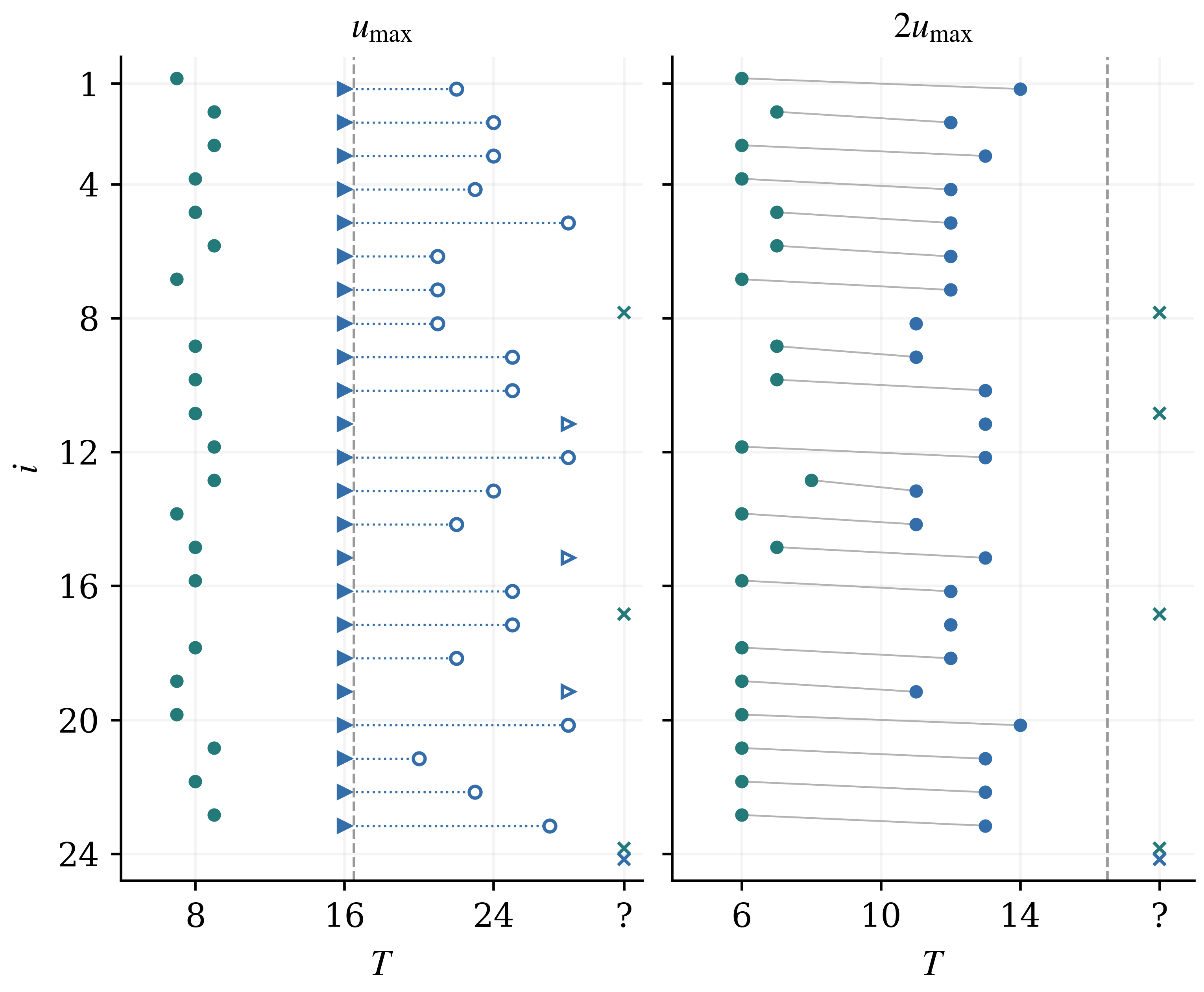}
\caption{Acquisition times and later arrivals.}
\label{fig:exp2_acquisition_times}
\end{subfigure}\hfill
\begin{subfigure}[t]{0.485\linewidth}
\centering
\includegraphics[width=\linewidth]{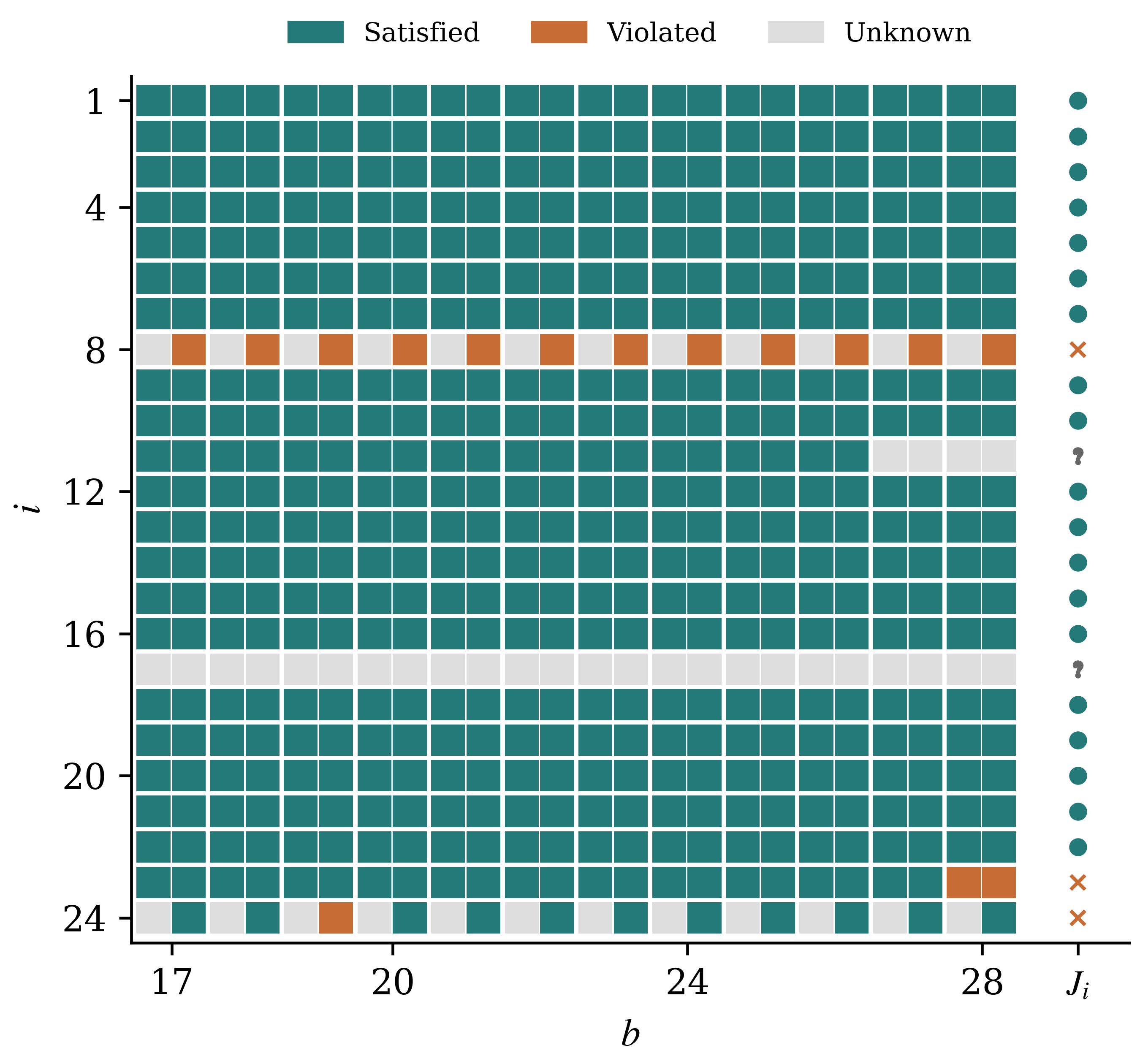}
\caption{Maintenance in band-selected networks.}
\label{fig:exp2_hold_outcomes}
\end{subfigure}
\captionsetup{width=\linewidth}
\caption{Acquisition and maintenance of the commanded tail law.
RSB and F denote band-selected and Fisher-selected networks.
Each training block~$b$ contains 200 optimizer updates.
The primary and secondary budgets allow control adjustments in
$z=\log\eta_G$ of magnitude at most~$u_{\max}$ and~$2u_{\max}$
per block, respectively.
(a,b)~Distance to target in tolerance units,
$D_{\mathrm{sym}}/\varepsilon_{\mathrm{KL}}$, measured at the end of each block
under the two budgets. The vertical axis is linear below $0.1$ and
logarithmic above. Thin curves are networks; thick curves are
pointwise medians. Solid/dotted curves denote controlled/uncontrolled runs.
The horizontal line marks tolerance, the vertical line the
deadline, and shading the hold. Triangles are lower bounds from
unresolved fits, excluded from medians; $n_b$ counts resolved observations.
(c)~Acquisition times~$T$, measured in training blocks, for each seed~$i$ under the two budgets.
Filled circles mark on-time acquisitions; open circles mark later
arrivals. Filled/open arrows indicate no arrival by the deadline/run
end; crosses under ``?'' indicate unknown times. Grey lines join
pairs. (d)~Hold observations for band-selected networks under the
primary budget: each cell's left/right halves report tolerance/task
retention. Grey denotes unknown observations; $J_i$ marks the joint
outcome as met (circle), missed (cross), or unknown (question mark).}
\label{fig:exp2_acquisition_maintenance}
\end{figure}

Figures~\ref{fig:exp2_primary_tracking} and~\ref{fig:exp2_acquisition_times}
show a clear difference in acquisition under the primary budget: 21 band-selected networks acquire their targets in 7--9 blocks; no Fisher-selected acquisition is observed by the deadline.
The later Fisher-selected arrivals occur at blocks 20--28 and do not count as timely acquisition.
Uncontrolled median trajectories remain outside tolerance, supporting the role of feedback in reaching the target.

Figure~\ref{fig:exp2_hold_outcomes} shows that 19 of the band-selected networks retain both the target spectrum and task performance throughout the sampled hold while learning continues.
Acquisition followed by maintenance therefore succeeds in 19 of 24 band-selected networks and none of the 24 Fisher-selected networks.
This joint advantage remains significant under the least favourable assignment of the two unknown band outcomes ($p=3.8\times10^{-6}$).

Doubling the maximum control adjustment per block enables acquisition from both selected regimes (Figs.~\ref{fig:exp2_secondary_tracking} and~\ref{fig:exp2_acquisition_times}), but the Fisher-selected networks still take about twice as long.
Under this larger budget, acquisition followed by maintenance shows no resolved advantage for band selection.
The advantage under the primary budget therefore concerns timely access to a regime that can be maintained.

The timing contrast agrees with forecasts based on control responses measured before evaluation: the band-selected networks were predicted to acquire on time, whereas the Fisher-selected networks were predicted to miss the primary deadline.
On this grid, the information cap determines the band selection; the response floor excludes no candidate.

\begin{figure}[!tbp]
\centering
\includegraphics[width=0.97\linewidth]{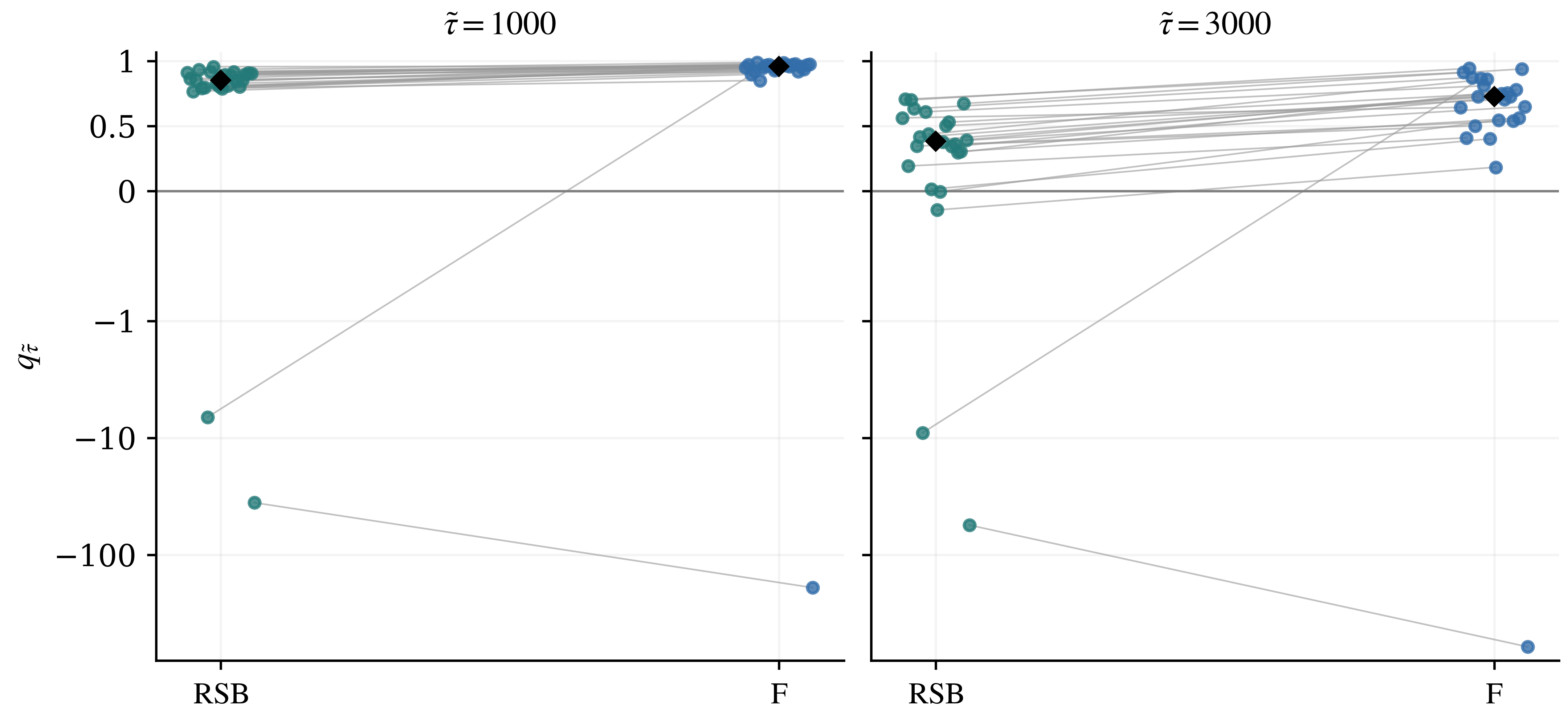}
\captionsetup{width=\linewidth}
\caption{Reconstruction of the filtered input at target time constants $\tilde\tau=1000$ (left) and $\tilde\tau=3000$ (right) input steps.
The horizontal axis groups networks by selection rule.
Gate diffusion is fixed within each group at $\eta_G=0.003$ for the RSB and $\eta_G=0.081$ for Fisher-only selection (F).
Each line joins two networks trained with the same seed.
Both endpoints receive the same horizontal offset, set by seed order for visibility.
Height gives the held-out score $q_{\tilde\tau}$ of Eq.~\eqref{eq:memory_probe_score}.
A score of one means perfect reconstruction, zero is the score for predicting the target mean, and negative values indicate larger error than that baseline. Black diamonds mark the median within each group.
In each panel, 23 of 24 lines rise from RSB to F, indicating better reconstruction by the Fisher-selected network in those pairs.
The median within-pair gain is $0.081$ at 1000 steps and $0.257$ at 3000 steps.
The vertical scale is linear within $[-1,1]$ and logarithmic beyond it to show the full range.}
\label{fig:exp2_reach}
\end{figure}

The memory probe shows the expected benefit accompanying the weaker steerability of Fisher-selected networks (Fig.~\ref{fig:exp2_reach}).
Their reconstruction advantage is significant at both tested time constants (adjusted $p=6.0\times10^{-6}$ for each) and is larger for the longer-memory target.
This advantage concerns typical performance: one pair with very poor reconstruction dominates the mean contrasts, leaving the mean differences unresolved.

These results support the predicted reach--sensitivity trade-off: longer memory accompanies weaker steerability and slower regime acquisition.
Increasing the control budget partly compensates for this cost.

\subsection{Pareto front navigation}
\label{sec:empirical_pareto_navigation}

The third experiment examines how the Pareto front manifests in trained RNNs.
Appendix~\ref{app:pareto_navigation_details} gives the protocol and extended results.

\subsubsection{Navigation by requirements}
\label{sec:navigation_by_requirements}

We test whether selection by requirements delivers the requested compromise in new neural networks, and what stability or responsiveness it gains over single-objective choices.
Following Proposition~\ref{prop:pareto_requirement_selection} and Eq.~\eqref{eq:pareto_fiber_selection}, we first select the most stable regime meeting the requirements, then its most steerable realization.
Three requests predicted attainable---comfortable, interior, and near-boundary---give the selected controls P1--P3; a fourth request is predicted unavailable (i.e., infeasible within the tested control family).
Requirements and control choices are fixed on separate training runs before evaluation on new neural networks, paired by random seed across controls.
We compare these choices with Fisher-only selection and reach-only selection (which maximizes the reach supported by the memory probe without stability or steerability constraints).
Each comparator uses one fixed control for all requests.

Table~\ref{tab:exp3_validation_attainment} shows that the preselected controls deliver the positive requests at P1 and P2, and at P3 except for one unresolved outcome.
The selected networks retain short-task performance, and each control satisfies the response floor.
Fisher-only selection fails every stability requirement, whereas reach-only meets every positive request.
The predicted unavailable request is unmet at its preselected nearest candidate in every network, consistent with the prediction from the selection sample.

\begin{table}[!tbp]
\centering
\begin{tabular}{llccc}
\toprule
& & \multicolumn{3}{c}{Networks attaining both requirements} \\
\cmidrule(lr){3-5}
Request & Selected control & Requirement-based & Fisher-only & Reach-only \\
\midrule
Comfortable & P1 & 24/24 & 0/24 & 24/24 \\
Interior & P2 & 24/24 & 0/24 & 24/24 \\
Near-boundary & P3 & 23/24 & 0/24 & 24/24 \\
\bottomrule
\end{tabular}
\caption{Attainment of the positive reach--stability requests. 
Requests are specified in Table~\ref{tab:exp3_navigation_requests}; P1--P3 are their
requirement-based selections. Each fraction counts networks meeting
both requirements under the common measurement and task conditions,
out of 24 planned random seeds. Fisher-only and reach-only use their
respective fixed comparator control for every request.}
\label{tab:exp3_validation_attainment}
\end{table}

\begin{figure}[!htbp]
\centering
\begin{subfigure}[t]{0.49\linewidth}
\centering
\includegraphics[width=\linewidth]{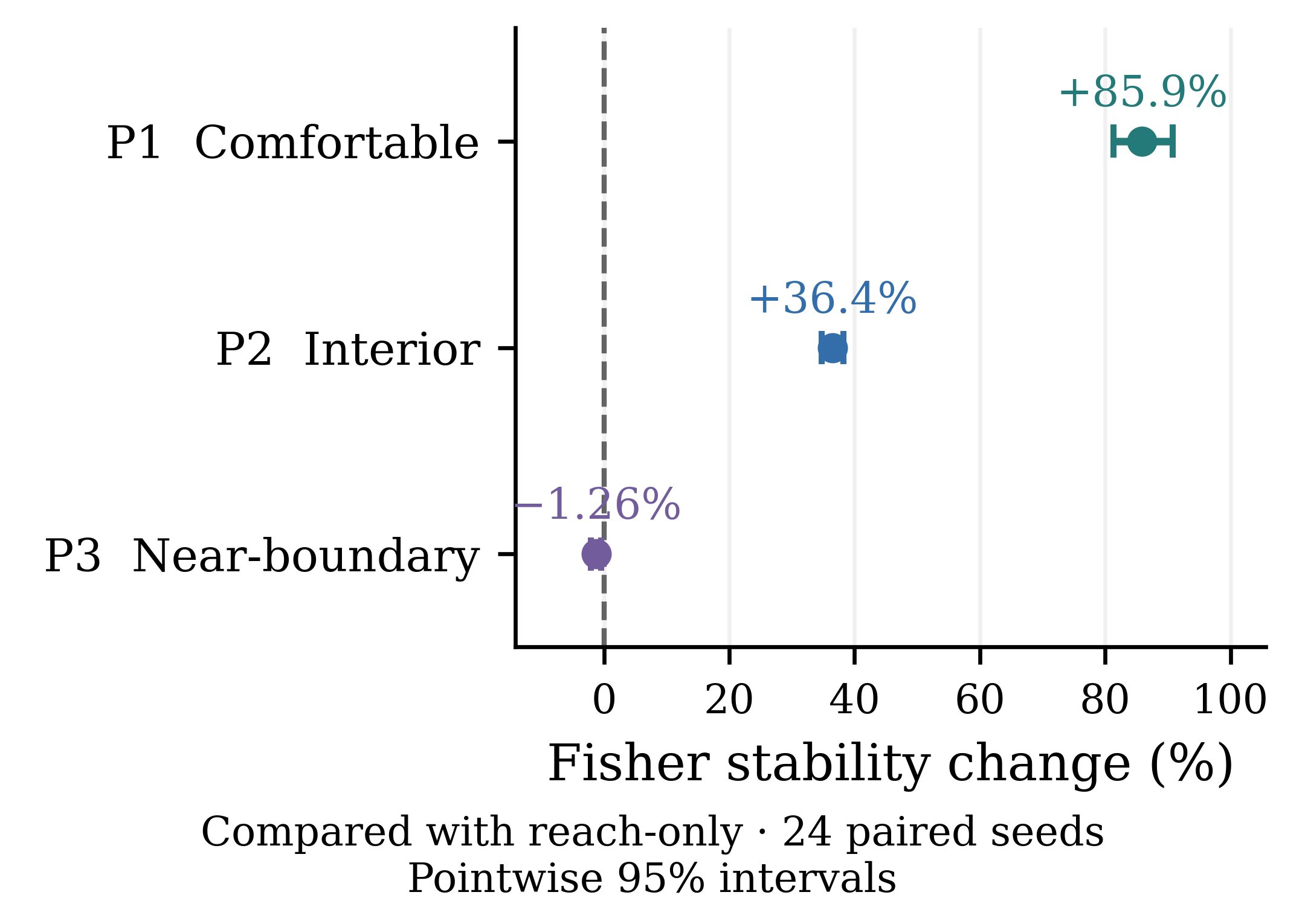}
\caption{Achieved Fisher stability.}
\label{fig:exp3_achieved_stability}
\end{subfigure}\hfill
\begin{subfigure}[t]{0.49\linewidth}
\centering
\includegraphics[width=\linewidth]{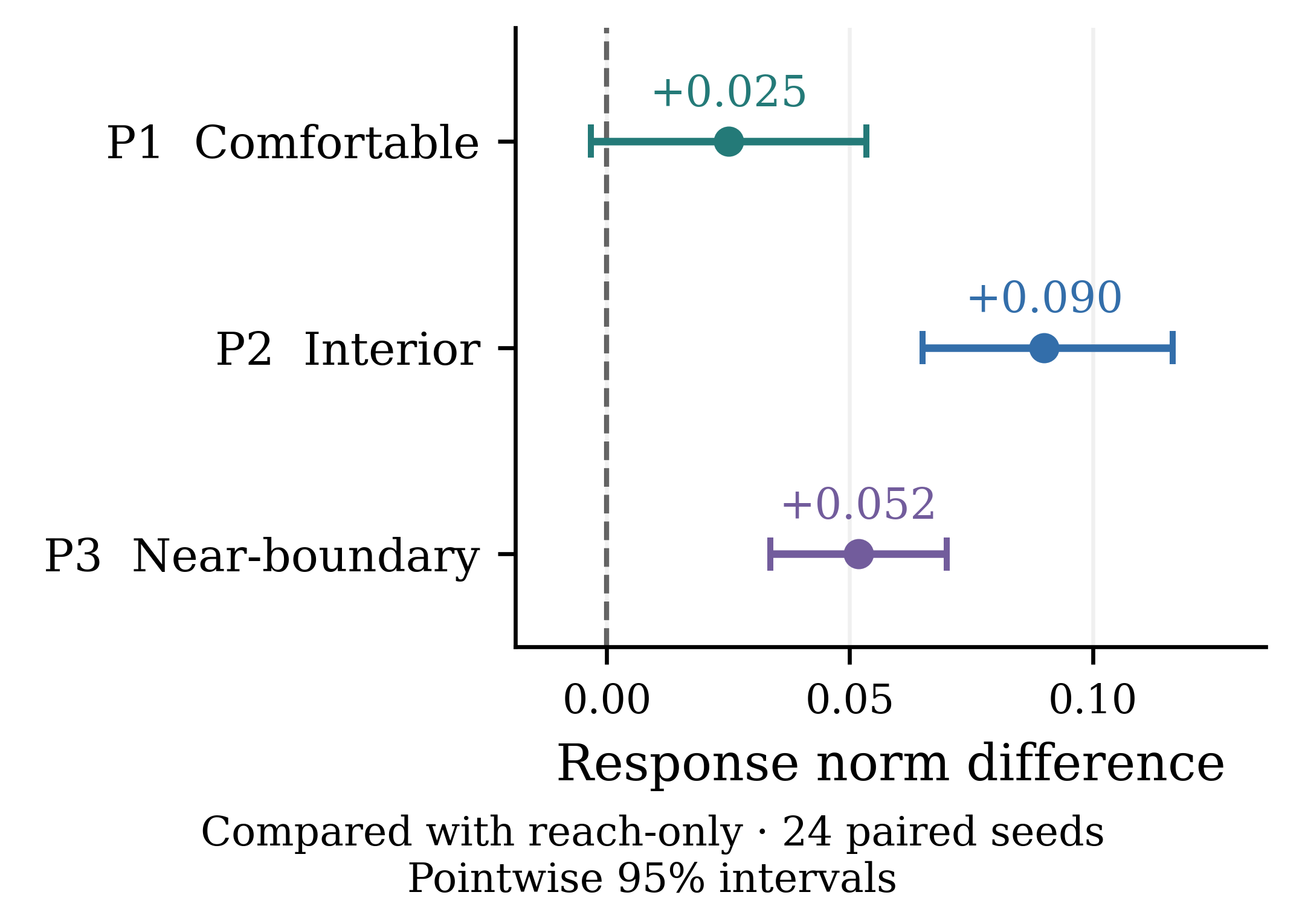}
\caption{Achieved control response.}
\label{fig:exp3_achieved_response}
\end{subfigure}
\caption{Achieved stability and responsiveness relative to reach-only selection, on 24 paired evaluation seeds.
(\subref{fig:exp3_achieved_stability})~Mean paired relative change in finite-window Fisher stability.
(\subref{fig:exp3_achieved_response})~Difference in the norms of the mean signed response vectors, $\|\overline{\widehat{\boldsymbol g}}_z\|$.
Positive values favor the requirement-based selection; bars are pointwise $95\%$ paired whole-seed bootstrap intervals.
The P3 contrast was specified before evaluation; the P1 and P2 comparisons are descriptive. Definitions and comparisons with Fisher-only are in Appendix~\ref{app:pareto_navigation_results}.}
\label{fig:exp3_navigation_achieved}
\end{figure}

Figure~\ref{fig:exp3_achieved_stability} compares Fisher stability at P1 and P2 with that of reach-only-selected networks.
The mean percentage increase in stability, computed within pairs, is $85.9\%$ $[81.3\%,90.8\%]$ at P1 and $36.4\%$ $[34.7\%,38.2\%]$ at P2; brackets give $95\%$ paired-bootstrap intervals.
Both selected regimes meet their reach requirements: they gain stability by giving up reach beyond what was requested.
P2 also responds more strongly to control perturbations (Fig.~\ref{fig:exp3_achieved_response}): the norm of its mean signed response vector exceeds that of reach-only selection by $0.0900$ $[0.0650,0.1165]$.
For P1, the response difference remains unresolved.

For the near-boundary request, the second stage retained P3.
Its pre-specified comparison with reach-only tests whether greater responsiveness can be gained while retaining the selected regime.
The mean fitted values of~$\beta$ met the equivalence criterion, and the norm of P3's mean signed response vector was larger by $0.0518$ $[0.0337,0.0700]$ (Fig.~\ref{fig:exp3_achieved_response}).
Both controls met the requested reach of $10000$ input steps in 23 of the 24 seed pairs, with the remaining pair unresolved.
P3's mean within-pair percentage loss of Fisher stability was $1.26\%$ $[0.41\%,2.05\%]$ (Fig.~\ref{fig:exp3_achieved_stability}).
These results support greater responsiveness at a matched order parameter, while retention within both pre-specified limits remains unresolved: the intervals extend beyond the allowed losses of $2\%$ in Fisher stability and $0.01$ in the minimum reconstruction score over the requested time constants (Appendix~\ref{app:pareto_navigation_results}).

\subsubsection{Empirical Pareto front and relative exchange rates}
\label{sec:empirical_pareto_front_relative_exchange_rates}

Section~\ref{sec:navigation_by_requirements} tested whether the selected regimes satisfy prescribed reach and stability requirements.
We now ask how much logarithmic reach $\widehat{\mathcal R}_N$ is gained as Fisher stability $\widehat{\mathcal S}_{\mathrm F,c}$ decreases along the empirical Pareto front.

Here, $\widehat{\mathcal R}_N$ denotes the logarithm of the reach estimate~$\widehat{\mathcal H}_N$, the time constant in input steps at which the reconstruction score of a readout fitted with $N$ samples falls to~$0.5$ (Table~\ref{tab:experimental_notation}).
To trace the empirical Pareto front around the selected regimes P1--P3, we focused on six of the 22 sampled controls.
We included P1--P3, two settings at the next lower drift for comparison across drifts, and one further diffusion step beyond P3 at the same drift.
At all six settings, we used a common reach probe with a fixed readout fitting budget of $N=49152$ and paired the 24 networks across settings by training seed.

\begin{figure}[!htbp]
\centering
\begin{subfigure}{0.96\linewidth}
\centering
\includegraphics[width=\linewidth]{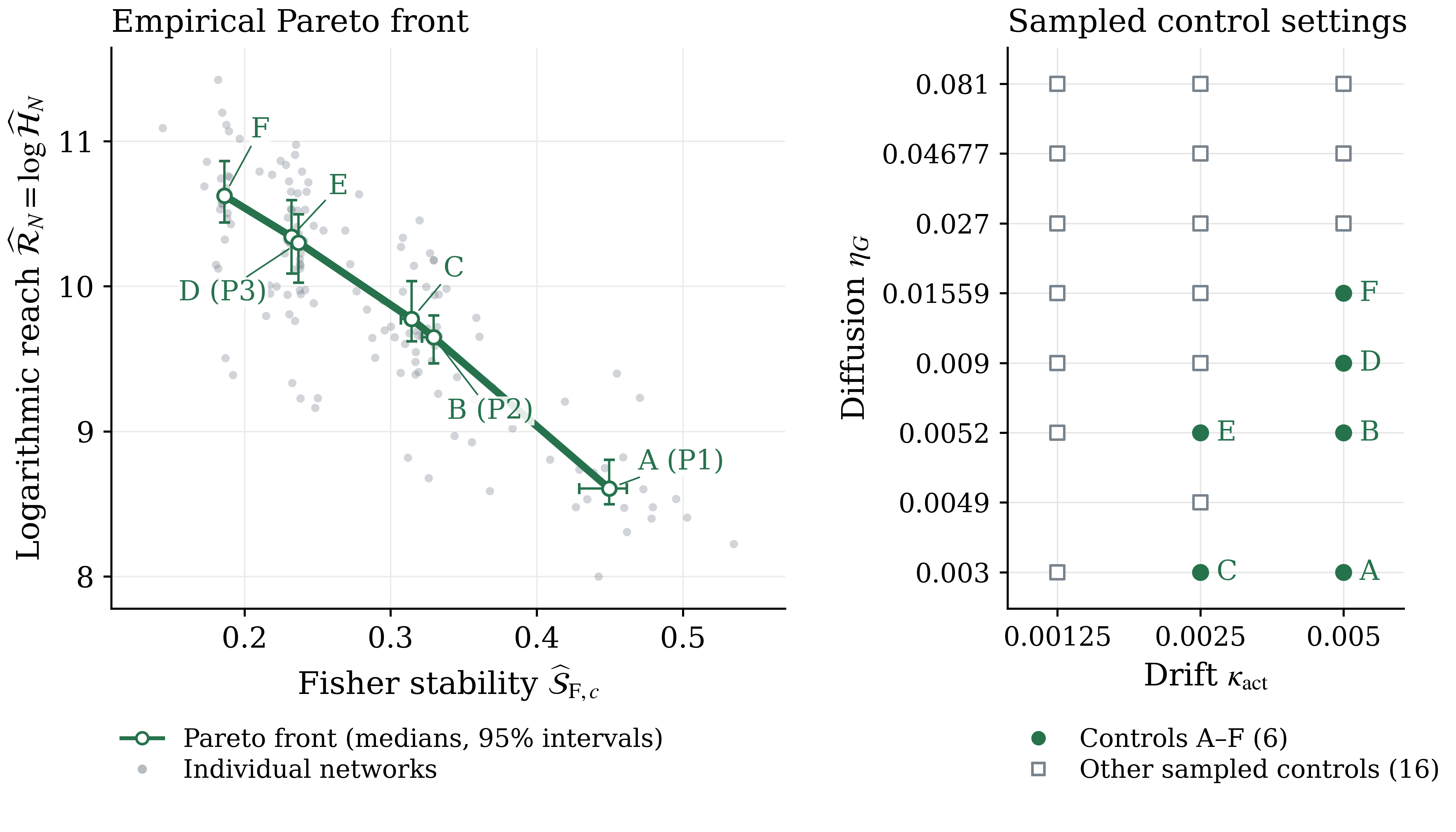}
\caption{Empirical Pareto front and sampled control settings.}
\label{fig:exp3_front_map}
\end{subfigure}

\smallskip
\begin{subfigure}{0.78\linewidth}
\centering
\includegraphics[width=\linewidth]{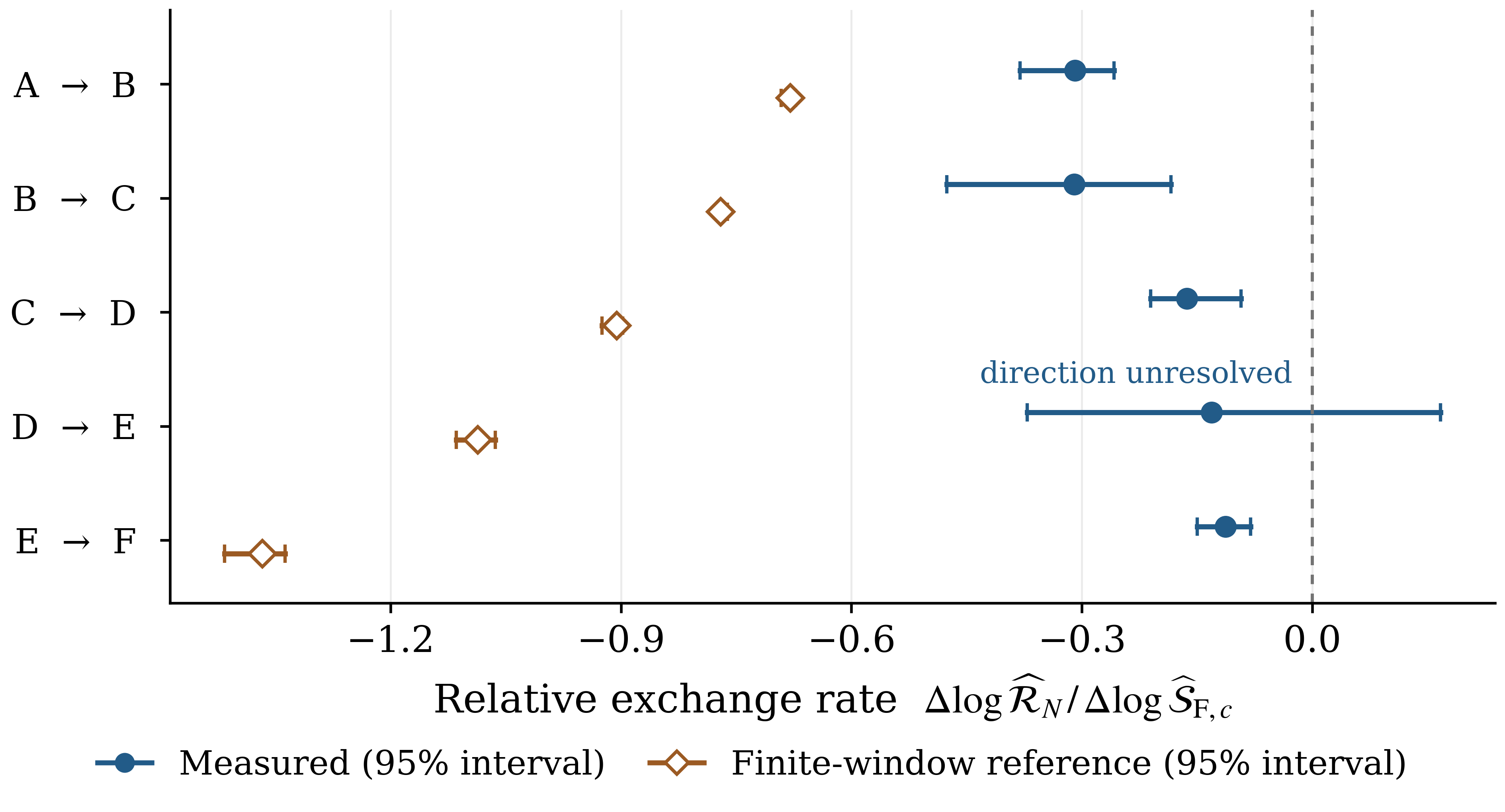}
\caption{Relative exchange rates on successive segments of the Pareto front.}
\label{fig:exp3_local_exchange}
\end{subfigure}
\captionsetup{width=\linewidth}
\caption{(\subref{fig:exp3_front_map})~The grid shows all 22 sampled settings, with one column per drift and one row per diffusion.
A--F identify the six controls used for the Pareto analysis, with 24 networks per control paired across controls by training seed.
Gray dots show individual networks with identified reach.
The green line joins the six non-dominated control medians in order of increasing logarithmic reach.
(\subref{fig:exp3_local_exchange})~For each adjacent pair, the blue circle shows the median across seeds of the within-seed relative exchange rate.
The diamond shows the corresponding finite-window reference. Bars in both panels give pointwise $95\%$ intervals.
The rate intervals condition on the displayed segment endpoints.}
\label{fig:exp3_pareto_front}
\end{figure}

At each control setting, medians across the 24 networks define a point in the reach--stability plane.
All six resulting points are non-dominated within the measured set and form the empirical Pareto front shown in Fig.~\ref{fig:exp3_front_map}.
For each adjacent pair of controls $a$ and $b$, we evaluate the relative exchange rate $\widehat{\mathcal E}_{ab}$ of Eq.~\eqref{eq:experimental_window_exchange} within each seed and compare the median across seeds with the finite-window reference for the same segment (Eq.~\eqref{eq:finite_window_exchange_reference}).
Appendix~\ref{app:empirical_front_exchange} describes the measurements and uncertainty estimates.

Figure~\ref{fig:exp3_front_map} shows how the measured dynamical regimes are ordered along the front.
From A to F, median logarithmic reach $\widehat{\mathcal R}_N$ rises from $8.61$ to $10.62$ as median Fisher stability $\widehat{\mathcal S}_{\mathrm F,c}$ falls from $0.450$ to $0.186$.
The navigation selections P1, P2, and P3 correspond to A, B, and D, respectively; C lies between P2 and P3 in the reach--stability plane.
As the control grid shows, P2 and P3 share the same drift $\kappa_{\rm act}=0.005$, whereas C attains its intermediate position at $\kappa_{\rm act}=0.0025$.

Four of the five segments have relative exchange rates whose $95\%$ intervals lie entirely below zero (Fig.~\ref{fig:exp3_local_exchange}).
The exception is the short step from D to E. Its median rate is still negative $-0.131$, with an interval of $[-0.371,0.167]$.
All 24 paired relative exchange rates on this segment are finite, but 15 are negative and nine are positive, leaving the direction unresolved.

All five median relative exchange rates are negative, consistent with the predicted trade-off between greater logarithmic reach and lower Fisher stability.
Steerability enters this comparison as a feasibility constraint: all six controls met the prescribed response floor in the selection sample.
Each median is closer to zero than its finite-window reference (Eq.~\eqref{eq:finite_window_exchange_reference}), with the largest gap on E$\to$F ($-0.113$ versus $-1.367$).
Both rates use the same paired change in Fisher stability, so the gap on this segment reflects a smaller gain in $\widehat{\mathcal R}_N$ at the measured sample budget than the leading $1/\beta$ scaling in Eq.~\eqref{eq:log_reach_objective} predicts from the change in $\widehat\beta_T$.

\subsubsection{Fisher-cap selection and Lyapunov diagnostics}
\label{sec:empirical_reductions}
We examine the finite-window counterpart of the Fisher reduction in Section~\ref{sec:maintext_reductions} by asking whether relaxing the cap on fitted tail-channel Fisher information selects the broadest spectra on the control grid.
We also examine how the measured pullback response (Table~\ref{tab:experimental_notation}) changes as the spectrum broadens at fixed actuator drift.
To assess whether the conjectured coincidence of the moment transition~$\beta=1$ with the edge of chaos can be tested on this grid, we check whether the sampled controls span a zero crossing of the maximal conditional Lyapunov exponent.
Appendix~\ref{app:pareto_reduction_details} gives the procedures and supplementary results.

\begin{figure}[!tbp]
\centering
\includegraphics[width=0.75\linewidth]{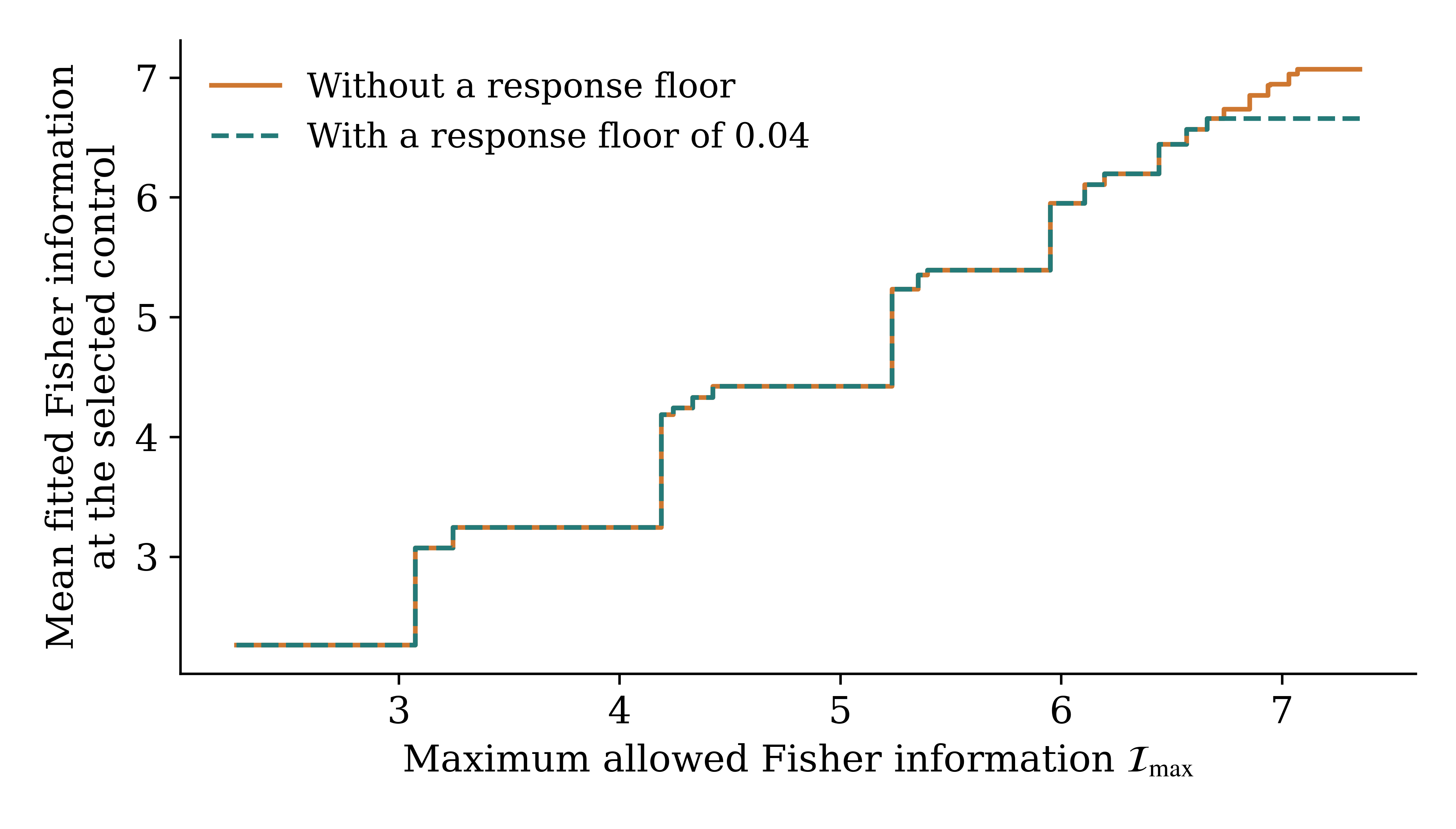}
\caption{Selection as the Fisher-information cap is relaxed, with and without a minimum control response.
At each cap, the selected control maximizes mean fitted Fisher information under the same task and measurement requirements.
The orange curve imposes no response floor; the teal curve additionally requires a response lower bound of at least $0.04$.
Their final plateaus show that the response requirement excludes the Fisher-only regime.
Steps reflect the discrete control grid.
This descriptive comparison leaves the navigation selections unchanged; details are given in Appendix~\ref{app:pareto_reduction_details}.}
\label{fig:exp3_fisher_cap}
\end{figure}

Figure~\ref{fig:exp3_fisher_cap} shows how the selected regime changes as the maximum allowed Fisher information increases.
At each information cap, we select the sampled actuator configuration~$(\kappa_{\mathrm{act}},\eta_G)$ with the largest mean fitted Fisher information among those satisfying the cap and the other requirements.
Without a response floor, the selection reaches the Fisher-only regime at the smallest drift and largest diffusion, where the spectra are broadest.
Its mean fitted information is $7.070$, close to the finite-window ceiling~$c^2/12=7.352$.
Requiring a minimum control response instead limits the selected information to $6.660$: the Fisher-only regime's response lower bound, $0.0071$, falls below the required $0.04$.
Thus, the steerability requirement excludes the broadest, most informative regime on this grid.

At the lowest drift, the broadest control has higher fitted Fisher information $\mathcal I_c(\widehat\beta_T)$ and a smaller measured pullback response than the narrowest control.
At the broad endpoint, the fitted tail law is therefore more sensitive to its exponent and less sensitive to control perturbations, consistent with the finite-window attenuation in Eq.~\eqref{eq:finite_support_pullback_attenuation}.

These results support the scalar prediction of the Fisher reduction on the finite window, together with the predicted attenuation of the pullback response.

We estimate the maximal conditional Lyapunov exponent and the spectral exponent under the same driving conditions (Appendix~\ref{app:lyapunov_estimation}).
All 525 late Lyapunov estimates are negative, and the largest control mean of the matched~$\widehat\beta_T$ is about~$0.62$.
These measurements did not locate either boundary on the sampled chart, leaving their conjectured coincidence untested.
Across adjacent controls, the mean Lyapunov estimates become more negative as the mean matched~$\widehat\beta_T$ increases, so the sampled range shows no approach to a zero crossing toward~$\beta=1$.
Appendix~\ref{app:pareto_reduction_details} reports the convergence checks, the comparison with the retention rate of the slowest neuron, and the variation across adjacent controls.

\section{Conclusions and future directions}
\label{sec:discussion}

Broadening the effective time-scale spectrum extends temporal reach, but its limiting gain is accompanied by sensitivity decoupling.
Along regular broadening routes, the steerability of the order parameter~$\beta$ vanishes, while the Fisher information of the canonical tail model diverges.
The controls become less able to move~$\beta$ precisely as the modeled law becomes more sensitive to that parameter.
The benefit of broader multi-time-scale dynamics therefore has to be considered together with the loss of controllability.

Finite margins turn this limitation into a selection rule.
A steerability tolerance and a cap on distributional sensitivity define a band of feasible dynamical regimes with positive volume whenever nonempty.
Within it, temporal reach and Fisher stability are compared along a Pareto front, with an explicit (theoretical) exchange rate.
Requirements on reach and stability can thus be assessed against a quantitative trade-off, while steerability remains a feasibility constraint.
Requirement-based selection identifies a non-dominated compromise and separates it from the choice of control parameters that realize it.
The outcome is a framework for navigating a continuum of potentially useful dynamical regimes, rather than seeking a universal optimum.

Three experiments on trained gated RNNs test how these predictions apply to the selection and control of dynamical regimes during learning.
The first shows how the two sensitivities separate as the spectrum of effective time scales broadens.
From the narrowest to the broadest control setting, mean tail variance rises about fourfold, while the median response of the estimated order parameter to the control falls about sixfold in magnitude.
Every paired comparison shows greater tail variance and a weaker control response at the broad endpoint.

The second experiment tests whether feedback can guide the learning dynamics to a prescribed regime by a deadline and sustain that regime as training continues.
For each network, the target regime is specified by a narrower tail law at a common distance from its initial fitted law.
Under the same control budget, most band-selected networks reach and maintain their targets.
No Fisher-selected network was observed to reach its target by the deadline, as forecast from the weaker measured control response in that regime.
Doubling the maximum adjustment per block allows most networks in both groups to succeed, although the Fisher-selected networks typically take twice as long to reach their targets.
The benefit of the Fisher-selected regime appears in the memory probe, where its networks typically reconstruct long-memory targets more accurately.

In the third experiment, controls selected by temporal reach and stability requirements guide learning toward regimes that deliver the requested compromise in most new networks, with gains in stability or responsiveness over single-objective choices.
The empirical Pareto front supports the predicted reach--stability trade-off, with consistent relative exchange rates between reach and stability.
Relaxing the information cap without a response floor selects the regime with the broadest time-scale spectrum, as the finite-window Fisher reduction predicts.
The current experimental setup does not verify the conjectured coincidence of the moment transition~$\beta=1$ with the edge of chaos: all late estimates of the maximal conditional Lyapunov exponent were negative, so no crossing was located.

The full-law Fisher response and the realization of the generalized Fisher scaling in normalized stationary families require further analysis. Direct estimation in control-parameter space could measure how the stationary law responds beyond changes in~$\beta$~\citep{berisha2015empirical,livi2018edge}.
The conjectured coincidence with the edge of chaos may arise in other architecture--optimizer families or under different driving conditions; identifying a mechanism linking the moment transition to the edge of chaos remains an open question.

The construction of the Pareto front requires three ingredients: a tail model of the time-scale spectrum indexed by an exponent~$\beta$, a scaling law linking $\beta$ to temporal reach, and a differentiable dependence of $\beta$ on the control parameters.
For gated RNNs, these are provided by the anti-collapse and learnability theories~\citep{livi_anticollapse,livi2026learnability}.
The differentiable structure and SGD-like optimization shared by many deep learning architectures provide a promising basis for extending this framework to other sequence models.
Establishing the corresponding mesoscopic description, learnability scaling, and response to controls will require dedicated analysis.

\paragraph{From regime selection to guaranteed control of the learning dynamics.}
Deep learning still obtains well-behaved training largely by trial and error.
Learning rates, schedules, initializations and regularizers are tuned until the dynamics behave acceptably, and the regime in which a network ends up operating is recognized after training, with no guarantee that it will be reached or kept.
A general theory that makes learning dynamics reliable by construction, bringing the coupled architecture--optimizer system into prescribed dynamical regimes and keeping it there while the task is learned, is missing.
Emergent broad spectra in trained LSTMs~\citep{mahto2021multitimescale} and the anti-collapse theory~\citep{livi_anticollapse} motivate this direction, but do not establish how prescribed regimes can be reached and maintained across architectures and optimizers with theoretical guarantees.
We regard such a theory as the most important direction opened by the present results.
The trade-off and its Pareto front identify useful target regimes and quantify their costs.
The next step is a control mechanism that guarantees their acquisition and retention while task learning continues.

The form of such a control mechanism follows from the separation of levels on which this paper rests. At the lower level, SGD-like updates continue to fit the task.
Above them, a mesoscopic observer estimates the dynamical regime from the population of time scales, and a controller adjusts the available controls toward a target selected on the Pareto front.
Extending this mechanism to the early, strongly non-stationary phases of learning would require a time-dependent mesoscopic description or observation windows over which the stationary approximation is justified.

The two levels act on different objects: task optimization updates the network weights, whereas the regime is an aggregate property of the coupled network--optimizer system that can be realized by many different weight configurations.
The regime can therefore be steered, in principle, without prescribing the weights that solve the task.
The experiment of Section~\ref{sec:regime_maintenance} is an elementary instance: a proportional rule acting on a single control acquired a commanded regime in times close to those forecast from the measured response.
The acquired regime was then maintained without further corrections, so the experiment shows that such a loop can be closed.
The present framework already returns a feasible regime or reports that the requirements are incompatible; the controller would then acquire that regime and hold it, or follow a changing target, with bounds on acquisition time, control effort and tracking error under stated assumptions on disturbances and measurement error.
Such a theory would also determine what the user must now declare: the minimum acceptable steerability, the coordinates in which control adjustments are measured, and the set of controls that may be searched.
In a closed loop, the actuators and their limits fix the available controls and the cost of moving them, and the required speed and accuracy of acquisition fix how much steerability is needed.

Developing such a control mechanism requires translating mesoscopic regime specifications into principles for designing network--optimizer systems.
Different network and optimizer configurations can share the same mesoscopic regime, leaving room for realizations adapted to the task.
A theory of this realization would identify compatible configurations, translate mesoscopic commands into effective adjustments during training, and bound the resulting approximation error.
Combined with an observer and a controller, it would connect the present trade-off and its Pareto front formulation to theoretical guarantees of entry into the anti-collapsed domain~$\mathcal{A}$, acquisition of a selected dynamical regime, and its retention during continued learning.

Such a framework would provide a foundation for reliable and controllable learning: SGD-like optimization would continue to learn the task, while feedback would regulate the mesoscopic dynamics.
An important first application would be to detect and counter unwanted changes in those dynamics before they compromise learning or previously acquired capabilities.
By establishing mesoscopic signatures and effective corrective controls, this approach could make the prevention or mitigation of learning failures---including loss of temporal learnability from vanishing gradients, catastrophic forgetting, and other harmful regime changes---explicit control objectives.

\bibliographystyle{abbrvnat}
\bibliography{bibliography}

\clearpage
\appendix

\section{Proofs of the parametric-sensitivity results}
\label{app:proofs}

This appendix collects the proofs deferred from
Section~\ref{sec:ift}.

\subsection{Jump-symbol regularity and IFT proof}
\label{app:proof_spectral_sensitivity}

The tempered-stable jump model, its adjoint symbol, and the
characteristic equation are taken from~\citet{livi_anticollapse}.
We recall the symbol representation, establish the regularity needed
for the IFT, and then prove Proposition~\ref{prop:spectral_sensitivity}
by applying the theorem to the positive root of the characteristic
equation.

\paragraph{Normalized L\'evy measure and adjoint symbol.}
For the symmetric tempered $\alpha$-stable family, write the L\'evy
measure as
\begin{equation}
\label{eq:appendix_normalized_levy_measure}
\nu(dy)
=
\eta_J\,\bar{\nu}_{\alpha_{\mathrm{jump}},\lambda}(dy),
\qquad
\bar{\nu}_{\alpha_{\mathrm{jump}},\lambda}(dy)
=
c_{\alpha_{\mathrm{jump}}}
\frac{e^{-\lambda|y|}}{|y|^{1+\alpha_{\mathrm{jump}}}}\,dy,
\end{equation}
where $\eta_J>0$ is the jump intensity,
$\alpha_{\mathrm{jump}}\in(0,2)$ is the tail index,
$\lambda>0$ is the tempering rate, and
$c_{\alpha_{\mathrm{jump}}}>0$ fixes the normalization convention;
we use a normalization that is $C^\infty$ in
$\alpha_{\mathrm{jump}}\in(0,2)$.
Thus, $\bar{\nu}_{\alpha_{\mathrm{jump}},\lambda}$ is the
L\'evy measure with the intensity factor~$\eta_J$ removed;
the function multiplying~$dy$ is its density with respect
to Lebesgue measure. Here ``normalized'' refers only to
factoring out~$\eta_J$, not to unit total mass.

The adjoint jump symbol acting on the exponential tail
$e^{\beta\zeta}$ is
\begin{equation}
\label{eq:appendix_adjoint_jump_symbol}
\Psi^*(\beta;\omega)
=
\int_{\mathbb{R}\setminus\{0\}}
\left(
e^{-\beta y}-1+\beta y\mathbf{1}_{\{|y|<1\}}
\right)\nu(dy).
\end{equation}
Substitution of~\eqref{eq:appendix_normalized_levy_measure} gives the
factorization~\eqref{eq:normalized_jump_symbol}, with
\begin{equation}
\label{eq:appendix_normalized_jump_symbol}
\bar{\Psi}^*(\beta;\alpha_{\mathrm{jump}},\lambda)
=
\int_{\mathbb{R}\setminus\{0\}}
\left(
e^{-\beta y}-1+\beta y\mathbf{1}_{\{|y|<1\}}
\right)
\bar{\nu}_{\alpha_{\mathrm{jump}},\lambda}(dy).
\end{equation}

\paragraph{Symmetric representation, finiteness, and positivity.}
The measure~$\bar{\nu}_{\alpha_{\mathrm{jump}},\lambda}$ is symmetric.
Pairing the integrands at $y$ and $-y$ cancels the compensators
before integration and gives
\begin{equation}
\frac12\left[ e^{-\beta y}-1+\beta y\mathbf{1}_{\{|y|<1\}} +e^{\beta y}-1-\beta y\mathbf{1}_{\{|y|<1\}}\right] = \cosh(\beta y)-1.
\end{equation}
Consequently,
\begin{equation}
\label{eq:appendix_symmetric_jump_symbol}
\bar{\Psi}^*(\beta;\alpha_{\mathrm{jump}},\lambda)
=
\int_{\mathbb{R}\setminus\{0\}}
\bigl(\cosh(\beta y)-1\bigr)
\bar{\nu}_{\alpha_{\mathrm{jump}},\lambda}(dy)
>0,
\qquad 0<\beta\le\lambda.
\end{equation}
Near the origin, the integrand is
$\tfrac12\beta^2y^2+O(y^4)$, which is integrable because
$\alpha_{\mathrm{jump}}<2$. In the tails, exponential tempering
dominates the factor $\cosh(\beta y)$ when $\beta<\lambda$. At
$\beta=\lambda$, the remaining tail is
$O(|y|^{-1-\alpha_{\mathrm{jump}}})$ and remains integrable because
$\alpha_{\mathrm{jump}}>0$. The integral is therefore finite on the
closed exponential-moment domain and strictly positive because its
integrand is positive for $y\neq0$.

\paragraph{Joint smoothness and differentiation under the integral.}
Finiteness alone does not justify differentiating the symbol in its
parameters. For that step, write $\alpha=\alpha_{\mathrm{jump}}$ and
consider any compact subset of
$\{(\beta,\alpha,\lambda):0<\alpha<2,\ |\beta|<\lambda\}$.
On this set, let $\alpha_+<2$ be the largest tail index and
$d=\min(\lambda-|\beta|)>0$ the gap to the exponential-moment
boundary. The symmetric integrand in
Eq.~\eqref{eq:appendix_symmetric_jump_symbol}, including its density,
is
\[
g(\beta,\alpha,\lambda;y)
=c_\alpha\bigl(\cosh(\beta y)-1\bigr)
e^{-\lambda|y|}|y|^{-1-\alpha}.
\]
For every fixed mixed derivative in $(\beta,\alpha,\lambda)$,
there are a constant~$C$ and an integer~$m\ge0$ such that, uniformly
on the compact set, its absolute value is bounded by
\begin{equation}
\label{eq:jump_symbol_derivative_majorant}
C\begin{cases}
|y|^{1-\alpha_+}\bigl(1+|\log|y||^m\bigr),
& 0<|y|\le1,\\[2pt]
e^{-d|y|}(1+|y|^m)\bigl(1+(\log|y|)^m\bigr),
& |y|>1.
\end{cases}
\end{equation}
Indeed, $\cosh(\beta y)-1$ and each of its $\beta$ derivatives
vanish at least quadratically in~$y$ near zero. Differentiation
in~$\lambda$ introduces powers of~$|y|$, while differentiation
in~$\alpha$ introduces logarithmic factors and derivatives
of~$c_\alpha$. The first bound is integrable because
$\alpha_+<2$, and the second because $d>0$.
Dominated differentiation therefore permits every finite-order
mixed derivative to pass under the integral and makes those
derivatives continuous. Thus $\bar\Psi^*$ is jointly $C^\infty$
for $|\beta|<\lambda$, and so is~$\Phi$ on the corresponding
control domain. Its polynomial dependence on~$\eta_G$ also gives a
smooth extension across the physical boundary~$\eta_G=0$.
These are local regularity statements away from $|\beta|=\lambda$;
finiteness at that boundary does not assert smoothness there.

\begin{proof}[Proof of Proposition~\ref{prop:spectral_sensitivity}]
\emph{Root existence, uniqueness, and transversality.}
Fix $\omega_0\in\mathcal{A}$, and let $\lambda_0$ be its tempering
parameter. We recall the root argument of~\citet{livi_anticollapse}.
The characteristic function satisfies $\Phi(0;\omega_0)=0$ and
$\partial_\beta\Phi(0;\omega_0)=-\kappa_0<0$.
Differentiating the symmetric symbol, as justified by
Eq.~\eqref{eq:jump_symbol_derivative_majorant}, gives
\[
\partial_\beta^2\Phi(\beta;\omega_0)
=2\eta_{G,0}
+\eta_{J,0}\!\int_{\mathbb{R}\setminus\{0\}}
y^2\cosh(\beta y)\,
\bar\nu_{\alpha_{\mathrm{jump},0},\lambda_0}(dy)>0,
\qquad 0\le\beta<\lambda_0.
\]
Strict positivity follows from $\eta_{J,0}>0$, including when
$\eta_{G,0}=0$. Continuity at~$\lambda_0$ and
$\Phi(\lambda_0;\omega_0)>0$, the defining condition for $\mathcal{A}$
in Eq.~\eqref{eq:anticollapsed_domain}, give a positive root
$\beta_0\in(0,\lambda_0)$. Strict convexity and $\Phi(0;\omega_0)=0$
make $\Phi(\beta;\omega_0)/\beta$ strictly increasing for~$\beta>0$,
so this positive root is unique. Rolle's theorem on $[0,\beta_0]$
gives a point $\xi\in(0,\beta_0)$ with
$\partial_\beta\Phi(\xi;\omega_0)=0$. Since the derivative is
strictly increasing,
$\partial_\beta\Phi(\beta_0;\omega_0)>0$.

\emph{Application of the IFT.}
The preceding domination argument establishes joint smoothness near
$(\beta_0,\omega_0)$. The strict inequality $\beta_0<\lambda_0$
leaves a neighborhood in which the root coordinate remains inside
the exponential-moment domain, even as~$\lambda$ varies.
This neighborhood can be taken inside~$\mathcal{A}$: for
$0\le\beta\le\lambda$ the integrand of the symbol is dominated in
the tails by a multiple of $|y|^{-1-\alpha_-}$, with $\alpha_->0$ the
smallest tail index on the neighborhood, so $\Phi(\lambda;\omega)$ is
continuous in~$\omega$ and the defining condition
$\Phi(\lambda;\omega)>0$ of Eq.~\eqref{eq:anticollapsed_domain}
persists near~$\omega_0$; hence $\mathcal{A}$ is open relative
to~$\Omega$.
At~$\eta_{G,0}=0$, we use the smooth extension in~$\eta_G$ before
restricting back to the physical domain~$\Omega$.
The IFT now applies because
$\Phi(\beta_0;\omega_0)=0$ and
$\partial_\beta\Phi(\beta_0;\omega_0)\ne0$.
It provides a neighborhood of~$\omega_0$ and a unique local
$C^\infty$ function~$b$ with $b(\omega_0)=\beta_0$ and
$\Phi(b(\omega);\omega)=0$. Shrinking the neighborhood if needed
ensures $0<b(\omega)<\lambda$. On its physical portion, uniqueness
of the positive root identifies $b(\omega)$ with~$\beta(\omega)$.
The same argument applies at every point of~$\mathcal{A}$, and
the local functions agree on overlaps. This establishes the claimed
smooth root function throughout~$\mathcal{A}$, with smoothness at
$\eta_G=0$ understood through the local extension.

\emph{Derivation of the sensitivity formula.}
The differentiability just obtained allows us to differentiate the
root identity in any control component, giving
\[
0=\partial_{\omega_j}\bigl[\Phi(\beta(\omega);\omega)\bigr]
=\partial_\beta\Phi(\beta(\omega);\omega)\,
  \partial_{\omega_j}\beta(\omega)
 +\partial_{\omega_j}\Phi(\beta(\omega);\omega).
\]
The last partial derivative holds the root coordinate fixed; the
preceding term accounts for its motion with the controls.
Division by the strictly positive $\partial_\beta\Phi$ yields
Eq.~\eqref{eq:ift_sensitivity}. Direct differentiation of
Eq.~\eqref{eq:characteristic_equation} gives its denominator,
Eq.~\eqref{eq:dPhi_dbeta}.
\end{proof}

\subsection{Componentwise sensitivities}
\label{app:componentwise_sensitivities}

With the IFT formula~\eqref{eq:ift_sensitivity} established,
we now calculate its five numerators. Differentiation under
the integral is justified in
Appendix~\ref{app:proof_spectral_sensitivity}.

\paragraph{Drift and Gaussian diffusion.}
The drift and diffusion terms in
$\Phi(\beta;\omega)=\eta_G\beta^2+\Psi^*(\beta;\omega)-\kappa\beta$
give directly
\[
\partial_\kappa\Phi=-\beta,
\qquad
\partial_{\eta_G}\Phi=\beta^2.
\]
Division by the positive denominator yields
\eqref{eq:sensitivity_kappa} and~\eqref{eq:sensitivity_etaG}.

\paragraph{Jump intensity.}
The normalized measure and symbol do not depend on~$\eta_J$.
Hence the linear factorization
$\Psi^*=\eta_J\bar{\Psi}^*$ gives
\[
\partial_{\eta_J}\Phi
=
\partial_{\eta_J}\Psi^*
=
\bar{\Psi}^*(\beta)>0.
\]
Equation~\eqref{eq:sensitivity_etaJ} follows, and increasing jump
intensity lowers~$\beta$.

\paragraph{Jump tail index.}
For brevity write $\alpha=\alpha_{\mathrm{jump}}$. Differentiating the
normalized L\'evy density in~\eqref{eq:appendix_normalized_levy_measure}
gives
\begin{equation}
\label{eq:appendix_alpha_density_derivative}
\partial_\alpha\bar{\nu}_{\alpha,\lambda}(dy)
=
\left(
\partial_\alpha\log c_\alpha-\log|y|
\right)
\bar{\nu}_{\alpha,\lambda}(dy).
\end{equation}
Differentiation under the integral in
\eqref{eq:appendix_symmetric_jump_symbol} therefore yields
\begin{equation}
\label{eq:appendix_alpha_symbol_derivative}
\partial_\alpha\Psi^*(\beta)
=
\eta_J\!\int_{\mathbb{R}\setminus\{0\}}
\bigl(\cosh(\beta y)-1\bigr)
\left(
\partial_\alpha\log c_\alpha-\log|y|
\right)
\bar{\nu}_{\alpha,\lambda}(dy).
\end{equation}
The logarithmic factor reweights small and large jumps in opposite
directions, while $\partial_\alpha\log c_\alpha$ changes the overall
normalization. Their balance depends on $(\beta,\alpha,\lambda)$, so
the sign of~\eqref{eq:appendix_alpha_symbol_derivative}, and hence of
\eqref{eq:sensitivity_alpha}, cannot be fixed uniformly.

\paragraph{Tempering.}
Differentiating the normalized L\'evy density with respect to~$\lambda$
gives
\begin{equation}
\label{eq:appendix_lambda_density_derivative}
\partial_\lambda\bar{\nu}_{\alpha,\lambda}(dy)
=
-|y|\,\bar{\nu}_{\alpha,\lambda}(dy).
\end{equation}
Consequently,
\begin{equation}
\label{eq:appendix_lambda_symbol_derivative}
\partial_\lambda\Psi^*(\beta)
=
-\eta_J\!\int_{\mathbb{R}\setminus\{0\}}
\bigl(\cosh(\beta y)-1\bigr)|y|
\bar{\nu}_{\alpha,\lambda}(dy)
<0.
\end{equation}
This proves~\eqref{eq:sensitivity_lambda}: stronger tempering
suppresses large jumps and raises~$\beta$.

\subsection{Uniform jump-symbol expansions and broadening balance}
\label{app:jump_symbol_expansion}

The local smoothness established in Appendix~\ref{app:proof_spectral_sensitivity}
justifies differentiation at each interior point. The estimates
below additionally control the remainders uniformly as~$\beta$
approaches zero and the jump parameters vary on compact sets.

\subsubsection{Normalized jump variance}

Define the normalized jump second moment
\begin{equation}
\label{eq:appendix_normalized_jump_variance}
\bar{\sigma}^2(\alpha,\lambda)
=
\int_{\mathbb{R}\setminus\{0\}}y^2
\bar{\nu}_{\alpha,\lambda}(dy)<\infty.
\end{equation}
Finiteness is a consequence of the tempering: the untempered stable
measure ($\lambda=0$) carries no finite second moment, and
condition~(iii) of Definition~\ref{def:regular_broadening} keeps the
jump-law parameter pair away from that degenerate boundary.

\subsubsection{Uniform small-$\beta$ expansion}

We derive the expansion of the normalized jump symbol and then those
of its derivatives, all with uniform remainders on the same compact
parameter set. Here $\alpha=\alpha_{\mathrm{jump}}$, as in
Appendix~\ref{app:componentwise_sensitivities}.
To expand~\eqref{eq:appendix_symmetric_jump_symbol} at small~$\beta$,
write
\begin{equation}
\label{eq:appendix_cosh_remainder}
\cosh(\beta y)-1
=
\tfrac12\beta^2y^2+r(\beta y),
\qquad
r(u)=\sum_{k\ge2}\frac{u^{2k}}{(2k)!}\;\ge\;0 .
\end{equation}
Since $(2k)!\ge 24\,(2k-4)!$ for every $k\ge2$, the remainder obeys
the elementary bound $0\le r(u)\le\tfrac{1}{24}\,u^{4}\cosh u$.
Integrating against~$\bar\nu_{\alpha,\lambda}$ and using the moment
definition~\eqref{eq:appendix_normalized_jump_variance},
\[
0
\;\le\;
\bar{\Psi}^*(\beta;\alpha,\lambda)
-\tfrac12\bar\sigma^2(\alpha,\lambda)\beta^2
\;\le\;
\frac{\beta^4}{24}
\int_{\mathbb{R}\setminus\{0\}}
y^{4}\cosh(\beta y)\,
\bar\nu_{\alpha,\lambda}(dy).
\]
Now let $K$ be a compact subset of the admissible jump-law parameter
domain $(0,2)\times(0,\infty)$, so that $\lambda\ge\lambda_{\min}>0$ and
$\alpha\le\alpha_{\max}<2$ on~$K$, and restrict
to~$\beta\le\lambda_{\min}/2$. Then
$\cosh(\beta y)\le e^{\lambda_{\min}|y|/2}$, and the integrand is
dominated by
$c_\alpha\,y^{4}e^{-\lambda_{\min}|y|/2}|y|^{-1-\alpha}$, which is
integrable near the origin, where it is $O(|y|^{3-\alpha_{\max}})$,
decays exponentially in the tails, and carries a normalization
constant~$c_\alpha$ bounded on~$K$. The fourth-moment integral is
therefore bounded by a constant~$C_K$ uniformly over
$(\alpha,\lambda)\in K$ and $\beta\le\lambda_{\min}/2$, which proves
\begin{equation}
\label{eq:appendix_jump_symbol_small_beta}
\bar{\Psi}^*(\beta;\alpha,\lambda)
=
\frac12\bar{\sigma}^2(\alpha,\lambda)\beta^2
+O(\beta^4),
\qquad \beta\downarrow0,
\end{equation}
uniformly on~$K$, with the sharper two-sided reading that the
remainder is nonnegative and at most $(C_K/24)\beta^4$. On every such
compact set, $\bar\sigma^2$ is bounded above and away from zero, by
continuity of $(\alpha,\lambda)\mapsto\bar\sigma^2$ under the same
domination together with strict positivity of the integrand.

The same scheme controls the $\beta$-derivative. Differentiating the
symmetric representation termwise gives
$\partial_\beta[\cosh(\beta y)-1]=y\sinh(\beta y)
=\beta y^2+y\,r'(\beta y)$ with $r'(u)=\sinh u-u$, an odd function
satisfying $u\,r'(u)\ge0$; from
$(2k+1)!\ge6\,(2k-2)!$ for every $k\ge1$,
$|r'(u)|\le\tfrac16|u|^{3}\cosh u$. The remainder is therefore
dominated by
$|y\,r'(\beta y)|\le\tfrac16\beta^{3}y^{4}\cosh(\beta y)$, and under
the same exponential domination as above,
\begin{equation}
\label{eq:appendix_jump_symbol_beta_derivative}
\bar\Psi^{*\prime}(\beta;\alpha,\lambda)
=
\bar\sigma^2(\alpha,\lambda)\,\beta
+O(\beta^3),
\end{equation}
uniformly for $(\alpha,\lambda)\in K$ and $\beta\le\lambda_{\min}/2$.

For the jump-parameter derivatives, hold~$\beta$ fixed and let
$q\in\{\alpha,\lambda\}$. The density derivatives
\eqref{eq:appendix_alpha_density_derivative} and
\eqref{eq:appendix_lambda_density_derivative} allow us to differentiate
the moment~\eqref{eq:appendix_normalized_jump_variance} and the
Taylor decomposition~\eqref{eq:appendix_cosh_remainder} under the
integral. Since the remainder~$r(\beta y)$ does not depend on~$q$,
\[
\begin{aligned}
\partial_q\bar\sigma^2(\alpha,\lambda)
&=\int_{\mathbb R\setminus\{0\}}y^2\,
  \partial_q\bar\nu_{\alpha,\lambda}(dy),\\
\partial_q\bar\Psi^*(\beta;\alpha,\lambda)
-\tfrac12\beta^2\partial_q\bar\sigma^2(\alpha,\lambda)
&=\int_{\mathbb R\setminus\{0\}}r(\beta y)\,
  \partial_q\bar\nu_{\alpha,\lambda}(dy).
\end{aligned}
\]
To justify these operations uniformly, note that the density
derivatives introduce a factor~$|y|$ for tempering or a logarithmic
factor for the tail index; $\partial_\alpha\log c_\alpha$ is bounded
on~$K$. Near zero, the absolute integrand of the moment derivative is
bounded by a constant times
$|y|^{1-\alpha_{\max}}(1+|\log|y||)$, which is integrable because
$\alpha_{\max}<2$. Using the bound on~$r$, the absolute remainder
integrand divided by~$\beta^4$ is bounded near zero by a constant
times $|y|^{3-\alpha_{\max}}(1+|\log|y||)$, also integrable.
In the tails, the same gap $\lambda-\beta\ge\lambda_{\min}/2$
leaves exponential decay that dominates the additional polynomial
and logarithmic factors. These bounds are uniform on~$K$, so the
moment derivatives are bounded and the remainder integral is
$O(\beta^4)$. Thus
\begin{equation}
\label{eq:appendix_jump_symbol_shape_expansion}
\partial_q\bar\Psi^*(\beta;\alpha,\lambda)
=
\frac12\partial_q\bar\sigma^2(\alpha,\lambda)\beta^2
+O(\beta^4),
\qquad
q\in\{\alpha,\lambda\},
\end{equation}
with a uniform remainder on the same compact set.
Combined with the exact sensitivity numerators derived in
Appendix~\ref{app:componentwise_sensitivities},
Eq.~\eqref{eq:appendix_jump_symbol_small_beta} shows that the
Gaussian-diffusion and jump-intensity numerators both vanish
quadratically near the broadening edge. Their relative
magnitude is set by $\bar{\sigma}^2/2$ and by the units and norm used
for the control parameters; it is not meaningful to assign one
channel a universal efficiency advantage over the other.

\subsubsection{Drift--diffusion balance}
\label{app:drift_diffusion_balance}

Let $\{\omega_n\}\subset\mathcal{A}$ satisfy conditions (i) and (iii) of Definition~\ref{def:regular_broadening}; the drift floor~(ii) is not needed for this derivation, a fact used in the discussion of the weak-drift route.
The uniform expansion above yields, at the root,
\begin{equation}
\label{eq:drift_diffusion_balance}
\Phi(\beta_n;\omega_n)
=
-\kappa_n\beta_n+C_{2,n}\beta_n^2
+o\bigl(C_{2,n}\beta_n^2\bigr),
\end{equation}
with $C_{2,n}$ defined in Eq.~\eqref{eq:broadening_coeff}.
Indeed, using the factorization~\eqref{eq:normalized_jump_symbol} and
the expansion~\eqref{eq:appendix_jump_symbol_small_beta},
\[
\Phi(\beta_n;\omega_n)
=
\eta_{G,n}\beta_n^2
+\eta_{J,n}
\Bigl[\tfrac12\bar\sigma_n^2\beta_n^2+R_n\Bigr]
-\kappa_n\beta_n
=
-\kappa_n\beta_n
+C_{2,n}\beta_n^2
+\eta_{J,n}R_n,
\]
where $|R_n|\le C\beta_n^4$ with a constant~$C$ uniform over the
compact set of jump-law parameters in condition~(iii). Because
$\bar\sigma_n^2\ge\bar\sigma_{\min}^2>0$ on that set, one has
$\eta_{J,n}\le2C_{2,n}/\bar\sigma_{\min}^2$, hence
\[
\bigl|\eta_{J,n}R_n\bigr|
\le
\frac{2C}{\bar\sigma_{\min}^2}\,
C_{2,n}\beta_n^4
=
C_{2,n}\beta_n^2\cdot O(\beta_n^2)
=
o\bigl(C_{2,n}\beta_n^2\bigr),
\qquad \beta_n\to0 ,
\]
which proves~\eqref{eq:drift_diffusion_balance}.
Evaluating at the root, $\Phi(\beta_n;\omega_n)=0$, and dividing by~$\beta_n>0$ gives the balance~\eqref{eq:regular_broadening_balance}, which is part~(b) of Lemma~\ref{lem:regular_broadening_existence}.
The same steps applied to the derivative~\eqref{eq:dPhi_dbeta}, with the expansion~\eqref{eq:appendix_jump_symbol_beta_derivative}, give $\partial_\beta\Phi(\beta_n;\omega_n)=C_{2,n}\beta_n(1+o(1))$, and hence $\partial_\kappa\beta(\omega_n)=C_{2,n}^{-1}(1+o(1))$ by Eq.~\eqref{eq:sensitivity_kappa}; the drift floor is again not used.

\subsection{Proof of Lemma~\ref{lem:regular_broadening_existence}}
\label{app:proof_regular_broadening_existence}

\paragraph{(a) Upper bound.}
Let $\omega\in\Omega$, so that $C_2(\omega)>0$. The symmetric
representation~\eqref{eq:appendix_symmetric_jump_symbol} and
$\cosh u-1\ge u^2/2$ give
$\bar\Psi^*(\beta)\ge\tfrac12\bar\sigma^2\beta^2$ for
$0\le\beta\le\lambda$. By Eq.~\eqref{eq:broadening_coeff},
\[
\Phi(\beta;\omega)\ge C_2(\omega)\beta^2-\kappa\beta,
\qquad 0\le\beta\le\lambda.
\]
At $\beta=\lambda$ the right-hand side is
$\lambda\,(C_2(\omega)\lambda-\kappa)$, which is positive when
$C_2(\omega)>\kappa/\lambda$. Then $\Phi(\lambda;\omega)>0$, so
$\omega\in\mathcal{A}$ by Eq.~\eqref{eq:anticollapsed_domain}.
For $\omega\in\mathcal{A}$, the same bound at the positive
root~$\beta=\beta(\omega)$ reads
$0\ge C_2(\omega)\beta^2-\kappa\beta$, that is,
$\beta\le\kappa/C_2(\omega)$.

\paragraph{(b) Balance.}
This balance is derived in Appendix~\ref{app:drift_diffusion_balance}, using only conditions~(i) and~(iii) of Definition~\ref{def:regular_broadening}.

\paragraph{Equivalence and its consequences.}
Let $\{\omega_n\}\subset\mathcal{A}$ satisfy condition~(iii).
If $C_{2,n}/\kappa_n\to\infty$, part~(a) gives $\beta_n\le\kappa_n/C_{2,n}\to0$.
Conversely, if $\beta_n\to0$, part~(b) gives $C_{2,n}/\kappa_n=\beta_n^{-1}(1+o(1))\to\infty$.
When these equivalent properties hold together with condition~(ii), conditions (i)--(iii) are all met and $C_{2,n}\ge\kappa_0\,C_{2,n}/\kappa_n\to\infty$.
In particular, on a subset of~$\mathcal{A}$ where $\kappa\ge\kappa_0>0$, the jump-law parameters lie in a compact subset of $(0,2)\times(0,\infty)$, and $C_2\le\bar C<\infty$, the ratio $C_2/\kappa$ is at most $\bar C/\kappa_0$.
No sequence in such a subset can have $\beta_n\to0$, so $\beta$ is bounded away from zero on it. \qed

\subsection{Proof of Proposition~\ref{prop:vanishing_parametric_sensitivity}}
\label{app:proof_vanishing_parametric_sensitivity}

The proof uses the IFT ratio~\eqref{eq:ift_sensitivity}: the
drift--diffusion balance keeps its denominator away from zero, while
the control derivatives in its numerator become small relative to
that denominator. The estimates must remain uniform even when the
noise intensities grow along the sequence.

Let $\{\omega_n\}$ approach a regular broadening limit and write
$\beta_n=\beta(\omega_n)$.
Because the jump-law parameter pair remains in a
compact subset of its admissible domain, the normalized
second moment is uniformly bounded above and away from zero, and
its first parameter derivatives are bounded. The symbol expansion
\eqref{eq:appendix_jump_symbol_small_beta} and the parameter-derivative
expansion~\eqref{eq:appendix_jump_symbol_shape_expansion} apply at
$(\alpha_{\mathrm{jump},n},\lambda_n)$ with remainder constants
independent of~$n$. The parameter derivatives are taken before
evaluating at this pair. Thus the uniform estimates of
Appendix~\ref{app:jump_symbol_expansion} apply to every sufficiently
late point of the sequence.

With $C_{2,n}$ defined in Eq.~\eqref{eq:broadening_coeff}, the moment
lower bound gives $\eta_{J,n}=O(C_{2,n})$. Combining the
root balance~\eqref{eq:regular_broadening_balance} with the
$\beta$-derivative expansion~\eqref{eq:appendix_jump_symbol_beta_derivative}
in the denominator~\eqref{eq:dPhi_dbeta} yields
\[
D_n
=
\partial_\beta\Phi(\beta_n;\omega_n)
=
\kappa_n(1+o(1)).
\]
Because $\kappa_n\ge\kappa_0$, the IFT denominator is therefore
bounded below by a positive constant for all sufficiently large~$n$.

It remains to bound the five numerators. Uniformly over the sequence,
\begin{align*}
|\partial_\kappa\Phi|&=\beta_n,
&|\partial_{\eta_G}\Phi|&=\beta_n^2,
&|\partial_{\eta_J}\Phi|&=O(\beta_n^2),\\
|\partial_q\Phi|
&=\eta_{J,n}O(\beta_n^2)
\le O(C_{2,n}\beta_n^2)
=O(\kappa_n\beta_n),
&&q&\in\{\lambda,\alpha_{\mathrm{jump}}\}.
\end{align*}
Dividing by $D_n=\kappa_n(1+o(1))$ gives the rates in
Proposition~\ref{prop:vanishing_parametric_sensitivity}. The
suppression is relative to the denominator: the numerators for
$q\in\{\lambda,\alpha_{\mathrm{jump}}\}$ need not vanish in
absolute size when the intensities grow, but the root balance bounds
them by $O(\kappa_n\beta_n)$, so their IFT ratios are $O(\beta_n)$.

If~$\eta_{J,n}$ stays bounded, these two numerators are themselves
$O(\beta_n^2)$. Since $D_n\ge\kappa_0/2$ for all sufficiently
large~$n$, their rates sharpen to
\[
\partial_\lambda\beta(\omega_n)=O(\beta_n^2),
\qquad
\partial_{\alpha_{\mathrm{jump}}}\beta(\omega_n)=O(\beta_n^2).
\]
The componentwise estimates share the upper bound $O(\beta_n)$:
since $0<\beta_n\le1$ eventually, $\beta_n^2\le\beta_n$, so a
quadratically vanishing component also satisfies this bound.
This common bound does not replace the sharper quadratic rates.
Because the gradient has five components, its Euclidean norm is
also $O(\beta_n)$; Definition~\ref{def:steerability} therefore gives
$\mathcal{G}(\omega_n)=O(\beta_n)\to0$.

For a unit control direction~$u_n$, with $\|u_n\|_2=1$, the
directional derivative $u_n^\top\nabla_\omega\beta(\omega_n)$ is
the first-order change in~$\beta$ per unit displacement along that
direction in the chosen control coordinates. Cauchy--Schwarz gives
\[
\bigl|u_n^\top\nabla_\omega\beta(\omega_n)\bigr|
\le\|u_n\|_2\,\|\nabla_\omega\beta(\omega_n)\|_2
=\mathcal{G}(\omega_n)=O(\beta_n)\longrightarrow0.
\]
Consequently, the first-order response of~$\beta$ vanishes regardless
of the chosen unit control direction. The bound is independent of
that choice, so changing direction along the sequence cannot prevent
this loss of sensitivity.
\qed

\subsection{Proof of Proposition~\ref{prop:uniform_vanishing}}
\label{app:proof_uniform_vanishing}

Fix $\omega\in S(\bar\beta)$ and write $\beta=\beta(\omega)$ and $D=\partial_\beta\Phi(\beta;\omega)$.
Let $\lambda_{\min}>0$ be the minimum of~$\lambda$ on~$K$ and initially restrict $\bar\beta\le\min\{1,\lambda_{\min}/2\}$, so that the uniform expansions apply.
The constants in $O_K(\cdot)$ depend only on the compact set~$K$ of jump-law parameters.
Lemma~\ref{lem:regular_broadening_existence}(a) gives $C_2\beta\le\kappa$.
Since the normalized jump variance is bounded away from zero on~$K$, Eq.~\eqref{eq:broadening_coeff} gives $\eta_J=O_K(C_2)$ and hence $\eta_J\beta=O_K(\kappa)$.
This controls the jump contribution even when the intensity grows.

We first bound the common denominator~$D$. At the root, the uniform expansions~\eqref{eq:appendix_jump_symbol_small_beta} and~\eqref{eq:appendix_jump_symbol_beta_derivative} give
\begin{equation}
\begin{aligned}
\kappa &= C_2\beta+O_K(\eta_J\beta^3),\\
D &= 2C_2\beta-\kappa+O_K(\eta_J\beta^3)
   = \kappa+O_K(\kappa\beta^2).
\end{aligned}
\end{equation}
The last equality uses the first line and $\eta_J\beta=O_K(\kappa)$.
We can therefore choose $\bar\beta_0\le\min\{1,\lambda_{\min}/2\}$, depending only on~$K$, so that $\kappa/2\le D\le2\kappa$ throughout $S(\bar\beta)$ whenever $\bar\beta\le\bar\beta_0$.

The component formulas~\eqref{eq:sensitivity_kappa}--\eqref{eq:sensitivity_lambda} now give $\partial_\kappa\beta=\beta/D$ and bound both intensity derivatives by $O_K(\beta^2/\kappa)$.
For either jump-law parameter $q\in\{\alpha_{\mathrm{jump}},\lambda\}$, the expansion \eqref{eq:appendix_jump_symbol_shape_expansion} gives $|\partial_q\beta|=O_K(\eta_J\beta^2/\kappa)=O_K(\beta)$.
Since $\kappa\ge\kappa_0$, the five components together give $\mathcal G(\omega)\le C(\kappa_0,K)\beta(\omega)$.
On $S(\bar\beta)$ we have $\beta(\omega)\le\bar\beta$, so taking the supremum gives Eq.~\eqref{eq:uniform_steerability_upper}.
If also $\kappa\le\kappa_{\max}$, the drift response $\partial_\kappa\beta=\beta/D$ from Eq.~\eqref{eq:sensitivity_kappa} gives $\mathcal G(\omega)\ge\beta/(2\kappa_{\max})$.
\qed

\subsection{Canonical Fisher scaling and the generalized scaling model}
\label{app:proof_fisher_scaling}

We first prove the canonical Fisher scaling~\eqref{eq:canonical_fisher_scaling}.
We then explain the rationale for the generalized scaling model~\eqref{eq:fisher_model_exponent}, which extends this benchmark to stronger distributional sensitivity, and clarify the role of the auxiliary tail calculation in motivating the range considered.

\paragraph{Fisher information of the canonical family.}
For the canonical density~\eqref{eq:canonical_tail_density}, differentiating the log density with respect to~$\beta$ at fixed~$\zeta$ gives
\[
\partial_\beta\log\rho_\beta^{\mathrm{can}}(\zeta)
=\frac{1}{\beta}+\zeta.
\]
Moreover, $\mathbb{E}_{\rho_\beta^{\mathrm{can}}}[\zeta]=-1/\beta$ and $\mathbb{E}_{\rho_\beta^{\mathrm{can}}}[\zeta^2]=2/\beta^2$.
The score is therefore the centered log-effective learning rate, $\zeta-\mathbb{E}_{\rho_\beta^{\mathrm{can}}}[\zeta]$.
Substituting into Eq.~\eqref{eq:distributional_sensitivity} identifies the Fisher information with its variance and the response of its mean:
\[
\begin{aligned}
\mathcal{I}_{\mathrm{can}}(\beta)
&=\mathbb{E}_{\rho_\beta^{\mathrm{can}}}
  \left[\left(\zeta-\mathbb{E}_{\rho_\beta^{\mathrm{can}}}[\zeta]\right)^2\right]
 =\operatorname{Var}_{\rho_\beta^{\mathrm{can}}}(\zeta)\\
&=\mathbb{E}_{\rho_\beta^{\mathrm{can}}}[\zeta^2]
  -\left(\mathbb{E}_{\rho_\beta^{\mathrm{can}}}[\zeta]\right)^2
 =\frac{2}{\beta^2}-\frac{1}{\beta^2}
 =\frac{1}{\beta^2}\\
&=\frac{\mathrm{d}}{\mathrm{d}\beta}
  \mathbb{E}_{\rho_\beta^{\mathrm{can}}}[\zeta].
\end{aligned}
\]
Together with Definition~\ref{def:fisher_stability}, this proves Eq.~\eqref{eq:canonical_fisher_scaling} and Proposition~\ref{prop:fisher_scaling}.
The canonical family therefore realizes~$\gamma=2$ exactly in Eq.~\eqref{eq:fisher_model_exponent}.

\paragraph{Rationale for the generalized scaling model.}
The canonical result isolates sensitivity due to changes in the normalized tail shape.
Along a section of control-parameter space, however, the tail mass and the rest of the stationary distribution may also change with~$\beta$.
The Fisher-information decomposition in Proposition~\ref{prop:fisher_factorization} identifies separate nonnegative contributions from these changes, providing a reason to consider sensitivity stronger than the canonical scaling.

The generalized scaling model~\eqref{eq:fisher_model_exponent} allows us to examine the consequences of such additional sensitivity.
Its canonical endpoint is~$\gamma=2$; the extension~$\gamma\in(2,3]$ explores divergence up to one additional inverse power of~$\beta$.
This range defines a controlled comparison of sensitivity scenarios.
The auxiliary calculation below illustrates how these powers arise in a tail integral and why normalization matters for their interpretation.

To examine how the tail amplitude affects the scaling, fix $M\geq0$ and consider the unnormalized tail profile
\[
\rho_{a,\beta}^{\mathrm{tail}}(\zeta)
=C_0\beta^a e^{\beta\zeta},
\qquad \zeta\leq-M,
\]
where $C_0>0$ and $a\in[0,1]$ are fixed. The choice~$a=1$ has the same $\beta$-dependence as the canonical amplitude, whereas~$a=0$ keeps the amplitude constant.
The exact canonical density is recovered for~$C_0=1$, $M=0$, and~$a=1$.
The logarithmic derivative with respect to~$\beta$ is
\[
\partial_\beta\log\rho_{a,\beta}^{\mathrm{tail}}(\zeta)
=\frac{a}{\beta}+\zeta.
\]
Using this profile in the integral of Eq.~\eqref{eq:distributional_sensitivity} defines the auxiliary tail integral~$J_a(\beta)$.
It has the same algebraic form as Fisher information, but it is not generally Fisher information because the profile is not normalized:
\begin{align}
J_a(\beta)
&=
\int_{-\infty}^{-M}
\left(\frac{a}{\beta}+\zeta\right)^2
C_0\beta^a e^{\beta\zeta}\,d\zeta \nonumber\\
\label{eq:tail_scaling_integral}
&=
C_0\beta^{a-3}
\int_{\beta M}^{\infty}(u-a)^2e^{-u}\,du,
\qquad u=-\beta\zeta.
\end{align}
Integrating by parts twice gives the closed form
\begin{equation}
\label{eq:tail_scaling_closed_form}
J_a(\beta)
=
C_0\beta^{a-3}e^{-\beta M}
\bigl[(\beta M-a)^2+2(\beta M-a)+2\bigr],
\end{equation}
whose bracket tends to $1+(1-a)^2$ as $\beta\downarrow0$. Hence
\begin{equation}
\label{eq:tail_envelope_score_variance}
J_a(\beta)
\sim
C_0\bigl[1+(1-a)^2\bigr]\,
\beta^{-(3-a)}
\qquad(\beta\downarrow0),
\end{equation}
an exact power law for $M=0$ and the asymptotic exponent otherwise, since for $M>0$ the remaining factor in Eq.~\eqref{eq:tail_scaling_closed_form} varies slowly with~$\beta$.

Setting~$\gamma=3-a$ in Eq.~\eqref{eq:tail_envelope_score_variance} spans the range~$[2,3]$: the canonical amplitude scaling gives~$\gamma=2$, while a constant amplitude gives~$\gamma=3$.
This provides an algebraic illustration of the powers considered in the generalized scaling model.

The calculation also specifies its own limitation.
For~$a<1$, the profile's total mass is
\[
\int_{-\infty}^{-M}
\rho_{a,\beta}^{\mathrm{tail}}(\zeta)\,d\zeta
=C_0\beta^{a-1}e^{-\beta M},
\]
which diverges as~$\beta\downarrow0$.
Normalizing this profile recovers the canonical scaling, so a stronger divergence in a normalized family must involve additional changes beyond this tail shape.
Accordingly, Eq.~\eqref{eq:tail_envelope_score_variance} illustrates the chosen powers but does not derive the generalized scaling model for the stationary law.

The role of Eq.~\eqref{eq:fisher_model_exponent} is to assess how stronger sensitivity would affect regime selection.
Through Eq.~\eqref{eq:fisher_model_stability}, larger~$\gamma$ gives a faster loss of Fisher stability as the spectrum broadens.
For the power-law representative~\eqref{eq:fisher_information_power_model}, increasing~$\gamma$ also raises the distributional floor~\eqref{eq:distributional_bound} at fixed prefactor~$C_I$ and information cap~$\mathcal I_{\max}>C_I$.
The range therefore quantifies how additional sensitivity can strengthen the cost of temporal reach.
Its upper endpoint is a modeling choice, not a universal bound; identifying the scaling of a particular stationary family requires further analysis of that family's normalized density.

\section{Band construction and Pareto selection}
\label{app:band_scope}
This appendix supports Section~\ref{sec:tradeoff}, from the feasible regimes to the selected control configuration.
Appendix~\ref{app:band_pointwise} establishes which exponents have sufficiently steerable dynamical regimes and how that conclusion depends on the available controls and their coordinates.
Appendix~\ref{app:band_one_sided} explains the choice of the upper boundary at~$\beta=1$ and the extension beyond it.

The remaining subsections follow the selection problem in order.
Appendix~\ref{app:pareto_linear_scalarization} explains why positive weighted sums of the declared objectives miss interior compromises and motivates selection through requirements.
Appendix~\ref{app:proof_pareto_requirement_selection} then proves joint requirement feasibility and complete front selection.
Appendix~\ref{app:pareto_requirement_attainment} distinguishes these results from attainment of an optimum for arbitrary requirements.
Finally, Appendix~\ref{app:pareto_control_realization} proves attainment of the second-stage search over controls realizing the selected regime.
The closing Remark~\ref{rem:tube} explains what selection by reach and stability adds to the geometric requirement that controls lie near a critical manifold.

\subsection{Regime realizability and steerability}
\label{app:band_pointwise}
This subsection justifies why the steerability constraint in Eq.~\eqref{eq:steerability_constraint} must be checked at the operating point, rather than inferred from the order parameter~$\beta$ alone.
The first argument constructs, for each $\beta\in(0,1)$, controls meeting any finite steerability tolerance on the unrestricted domain.
The second constructs controls with the same~$\beta$ whose steerability falls below that tolerance.
Together, they distinguish finding a suitable realization from assuming that every realization is suitable.
The third gives and proves the quantitative tolerance tests under bounded drift, linking them to the distributional floor.
The last explains why the response depends on how control displacements are measured.
We use the Euclidean steerability of Definition~\ref{def:steerability} in the coordinates~$\omega$, except in the final comparison with a log chart.

\paragraph{Constructing a steerable realization.}
There are two steps: realize a chosen value of the order parameter by admissible controls, then adjust those controls to meet the steerability tolerance without changing~$\beta$.
For the first step, choose a target~$\beta_0\in(0,1)$ and fix $\lambda>1$, $\alpha_{\mathrm{jump}}\in(0,2)$, $\eta_J>0$, and $\eta_G\ge0$.
Since the drift is still free, solve Eq.~\eqref{eq:characteristic_equation} for~$\kappa$ at that target, rather than solving for~$\beta$:
\begin{equation}
\label{eq:target_exponent_drift}
\kappa=\eta_G\beta_0+
\eta_J\frac{\bar\Psi^*(\beta_0)}{\beta_0}>0
\end{equation}
because $\eta_J>0$ and $\bar\Psi^*(\beta_0)>0$.
Substitution gives $\Phi(\beta_0;\omega)=0$.
To verify membership in~$\mathcal{A}$, note that $0<\beta_0<1<\lambda$ and use strict convexity between the endpoints~$0$ and~$\lambda$:
\[
\begin{aligned}
0=\Phi(\beta_0;\omega)
&<\left(1-\frac{\beta_0}{\lambda}\right)\Phi(0;\omega)
 +\frac{\beta_0}{\lambda}\Phi(\lambda;\omega)
\\
&=\frac{\beta_0}{\lambda}\Phi(\lambda;\omega).
\end{aligned}
\]
Thus $\Phi(\lambda;\omega)>0$, so $\omega\in\mathcal{A}$ by Eq.~\eqref{eq:anticollapsed_domain}.
Uniqueness of the positive root (Proposition~\ref{prop:spectral_sensitivity}) therefore identifies $\beta(\omega)=\beta_0$; its steerability has not yet been specified.
This establishes that the target exponent is realizable, but does not yet ensure the response required by Eq.~\eqref{eq:steerability_constraint}.

For the second step, exploit the homogeneity of the characteristic equation in the three rates.
Multiplying all three by the same positive factor is a \emph{common-rate rescaling}. For $s>0$, define
\begin{equation}
\label{eq:common_rate_rescaling}
\begin{aligned}
\omega_s&=(s\kappa,s\eta_G,s\eta_J,
\alpha_{\mathrm{jump}},\lambda),
\\
\Phi(\beta;\omega_s)&=s\Phi(\beta;\omega).
\end{aligned}
\end{equation}
The rescaled control stays in~$\mathcal{A}$, with the same root, and the denominator in Eq.~\eqref{eq:sensitivity_denominator} satisfies $D(\omega_s)=sD(\omega)$.
The drift-direction response in Eq.~\eqref{eq:sensitivity_kappa} alone then gives the lower bound
\[
\mathcal{G}(\omega_s)
\ge\partial_\kappa\beta(\omega_s)
=\frac{\beta_0}{sD(\omega)}\longrightarrow\infty
\qquad(s\downarrow0).
\]
For every $\beta_0$ strictly between the distributional floor
and~$1$, a sufficiently small~$s$ therefore meets any finite
tolerance~$\varepsilon$. This proves the full-domain equality in
Eq.~\eqref{eq:feasible_exponent_set} and shows that steerability
has no maximum on any nonempty unrestricted feasible fiber.
This is why the second-stage selection in
Eq.~\eqref{eq:pareto_fiber_selection} specifies a restricted
searched control set.
Nonemptiness is equivalent to $\beta_{\mathrm{floor}}<1$, hence to
$\mathcal{I}_{\max}>C_I$ by Eq.~\eqref{eq:distributional_bound}.
Relative openness of the band is understood within~$\Omega$,
including its allowed face~$\eta_G=0$.
The rescaling sends $\kappa$ to zero, so it does not preserve a
common drift floor and does not contradict regular broadening.
The conclusion is constructive feasibility on the full domain:
each allowed order-parameter value has a steerable realization.
For prescribed control ranges, the feasible targets are instead
the values realized by configurations in those ranges that pass
both margins.

\paragraph{Why the order parameter alone is insufficient.}
The existence of a steerable realization does not mean that every
control producing the same exponent meets the tolerance. To show
this, keep~$\beta_0$, $\eta_J$ and the jump-law parameters fixed,
let~$\eta_G=t\to\infty$, and choose~$\kappa_t$ by
Eq.~\eqref{eq:target_exponent_drift}. The same construction gives
$\omega_t\in\mathcal{A}$ and $\beta(\omega_t)=\beta_0$ for every~$t$.
Substituting the chosen drift into
Eq.~\eqref{eq:sensitivity_denominator} gives
\[
D(\omega_t)
=t\beta_0+\eta_J\left[
  \bar\Psi^{*\prime}(\beta_0)-\frac{\bar\Psi^*(\beta_0)}{\beta_0}
\right]
=t\beta_0+O(1).
\]
The five sensitivity numerators in
Eqs.~\eqref{eq:sensitivity_kappa}--\eqref{eq:sensitivity_lambda}
remain bounded because the exponent, jump intensity and jump-law
parameters are fixed.
Consequently, $\mathcal{G}(\omega_t)=O(t^{-1})\to0$ along a fixed
$\beta$-level: for any fixed $\varepsilon>0$, these controls
eventually fail Eq.~\eqref{eq:steerability_constraint} without
changing the order parameter. This construction uses unbounded drift
$\kappa_t\to\infty$. Together with the first construction, it proves
that the same order parameter can be realized by controls that meet
the tolerance and controls that fail it. This is why a scalar floor
cannot replace the pointwise steerability constraint on the full
domain.

\paragraph{Quantitative tests under bounded drift.}
The preceding counterexample allows the drift to grow without bound.
When it is bounded above and away from zero, the uniform estimates
of Proposition~\ref{prop:uniform_vanishing} turn~$\beta$ into a
quantitative test of the remaining control response. The following
remark states the tests used to interpret the constraint in
Eq.~\eqref{eq:steerability_constraint}.

\begin{remark}[Bounds for checking the steerability tolerance]
\label{rem:bounded_floor}
Consider controls with $0<\kappa_0\le\kappa\le\kappa_{\max}$ and
jump-law parameters in a fixed compact set~$K$, as in
Proposition~\ref{prop:uniform_vanishing}. For a sufficiently small
cutoff~$\bar\beta_0$ from that proposition, every such control with
$\beta(\omega)\le\bar\beta_0$ satisfies
\[
\begin{aligned}
\beta(\omega)\le\frac{\varepsilon}{C(\kappa_0,K)}
&\ \Longrightarrow\ \mathcal{G}(\omega)\le\varepsilon,
\\
\beta(\omega)>2\kappa_{\max}\varepsilon
&\ \Longrightarrow\ \mathcal{G}(\omega)>\varepsilon.
\end{aligned}
\]
Thus $\beta>\varepsilon/C(\kappa_0,K)$ is necessary for the
steerability constraint, while $\beta>2\kappa_{\max}\varepsilon$
is sufficient within this small-$\beta$ regime.
\end{remark}

\begin{proof}
The control~$\omega$ belongs to the region $S(\beta(\omega))$ of Eq.~\eqref{eq:broadening_region}.
Applying the uniform upper bound of Proposition~\ref{prop:uniform_vanishing} with $\bar\beta=\beta(\omega)$ gives $\mathcal{G}(\omega)\le C(\kappa_0,K)\beta(\omega)$.
Consequently, under the first threshold condition,
\[
\mathcal{G}(\omega)
\le C(\kappa_0,K)\beta(\omega)
\le\varepsilon.
\]
Its contrapositive is the necessary condition in the remark.
For the second test, the additional bound $\kappa\le\kappa_{\max}$ gives, by the same proposition,
\[
\mathcal{G}(\omega)
\ge\frac{\beta(\omega)}{2\kappa_{\max}}
>\varepsilon
\qquad\text{when }\beta(\omega)>2\kappa_{\max}\varepsilon.
\]
This proves the sufficient condition.
Both estimates use the same small-$\beta$ cutoff, decreased if necessary so that both apply.
\end{proof}

These tests prove that a fixed positive tolerance excludes a neighborhood of~$\beta=0$ under the stated control restrictions.
Between the exclusion and acceptance thresholds, the explicit gradient determines membership; the gap reflects the bounds, not an ambiguity in the constraint.
The distributional floor in Eq.~\eqref{eq:distributional_bound} is imposed independently and is exact for its chosen information model. The steerability requirement can further restrict the regimes above that floor.
Neither these bounds nor a restriction of the available controls guarantees that the resulting feasible exponent set is an interval.

Thus the front is always formed from the order-parameter values that actually satisfy both margins, not from either threshold alone.

\paragraph{Why the control coordinates matter.}
These conclusions concern response per unit displacement in~$\omega$, not a coordinate-independent magnitude.
To make this dependence explicit, consider measuring changes in the three positive rates relatively, using the Euclidean norm in the chart
$(\log\kappa,\log\eta_G,\log\eta_J,\alpha_{\mathrm{jump}},\lambda)$.
The chain rule replaces the first three gradient components by
$\kappa\partial_\kappa\beta$,
$\eta_G\partial_{\eta_G}\beta$, and
$\eta_J\partial_{\eta_J}\beta$.
Under Eq.~\eqref{eq:common_rate_rescaling}, these products and the two remaining derivatives are invariant.
Thus, common rate rescaling leaves the response unchanged when rate perturbations are measured relatively.
Along the fixed-$\beta_0$ route~$\omega_t$ above, instead,
\[
\kappa_t\partial_\kappa\beta(\omega_t)\to\beta_0,
\qquad
t\partial_{\eta_G}\beta(\omega_t)\to-\beta_0,
\]
while the other three log-chart components vanish.
Its Euclidean norm therefore tends to $\sqrt{2}\,\beta_0$, not zero.
This proves that the full-domain image and unbounded-fiber arguments, as well as the fixed-exponent collapse, use the original definition of~$\mathcal{G}$ and cannot simply be transferred to a log-chart constraint.
The practical consequence is to fix the coordinates and norm before specifying the steerability tolerance.
Changing that convention can change the admissible configurations and hence the feasible portion of the front, while leaving the objective laws as functions of~$\beta$ unchanged.

\subsection{The upper boundary and the concentrated side}
\label{app:band_one_sided}
The band stops at~$\beta=1$ by choice, not by necessity: $\beta=1$ is not a singularity of the theory but a moment transition.
The characteristic equation is smooth across it (Proposition~\ref{prop:spectral_sensitivity}) and the envelope stays power-law, $f(\ell)\asymp\ell^{-\beta}$, on both sides; what changes is that the mean time scale passes from infinite ($\beta<1$) to finite ($\beta>1$).
The two sides are not symmetric, as the next proposition records.

\begin{proposition}[Concentrated-side behaviour, $\beta>1$]
\label{prop:concentrated_side}
Let $K_c\subset\mathcal{A}$ be a compact control set on which $1<\beta(\omega)<\lambda$ at every point, and let $\beta$ increase along it.
Then the three reach--sensitivity quantities behave qualitatively differently from the broadening edge:
\begin{enumerate}[label=(\roman*),leftmargin=2.2em]
\item \emph{Fisher stability keeps improving} (under the canonical
      law~\eqref{eq:canonical_fisher_scaling}; the exponent $\gamma=2$ is exact for the
      canonical family at every $\beta>0$, while $\gamma\in(2,3]$ is
      used only as a monotone extrapolation of the broadening-edge
      model~\eqref{eq:fisher_model_stability}): the
      stability $\mathcal{S}_{\mathrm{F}}(\beta)=\beta^{\gamma}$ is
      strictly increasing, with $\mathcal{S}_{\mathrm{F}}(\beta)>1$ for
      $\beta>1$.
\item \emph{Reach declines but stays power-law:}
      $\widetilde{\mathcal H}_N(\beta)$ is strictly decreasing in
      $\beta$, yet remains polynomial in~$N$ with strictly positive
      exponent $1/(\kappa_\alpha\beta)$.
\item \emph{No forced steerability collapse:}
      on~$K_c$ the steerability~$\mathcal{G}(\omega)$ is bounded above
      and below by
      positive constants. In particular it neither vanishes---as it
      does at the broadening edge $\beta\downarrow0$
      (Proposition~\ref{prop:vanishing_parametric_sensitivity})---nor
      improves without bound.
\end{enumerate}
\end{proposition}

\begin{proof}
Claim~(i) follows exactly from
$\mathcal{S}_{\mathrm{F}}^{\mathrm{can}}(\beta)=\beta^2$
(Proposition~\ref{prop:fisher_scaling}). The same monotonic conclusion
holds for the power-law stability representative in
Eq.~\eqref{eq:fisher_stability_power_model}, with $C_{\mathrm{F}}=1$ and
every~$\gamma\in[2,3]$. For~(ii), the exponent $1/(\kappa_\alpha\beta)$ is strictly
positive and strictly decreasing in~$\beta$, so
$\widetilde{\mathcal H}_N$ is a positive power of~$N$ and strictly
decreasing in~$\beta$ for $N>1$. For~(iii), by
Proposition~\ref{prop:spectral_sensitivity} the denominator
$\partial_\beta\Phi>0$ is continuous and the numerators
$\partial_{\omega_j}\Phi$ are continuous on~$\mathcal{A}$; on the
compact control set~$K_c$ the denominator is bounded above and below
by positive constants, while the $\kappa$-component alone gives
$|\partial_\kappa\beta|=\beta/\partial_\beta\Phi>0$, so $\mathcal{G}$ is
bounded below, and continuity bounds it above. Unlike the broadening
edge, $\beta$ is bounded away from zero on~$K_c$, so the
$\beta$-factors in the numerators are bounded below and
$\mathcal{G}$ does not tend to zero on~$K_c$.
\end{proof}

Compactness of the control set in claim~(iii) is essential.
Level sets of~$\beta$ are unbounded in control-parameter space, and along them the steerability can collapse at fixed $\beta>1$ as well: letting $\eta_G\to\infty$ with $\kappa$ adjusted to hold~$\beta$ fixed drives $\partial_\beta\Phi\to\infty$ while every numerator stays bounded, so $\mathcal{G}\to0$.
The concentrated-side contrast with the broadening edge is therefore a statement about bounded control families.
What is specific to the broadening edge is that the collapse there is unavoidable: it occurs along every regular broadening route (Proposition~\ref{prop:vanishing_parametric_sensitivity}) and uniformly on broadening regions (Proposition~\ref{prop:uniform_vanishing}), whereas on the concentrated side it requires leaving every compact interior control family, through unbounded controls or approach to the boundary of the admissible domain.

\begin{figure}[tp!]
\centering
\includegraphics[width=0.86\linewidth]{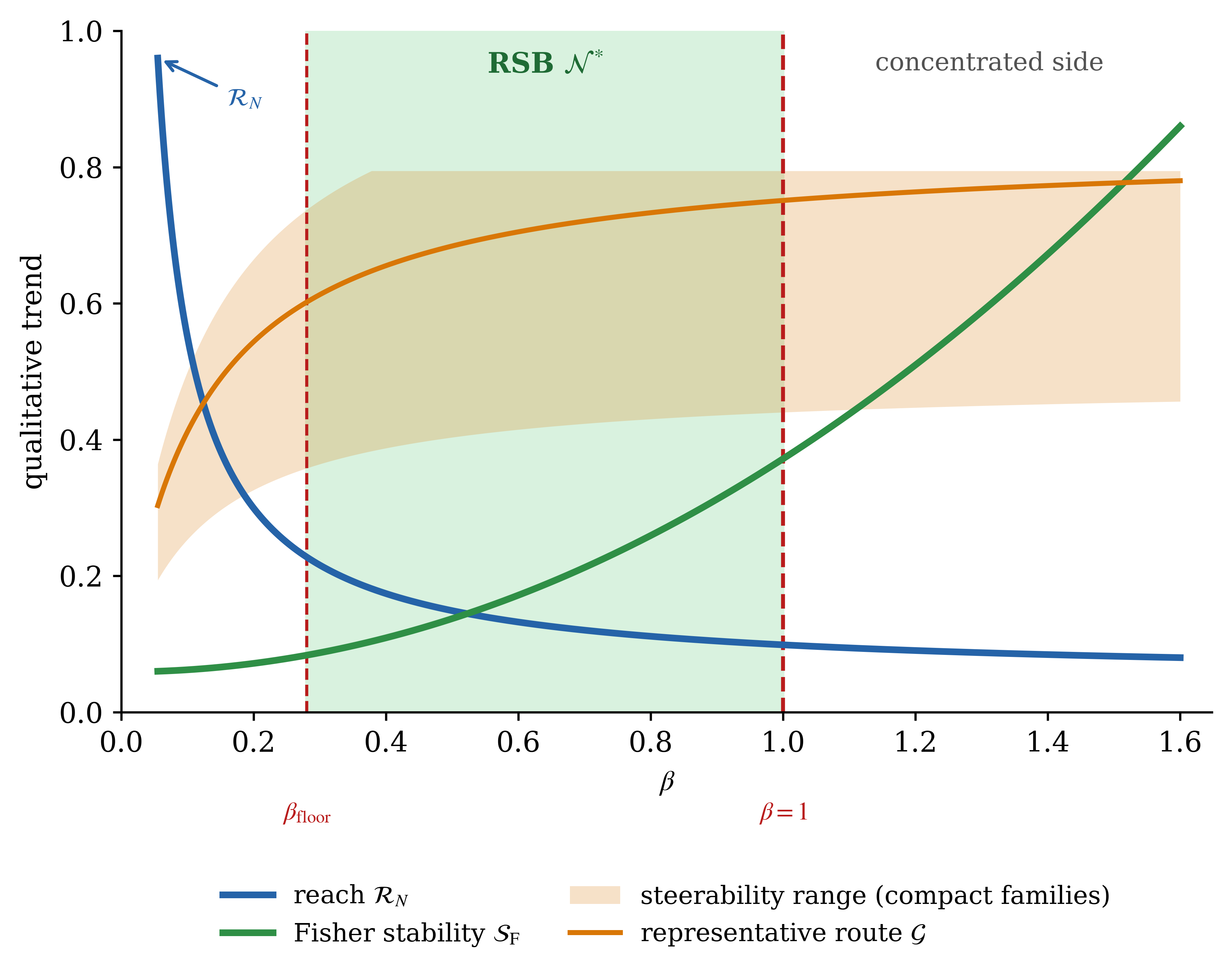}
\caption{Reach--sensitivity quantities across the moment transition at $\beta=1$.
Extending Figure~\ref{fig:tradeoff_curves_band} past the upper boundary $\beta=1$ exposes the asymmetry of the trade-off.
Temporal reach $\mathcal{R}_N\propto1/\beta$ decreases smoothly and monotonically across the whole range---it diverges as $\beta\downarrow0$ and keeps declining for $\beta>1$, with no feature at $\beta=1$ other than the change in meaning ($\mathbb{E}[\tau]$ passes from infinite to finite).
Fisher stability $\mathcal{S}_{\mathrm{F}}(\beta)\asymp\beta^{\gamma}$ increases monotonically: it collapses at the broadening edge but keeps improving on the concentrated side.
The orange shading illustrates how steerability can vary among control configurations with the same~$\beta$.
Along regular broadening sequences, steerability vanishes as~$\beta\downarrow0$; on any compact control family in the interior of~$\mathcal A$ with~$\beta>1$, it remains bounded above and away from zero.
The lower edge $\beta\downarrow0$ is therefore a genuine singular wall, where reach diverges while the other quantities collapse together; the upper region $\beta>1$ exhibits no such collapse, so $\beta=1$ acts as a utility boundary.
The curves are schematic and illustrative rather than fitted; $\beta_{\max}$ is arbitrary and the domain edge $\beta\to\lambda$ lies further right.}
\label{fig:tradeoff_curves_extended}
\end{figure}

The three trends are qualitatively unlike the broadening edge, where steerability and Fisher stability vanish together: on the concentrated side only temporal reach degrades, and only gently, remaining power-law throughout (Figure~\ref{fig:tradeoff_curves_extended}).
This is the formal content of the one-sidedness of~$\mathcal{N}^{*}$; $\beta=1$ is a utility boundary, not a point of fragility or lost regularity.

Nothing therefore prevents extending the band across~$\beta=1$.
Doing so would admit dynamical regimes with concentrated spectra, trading temporal reach for the improved Fisher stability and retained steerability margins quantified in Proposition~\ref{prop:concentrated_side}; a genuine trade-off, simply resolved in favour of stability rather than reach.
We adopt the one-sided convention $\beta<1$ because the present framework targets long-range temporal reach.

\begin{remark}[Cost of a two-sided band]
\label{rem:two_sided}
The one-sided convention is also the parsimonious one. The upper boundary $\beta=1$ is parameter-free: it is fixed by the moment transition and requires no tolerance to be chosen.
A two-sided band would instead replace it with a reach floor (i.e. a minimum acceptable logarithmic reach $\mathcal{R}_{\min}$ and its preimage $\beta_{\mathrm{reach}}(\mathcal{R}_{\min})$, the largest $\beta$ with $\mathcal{R}_N(\beta)\ge \mathcal{R}_{\min}$) mirroring, on the concentrated side, the feasibility conditions that already determine the lower edge.
This is a modeling choice rather than a limitation: the two-sided construction is available at the cost of one additional threshold, and buys in return a wider range of realizable dynamics, namely the more Fisher-stable, shorter-reach dynamical regimes with $\beta>1$.
We retain the one-sided band here and leave the reach-floor extension as a natural direction for future modeling.
\end{remark}

\subsection{Linear scalarization and requirement-based selection}
\label{app:pareto_linear_scalarization}
Section~\ref{sec:pareto_navigation} selects a dynamical regime through requirements: one objective is maximized while the other must meet a required level.
A standard alternative for singling out a point of a Pareto front is linear scalarization, which optimizes a weighted sum of the objectives~\citep{emmerich2018tutorial}.
This subsection explains why the selection rule is not built on weighted sums.
The two methods are compared on two properties: whether every point of the front can be selected, and whether the selection is unchanged when an objective is replaced by a strictly increasing function of itself.
We use logarithmic reach~\eqref{eq:log_reach_objective} and the power-law stability model~\eqref{eq:fisher_stability_power_model}, with $A_N>0$, $C_{\mathrm{F}}>0$, and $\gamma>0$ fixed.

If two feasible configurations have different exponents, the one with smaller~$\beta$ has greater reach but smaller Fisher stability.
If their exponents agree, both objective values agree, so neither strictly improves a component.
Thus, neither configuration dominates the other. Every feasible configuration is Pareto efficient, and the band's objective image is exactly the front in Eq.~\eqref{eq:reach_fisher_projection}.
This argument is unchanged by restricting the control family. Efficiency alone therefore does not select a compromise.

A linear scalarization would select a regime by maximizing $w_R\mathcal{R}_N+w_S\mathcal{S}_{\mathrm{F}}$, with $w_R,w_S>0$.
Along the graph~\eqref{eq:reach_fisher_front},
\[
\frac{\mathrm{d}^2}{\mathrm{d}\mathcal{S}_{\mathrm{F}}^2}
\bigl(w_R\mathcal{R}_N+w_S\mathcal{S}_{\mathrm{F}}\bigr)
=w_R A_NC_{\mathrm{F}}^{1/\gamma}
\frac{1}{\gamma}\left(1+\frac{1}{\gamma}\right)
\mathcal{S}_{\mathrm{F}}^{-1/\gamma-2}>0.
\]
The weighted sum is strictly convex on every arc of the front, that is, on the part traced by a nondegenerate interval of feasible exponents.
Since both objectives are maximized, no interior point of such an arc can be optimal.
On a closed arc, a maximum lies at an endpoint; when an endpoint is excluded, a supremum need not be attained.
The inability of linear scalarization to recover parts of a Pareto front is familiar~\citep{emmerich2018tutorial}; here it follows directly from the curvature of the modeled front.

This conclusion depends on the objective coordinates.
For example, replacing stability by the strictly increasing transform $-1/\mathcal{S}_{\mathrm{F}}=-\mathcal{I}$ preserves Pareto comparisons, but a positive weighted sum becomes $w_R A_N/\beta-w_I C_I\beta^{-\gamma}$.
For $\gamma>1$ its derivative changes from positive to negative at
\[
\beta=\left(\frac{\gamma w_I C_I}{w_R A_N}\right)^{1/(\gamma-1)},
\qquad w_R,w_I>0.
\]
Choosing the weight ratio can therefore select any feasible interior exponent.
Thus the limitation concerns weighted sums of the declared reach--stability coordinates, and what a weighted sum selects changes with the coordinates of the objectives.

Selection by requirements has neither limitation.
Proposition~\ref{prop:pareto_requirement_selection} shows that every point of the front is selected uniquely by a suitable requirement, as in Eq.~\eqref{eq:pareto_complete_selection}.
Separate strictly increasing transformations of the objectives preserve the requirement inequalities when their thresholds are transformed accordingly, and preserve the maximizers of the objective being optimized.
The selected exponents are therefore unchanged by such transformations, which is the invariance stated in Section~\ref{sec:pareto_navigation}.
The next subsection proves feasibility and complete selection.

\subsection{Requirement feasibility and complete front selection}
\label{app:proof_pareto_requirement_selection}
We prove Proposition~\ref{prop:pareto_requirement_selection} in the order of the selection procedure: first determine whether the requirements can be met, then show how a requirement selects any chosen feasible compromise.
The feasibility argument yields the capability inequality and the exact full-domain conditions before the two selection identities are proved.
Apart from the full-domain conditions, the arguments do not use the form of~$\mathcal{B}^{*}$.
For a restricted control family they therefore apply with~$\mathcal{B}^{*}$ replaced by the image of its feasible configurations, which need not be connected or compact.

\begin{proof}[Proof of Proposition~\ref{prop:pareto_requirement_selection}]
Throughout, $A_N>0$, $C_{\mathrm{F}}>0$, and $\gamma>0$ are fixed,
and both requirements $r_{\mathrm{req}}$ and $s_{\mathrm{req}}$ are
strictly positive.

\emph{Feasibility.}
For any $\beta>0$, Eqs.~\eqref{eq:log_reach_objective}
and~\eqref{eq:fisher_stability_power_model} give the exact equivalences
\[
\begin{aligned}
\mathcal{R}_N(\beta)\ge r_{\mathrm{req}}
&\quad\Longleftrightarrow\quad
\beta\le A_N/r_{\mathrm{req}}=\beta_R,\\
\mathcal{S}_{\mathrm{F}}(\beta)\ge s_{\mathrm{req}}
&\quad\Longleftrightarrow\quad
\beta\ge(s_{\mathrm{req}}/C_{\mathrm{F}})^{1/\gamma}=\beta_S.
\end{aligned}
\]
If a control~$\omega\in\mathcal{N}^{*}$ meets both requirements,
then $\beta(\omega)\in\mathcal{B}^{*}$ by
Eq.~\eqref{eq:feasible_exponent_set}, and the equivalences place it
in $[\beta_S,\beta_R]$. Thus
$\mathcal{B}^{*}(r_{\mathrm{req}},s_{\mathrm{req}})$ is nonempty.
Conversely, let~$\beta_0$ belong to that intersection. By the
definition of~$\mathcal{B}^{*}$, at least one control
$\omega_0\in\mathcal{N}^{*}$ satisfies
$\beta(\omega_0)=\beta_0$. The same equivalences show that this
control meets both requirements, proving sufficiency.

\emph{The capability inequality.}
A nonempty intersection requires $\beta_S\le\beta_R$. Positivity
of the constants and requirements gives
\[
\left(\frac{s_{\mathrm{req}}}{C_{\mathrm{F}}}\right)^{1/\gamma}
\le\frac{A_N}{r_{\mathrm{req}}}
\quad\Longleftrightarrow\quad
r_{\mathrm{req}}s_{\mathrm{req}}^{1/\gamma}
\le A_N C_{\mathrm{F}}^{1/\gamma}.
\]
This proves Eq.~\eqref{eq:pareto_capability_inequality}. The inequality
only orders the endpoints of the requirement interval; it does not
ensure that the interval meets~$\mathcal{B}^{*}$. For a nonempty
band on the full domain,
Eq.~\eqref{eq:feasible_exponent_set} makes the intersection nonempty
exactly when the endpoints are ordered, the lower endpoint is below~$1$,
and the upper endpoint is above~$\beta_{\mathrm{floor}}$.
This is Eq.~\eqref{eq:pareto_full_domain_feasibility}.
For a restricted family, a gap in its exponent image can also
prevent realization even when these three inequalities hold.

\emph{Reach maximization with a stability requirement.}
Fix any~$\beta^{\star}\in\mathcal{B}^{*}$. Strict increase of
$\mathcal{S}_{\mathrm{F}}$ implies
\[
\bigl\{\beta\in\mathcal{B}^{*}:
\mathcal{S}_{\mathrm{F}}(\beta)
\ge\mathcal{S}_{\mathrm{F}}(\beta^{\star})\bigr\}
=\mathcal{B}^{*}\cap[\beta^{\star},\infty).
\]
The point~$\beta^{\star}$ itself belongs to this set. Every other
member has $\beta>\beta^{\star}$ and hence
\[
\mathcal{R}_N(\beta)=\frac{A_N}{\beta}
<\frac{A_N}{\beta^{\star}}
=\mathcal{R}_N(\beta^{\star}).
\]
The maximum is therefore attained uniquely at~$\beta^{\star}$,
which proves the first identity in
Eq.~\eqref{eq:pareto_complete_selection}.

\emph{Stability maximization with a reach requirement.}
Strict decrease of~$\mathcal{R}_N$ likewise gives
\[
\bigl\{\beta\in\mathcal{B}^{*}:
\mathcal{R}_N(\beta)\ge\mathcal{R}_N(\beta^{\star})\bigr\}
=\mathcal{B}^{*}\cap(0,\beta^{\star}].
\]
Again~$\beta^{\star}$ is feasible. Every other member satisfies
$\beta<\beta^{\star}$, so
\[
\mathcal{S}_{\mathrm{F}}(\beta)
=C_{\mathrm{F}}\beta^\gamma
<C_{\mathrm{F}}(\beta^{\star})^\gamma
=\mathcal{S}_{\mathrm{F}}(\beta^{\star}).
\]
This proves the second identity. Neither argument requires
compactness or connectedness, because the selected exponent is
already a member of~$\mathcal{B}^{*}$. Since every point of the
front corresponds to exactly one such exponent
(Eq.~\eqref{eq:reach_fisher_projection}), the construction selects
every objective pair uniquely. The controls realizing that pair can
nevertheless be multiple, as described by the fiber in
Eq.~\eqref{eq:pareto_control_fiber}.
\end{proof}

\subsection{Attainment for arbitrary requirements}
\label{app:pareto_requirement_attainment}
The completeness statement starts from a feasible target exponent.
It does not assert that every feasible pair of requirements
defines an attained optimum. To distinguish these claims, suppose
$\mathcal{B}_{\mathrm{req}}
=\mathcal{B}^{*}(r_{\mathrm{req}},s_{\mathrm{req}})$ is nonempty,
and write $\beta_-=\inf\mathcal{B}_{\mathrm{req}}$ and
$\beta_+=\sup\mathcal{B}_{\mathrm{req}}$. Since
$0<\beta_S\le\beta_-\le\beta_+\le\beta_R<\infty$, monotonicity
and continuity give
\[
\sup_{\beta\in\mathcal{B}_{\mathrm{req}}}
\mathcal{R}_N(\beta)=\frac{A_N}{\beta_-},
\qquad
\sup_{\beta\in\mathcal{B}_{\mathrm{req}}}\mathcal{S}_{\mathrm{F}}(\beta)
=C_{\mathrm{F}}\beta_+^\gamma.
\]
Indeed, sequences in~$\mathcal{B}_{\mathrm{req}}$ approaching its infimum or supremum
approach these objective values. Strict monotonicity implies that
the reach supremum is attained if and only if
$\beta_-\in\mathcal{B}_{\mathrm{req}}$,
and the stability supremum if and only if
$\beta_+\in\mathcal{B}_{\mathrm{req}}$.
When~$\beta_S\in\mathcal{B}^{*}$, feasibility of the requirements
makes it the unique reach maximizer; when
$\beta_R\in\mathcal{B}^{*}$, it is the unique stability maximizer.
The scalar capability inequality alone guarantees neither membership.

On the full domain, given joint feasibility,
$\beta_-=\max\{\beta_{\mathrm{floor}},\beta_S\}$ and
$\beta_+=\min\{1,\beta_R\}$.
The lower endpoint is included exactly when
$\beta_S>\beta_{\mathrm{floor}}$, equivalently
$s_{\mathrm{req}}>1/\mathcal{I}_{\max}$; the upper endpoint is
included exactly when $\beta_R<1$, equivalently
$r_{\mathrm{req}}>A_N$.
These are the stated attainment conditions, not additional tests
for joint feasibility.

For an example involving a restricted control family, replace
$\mathcal{B}^{*}$ in the preceding argument by the feasible image
$(0.2,0.4)\cup(0.6,0.8)$ and take requirements giving
$\beta_S=0.3$ and $\beta_R=0.5$. Then
$\mathcal{B}_{\mathrm{req}}=[0.3,0.4)$ is nonempty
and has a unique reach maximizer at~$0.3$, but stability only
approaches its supremum as $\beta\uparrow0.4$; neither $0.4$ nor
$\beta_R=0.5$ is feasible. An approximate maximizer must remain
inside~$\mathcal{B}_{\mathrm{req}}$. This issue does not arise for the calibrated thresholds
in Eq.~\eqref{eq:pareto_complete_selection}, whose target
$\beta^{\star}$ is feasible by construction.

\subsection{Control realization of the selected regime}
\label{app:pareto_control_realization}
Once a feasible exponent~$\beta^{\star}$ has been selected, the second
stage seeks the most steerable feasible configuration realizing it
within the searched set~$\mathcal{D}$. We show that this maximum is
attained when~$\mathcal{D}$ is compact and contains a feasible
realization of the target.
Let the searched set~$\mathcal{D}$ in
Eq.~\eqref{eq:pareto_fiber_selection} be compact and suppose
$\mathcal{F}_{\beta^{\star}}\cap\mathcal{D}$ is nonempty.
By continuity of~$\beta$, the set
$\{\omega\in\mathcal{D}:\beta(\omega)=\beta^{\star}\}$ is
compact. Continuity of~$\mathcal{G}$ gives a maximizer on this
closed level set. At least one member has
$\mathcal{G}>\varepsilon$, by the nonempty-intersection hypothesis,
so the maximizing value also exceeds~$\varepsilon$. Since the
target exponent is already within the band's strict spectral
bounds and~$\mathcal{D}\subset\{\omega\in\mathcal{A}:\lambda>1\}$,
that maximizer belongs to~$\mathcal{F}_{\beta^{\star}}\cap\mathcal{D}$.
It therefore solves Eq.~\eqref{eq:pareto_fiber_selection}, even
though the feasible fiber itself need not be closed.

\begin{remark}[Geometric thickening versus RSB selection]
\label{rem:tube}
Consider an exact criticality prescription, such as one based on the divergence of Fisher information (Appendix~\ref{app:fisher_reduction}), and suppose its target is a smooth codimension-one manifold~$\mathcal{M}$ in control-parameter space, that is, a hypersurface with one dimension fewer than that space.
Its tubular neighborhood,
\[
\mathcal{T}_r(\mathcal{M})
=
\{\omega:d(\omega,\mathcal{M})<r\},
\]
is a legitimate finite-margin relaxation of an exact criticality prescription.
If the metric~$d$ has an interpretable physical normalization and~$r$ is tied to an operational tolerance, the tube has positive volume and can make placement and maintenance less restrictive than exact tracking of~$\mathcal{M}$. Neither positive volume nor the mere existence of a maintenance region therefore distinguishes the RSB.

What geometric thickening supplies is an admissibility rule based on proximity.
By itself, it does not identify which operating quantities compete, quantify what is gained and lost when moving through the admissible region, or determine which regime should be selected for a given task.
The RSB follows a different logical sequence: sensitivity decoupling identifies the competing responses; finite margins define the feasible domain; and Eqs.~\eqref{eq:reach_fisher_front} and~\eqref{eq:reach_fisher_invariant} order its objective image as an explicit Pareto front.
Proposition~\ref{prop:pareto_requirement_selection} then converts requirements into a feasibility test and a complete front-selection rule, while Eqs.~\eqref{eq:pareto_control_fiber} and~\eqref{eq:pareto_fiber_selection} separate that selection from the realization problem in control-parameter space.

A tubular neighborhood can of course be equipped with the same objectives and constraints.
In that case, however, its operational content comes from the added trade-off and multi-objective selection machinery, not from proximity to criticality alone.
\end{remark}

\section{The Fisher reduction}
\label{app:fisher_reduction}

Section~\ref{sec:distributional_sensitivity} introduced the tail-channel Fisher information~$\mathcal{I}(\beta)$, the Fisher information of the canonical model~\eqref{eq:canonical_tail_density} with respect to the order parameter~$\beta$, whose scaling law is Eq.~\eqref{eq:canonical_fisher_scaling}.
To connect this quantity to a Fisher-information criterion in control-parameter space, we must relate sensitivity with respect to~$\beta$ to sensitivity with respect to the controls~$\omega$.

The connection is through the implicit function~$\beta(\omega)$,
but the order parameter does not uniquely specify the control
configuration. Different controls can yield the same~$\beta$
while producing different stationary laws and different
parametric sensitivities. A change of~$\omega$ can therefore
modify the stationary law both through~$\beta$ and through
features that~$\beta$ does not describe. Even the contribution
through~$\beta$ depends on how strongly the order parameter
responds to the control change. Consequently, the tail-channel Fisher
information~$\mathcal{I}(\beta)$ alone does not determine
the full Fisher information in control-parameter space.

\subsection{Scalar and full Fisher criteria}
\label{subsec:fisher_eoc}

\subsubsection{The full Fisher matrix in control-parameter space}

Fisher-information approaches to criticality \citep{prokopenko2011relating,kalloniatis2018fisher,livi2018edge} start from a family of probability laws indexed by control coordinates and monitor the Fisher information matrix (FIM) of that family.
For the stationary spectral family studied here, the random variable is the log-effective rate~$\zeta$, the law is the stationary density~$\rho_\infty(\zeta;\omega)$ of Section~\ref{sec:stationary_model}, and the controls are the mesoscopic control parameters~$\omega\in\mathcal{A}\subset\Omega$, where~$\Omega$ is the admissible control domain~\eqref{eq:control_domain}.
Under the usual score regularity conditions, the FIM is the score covariance
\begin{equation}
\label{eq:full_control_fisher}
\bigl[F_\omega(\omega)\bigr]_{ij}
=
\int_{-\infty}^{\infty}
\partial_{\omega_i}\log\rho_\infty(\zeta;\omega)\,
\partial_{\omega_j}\log\rho_\infty(\zeta;\omega)\,
\rho_\infty(\zeta;\omega)\,d\zeta.
\end{equation}
We write $F_\omega$ for the FIM in the control coordinates~$\omega$, leaving its dependence on the evaluation point implicit unless needed.
It extends the scalar Fisher information of Section~\ref{sec:distributional_sensitivity} to all control coordinates, and its information-geometric meaning is the multiparameter counterpart of Eq.~\eqref{eq:fisher_local_kl},
\begin{equation}
\label{eq:control_fisher_local_kl}
D_{\mathrm{KL}}\!
\left(\rho_\infty(\cdot\,;\omega)\,\|\,\rho_\infty(\cdot\,;\omega+\delta\omega)\right)
=
\frac12\,\delta\omega^\top
F_\omega(\omega)\,\delta\omega
+o\!\left(\|\delta\omega\|^2\right).
\end{equation}
The FIM describes how the local distinguishability of neighboring laws depends on the magnitude and direction of a displacement in control-parameter space~\citep{amari2000methods,nielsen2020informationgeometry}.
This matrix includes every way in which changing~$\omega$ modifies the stationary law: not only the order parameter~$\beta$, but also the scale, tail amplitude, and body of the law.

When $F_\omega$ is positive definite, the quadratic KL approximation defines an ellipsoid of control displacements whose divergence remains below a prescribed small threshold.
In the chosen control coordinates, its volume is proportional to $(\det F_\omega)^{-1/2}$.
The determinant therefore provides a volume-based summary of local distributional sensitivity: a larger determinant corresponds to a smaller control volume within the same KL tolerance~\citep{amari2000methods,nielsen2020informationgeometry}.
A determinant-based Fisher prescription seeks unbounded values of the determinant of this full matrix.
When this divergence occurs on approach to finite control values, we denote the corresponding Fisher critical manifold by
\begin{equation}
\label{eq:fisher_manifold}
\mathcal{M}_{\mathrm{F}}
=
\left\{
\omega_c:
\det F_\omega(\omega)\to\infty
\text{ as }\omega\to\omega_c
\right\}.
\end{equation}
In finite systems, peaks of $\det F_\omega$ serve as proxies for this limiting locus.
The matrix can be estimated from samples at nearby control configurations, as in the nonparametric study of echo-state networks by~\citet{livi2018edge}.

\subsubsection{Score regularity}
\label{app:fisher_setting}
Hypothesis (H1) requires that, within each probability family used in the Fisher reduction, the densities have common parameter-independent support, are differentiable in their parameters, and have square-integrable scores at each interior point.
Differentiation may be passed under the normalization integrals, both for the full law and for conditional laws on fixed measurable cells of positive mass.
For Eq.~\eqref{eq:control_fisher_local_kl}, we also assume the local smoothness needed for a second-order KL expansion.
These are local regularity assumptions; conditions along a broadening sequence are imposed separately where needed.
In particular, (H1) does not assert invertibility of any Fisher block, dependence of the tail law on~$\beta$ alone, or an asymptotic rate of divergence.

\subsubsection{From the scalar formulation to the full Fisher criterion}

The canonical tail model~\eqref{eq:canonical_tail_density} isolates the spectral broadening that governs temporal reach.
Its Fisher information with respect to~$\beta$ is explicit in Eq.~\eqref{eq:canonical_fisher_scaling}, and the characteristic equation~\eqref{eq:characteristic_equation} relates~$\beta$ to the controls.
Together these relations give the modeled tail response to the controls without reconstructing the full stationary law.
The scalar Fisher criterion maximizes the tail-channel information, and the RSB caps this same quantity.
The full Fisher matrix also records how the controls change the body of the stationary law and the mass carried by its tail.

Does divergence of the tail-channel Fisher information as~$\beta\downarrow0$ also imply divergence of~$\det F_\omega$?
The answer depends on how the controls change both~$\beta$ and the rest of the stationary law.
We examine regular broadening sequences, along which~$\beta\downarrow0$ requires unbounded broadening coefficients (Lemma~\ref{lem:regular_broadening_existence}).
Here the divergence criterion underlying Eq.~\eqref{eq:fisher_manifold} applies along a sequence with no finite limiting control configuration~$\omega_c$.

To isolate how the order parameter~$\beta$ contributes to the full
Fisher determinant, we use~$\beta$ as one of the
control coordinates. Write $\omega=(\kappa,\nu)$ with
$\nu=(\eta_G,\eta_J,\alpha_{\mathrm{jump}},\lambda)$.
Since $\partial_\kappa\beta=\beta/\partial_\beta\Phi>0$
(Proposition~\ref{prop:spectral_sensitivity}), the drift can locally
be recovered as a function~$\kappa(\beta,\nu)$. We may therefore
replace~$\kappa$ by~$\beta$, without adding a new control parameter:
\begin{equation}
\label{eq:beta_control_coordinates}
\widetilde\omega
=
T(\omega)
=
\bigl(\beta(\omega),\nu\bigr).
\end{equation}
The stationary law is unchanged and it is now written as $\rho_\infty(\zeta;\kappa(\beta,\nu),\nu)$.
Its full FIM, computed with respect to~$(\beta,\nu)$, has the block form
\begin{equation}
F_{\widetilde\omega}
=
\begin{pmatrix}
F_{\beta\beta} & F_{\beta\nu}\\
F_{\nu\beta} & F_{\nu\nu}
\end{pmatrix},
\qquad F_{\nu\beta}=F_{\beta\nu}^{\top}.
\end{equation}
Here, $F_{\beta\beta}$ is the scalar information for changes in~$\beta$ at fixed~$\nu$, $F_{\nu\nu}$ is the $4\times4$ block
for changes in~$\nu$ at fixed~$\beta$, and the cross blocks contain
the covariances between their scores. These are blocks of
$F_{\widetilde\omega}$, not submatrices taken directly from
$F_\omega$. The two full matrices are related by the chain rule,
$F_\omega=(D_\omega T)^{\top}F_{\widetilde\omega}D_\omega T$,
where $D_\omega T$ is the Jacobian of the coordinate change~\eqref{eq:beta_control_coordinates}.
In particular, $F_{\beta\beta}$ concerns the full stationary law
and need not equal the tail-channel Fisher information~$\mathcal{I}(\beta)$.

When $F_{\nu\nu}$ is invertible, its Schur complement \cite{horn2012matrix} defines the effective information for~$\beta$,
\begin{equation}
\label{eq:effective_beta_information}
\mathcal{I}_{\mathrm{eff}}(\beta,\nu)
=
F_{\beta\beta}
-F_{\beta\nu}F_{\nu\nu}^{-1}F_{\nu\beta}.
\end{equation}
Subtracting the cross-block term discounts changes in the law that
can be mimicked, to first order, by varying~$\nu$. Thus
$\mathcal{I}_{\mathrm{eff}}$ is the information about~$\beta$ when
$\nu$ is unknown, and the scalar factor that enters the determinant
factorization below.

The criterion remains $\det F_\omega$, evaluated in the declared
control coordinates~$\omega$. The auxiliary matrix~$F_{\widetilde\omega}$
describes the same law in the coordinates of
Eq.~\eqref{eq:beta_control_coordinates} and is used to analyze this
objective, not to replace it. The coordinate-change Jacobian must be
retained when returning to~$\omega$, because it can affect both the
location of determinant peaks and the limiting behavior.

The following proposition gives the scalar criterion recovered by cap removal
and identifies the factors governing the full determinant in control-parameter space.

\begin{proposition}[Reduction to the Fisher criterion]
\label{prop:fisher_reduction}
Let the stationary family on~$\mathcal{A}\subset\Omega$ satisfy the score regularity (H1) specified in Appendix~\ref{app:fisher_setting}.
The statement has the following two parts.
\begin{enumerate}[label=(\roman*),leftmargin=2.2em]
\item \emph{Removing the margin recovers the scalar Fisher criterion.}
For the canonical Fisher scaling~\eqref{eq:canonical_fisher_scaling}, or a fixed power-law representative~\eqref{eq:fisher_information_power_model} of the generalized scaling model, let the cap be $\mathcal{I}_{\max}>C_I$.
The cap imposes the distributional floor~\eqref{eq:distributional_bound}. On the scalar interval $(\beta_{\mathrm{dist}},1)$, the supremum of the Fisher information is $\mathcal{I}_{\max}$, and every supremizing sequence satisfies $\beta_n\to\beta_{\mathrm{dist}}$.
Removing the cap, $\mathcal{I}_{\max}\to\infty$, sends~$\beta_{\mathrm{dist}}\downarrow0$ and thus recovers the uncapped scalar Fisher prescription of approaching the broadening limit~$\beta\downarrow0$.
The reach-maximal end of the full-domain Pareto front follows this floor by Eq.~\eqref{eq:feasible_exponent_set}; after restricting the controls, this holds only while the floor remains the binding lower edge of the realized exponent set.
Along a regular broadening route, feasibility also requires jointly relaxing the steerability tolerance (Corollary~\ref{cor:sensitivity_decoupling}).

\item \emph{Scaling of the full Fisher determinant.}
If~$F_{\nu\nu}$ is invertible, the full determinant factorizes as
\begin{equation}
\label{eq:fisher_determinant_factorization}
\det F_{\widetilde\omega}
=
\mathcal{I}_{\mathrm{eff}}\,\det F_{\nu\nu},
\qquad
\det F_{\omega}
=
\bigl(\partial_\kappa\beta\bigr)^2\,
\mathcal{I}_{\mathrm{eff}}\,\det F_{\nu\nu}.
\end{equation}
For a control-independent tail cell $\mathcal{C}=(-\infty,\zeta_0]$ with $0<P_\omega(\mathcal{C})<1$ throughout the neighborhood considered, assume (H2): the law conditional on~$\mathcal{C}$ depends on the controls only through~$\beta(\omega)$.
Then, $\mathcal{I}_{\mathrm{eff}}$ is bounded below by the tail mass times the conditional Fisher information, as in Eq.~\eqref{eq:tail_effective_bound}.

Along a regular broadening sequence, use the coordinates of Eq.~\eqref{eq:beta_control_coordinates}.
Assume along this sequence that (H3) $F_{\beta\beta}\sim C_{\mathrm{full}}\beta_n^{-\gamma}$, with $C_{\mathrm{full}}>0$ and the same exponent as the modeled tail-channel information in Eq.~\eqref{eq:full_beta_channel_assumption}.
Under~(H4), $F_{\nu\nu}$ is eventually positive definite and the correction subtracted from~$F_{\beta\beta}$ in Eq.~\eqref{eq:effective_beta_information} is $o(F_{\beta\beta})$.
Then,
\begin{equation}
\label{eq:fisher_full_control_scaling}
\det F_\omega(\omega_n)
\sim
\frac{C_{\mathrm{full}}}{\kappa_n^2}\,
\beta_n^{2-\gamma}\,
\det F_{\nu\nu}(\widetilde\omega_n).
\end{equation}
With bounded drift, the full determinant therefore has the same order as~$\det F_{\nu\nu}$ for the canonical exponent~$\gamma=2$ and as~$\beta_n^{2-\gamma}\det F_{\nu\nu}$ for~$\gamma>2$.
\end{enumerate}
\end{proposition}

In Appendix~\ref{app:fisher_scalar}, Corollary~\ref{cor:uncapped_scalar_criterion} and the subsequent feasible-front argument establish part~(i).
For part~(ii), Appendix~\ref{app:fisher_full_matrix} proves the exact determinant factorization and the tail-based lower bound under (H2).
Appendix~\ref{app:fisher_determinant} derives the determinant scaling under (H3)--(H4), without requiring (H2).
The factorization and tail bounds are checked on truth-known families in Fig.~\ref{fig:tail_channel_consistency}.
Appendix~\ref{app:scalar_control_response} then derives the pullback response of the modeled tail law to control perturbations, whose finite-window counterpart is measured in the experiments.

\subsection{Removing the scalar cap}
\label{app:fisher_scalar}
We prove part~(i) of Proposition~\ref{prop:fisher_reduction}: as the cap on tail-channel Fisher information is removed, maximizing this information favors the broadening limit $\beta\downarrow0$, where it diverges.
We then examine how steerability and restrictions on the available controls affect access to this limit along the feasible Pareto front.
We begin with the unbounded-support canonical family of Eq.~\eqref{eq:canonical_tail_density} and the power-law representative~\eqref{eq:fisher_information_power_model} of the generalized scaling model.

\begin{corollary}[Scalar Fisher criterion and the broadening limit]
\label{cor:uncapped_scalar_criterion}
For the unbounded-support canonical family,
$\mathcal{I}(\beta)=\beta^{-2}$ exactly, and
for $\mathcal{I}_{\max}>1$ the strict cap
$\mathcal{I}(\beta)<\mathcal{I}_{\max}$ is equivalent to
$\beta>\beta_{\mathrm{dist}}$, with the floor defined in
Eq.~\eqref{eq:distributional_bound}. On the scalar
range~$(\beta_{\mathrm{dist}},1)$,
\[
\sup_{\beta\in(\beta_{\mathrm{dist}},1)}\mathcal{I}(\beta)
=\mathcal{I}(\beta_{\mathrm{dist}})
=
\mathcal{I}_{\max},
\]
the supremum is not attained, and every supremizing sequence satisfies $\beta_n\to\beta_{\mathrm{dist}}$.
For each finite cap, increasing the tail-channel Fisher information drives~$\beta$ toward its lower bound $\beta_{\mathrm{dist}}$, while the information approaches $\mathcal{I}_{\max}$.
Removing the cap, $\mathcal{I}_{\max}\to\infty$, sends this lower bound to zero.
On the uncapped interval~$(0,1)$, the scalar Fisher criterion therefore favors arbitrarily small~$\beta$, with $\mathcal{I}(\beta)\to\infty$ as~$\beta\downarrow0$; no finite maximizer exists.

The same conclusions hold for the power-law representative~\eqref{eq:fisher_information_power_model} of the generalized scaling model, with fixed $C_I>0$, $\gamma\in(2,3]$ and $\mathcal{I}_{\max}>C_I$.
The asymptotic scaling~\eqref{eq:fisher_model_exponent} alone guarantees divergence as~$\beta\downarrow0$, but does not establish monotonicity or the exact cap--floor relation.
\end{corollary}

\begin{proof}
Both cases use Eq.~\eqref{eq:fisher_information_power_model};
the canonical case has $(C_I,\gamma)=(1,2)$ by
Eq.~\eqref{eq:canonical_fisher_scaling}. For positive~$\beta$,
\[
C_I\beta^{-\gamma}<\mathcal{I}_{\max}
\quad\Longleftrightarrow\quad
\beta^{\gamma}>\frac{C_I}{\mathcal{I}_{\max}}
\quad\Longleftrightarrow\quad
\beta>\beta_{\mathrm{dist}}.
\]
Since $\mathcal{I}_{\max}>C_I$, we have
$0<\beta_{\mathrm{dist}}<1$. We first consider the strict scalar
interval~$(\beta_{\mathrm{dist}},1)$, before imposing steerability
and control realizability.

The derivative
$\mathcal{I}'(\beta)=-\gamma C_I\beta^{-\gamma-1}<0$
shows strict monotonicity. Hence every
$\beta\in(\beta_{\mathrm{dist}},1)$ satisfies
$\mathcal{I}(\beta)<\mathcal{I}(\beta_{\mathrm{dist}})=\mathcal{I}_{\max}$.
The sequence
$\beta_m=\beta_{\mathrm{dist}}+(1-\beta_{\mathrm{dist}})/(m+1)$
belongs to this interval and converges to~$\beta_{\mathrm{dist}}$,
so continuity gives
$\mathcal{I}(\beta_m)\to\mathcal{I}_{\max}$.
The supremum is therefore exactly~$\mathcal{I}_{\max}$ and is not attained. Conversely, for any supremizing sequence,
\[
\beta_m
=\left(\frac{C_I}{\mathcal{I}(\beta_m)}\right)^{1/\gamma}
\longrightarrow
\left(\frac{C_I}{\mathcal{I}_{\max}}\right)^{1/\gamma}
=\beta_{\mathrm{dist}}.
\]

Finally, with $C_I$ and~$\gamma$ fixed, Eq.~\eqref{eq:distributional_bound} gives $\beta_{\mathrm{dist}}\to0$ as the cap is removed.
On the uncapped interval~$(0,1)$, the same inverse relation shows that $\mathcal{I}(\beta_m)\to\infty$ if and only if $\beta_m\to0$.
Thus, the scalar Fisher criterion is recovered at the limiting broadening boundary, not at an interior maximizer.
\end{proof}

To complete part~(i) of Proposition~\ref{prop:fisher_reduction}, we connect the scalar result to the feasible Pareto front.
On the full control domain, every value of~$\beta$ between the distributional floor and~$1$ has a feasible realization, by Eq.~\eqref{eq:feasible_exponent_set}.
Since logarithmic reach~\eqref{eq:log_reach_objective} decreases strictly with~$\beta$, maximizing reach and maximizing Fisher information both favor approaching that floor.
Removing the Fisher cap therefore moves the reach-maximal end of the front toward the broadening limit~$\beta\downarrow0$.

For a restricted control family, the available feasible configurations may impose a higher infimum of~$\beta$.
Lowering the distributional floor then need not extend the front toward greater reach.
The scalar cap-removal result describes that extension only while the Fisher cap determines the lower edge of the feasible order-parameter values.

Full-domain realizability also does not guarantee feasibility along a prescribed broadening route.
Along any regular broadening sequence, Corollary~\ref{cor:sensitivity_decoupling} gives $\mathcal{G}(\omega_n)\to0$, so every fixed steerability tolerance~$\varepsilon>0$ is eventually violated.
To remain feasible along such a sequence, the tolerances must satisfy
$0<\varepsilon_n<\mathcal{G}(\omega_n)$ and hence tend to zero.
Thus, approaching the scalar Fisher limit along a regular broadening route requires relaxing both the information cap and the minimum acceptable steerability.

\subsection{Connecting tail-channel information to the full Fisher determinant}
\label{app:fisher_full_matrix}

We now ask how the sensitivity of the tail model contributes to the determinant-based Fisher criterion, which concerns the full stationary law and all control coordinates.
Using the coordinates~$\widetilde\omega=(\beta,\nu)$ of Eq.~\eqref{eq:beta_control_coordinates}, we separate variation of the order parameter from variation of the remaining controls~$\nu$.
Write~$F_{\widetilde\omega}$ for the full FIM of~$\rho_\infty$ in these coordinates, with blocks~$F_{\beta\beta}$, $F_{\beta\nu}=F_{\nu\beta}^{\top}$, and~$F_{\nu\nu}$.
The entry~$F_{\beta\beta}$ measures the sensitivity of the full stationary law to~$\beta$ at fixed~$\nu$.

Two exact results establish the connection.
The first factorizes the full determinant through the effective information of Eq.~\eqref{eq:effective_beta_information}, which accounts for the coupling between~$\beta$ and the remaining controls.
The second bounds this effective information from below by the information carried by the far tail.
Together, they identify how tail sensitivity enters the full determinant and which additional factors govern its behavior.

The factorization requires the score regularity~(H1) and an invertible transverse block~$F_{\nu\nu}$.
The lower bound on effective information additionally requires the tail-dependence hypothesis~(H2) of Proposition~\ref{prop:fisher_reduction}, restated in part~(ii) below.
These relations hold without assuming a divergence rate and provide the basis for the subsequent scaling analysis.

\begin{proposition}[Exact factorization and tail-channel lower bound]
\label{prop:fisher_factorization}
Assume the score regularity (H1) of Appendix~\ref{app:fisher_setting} and that $F_{\nu\nu}$ is invertible.
\begin{enumerate}[label=(\roman*),leftmargin=2.2em]
\item \emph{(Effective information.)} Define the Schur complement
\begin{equation}
\mathcal{I}_{\mathrm{eff}}(\beta,\nu)
=
F_{\beta\beta}
-F_{\beta\nu}F_{\nu\nu}^{-1}F_{\nu\beta}.
\end{equation}
Then
\begin{equation}
\det F_{\widetilde\omega}
=
\mathcal{I}_{\mathrm{eff}}\,\det F_{\nu\nu},
\qquad
\det F_{\omega}
=
\bigl(\partial_\kappa\beta\bigr)^2\,
\mathcal{I}_{\mathrm{eff}}\,\det F_{\nu\nu},
\end{equation}
with $\mathcal{I}_{\mathrm{eff}}\le F_{\beta\beta}$ and equality exactly when $F_{\beta\nu}=0$.
When~$F_\omega$ is invertible,
\[
\mathcal{I}_{\mathrm{eff}}
=\bigl(\nabla_\omega\beta^{\top}
F_\omega^{-1}\nabla_\omega\beta\bigr)^{-1}.
\]
Its reciprocal is the Cram\'er--Rao lower bound, per observation, on the variance of an unbiased estimator of~$\beta(\omega)$ when the remaining controls are unknown~\citep{lehmann1998theory}.
The block-matrix identities used here are standard~\citep{horn2012matrix}.

\item \emph{(Tail-channel lower bound.)} Fix $\zeta_0$ independently of the controls, set $\mathcal{C}=(-\infty,\zeta_0]$, and suppose its mass satisfies $0<P_\omega(\mathcal{C})<1$ in the neighborhood considered.
Let $\rho_{\mathcal{C}}$ be the tail-conditional law and $\mathcal{I}_{\mathcal{C}}(\beta;\nu)$ its Fisher information along~$\beta$ at fixed~$\nu$.
Then, by the chain rule of Fisher information under conditioning and the resulting data-processing inequality~\citep{zamir1998fisher},
\begin{equation}
\label{eq:tail_partition_bound}
F_{\beta\beta}\;\ge\;P_\omega(\mathcal{C})\,\mathcal{I}_{\mathcal{C}}(\beta;\nu).
\end{equation}
This scalar bound does not require (H2).
Under the additional tail-dependence hypothesis (H2), the conditional law $\rho_{\mathcal{C}}$ depends on~$\omega$ only through~$\beta(\omega)$ throughout the neighborhood considered.
We then write its information as $\mathcal{I}_{\mathcal{C}}(\beta)$ and obtain
\begin{equation}
\label{eq:tail_loewner_bound}
F_\omega
\;\succeq\;
P_\omega(\mathcal{C})\,\mathcal{I}_{\mathcal{C}}(\beta)\,
\nabla_\omega\beta\,\nabla_\omega\beta^{\top}.
\end{equation}
Here, $A\succeq B$ means that $A-B$ is positive semidefinite: $v^{\top}Av\ge v^{\top}Bv$ for every vector~$v$.
Thus, the inequality bounds Fisher information in every direction of control-parameter space.
Consequently,
\begin{equation}
\label{eq:tail_effective_bound}
\mathcal{I}_{\mathrm{eff}}\;\ge\;P_\omega(\mathcal{C})\,\mathcal{I}_{\mathcal{C}}(\beta).
\end{equation}
If the far tail is exactly exponential on~$\mathcal{C}$,
$\rho_\infty(\zeta;\omega)=C(\omega)e^{\beta(\omega)\zeta}$ for $\zeta\le\zeta_0$, then $\rho_{\mathcal{C}}$ depends on~$\omega$ only through~$\beta$, $\mathcal{I}_{\mathcal{C}}(\beta)=\beta^{-2}$ exactly, and
\begin{equation}
\label{eq:tail_bound_exponential}
F_{\beta\beta}\;\ge\;\frac{P_\omega(\mathcal{C})}{\beta^{2}},
\qquad
P_\omega(\mathcal{C})=\frac{C(\omega)}{\beta}\,e^{\beta\zeta_0}.
\end{equation}
\end{enumerate}
\end{proposition}

\begin{proof}
\emph{(i)}
We first separate the contribution of~$\beta$ from that of the remaining controls.
Since~$F_{\nu\nu}$ is invertible, the block determinant identity gives
\begin{equation*}
\det F_{\widetilde\omega} =\det F_{\nu\nu} \bigl(F_{\beta\beta} -F_{\beta\nu}F_{\nu\nu}^{-1}F_{\nu\beta}\bigr) = \det F_{\nu\nu}\,\mathcal{I}_{\mathrm{eff}}.
\end{equation*}
The term subtracted from~$F_{\beta\beta}$ accounts for the coupling between the order parameter and the other controls.
Because~$F_{\widetilde\omega}$ is positive semidefinite, its invertible principal block~$F_{\nu\nu}$ is positive definite.
Consequently,
$F_{\beta\nu}F_{\nu\nu}^{-1}F_{\nu\beta}\ge0$,
with equality exactly when~$F_{\nu\beta}=0$.
Thus, $\mathcal{I}_{\mathrm{eff}}\le F_{\beta\beta}$:
the effective information equals the information at fixed~$\nu$ only when the cross block vanishes.

We next express the determinant in the original control coordinates.
The transformation~$T(\omega)=(\beta(\kappa,\nu),\nu)$ replaces~$\kappa$ by~$\beta$ and leaves the other coordinates unchanged.
Its Jacobian therefore has the block form
\[
J=D_\omega T
=
\begin{pmatrix}
\partial_\kappa\beta & \nabla_\nu\beta^{\top}\\
0 & I
\end{pmatrix},
\qquad
\det J=\partial_\kappa\beta.
\]
The chain rule for the score gives
$F_\omega=J^{\top}F_{\widetilde\omega}J$.
Taking determinants yields
\[
\det F_\omega
=(\det J)^2\det F_{\widetilde\omega}
=(\partial_\kappa\beta)^2
\,\mathcal{I}_{\mathrm{eff}}\,\det F_{\nu\nu}.
\]

Finally, suppose~$F_\omega$ is invertible.
The block-inverse formula gives
\[
[F_{\widetilde\omega}^{-1}]_{\beta\beta}
=\frac{1}{\mathcal{I}_{\mathrm{eff}}}.
\]
To express this identity in the original coordinates, let~$e_1$ be the unit vector selecting the~$\beta$ coordinate.
Then~$\nabla_\omega\beta=J^{\top}e_1$ and
$F_\omega^{-1}=J^{-1}F_{\widetilde\omega}^{-1}J^{-\top}$, so
\[
\begin{aligned}
\nabla_\omega\beta^{\top}
F_\omega^{-1}\nabla_\omega\beta
&=e_1^{\top}F_{\widetilde\omega}^{-1}e_1\\
&=[F_{\widetilde\omega}^{-1}]_{\beta\beta}
=\frac{1}{\mathcal{I}_{\mathrm{eff}}}.
\end{aligned}
\]
This quantity is the Cram\'er--Rao variance bound per observation for unbiased estimation of~$\beta(\omega)$ when the remaining controls are unknown~\citep{lehmann1998theory}, establishing the stated interpretation.

\emph{(ii)}
We first separate information about whether an observation lies in the tail from information about its value within the tail or its complement.
Let~$A(\zeta)\in\{\mathcal C,\mathcal C^c\}$ denote the cell containing~$\zeta$, and let~$\rho_A$ be the density conditional on that cell.
On each cell, $\rho_\infty(\zeta;\omega)=P_\omega(A)\rho_A(\zeta;\omega)$, so the score splits as
\begin{equation}
\label{eq:partition_score_decomposition}
\nabla_\omega\log\rho_\infty
=\nabla_\omega\log P_\omega(A)+\nabla_\omega\log\rho_A.
\end{equation}
The first term measures changes in the probability of the cell; the second measures changes in the conditional distribution within it.

Because the partition is fixed independently of the controls, assumption~(H1) permits differentiation under the conditional normalization integral:
\begin{equation}
\label{eq:conditional_score_zero}
\mathbb E[\nabla_\omega\log\rho_A(\zeta)\mid A]
=\int_A\nabla_\omega\rho_A(\zeta;\omega)\,d\zeta
=\nabla_\omega 1=0.
\end{equation}
Thus, the conditional score has zero mean.
The cross terms between the two scores in Eq.~\eqref{eq:partition_score_decomposition} therefore vanish when computing their expected outer product.

Let~$F_\omega^{\mathrm{part}}$ be the Fisher matrix of the two cell probabilities, and let~$F_\omega^{(A)}$ be the Fisher matrix of the conditional density~$\rho_A$.
We obtain the Fisher-information chain rule~\citep{zamir1998fisher},
\begin{equation}
\label{eq:fisher_partition_decomposition}
F_\omega
=F_\omega^{\mathrm{part}}
+\sum_{A\in\{\mathcal C,\mathcal C^c\}}P_\omega(A)\,F_\omega^{(A)}.
\end{equation}
Every term is positive semidefinite, so retaining only the tail contribution gives
$F_\omega\succeq P_\omega(\mathcal C)F_\omega^{(\mathcal C)}$.
Applying the same decomposition in the coordinates~$\widetilde\omega=(\beta,\nu)$ and taking its~$\beta\beta$ entry proves Eq.~\eqref{eq:tail_partition_bound}.
This first bound does not require~(H2).

We now impose~(H2), which states that the tail-conditional density depends on the controls only through~$\beta(\omega)$.
The chain rule gives
$\nabla_\omega\log\rho_{\mathcal C}
=(\partial_\beta\log\rho_{\mathcal C})\nabla_\omega\beta$,
and hence
\begin{equation}
\label{eq:conditional_tail_fisher_matrix}
F_\omega^{(\mathcal C)}
=\mathcal I_{\mathcal C}(\beta)\,
\nabla_\omega\beta\,\nabla_\omega\beta^\top.
\end{equation}
Substitution into the tail contribution of Eq.~\eqref{eq:fisher_partition_decomposition} proves Eq.~\eqref{eq:tail_loewner_bound}.
Under~(H2), the conditional tail therefore contributes information through changes in~$\beta$ alone.

To show that this contribution also bounds the effective information, return to the coordinates~$\widetilde\omega$.
Using the invertible Jacobian~$J$ from part~(i) and the identity~$\nabla_\omega\beta=J^\top e_1$, Eq.~\eqref{eq:tail_loewner_bound} becomes
\begin{equation}
\label{eq:tail_bound_beta_coordinates}
F_{\widetilde\omega}
-P_\omega(\mathcal C)\mathcal I_{\mathcal C}(\beta)\,e_1e_1^\top
\succeq0.
\end{equation}
The subtraction changes only the~$\beta\beta$ entry.
Since~$F_{\nu\nu}$ is positive definite, the matrix in Eq.~\eqref{eq:tail_bound_beta_coordinates} is positive semidefinite exactly when its Schur complement is nonnegative.
That complement is
$\mathcal I_{\mathrm{eff}}-P_\omega(\mathcal C)\mathcal I_{\mathcal C}(\beta)$,
which proves Eq.~\eqref{eq:tail_effective_bound}.
Thus, accounting for the unknown remaining controls cannot reduce the effective information below the conditional tail contribution.

Finally, suppose the stationary density is exactly exponential on the fixed tail cell:
$\rho_\infty(\zeta;\omega)=C(\omega)e^{\beta(\omega)\zeta}$ for~$\zeta\le\zeta_0$.
Integrating over~$\mathcal C$ gives the tail mass stated in Eq.~\eqref{eq:tail_bound_exponential}.
Dividing by this mass yields
\begin{equation}
\label{eq:normalized_exponential_tail}
\rho_{\mathcal C}(\zeta;\omega)
=\frac{\rho_\infty(\zeta;\omega)}{P_\omega(\mathcal C)}
=\beta e^{\beta(\zeta-\zeta_0)},
\qquad \zeta\le\zeta_0.
\end{equation}
The amplitude cancels, leaving dependence on the controls only through~$\beta$, so~(H2) holds.
In the variable~$u=\zeta_0-\zeta\ge0$, this is the exponential law of rate~$\beta$.
Its Fisher information is~$\mathcal I_{\mathcal C}(\beta)=\beta^{-2}$ by the canonical calculation in Proposition~\ref{prop:fisher_scaling}; the change of variable is independent of the controls.
Substituting this information into Eq.~\eqref{eq:tail_partition_bound} proves Eq.~\eqref{eq:tail_bound_exponential}.
\end{proof}

Proposition~\ref{prop:fisher_factorization} connects tail sensitivity to the full Fisher matrix.
Its bounds involve the conditional information~$\mathcal I_{\mathcal C}$, which equals~$\beta^{-2}$ for an exactly exponential tail.
The density asymptotic~\eqref{eq:left_tail} alone does not establish this information scaling without additional control of score derivatives and their integrals.

Under~(H2), the tail contribution bounds the effective information from below even when the remaining controls are unknown, by Eq.~\eqref{eq:tail_effective_bound}.
This does not by itself imply divergence in the original control coordinates.
Along regular broadening, vanishing steerability keeps the canonical matrix lower bound bounded, while the Jacobian factor in Eq.~\eqref{eq:fisher_determinant_factorization} offsets the canonical~$\beta^{-2}$ growth in the determinant bound.
Divergence of the full determinant therefore requires additional assumptions on the full~$\beta$ channel and the transverse blocks, developed below.

\begin{remark}[Tail shape and additional sensitivity]
\label{rem:tail_shape_amplitude}
For the exactly exponential tail in Eq.~\eqref{eq:tail_bound_exponential}, the conditional tail shape contributes
$P_\omega(\mathcal C)\beta^{-2}$ to~$F_{\beta\beta}$.
This contribution scales as~$\beta^{-2}$ when the tail mass stays bounded away from zero, and cannot grow faster because~$P_\omega(\mathcal C)\le1$.
Stronger divergence must therefore come from changes in the tail mass or in the conditional distribution outside the tail.
These additional sources of sensitivity motivate the extension~$\gamma\in(2,3]$ in the generalized scaling model~\eqref{eq:fisher_model_exponent}; its rationale and scope are discussed in Appendix~\ref{app:proof_fisher_scaling}.
\end{remark}

\begin{figure}[tp!]
\centering
\includegraphics[width=\linewidth]{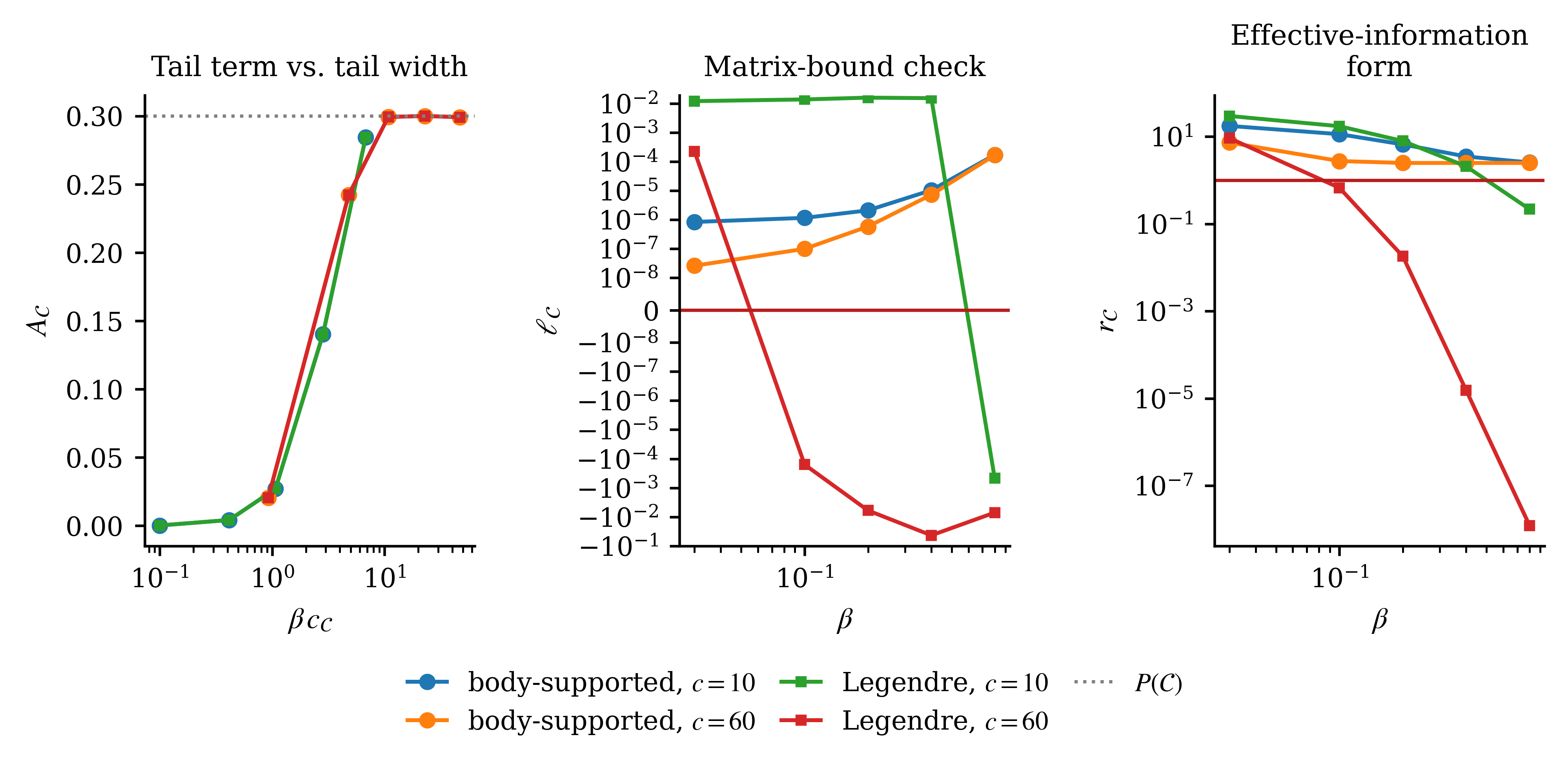}
\caption{Numerical checks of the tail-information bounds.
Circles denote body-supported changes, which preserve the conditional tail shape at fixed~$\beta$ and satisfy~(H2).
Squares denote Legendre polynomial changes, which also alter the conditional tail and violate~(H2).
Left: the scaled tail contribution~$A_{\mathcal C}$ approaches~$P(\mathcal C)\simeq0.30$ as~$\beta c_{\mathcal C}$ grows, where~$c_{\mathcal C}=c-y_0$.
This is a finite-window crossover; at fixed width, $A_{\mathcal C}\to0$ as~$\beta\downarrow0$.
Middle: a negative matrix-bound margin~$\ell_{\mathcal C}$ identifies a violation.
Right: $r_{\mathcal C}<1$ identifies the equivalent failure of the effective-information bound.
The quantities are defined in Eq.~\eqref{eq:tail_channel_plot_statistics}.}
\label{fig:tail_channel_consistency}
\end{figure}

\paragraph{Numerical consistency diagnostic.}
Figure~\ref{fig:tail_channel_consistency} checks the Fisher identities and the role of~(H2) in the tail-information bounds.
We compare two synthetic families with the same reference spectrum, but different ways in which the other controls can change the conditional tail.

In the log-time variable~$y=\log(\tau/\tau_{\min})$, the families take the form
\begin{equation}
\label{eq:tail_channel_diagnostic_family}
q_{\beta,\nu}(y)
=\frac{\exp[-\beta y+\sum_{j=1}^{4}\nu_jh_j(y)]}{Z(\beta,\nu)}
\,\mathbf 1_{[0,c]}(y),
\end{equation}
where~$Z$ normalizes the density and the coefficients~$\nu_j$ control changes specified by the functions~$h_j$.
At~$\nu=0$, both constructions reduce to the finite-window canonical model.
For each reference law, we choose a tail cell~$\mathcal C=[y_0,c]$ containing approximately~$30\%$ of its mass.
In the body-supported construction, all~$h_j$ vanish on~$\mathcal C$: varying~$\nu$ can change the body and tail mass, but leaves the conditional tail shape unchanged at fixed~$\beta$, satisfying~(H2).
In the comparison construction, the~$h_j$ are Legendre polynomials of degrees~$2$--$5$ that also vary inside~$\mathcal C$.
Their coefficients can therefore change the conditional tail shape at fixed~$\beta$, violating~(H2).
The support, cell, and functions remain fixed during parameter differentiation.

We evaluate the Fisher matrices at~$\nu=0$ as covariances of~$(-y,h_1,\ldots,h_4)$, using deterministic quadrature at five values of~$\beta$ between~$0.03$ and~$0.8$ and window widths~$c\in\{10,60\}$.
Coordinate transformations are checked using the auxiliary chart
\begin{equation}
\label{eq:tail_channel_diagnostic_chart}
\beta=\frac{\kappa}{1+\kappa}(1+0.1\nu_1),
\end{equation}
whose coordinates are synthetic rather than calibrated mesoscopic controls.
The plotted summaries are
\begin{equation}
\label{eq:tail_channel_plot_statistics}
\begin{gathered}
A_{\mathcal C}=P(\mathcal C)\mathcal I_{\mathcal C}(\beta)\beta^2,
\qquad
r_{\mathcal C}=\frac{\mathcal I_{\mathrm{eff}}}{P(\mathcal C)\mathcal I_{\mathcal C}(\beta)},\\
\ell_{\mathcal C}
=\frac{\lambda_{\min}\!\left(F_\omega-P(\mathcal C)\mathcal I_{\mathcal C}(\beta)
\nabla_\omega\beta\nabla_\omega\beta^\top\right)}{\|F_\omega\|_2}.
\end{gathered}
\end{equation}
The conditions~$\ell_{\mathcal C}\ge0$ and~$r_{\mathcal C}\ge1$ express the matrix and effective-information forms of the same bound.

The determinant and effective-information identities hold numerically in all~$20$ cases, with a largest residual of order~$10^{-6}$ at a condition number of order~$10^{11}$.
The scalar partition bound~\eqref{eq:tail_partition_bound} holds throughout.
The stronger bounds~\eqref{eq:tail_loewner_bound} and~\eqref{eq:tail_effective_bound} hold in all~$10$ body-supported cases and fail in the same~$5$ of the~$10$ Legendre cases.
Thus, knowing the reference spectrum is insufficient: the stronger bounds can fail when the other controls are allowed to change its conditional tail.

\subsection{Scaling of the full Fisher determinant}
\label{app:fisher_determinant}
As the spectrum broadens, the full stationary law can become more sensitive to~$\beta$ while retaining less information about controls that leave~$\beta$ fixed.
To see how these changes enter the determinant, we first evaluate the effective information about~$\beta$ in Eq.~\eqref{eq:fisher_determinant_factorization}, keeping the transverse factor~$\det F_{\nu\nu}$ explicit.
We then include the coordinate Jacobian to obtain the divergence criterion in the original controls.

\noindent\textbf{Full-channel scaling (H3).}
To connect the scalar and full Fisher criteria, we assume that the modeled information~$\mathcal I(\beta)$ and the full stationary law's information~$F_{\beta\beta}$ have the same scaling exponent along the sequence being studied.
Their prefactors need not coincide.
Write~$\widetilde\omega_n=T(\omega_n)=(\beta_n,\nu_n)$ with~$\beta_n\to0$, and assume
\begin{equation}
\label{eq:full_beta_channel_assumption}
\mathcal I(\beta_n)\sim C_I\beta_n^{-\gamma},
\qquad
\bigl[F_{\widetilde\omega}(\widetilde\omega_n)\bigr]_{\beta\beta}
\sim C_{\mathrm{full}}\beta_n^{-\gamma},
\qquad C_I,C_{\mathrm{full}},\gamma>0.
\end{equation}
The first relation strengthens the generalized scaling model~\eqref{eq:fisher_model_exponent} by specifying an asymptotic prefactor; the model comparison uses~$\gamma\in[2,3]$.
The second assumes the same scaling exponent for the sensitivity of the full stationary law to~$\beta$ at fixed~$\nu$.
For the canonical benchmark, Eq.~\eqref{eq:canonical_fisher_scaling} establishes the first relation exactly with~$C_I=1$ and~$\gamma=2$; matching that rate in the full stationary family remains the additional hypothesis~(H3).

\noindent\textbf{Negligible relative Schur correction (H4).}
Along the sequence in~(H3), assume that $F_{\nu\nu}(\widetilde\omega_n)$ is positive definite for all sufficiently large~$n$ and that
\begin{equation}
\label{eq:fisher_transverse_regularity}
\frac{F_{\beta\nu}F_{\nu\nu}^{-1}F_{\nu\beta}}{F_{\beta\beta}}
\longrightarrow 0,
\qquad \widetilde\omega_n=(\beta_n,\nu_n).
\end{equation}
All blocks are evaluated at~$\widetilde\omega_n$, so~$\nu_n$ may vary along the sequence.
Accounting for the unknown controls~$\nu$ then removes a vanishing fraction of the information about~$\beta$, even if some transverse eigenvalues approach zero.

Write $q=P_\omega(\mathcal C^c)$ for the probability outside the tail cell and consider first the exactly exponential conditional tail of Eq.~\eqref{eq:normalized_exponential_tail}.
When $F_{\nu\nu}$ is positive definite, Eqs.~\eqref{eq:tail_effective_bound} and~\eqref{eq:effective_beta_information} give $(1-q)\beta^{-2}\le\mathcal I_{\mathrm{eff}}\le F_{\beta\beta}$.
If $q\to0$ and $\beta_n^2F_{\beta\beta}\to1$, these bounds give $\mathcal I_{\mathrm{eff}}/F_{\beta\beta}\to1$, which verifies the limit in~(H4).

More generally, under~(H2) the conditional tail law depends only on~$\beta$.
Taking the $\nu\nu$ block of Eq.~\eqref{eq:fisher_partition_decomposition} at fixed~$\beta$ gives
\begin{equation}
\label{eq:transverse_block_decomposition}
F_{\nu\nu}
=\frac{q}{1-q}\,(\nabla_\nu\log q)(\nabla_\nu\log q)^{\top}
+q\,F^{(\mathcal C^c)}_{\nu\nu}.
\end{equation}
The first term in Eq.~\eqref{eq:transverse_block_decomposition} measures changes in the probability of falling outside the tail cell, and the second measures changes in the law conditional on falling there.
As $q\to0$, both terms vanish if $q\|\nabla_\nu\log q\|^2\to0$ and $q\|F^{(\mathcal C^c)}_{\nu\nu}\|_{\mathrm{op}}\to0$. In that case $\det F_{\nu\nu}\to0$.
Keeping the transverse determinant of order one is thus a separate assumption about the stationary family.

\begin{proposition}[Fisher determinant scaling in \texorpdfstring{$\beta$}{beta}-adapted coordinates]
\label{prop:fisher_uncapped_limit}
Let~$\{\omega_n\}\subset\operatorname{int}\mathcal A$ satisfy~$\beta_n=\beta(\omega_n)\to0$, and write~$\widetilde\omega_n=T(\omega_n)=(\beta_n,\nu_n)$ in the coordinates of Eq.~\eqref{eq:beta_control_coordinates}.
Assume the score regularity~(H1), the full-channel scaling~(H3), and the relative Schur condition~(H4) along this same sequence.
Then
\begin{equation}
\label{eq:fisher_beta_determinant_scaling}
\det F_{\widetilde\omega}(\widetilde\omega_n)
\sim C_{\mathrm{full}}\beta_n^{-\gamma}
\det F_{\nu\nu}(\widetilde\omega_n).
\end{equation}
\end{proposition}

\begin{proof}
Dividing Eq.~\eqref{eq:effective_beta_information} by~$F_{\beta\beta}$ and using~(H4) gives $\mathcal I_{\mathrm{eff}}/F_{\beta\beta}\to1$.
By~(H3),
\begin{equation}
\label{eq:effective_information_asymptotic}
\mathcal I_{\mathrm{eff}}(\widetilde\omega_n)
\sim F_{\beta\beta}(\widetilde\omega_n)
\sim C_{\mathrm{full}}\beta_n^{-\gamma}.
\end{equation}
Substitution into the exact factorization~\eqref{eq:fisher_determinant_factorization} proves the determinant scaling.
\end{proof}

A sufficient special case is that the four eigenvalues of~$F_{\nu\nu}$ stay in a fixed interval $[m,M]\subset(0,\infty)$ and $\|F_{\beta\nu}\|\le C_{\mathrm{cross}}$ uniformly along the sequence.
Then
\begin{equation}
\label{eq:fisher_cross_correction_bound}
0\le F_{\beta\nu}F_{\nu\nu}^{-1}F_{\nu\beta}
\le\frac{\|F_{\beta\nu}\|^2}{m}
\le\frac{C_{\mathrm{cross}}^2}{m}.
\end{equation}
Since $F_{\beta\beta}\to\infty$ under~(H3), this bound implies~(H4).
In this special case $m^4\le\det F_{\nu\nu}\le M^4$, so the determinant in the adapted coordinates diverges.
At a point where $F_{\nu\nu}$ is singular, any null direction of this block has zero score variance and hence zero covariance with the $\beta$ score. The full determinant is then zero in both charts.

To pass from the adapted coordinates to the original controls, we use the drift response~$\partial_\kappa\beta$ along regular broadening.

\begin{corollary}[Fisher determinant scaling in the original controls]
\label{cor:fisher_full_control_scaling}
Let~$\{\omega_n\}$ approach a regular broadening limit and satisfy~(H1), (H3), and~(H4) along the same sequence.
Then the determinant obeys Eq.~\eqref{eq:fisher_full_control_scaling}. In particular,
\begin{equation}
\label{eq:fisher_determinant_divergence_criterion}
\det F_\omega(\omega_n)\longrightarrow\infty
\quad\Longleftrightarrow\quad
\frac{\det F_{\nu\nu}(\widetilde\omega_n)}
{\kappa_n^2\,\beta_n^{\gamma-2}}\longrightarrow\infty.
\end{equation}
If this ratio tends to zero, so does the full determinant. If it stays bounded above and away from zero, the full determinant does as well.
\end{corollary}

\begin{proof}
Along regular broadening, $\partial_\beta\Phi(\beta_n;\omega_n)\sim\kappa_n$ by the denominator estimate in the proof of Proposition~\ref{prop:vanishing_parametric_sensitivity}.
The sensitivity formula~\eqref{eq:sensitivity_kappa} therefore yields
\begin{equation}
\label{eq:regular_drift_response_asymptotic}
\partial_\kappa\beta(\omega_n)
=\frac{\beta_n}{\partial_\beta\Phi(\beta_n;\omega_n)}
=\frac{\beta_n}{\kappa_n}(1+o(1)).
\end{equation}
Substituting this estimate and the adapted-coordinate scaling~\eqref{eq:fisher_beta_determinant_scaling} into the determinant factorization gives Eq.~\eqref{eq:fisher_full_control_scaling}.
The ratio in Eq.~\eqref{eq:fisher_determinant_divergence_criterion} is therefore asymptotic to $\det F_\omega(\omega_n)/C_{\mathrm{full}}$.
\end{proof}

With bounded drift, the coordinate Jacobian offsets the canonical growth at~$\gamma=2$, so the full determinant vanishes whenever the transverse determinant vanishes.
For~$\gamma>2$, the full determinant can still diverge while $\det F_{\nu\nu}\to0$ if $\det F_{\nu\nu}/\beta_n^{\gamma-2}\to\infty$.
When $\det F_{\nu\nu}=\Theta(1)$ and the drift is bounded, the full determinant is of finite nonzero order for~$\gamma=2$ and diverges for~$\gamma>2$.

The bounded-drift condition concerns both noise sources.
By Eqs.~\eqref{eq:regular_broadening_balance} and~\eqref{eq:broadening_coeff}, it is equivalent to~$\beta_n C_{2,n}=O(1)$, where~$C_{2,n}$ combines Gaussian diffusion and jump intensity.
If~$\eta_{J,n}$ remains bounded, this reduces to~$\beta_n\eta_{G,n}=O(1)$.

\subsection{Pullback of the tail-channel Fisher information to the controls}
\label{app:scalar_control_response}
Along regular broadening, the tail law becomes more sensitive to a change in~$\beta$, while a unit change in the original control coordinates produces a smaller first-order change in~$\beta$.
To determine how distinguishable nearby tail laws are per control displacement, we combine the tail-channel Fisher information with the response of~$\beta$ in the chosen control coordinates.

For a one-parameter tail-channel family~$\rho_\beta$, with the canonical law~\eqref{eq:canonical_tail_density} as the benchmark, let~$z$ denote the declared control coordinates, and write $\beta(z)$ for the order parameter expressed in those coordinates.
The composed model~$\rho_{\beta(z)}$ depends on the controls only through~$\beta(z)$.
The chain rule gives its FIM in control-parameter space,
\begin{equation}
\label{eq:tail_fisher_pullback}
F^{(\beta)}_z(z)
=
\mathcal{I}(\beta(z))\,
\nabla_z\beta(z)
\nabla_z\beta(z)^{\top}.
\end{equation}
This is the \emph{pullback} of the tail-channel Fisher information through the map~$z\mapsto\beta(z)$: it measures the same tail-channel distinguishability per displacement of the controls, rather than of~$\beta$ itself.
Taking~$z=\omega$ gives the matrix $F^{(\beta)}_\omega$ in the original mesoscopic controls $\omega$.
The next proposition quantifies the balance between tail-channel Fisher information and parametric response, and its proof derives the formula from the score chain rule.

The matrix~$F^{(\beta)}_\omega$ has rank at most one, so its determinant is identically zero in the five-dimensional control-parameter space, even when its nonzero eigenvalue diverges.
It describes only the tail channel represented by~$\rho_\beta$; in general it is not equal to the full matrix~$F_\omega$, because the actual stationary density may also change through directions not determined by~$\beta$.
Equality holds under the closure $\rho_\infty(\zeta;\omega)=\rho_{\beta(\omega)}(\zeta)$, which identifies the full stationary law with the tail-channel model.

\begin{proposition}[Tail-channel Fisher information and its pullback to control-parameter space]
\label{prop:fisher_pullback_balance}
Assume the score regularity (H1) of Appendix~\ref{app:fisher_setting} for the one-parameter tail-channel family.
In the original coordinates $z=\omega$, the matrix~$F^{(\beta)}_\omega$ defined by Eq.~\eqref{eq:tail_fisher_pullback} has rank at most one and sole possible nonzero eigenvalue, the pullback response,
\begin{equation}
\label{eq:fisher_pullback_eigenvalue}
e_\beta(\omega) = \mathcal{I}(\beta)\,\mathcal{G}(\omega)^2.
\end{equation}
Suppose that, along a broadening sequence,
\begin{equation}
\label{eq:fisher_pullback_rates}
\mathcal{I}(\beta)\sim C_I\beta^{-\gamma},
\qquad
\mathcal{G}(\omega)\sim C_G\beta^p,
\qquad C_I,C_G,\gamma,p>0.
\end{equation}
Then
\begin{equation}
\label{eq:fisher_pullback_trichotomy}
e_\beta(\omega) \sim C_I C_G^2\,\beta^{2p-\gamma},
\end{equation}
so the pullback response diverges if $\gamma>2p$, remains of finite nonzero order if $\gamma=2p$, and vanishes if $\gamma<2p$.
For the canonical normalized-tail family, $\mathcal{I}(\beta)=\beta^{-2}$; the proven regular-broadening estimate $\mathcal{G}=O(\beta)$ therefore gives $e_\beta=O(1)$.
Thus, diverging tail-channel Fisher information does not, by itself, imply Fisher divergence in control-parameter space.

Along a regular broadening sequence with $\kappa_n\le\kappa_{\max}$, Proposition~\ref{prop:uniform_vanishing} gives $\mathcal{G}(\omega_n)=\Theta(\beta_n)$.
Under the canonical scaling~\eqref{eq:canonical_fisher_scaling}, or its generalized scaling model in Eq.~\eqref{eq:fisher_model_exponent}, this yields
\begin{equation}
\label{eq:fisher_pullback_regular_scaling}
e_\beta(\omega_n)=\Theta(\beta_n^{2-\gamma}).
\end{equation}
It remains bounded above and away from zero for~$\gamma=2$, and diverges for~$\gamma>2$.
\end{proposition}

\begin{proof}
For the one-parameter family~$\rho_\beta$, the composed model $\rho_{\beta(z)}$ depends on the controls only through~$\beta(z)$.
Hold the observed log rate~$\zeta$ fixed where the density is positive.
We differentiate the density family with respect to its scalar parameter~$\beta$ before evaluating at the control-dependent value~$\beta(z)$.
For each control component~$z_j$, differentiating the logarithm and applying the scalar chain rule gives
\[
\begin{aligned}
\partial_{z_j}\log\rho_{\beta(z)}(\zeta)
&=
\frac{1}{\rho_{\beta(z)}(\zeta)}
\left.\partial_\beta\rho_\beta(\zeta)\right|_{\beta=\beta(z)}
\partial_{z_j}\beta(z)\\
&=
\left.\partial_\beta\log\rho_\beta(\zeta)\right|_{\beta=\beta(z)}
\partial_{z_j}\beta(z).
\end{aligned}
\]
The scalar score factor is the same for every component.
Collecting these identities into a vector yields
\begin{equation}
\label{eq:beta_score_chain_rule}
\nabla_z\log\rho_{\beta(z)}(\zeta)
=
\left.
\partial_\beta\log\rho_\beta(\zeta)
\right|_{\beta=\beta(z)}
\nabla_z\beta(z).
\end{equation}
Under (H1), its Fisher matrix is the expected outer product of this score.
Write $v=\nabla_z\beta$, which is independent of the observed log rate~$\zeta$. It factors out of the expectation, while the expected squared scalar score is~$\mathcal{I}(\beta)$ by Eq.~\eqref{eq:distributional_sensitivity}.
This proves the pullback formula~\eqref{eq:tail_fisher_pullback},
\[
F^{(\beta)}_z=\mathcal{I}(\beta)\,vv^\top.
\]
The outer product $vv^\top$ has rank zero when $v=0$ and otherwise rank one, with nonzero eigenvalue $\|v\|^2$.
Multiplication by $\mathcal{I}(\beta)$ therefore gives the sole possible nonzero eigenvalue~$\mathcal{I}(\beta)\|v\|^2$.
For~$z=\omega$, we have~$v=\nabla_\omega\beta$, recovering $e_\beta=\mathcal{I}(\beta)\mathcal{G}^2$ in Eq.~\eqref{eq:fisher_pullback_eigenvalue}.
Substituting the rates in~\eqref{eq:fisher_pullback_rates} yields
\[
e_\beta \sim C_I C_G^2\beta^{2p-\gamma},
\]
from which the three cases follow by the sign of~$2p-\gamma$.
For the canonical family, $\mathcal{I}(\beta)=\beta^{-2}$; hence $\mathcal{G}=O(\beta)$ implies $e_\beta=\beta^{-2}O(\beta^2)=O(1)$.

For the bounded-drift rate in Eq.~\eqref{eq:fisher_pullback_regular_scaling}, let~$\{\omega_n\}$ be a regular broadening sequence with~$\kappa_n\le\kappa_{\max}$ and write~$\beta_n=\beta(\omega_n)$.
Its common drift floor and compact jump-parameter set allow us to apply Proposition~\ref{prop:uniform_vanishing} with~$\bar\beta=\beta_n$.
Since~$\omega_n\in S(\beta_n)$, its upper and lower bounds give
\[
\frac{\beta_n}{2\kappa_{\max}}
\le\mathcal{G}(\omega_n)\le C\beta_n
\]
for all sufficiently large~$n$.
Thus, $\mathcal{G}(\omega_n)^2=\Theta(\beta_n^2)$; no convergence of $\mathcal{G}(\omega_n)/\beta_n$ to a constant is required.
Combining this rate with the canonical Fisher scaling~\eqref{eq:canonical_fisher_scaling}, or its modeled extension~\eqref{eq:fisher_model_exponent}, yields
\[
e_\beta(\omega_n)
=\mathcal{I}(\beta_n)\mathcal{G}(\omega_n)^2
=\Theta(\beta_n^{-\gamma}\beta_n^2)
=\Theta(\beta_n^{2-\gamma}).
\]
At~$\gamma=2$, the canonical Fisher growth~$\beta_n^{-2}$ is offset by the squared control response of order~$\beta_n^2$, leaving $e_\beta(\omega_n)$ bounded above and away from zero. For~$\gamma>2$, the exponent~$2-\gamma$ is negative and $\beta_n^{2-\gamma}=1/\beta_n^{\gamma-2}\to\infty$.
The generalized scaling model then outweighs the suppression of the control response, and the pullback response diverges.
\end{proof}

Proposition~\ref{prop:fisher_pullback_balance} is the expression in control-parameter space of the sensitivity decoupling of Corollary~\ref{cor:sensitivity_decoupling}.
The pullback response in Eq.~\eqref{eq:fisher_pullback_eigenvalue} is the largest local Fisher response of the modeled tail law per squared unit control displacement, attained along~$\nabla_\omega\beta$ when that gradient is nonzero.
Directions orthogonal to the gradient do not change the scalar model to first order, although they may change the full stationary law.
Thus, diverging tail-channel Fisher information does not, by itself, imply a diverging pullback response.

\subsection{Summary of the Fisher reduction}
\label{app:fisher_synthesis}

Removing the scalar information cap sends the distributional floor~$\beta_{\mathrm{dist}}$ to zero, so the uncapped scalar Fisher criterion favors the broadening limit~$\beta\downarrow0$ (Corollary~\ref{cor:uncapped_scalar_criterion}).
To see when the full Fisher determinant also diverges, consider regular broadening in~$\mathcal A$ with bounded drift, as on the fixed-drift route constructed after Lemma~\ref{lem:regular_broadening_existence}.
Under~(H3)--(H4), the full determinant then has the same order as~$\beta_n^{2-\gamma}\det F_{\nu\nu}$ (Eq.~\eqref{eq:fisher_full_control_scaling}).
For~$\gamma=2$, its order is therefore set by~$\det F_{\nu\nu}$, which measures how much information the stationary law retains about control changes that leave~$\beta$ fixed.
For~$\gamma>2$, broadening contributes a diverging factor, and the full determinant diverges exactly when~$\det F_{\nu\nu}/\beta_n^{\gamma-2}\to\infty$.
This holds if the transverse determinant stays bounded away from zero, and even if it tends to zero more slowly than~$\beta_n^{\gamma-2}$.

Table~\ref{tab:fisher_boundary_summary} also gives the pullback response, which measures how strongly the modeled tail law responds to control changes through~$\beta$.
It is the product of the tail-channel Fisher information and squared steerability.
Along the same broadening routes, squared steerability is of order~$\beta_n^2$.
This offsets the canonical information growth~$\beta_n^{-2}$, leaving the pullback response bounded above and away from zero.
For~$\gamma>2$, the information grows faster and the pullback response diverges.

Reaching the broadening limit also requires relaxing the steerability tolerance.
Under the conditions of Remark~\ref{rem:bounded_floor}, any fixed positive minimum steerability keeps feasible values of~$\beta$ bounded away from zero, even after the scalar information cap is removed.

\begin{table}[tph!]
\centering
\small
\begin{tabularx}{\linewidth}{@{}>{\raggedright\arraybackslash}p{0.30\linewidth}>{\raggedright\arraybackslash}Xcc@{}}
\toprule
\textbf{Quantity monitored} & \textbf{Asymptotic rate and reference}
& $\gamma=2$ & $2<\gamma\le3$ \\
\midrule
Tail-channel Fisher information~$\mathcal I(\beta_n)$
& $\Theta(\beta_n^{-\gamma})$;
Eqs.~\eqref{eq:canonical_fisher_scaling} and~\eqref{eq:fisher_model_exponent}
& $\to\infty$ & $\to\infty$ \\
\addlinespace
Full Fisher determinant~$\det F_\omega$
& Eq.~\eqref{eq:fisher_full_control_scaling}
& $\Theta(\det F_{\nu\nu})$ & $\Theta(\beta_n^{2-\gamma}\det F_{\nu\nu})$ \\
\cmidrule(lr){1-4}
Pullback response~$e_\beta=\mathcal I\mathcal G^2$
& $\Theta(\beta_n^{2-\gamma})$;
Eq.~\eqref{eq:fisher_pullback_regular_scaling}
& $\Theta(1)$ & $\to\infty$ \\
\bottomrule
\end{tabularx}
\caption{Asymptotic Fisher quantities as~$\beta_n\downarrow0$ in the unbounded-support setting.
The last two rows assume regular broadening with~$0<\kappa_0\le\kappa_n\le\kappa_{\max}<\infty$, giving~$\mathcal G=\Theta(\beta_n)$.
The determinant rates assume~(H1), (H3), and~(H4), with $F_{\nu\nu}$ evaluated along the same sequence. The pullback concerns the chosen tail model.
The rates for~$\gamma>2$ use the generalized scaling model.
Here, $\Theta(1)$ means bounded above and away from zero.
The experiments measure the finite-window counterpart of the pullback response (Appendices~\ref{app:finite_fisher_info_control_response} and~\ref{app:finite_window_quality}).}
\label{tab:fisher_boundary_summary}
\end{table}

\section{Finite-window Fisher information}
\label{app:finite_window_fisher}

The experiments fit the canonical tail model over a fixed observation window (Section~\ref{sec:experimental_conventions}).
Conditioning on that window puts a ceiling on the tail-channel Fisher information.
We use the pullback derived in Appendix~\ref{app:scalar_control_response} to bound the resulting sensitivity to control perturbations, and then determine how the window changes the reach--stability proxy front and its exchange reference.

\subsection{Finite-window Fisher information and its pullback response}
\label{app:finite_fisher_info_control_response}

The experiments compare time-scale spectra over a common finite observation window.
To give these comparisons a common measurement model, we condition and renormalize the canonical family~\eqref{eq:canonical_tail_density} on that window, keeping its endpoints fixed independently of the controls.
The resulting finite-window canonical model is fitted in all three experiments to estimate the tail exponent and compute the fitted Fisher information and its reciprocal, Fisher stability (Section~\ref{sec:experimental_conventions}).

We first derive the Fisher information of this model, then use it to adapt the pullback response of Proposition~\ref{prop:fisher_pullback_balance}.
The finite window changes the information entering the pullback, while the chain-rule relation to the controls remains unchanged.

Write $y=\log(\tau/\tau_{\min})\in[0,c]$ for the log time scale, where $c=\log(\tau_{\max}/\tau_{\min})>0$.
The density of the finite-window canonical model is
\begin{equation}
\label{eq:finite_window_tail_density}
\rho_{\beta,c}(y)
=\frac{e^{-\beta y}}{Z_c(\beta)}\,\mathbf 1_{[0,c]}(y),
\qquad
Z_c(\beta)=\int_0^c e^{-\beta y}\,dy
=\frac{1-e^{-\beta c}}{\beta},
\end{equation}
for $\beta>0$, with $Z_c(\beta)\to c$ as~$\beta\downarrow0$.
This is a one-parameter exponential family with natural parameter $-\beta$ and sufficient statistic~$y$~\citep{nielsen2020informationgeometry}.
The model mean is the expected log time scale under this density for a specified value of~$\beta$.
Differentiating~$Z_c$ with respect to~$\beta$, with~$c$ fixed, gives $Z_c'(\beta)=-\int_0^c y e^{-\beta y}\,dy$.
Hence,
\begin{equation}
\label{eq:finite_window_mean}
\begin{aligned}
m_c(\beta)
&=\mathbb E_{\beta,c}[y]
 =\frac{\int_0^c y e^{-\beta y}\,dy}{Z_c(\beta)}
 =-\partial_\beta\log Z_c(\beta)\\
&=\frac1\beta-\frac{c}{e^{\beta c}-1},
\qquad \beta>0.
\end{aligned}
\end{equation}

Let~$\mathcal I_c(\beta)$ denote its Fisher information with respect
to~$\beta$, with the window width~$c$ held fixed, as in
Definition~\ref{def:distributional_sensitivity}.
Since $\log\rho_{\beta,c}(y)=-\beta y-\log Z_c(\beta)$ on the
window, its score is
\[
\partial_\beta\log\rho_{\beta,c}(y)
=-y-\partial_\beta\log Z_c(\beta)=m_c(\beta)-y.
\]
Fisher information is the expected square of this score. Here the
score is the negative of~$y$ centered at its model mean, so
\begin{equation}
\label{eq:empirical_fisher_variance}
\mathcal I_c(\beta)
=\mathbb E_{\beta,c}\!\left[
  \bigl(\partial_\beta\log\rho_{\beta,c}(y)\bigr)^2\right]
=\mathbb E_{\beta,c}\!\left[(y-m_c(\beta))^2\right]
=\operatorname{Var}_{\beta,c}(y).
\end{equation}
This equality with the variance of~$y$ is a property of the specified family and parametrization, not of Fisher information in general~\citep{nielsen2020informationgeometry}.
The sample variance~$\widehat V$ estimates this population information when the family describes the observations; outside the family it remains an empirical measure of spread.

We next ask how changing~$\beta$ shifts the model mean.
Relating this shift to Fisher information connects distributional sensitivity to an observable statistic and explains how the mean can be used to fit~$\beta$.
The derivative~$m_c'(\beta)=\mathrm d m_c(\beta)/\mathrm d\beta$ measures how this expected log time scale changes as~$\beta$ varies, with both observation endpoints, and hence~$c$, held fixed.
It is a response of the model mean, not a derivative of the observed sample mean.
The interval is fixed and bounded, so differentiation can be taken under the moment integral.
Using $\partial_\beta\rho_{\beta,c} = \rho_{\beta,c}\,\partial_\beta\log\rho_{\beta,c}$ gives
\begin{equation}
\label{eq:finite_window_mean_response}
\begin{aligned}
m_c'(\beta)
&=\int_0^c y\,\partial_\beta\rho_{\beta,c}(y)\,dy\\
&=\mathbb E_{\beta,c}\!\left[y\bigl(m_c(\beta)-y\bigr)\right]\\
&=m_c(\beta)^2-\mathbb E_{\beta,c}[y^2]
 =-\operatorname{Var}_{\beta,c}(y)
 =-\mathcal I_c(\beta)<0.
\end{aligned}
\end{equation}
Thus, increasing~$\beta$ decreases the expected log time scale, and Fisher information gives the magnitude of that local response.

For observations with sample mean~$\overline y$, consider the fit
obtained by maximizing the sum of their log densities over
$\beta\ge0$. For independent observations, this is the usual
maximum-likelihood fit~\citep{lehmann1998theory}.
If the maximizer satisfies~$\widehat\beta_T>0$, it lies away from
the parameter boundary, so the derivative of this objective
vanishes. The average score over the observations is
$m_c(\beta)-\overline y$; setting it to zero matches the model mean
in Eq.~\eqref{eq:finite_window_mean} to the observed sample mean:
\begin{equation}
\label{eq:tail_mean_matching}
\overline y=m_c(\widehat\beta_T).
\end{equation}
Strict decrease of~$m_c$ makes an interior fit unique and implies
that a larger sample mean gives a smaller fitted exponent.
For fitting, we include the continuous extension at~$\beta=0$:
the uniform density on~$[0,c]$, with mean~$m_c(0)=c/2$.
A sample mean at or above~$c/2$ therefore makes
the average score nonpositive throughout~$\beta\ge0$, giving the
boundary fit~$\widehat\beta_T=0$. This is a boundary estimate in the
finite-window canonical model, not an operating configuration with~$\beta=0$
in the underlying dynamics.

To determine how the finite window changes the broadening-edge behavior, we now evaluate the variance in Eq.~\eqref{eq:empirical_fisher_variance} explicitly as a function of~$\beta$ and~$c$.
The mean-response identity \eqref{eq:finite_window_mean_response} lets us do this by differentiating the known mean~\eqref{eq:finite_window_mean}.
The same Fisher information therefore has the following closed form for~$\beta>0$, together with its broadening limit:
\begin{equation}
\label{eq:finite_window_information}
\mathcal I_c(\beta)
=\frac1{\beta^2}
-\frac{c^2e^{\beta c}}{(e^{\beta c}-1)^2},
\qquad
\lim_{\beta\downarrow0}\mathcal I_c(\beta)=\frac{c^2}{12}.
\end{equation}
At fixed~$c$, the small parameter is~$\beta c$.
Expanding the exponentials in the second term and dividing their Taylor series gives
\[
\frac{c^2e^{\beta c}}{(e^{\beta c}-1)^2}
=\frac1{\beta^2}-\frac{c^2}{12}
  +\frac{\beta^2c^4}{240}+O(\beta^4c^6).
\]
The two~$\beta^{-2}$ terms therefore cancel in
Eq.~\eqref{eq:finite_window_information}, leaving
\begin{equation}
\label{eq:finite_window_information_small_beta}
\mathcal I_c(\beta)
=\frac{c^2}{12}-\frac{\beta^2c^4}{240}
+O(\beta^4c^6),
\qquad \beta\downarrow0\quad(c\text{ fixed}).
\end{equation}
This finite limit also follows from the variance identity: the density tends to the uniform law on~$[0,c]$, whose variance is
\[
\frac1c\int_0^c\left(y-\frac c2\right)^2\,dy=\frac{c^2}{12}.
\]

The dimensionless width $\beta c$ describes the crossover.
For $\beta c\gg1$, the second term in Eq.~\eqref{eq:finite_window_information} is small relative to the first, and $\mathcal I_c(\beta)\simeq\beta^{-2}$.
At the opposite limit, Eq.~\eqref{eq:finite_window_information_small_beta} shows that reciprocal information approaches~$12/c^2$, so the Fisher stability remains positive at fixed window width.
Removing a cap on $\mathcal I_c$ does not remove this window: the scalar divergence in Corollary~\ref{cor:uncapped_scalar_criterion} concerns the unbounded family.

\subsubsection{Pullback response to control perturbations for the finite-window model}
\label{app:pullback_response_finite-window}

Appendix~\ref{app:scalar_control_response} derives the pullback response by combining tail-channel Fisher information with the response of~$\beta$ to the controls.
Here, we apply that construction to the finite-window canonical model~\eqref{eq:finite_window_tail_density} used in the experiments.
The corollary below combines its finite information ceiling with a bound on the control response to show that the pullback response vanishes near the broadening edge.
This provides the theoretical counterpart of the measured product of fitted information and squared directional response in Section~\ref{sec:empirical_decoupling}.

In Eq.~\eqref{eq:tail_fisher_pullback}, we replace~$\mathcal I$ by the finite-window information~$\mathcal I_c$ of Eq.~\eqref{eq:finite_window_information}.
Denote the resulting matrix by~$F^{(\beta)}_{z,c}$; the subscript~$c$ records the finite observation window.
Its rank remains at most one.
The response bound below must hold in the same declared chart~$z$ as the derivatives in the pullback and the control perturbations.

\begin{corollary}[Passive attenuation of the finite-window tail channel]
\label{cor:finite_support_passive_attenuation}
Let $\rho_{\beta,c}$ be the density of the finite-window canonical model in
Eq.~\eqref{eq:finite_window_tail_density}, with fixed
$\tau_{\min}>0$ and $c>0$ independent of the controls, and
$\beta>0$. Its information~$\mathcal I_c(\beta)$ is strictly
decreasing, with supremum~$c^2/12$ approached as~$\beta\downarrow0$
and not attained at any positive~$\beta$.
In any declared control chart $z$ for which
$\|\nabla_z\beta\|\le C\beta$ near the broadening edge, the finite-window pullback response, the sole
possible nonzero eigenvalue of~$F^{(\beta)}_{z,c}$ obtained from
Eq.~\eqref{eq:tail_fisher_pullback} with~$\mathcal I=\mathcal I_c$, obeys
\begin{equation}
\label{eq:finite_support_pullback_attenuation}
e_{\beta,c}(z)
=\mathcal I_c(\beta)\|\nabla_z\beta\|^2
\le\frac{c^2C^2}{12}\,\beta^2
\longrightarrow0.
\end{equation}
\end{corollary}

\begin{proof}
We first establish the information ceiling used in the bound.
With~$x=\beta c/2>0$, differentiating
Eq.~\eqref{eq:finite_window_information} gives
\[
\mathcal I_c'(\beta)
=\frac{c^3}{4}\left(\frac{\cosh x}{\sinh^3x}-\frac1{x^3}\right).
\]
This derivative is negative because~$\sinh^3x>x^3\cosh x$.
To verify the inequality, differentiate the logarithm of their ratio:
\[
\frac{\mathrm d}{\mathrm dx}
\log\frac{\sinh^3x}{x^3\cosh x}
=\frac{x(3+2\sinh^2x)-3\sinh x\cosh x}
       {x\sinh x\cosh x}.
\]
The numerator vanishes at zero and has derivative
$4\sinh x\,(x\cosh x-\sinh x)>0$ for~$x>0$:
the expression in parentheses also vanishes at zero and has
derivative~$x\sinh x>0$. The ratio therefore increases from its
limit~$1$ at zero, proving the inequality.
Together with the limit in
Eq.~\eqref{eq:finite_window_information_small_beta}, strict decrease
gives~$0<\mathcal I_c(\beta)<c^2/12$ for~$\beta>0$.

Equation~\eqref{eq:tail_fisher_pullback}, with~$\mathcal I=\mathcal I_c$,
gives a matrix~$F^{(\beta)}_{z,c}$ of rank at most one, with sole
possible nonzero eigenvalue
$\mathcal I_c(\beta)\|\nabla_z\beta\|^2$.
Multiplying the information ceiling by the assumed squared
gradient bound gives
Eq.~\eqref{eq:finite_support_pullback_attenuation}.
\end{proof}

The finite window changes two behaviors summarized for unbounded support in Table~\ref{tab:fisher_boundary_summary}.
The tail-channel Fisher information no longer diverges, but it still increases monotonically toward the broadening edge, where it approaches its supremum~$c^2/12$.
Thus, the scalar Fisher criterion favors the same broadening limit~$\beta\downarrow0$ as in the unbounded model.
The pullback response differs for the same reason.
In the canonical unbounded case it stays bounded, because the divergence of the information compensates for the vanishing response of~$\beta$; on a finite window the information saturates, so the pullback response tends to zero under the stated bound.
Table~\ref{tab:finite_window_fisher_summary} summarizes these finite-window conclusions.

We call this \emph{passive attenuation}. Near the broadening edge, a small change of the controls moves the tail law less and less.
It does not guarantee control, because the weakening acts in both directions: unwanted perturbations of the controls have less effect on the tail law, but so do the adjustments applied to correct it.
The pullback-response result therefore is not informative about how quickly a regime can be recovered or whether a feedback loop is stable, and it covers only changes that act through~$\beta$ in the tail model.

\begin{table}[tbp]
\centering
\small
\begin{tabularx}{\linewidth}{@{}>{\raggedright\arraybackslash}p{0.31\linewidth}>{\raggedright\arraybackslash}p{0.23\linewidth}>{\raggedright\arraybackslash}X@{}}
\toprule
\textbf{Quantity monitored} & \textbf{Broadening limit} & \textbf{Interpretation} \\
\midrule
Tail-channel Fisher information~$\mathcal I_c(\beta)$
& $\uparrow c^2/12$
& Sensitivity to~$\beta$ approaches a finite ceiling. \\
\addlinespace
Pullback response~$e_{\beta,c}=\mathcal I_c\|\nabla_z\beta\|^2$
& $O(\beta^2)\to0$
& Tail sensitivity to control parameters vanishes in the declared chart. \\
\cmidrule(lr){1-3}
Full Fisher determinant
& Not determined by the tail model
& Requires the remaining distributional response channels. \\
\bottomrule
\end{tabularx}
\caption{Behavior as $\beta\downarrow0$ on a finite observation window of fixed logarithmic width~$c$.
The second row assumes $\|\nabla_z\beta\|\le C\beta$ in the same control chart used for the pullback (Corollary~\ref{cor:finite_support_passive_attenuation}).
The full Fisher determinant is distinct from the pullback response, since it is not determined by the conditional tail model and is not estimated in the finite-window model considered here.}
\label{tab:finite_window_fisher_summary}
\end{table}

\subsection{Finite-window front and relative exchange rate}
\label{app:finite_window_quality}

The finite observation window changes the theoretical reach--stability front and makes its relative exchange rate depend on the dynamical regime.
We derive these changes for the finite-window canonical model, retaining the reach proxy $\mathcal R_N$.
The resulting front and relative exchange rate provide theoretical references for the measurements in Section~\ref{sec:empirical_pareto_navigation}; their estimation and uncertainty are described in Appendix~\ref{app:empirical_front_exchange}.

We use the finite-window Fisher stability~$\mathcal S_{\mathrm F,c}$ with the information in Eq.~\eqref{eq:finite_window_information}, and the logarithmic reach~$\mathcal R_N$ of Eq.~\eqref{eq:log_reach_objective}.
These two objectives give the curve
\begin{equation}
\left(\mathcal S_{\mathrm F,c}(\beta),\mathcal R_N(\beta)\right)
=\left(\frac1{\mathcal I_c(\beta)},\frac{A_N}{\beta}\right).
\end{equation}
The stability coordinate increases strictly with~$\beta$, while the reach proxy decreases, so every feasible order parameter still gives a nondominated point.
At fixed sample budget~$N$ and finite-sample fluctuation index~$\alpha$ (Section~\ref{sec:phase_learnability}),
\begin{equation}
\log\mathcal R_N
=\log\log N-\log\kappa_\alpha-\log\beta.
\end{equation}
Thus, $\kappa_\alpha$ sets the reach scale but cancels from relative changes between operating points.
No estimate of~$\alpha$ is needed for this exchange reference, provided the same concentration regime applies at the compared points.
If~$\alpha$ varies, the change in $\log\kappa_\alpha$ also contributes; predicting the size of the learnability window or its scaling with sample budget likewise requires specifying that regime.
Let $\gamma_c(\beta)$ denote the Fisher stability elasticity, the relative change in finite-window Fisher stability per relative change in~$\beta$.
With~$\alpha$ held fixed, the relative exchange rate follows by the chain rule:
\begin{equation}
\label{eq:finite_window_exchange_reference}
\gamma_c(\beta)
=-\frac{\mathrm d\log\mathcal I_c}{\mathrm d\log\beta},
\qquad
\frac{\mathrm d\log\mathcal R_N}
     {\mathrm d\log\mathcal S_{\mathrm F,c}}
=-\frac1{\gamma_c(\beta)}.
\end{equation}
The relative exchange rate is therefore no longer constant along the front.
For $\beta c\gg1$, $\gamma_c\to2$ and the canonical rate $-1/2$ of Eq.~\eqref{eq:exchange_rate} is recovered.
For the opposite limit, we use the small-$\beta$ expansion in Eq.~\eqref{eq:finite_window_information_small_beta} at fixed~$c$.
Taking its reciprocal gives the stability expansion; applying $\gamma_c=-\beta\mathcal I_c'/\mathcal I_c$ gives the Fisher stability elasticity:
\begin{equation}
\mathcal S_{\mathrm F,c}
=\frac{12}{c^2}+\frac35\beta^2+O(\beta^4c^2),
\qquad
\gamma_c(\beta)=\frac{\beta^2c^2}{10}+O(\beta^4c^4).
\end{equation}
Thus, replacing only the Fisher coordinate makes the relative exchange rate more negative toward the broadening edge: stability approaches a positive floor while the retained reach proxy continues to grow.
It does not by itself imply saturation of reach.
The requirement construction of Section~\ref{sec:pareto_navigation} continues to apply to this monotone proxy curve.
A stability requirement $s_{\rm req}>12/c^2$ gives the lower threshold $\beta_S=\mathcal I_c^{-1}(1/s_{\rm req})$; a smaller requirement adds no restriction.
The existing feasibility and steerability constraints still determine which order parameters are available.

\section{Definition and numerical estimation of the maximal conditional Lyapunov exponent}
\label{app:lyapunov_estimation}

\subsection{Definition at a frozen checkpoint}
\label{app:lyapunov_definition}

Lyapunov exponents describe the exponential growth or decay of infinitesimal state perturbations in recurrent networks~\citep{kadmon2015transition,engelken2023lyapunov,clark2026lyapunov}.
In an input-driven network, distinct dynamical regimes can coexist under the same drive~\citep{ceni2020multistability}, and a change of input can suppress chaos at fixed weights~\citep{rajan2010stimulus}.
We therefore specify the regime and driving law for each measurement.

Fix a trained configuration~$\vartheta$ of Eq.~\eqref{eq:multi_gate_update}, with optimizer updates and parameter actuation disabled.
We perturb the initial recurrent state while driving the reference and perturbed trajectories with the same input realization, the convention defining the \emph{conditional} Lyapunov exponent~\citep{pecora1991driving}.
Along the reference trajectory, let $\mathcal J_t(\vartheta)=\partial h_t/\partial h_{t-1}$ be the full state Jacobian at time~$t$, including the state dependence of the gates.
An infinitesimal displacement then evolves as $\delta h_t=\mathcal J_t(\vartheta)\,\delta h_{t-1}$.

We assume an ergodic stationary law of the joint state and driving process for which the following limit exists almost surely and is finite.
The maximal conditional Lyapunov exponent is the asymptotic logarithmic growth rate per recurrent step~\citep{viana2014lectures,pecora1991driving},
\begin{equation}
\label{eq:lyapunov_definition}
\chi_{\max}(\vartheta)
=
\lim_{t\to\infty}\frac{1}{t}
\log\bigl\|\mathcal{J}_t(\vartheta)\cdots
\mathcal{J}_1(\vartheta)\bigr\|_2.
\end{equation}
The induced Euclidean operator norm gives the largest amplification over unit initial perturbations. The exponent is the same for almost every trajectory sampled from this regime.

\subsection{Estimation from tangent perturbations}

We estimate the exponent in Eq.~\eqref{eq:lyapunov_definition} by propagating and repeatedly normalizing tangent vectors along trajectories drawn under the task's driving law~\citep{engelken2023lyapunov}.

\paragraph{Full state derivative and tangent propagation.}
The implementation evaluates the Jacobian--vector product analytically.
Write $c_t=\tanh(W_hx_t+U_hh_{t-1}+b_h)$ for the candidate state and $D_hs_t=\partial s_t/\partial h_{t-1}$ for the derivative of the implemented gate.
Differentiating Eq.~\eqref{eq:multi_gate_update} at fixed input and parameters gives, for any state direction~$v$,
\begin{equation}
\label{eq:lyapunov_full_tangent_product}
\begin{aligned}
\mathcal J_t v
={}&(1-s_t)\odot v
  +s_t\odot(1-c_t^{\odot2})\odot(U_hv)\\
 &+(c_t-h_{t-1})\odot(D_hs_t\,v).
\end{aligned}
\end{equation}
Here, $c_t^{\odot2}$ denotes the elementwise square. The three terms
retain direct state retention, recurrent candidate feedback and
state-dependent gate feedback. The gate derivative includes the
fixed lower gate bound used to enforce the transport ceiling.

For each input trajectory, we generate independent initial perturbation vectors by drawing their components independently from a standard normal distribution. We then divide each vector by its Euclidean norm, obtaining a unit vector that specifies the initial perturbation direction.
After state washout, every recurrent step applies
\begin{equation}
\label{eq:lyapunov_tangent_normalization}
w_t=\mathcal J_t v_{t-1},
\qquad r_t=\|w_t\|_2,
\qquad v_t=\frac{w_t}{r_t}.
\end{equation}
Before collecting growth measurements, we propagate and renormalize these vectors for a preliminary interval, called the tangent warm-up. Its purpose is to reduce the influence of the randomly chosen initial directions. Growth during this interval is excluded from the exponent estimate. The measurement phase then continues from the vectors reached at the end of warm-up.
Normalization preserves the logarithmic growth of the corresponding unnormalized perturbation: starting from a
unit vector~$v_0$, over any subsequent~$m$ steps,
\begin{equation}
\label{eq:lyapunov_accumulated_growth}
\sum_{t=1}^{m}\log r_t
=\log\|\mathcal J_m\cdots\mathcal J_1v_0\|_2.
\end{equation}
Under the ergodic assumptions of Appendix~\ref{app:lyapunov_definition}, a generic initial direction with a component in the leading Lyapunov subspace has the maximal asymptotic growth rate.
At finite duration, the growth along this direction need not equal the operator-norm growth in Eq.~\eqref{eq:lyapunov_definition}.

\paragraph{Reporting window and aggregation.}
Index the~$T$ scored steps after both warm-ups by $t=1,\ldots,T$.
For input trajectory~$i$ and initial orientation~$a$, the reported
estimate averages the logarithmic stretches over the final half,
\begin{equation}
\label{eq:lyapunov_late_window_estimator}
\widehat\chi_{i,a}
=\frac{1}{|\mathcal W|}\sum_{t\in\mathcal W}\log r_{t,i,a},
\qquad
\mathcal W=\{\lfloor T/2\rfloor+1,\ldots,T\}.
\end{equation}
Full-window cumulative means and block means are retained for the convergence diagnostics.
Gate rates used for the matched spectral measurements are accumulated over exactly the same late window on each input trajectory, once per trajectory.

There are $R$ independent input trajectories and $O$ initial
orientations per trajectory. The orientations share the same input
and state history, and are averaged before estimating variability
across trajectories:
\begin{equation}
\label{eq:lyapunov_trajectory_aggregation}
\widehat\chi_i=\frac1O\sum_{a=1}^{O}\widehat\chi_{i,a},
\qquad
\widehat\chi_{\max}=\frac1R\sum_{i=1}^{R}\widehat\chi_i,
\qquad
\operatorname{SE}(\widehat\chi_{\max})
=\sqrt{\frac{\sum_{i=1}^{R}(\widehat\chi_i-\widehat\chi_{\max})^2}
                   {R(R-1)}}.
\end{equation}
The standard error describes input-trajectory variability at the
fixed checkpoint. The orientations are not additional independent
replicates; inference across trained networks retains the whole-seed
design of Appendix~\ref{app:pareto_navigation_details}. All exponents
are logarithmic growth rates per recurrent step.

\paragraph{Convergence and sign diagnostics.}
The computation checks agreement between the third and fourth
quarters of the scored interval, between the final two blocks and
the preceding two blocks, and between the full-window cumulative
mean and the first-half cumulative mean. It also checks the spread
of the late-window growth estimates across initial orientations.
Each discrepancy is assessed by its maximum over input trajectories.
With at least four complete blocks, all four checks must be within
the tolerance
\begin{equation}
\label{eq:lyapunov_numerical_tolerance}
\delta_\chi=\max\{10^{-6},\,0.05|\widehat\chi_{\max}|\}
\end{equation}
for the numerical convergence diagnostic to pass. Agreement across
orientations concerns their growth estimates, rather than geometric
alignment of the vectors themselves.

The sign is assessed on the interval $\widehat\chi_{\max}\pm\rho$,
where the radius~$\rho$ is the largest of the four discrepancies above
and of twice the standard error. This interval is a numerical
diagnostic, not a confidence interval. A positive or negative sign is
classified as numerically resolved only when the convergence checks
pass and the interval lies wholly above~$10^{-6}$ or
below~$-10^{-6}$, respectively. When the checks pass and the interval
lies within~$\pm10^{-6}$, the exponent is reported as within the
numerical margin. All remaining cases are unresolved.

\section{Memory and temporal reach in a solvable case}
\label{app:memory_reach}

The main text uses the word memory informally
(Section~\ref{sec:phase_learnability}) and reads the memory of a
trained network as a proxy for its temporal reach.
This appendix first separates three notions that are easily conflated: the time scales of the dynamics, the memory of the state, and temporal reach of the learning dynamics.
It then solves a special case of the model in which the autocorrelation of the state and the coupling envelope are controlled by the same mixture of time scales, relates the result to temporal reach and outlines a possible extension to auto-mutual information.
Finally, it states the limits of the solvable case and what the experiments presented in this paper can support beyond the solvable case.

\paragraph{Time scales, memory, and temporal reach.}
Dynamics organized over multiple time scales is a classical subject that is common to complex systems in many
fields, from climate to neural systems and the economy~\citep{boossbavnbek2024multiplicity,kuehn2015multiple}.
Here, we focus on the time-scale spectrum associated with artificial neurons in gated RNNs.

Memory is a property of the state's evolution: it usually describes how long the state retains information about its own past or about past inputs.
The literature contains several definitions.
They include autocorrelation, whose lack of summability defines long memory~\citep{beran1994statistics}; auto-mutual information, which also captures nonlinear dependence~\citep{fraser1986independent}; memory capacity~\citep{dambre2012information}; and the Fisher memory of the state about past inputs~\citep{ganguli2008memory}.
A broad time-scale spectrum does not by itself imply a long memory in any of them. Slow neurons that the input does not excite, or that the observable does not read, leave no trace, and different measures can decay at different rates.

Temporal reach~\citep{livi2026learnability} is a property of SGD-based learning: it is the largest lag at which a dependence remains detectable from $N$~samples.
It follows from the time-scale spectrum generated by the neural network and the optimizer during the late-training phases.
Memory and reach are thus two consequences of the spectrum, each under its own assumptions, and neither is a special case of the other.

The solvable case below shows how they are related when both can be computed.

\paragraph{Autocorrelation and temporal reach in a solvable case.}
The solvable case isolates the retention of the state by per-neuron
gates. It lets us compute the neuronal and population autocorrelations
and identify when a broad time-scale spectrum produces non-summable
memory.

\begin{proposition}[State autocorrelation and the time-scale spectrum]
\label{prop:state_autocorrelation}
Consider Eq.~\eqref{eq:multi_gate_update} at fixed parameters, with
constant gates $s_{t,q}=s_q\in(0,1)$ independent of the state and
input, no recurrent coupling in the candidate state ($U_h=0$), and
inputs that are independent and identically distributed in time.
Writing $a_q=1-s_q$ and
$\xi_{q,t}=\tanh\bigl((W_hx_t+b_h)_q\bigr)$, each neuron obeys
\begin{equation}
\label{eq:solvable_recursion}
h_{q,t}=a_q\,h_{q,t-1}+(1-a_q)\,\xi_{q,t}.
\end{equation}
Assume $\operatorname{Var}(\xi_{q,t})>0$ for every~$q$ and consider
the stationary causal solution of this recursion. The gates may
differ across neurons, and the drives may be correlated across
neurons while remaining independent in time. Define
$\tau_q=-1/\log a_q$. Then:
\begin{enumerate}[label=(\roman*),leftmargin=2.2em]
\item \emph{Neurons.} For every neuron~$q$ and every integer lag
$\ell\ge0$, the normalized autocorrelation equals the transport factor:
\begin{equation}
\label{eq:neuron_autocorrelation}
\operatorname{Corr}(h_{q,t},h_{q,t-\ell})=a_q^\ell=e^{-\ell/\tau_q}.
\end{equation}
\item \emph{Population.} The population average of these
normalized autocorrelations is
\begin{equation}
\label{eq:population_autocorrelation}
\bar\phi_H(\ell)=\frac1H\sum_{q=1}^{H}e^{-\ell/\tau_q}.
\end{equation}
In a continuum population description with the time-scale density
$p_\infty$ of Section~\ref{sec:stationary_model}, it becomes
$\bar\phi(\ell)=\int_0^\infty e^{-\ell/\tau}\,p_\infty(\tau)\,d\tau$.
The tail~\eqref{eq:timescale_pushforward} then gives
\begin{equation}
\label{eq:autocorrelation_power_law}
\bar\phi(\ell)\sim C\,\Gamma(\beta)\,\ell^{-\beta},
\qquad \ell\to\infty,
\end{equation}
where $\Gamma(\cdot)$ is the Euler gamma function.
\item \emph{Summability.} In the continuum description of part~(ii),
the integrated population autocorrelation is
\begin{equation}
\label{eq:integrated_autocorrelation}
1+2\sum_{\ell=1}^{\infty}\bar\phi(\ell)
=\int_0^\infty\coth\left(\frac{1}{2\tau}\right)\,p_\infty(\tau)\,d\tau,
\end{equation}
which is finite if and only if the mean time scale is finite. Under
the tail~\eqref{eq:timescale_pushforward}, the autocorrelation is
summable for $\beta>1$ and not summable for $0<\beta\le1$.
\item \emph{Ordering.} For the time-scale laws induced by the canonical
family~\eqref{eq:canonical_tail_density} and by the finite-window canonical
model~\eqref{eq:finite_window_tail_density} on a common fixed window, $\bar\phi(\ell)$ is
strictly decreasing in~$\beta$ at every integer lag $\ell\ge1$.
\end{enumerate}
\end{proposition}

\begin{proof}
(i) Iterating Eq.~\eqref{eq:solvable_recursion} $\ell$~times gives
$h_{q,t}=a_q^\ell h_{q,t-\ell}+(1-a_q)\sum_{j=0}^{\ell-1}a_q^j\xi_{q,t-j}$.
The drives in the sum are independent of~$h_{q,t-\ell}$, which depends
only on the inputs up to time~$t-\ell$. Hence
$\operatorname{Cov}(h_{q,t},h_{q,t-\ell})
=a_q^\ell\operatorname{Var}(h_{q,t-\ell})$, and stationarity gives
Eq.~\eqref{eq:neuron_autocorrelation}. The variance is finite because
$\tanh$ is bounded; stationarity and independence also give
$\operatorname{Var}(h_{q,t})
=\frac{1-a_q}{1+a_q}\operatorname{Var}(\xi_{q,t})>0$.
The state Jacobian is diagonal with entries~$a_q$, so the transport
factor at lag~$\ell$ is the retention product~$a_q^\ell$, with no
recurrent correction. The drive is not linearized and no Gaussian
statistics are assumed.

(ii) Equation~\eqref{eq:population_autocorrelation} averages~(i), and
its continuum form replaces the empirical population of time scales
by a density, as for the envelope~\citep{livi_anticollapse}.
For $\ell>0$, set $u=\ell/\tau$, so that
$\tau=\ell/u$ and $d\tau=-\ell u^{-2}\,du$.
The limits $\tau\downarrow0$ and $\tau\to\infty$ correspond to
$u\to\infty$ and $u\downarrow0$, respectively. Hence
\begin{equation}
\label{eq:autocorrelation_tail_integral}
\begin{aligned}
\int_0^\infty e^{-\ell/\tau}\,C\tau^{-1-\beta}\,d\tau
&=C\int_\infty^0 e^{-u}
  \left(\frac{\ell}{u}\right)^{-1-\beta}
  \left(-\frac{\ell}{u^2}\right)\,du\\
&=C\int_0^\infty e^{-u}
  \left(\frac{\ell}{u}\right)^{-1-\beta}
  \frac{\ell}{u^2}\,du\\
&=C\int_0^\infty e^{-u}
  \ell^{-1-\beta}u^{1+\beta}\,\ell u^{-2}\,du\\
&=C\,\ell^{-\beta}\int_0^\infty e^{-u}u^{\beta-1}\,du\\
&=C\,\Gamma(\beta)\,\ell^{-\beta}.
\end{aligned}
\end{equation}
The final integral is the defining integral of the Euler gamma
function, which converges for $\beta>0$.
For any prescribed relative error, the tail asymptotic bounds
$p_\infty(\tau)$ by the corresponding multiples of
$C\tau^{-1-\beta}$ for all~$\tau\ge T$ with~$T$ sufficiently large.
The part of the probability mixture below~$T$ contributes at most
$e^{-\ell/T}$, and the power-law comparison integral below~$T$ is
also exponentially small in~$\ell$. These bounds give
Eq.~\eqref{eq:autocorrelation_power_law}.

(iii) For each~$\tau>0$, the ratio $e^{-1/\tau}$ lies in $(0,1)$,
so the geometric-series identity
$\sum_{\ell=1}^{\infty}r^\ell=r/(1-r)$ applies. Thus
\begin{equation}
\label{eq:single_timescale_correlation_sum}
\begin{aligned}
1+2\sum_{\ell\ge1}e^{-\ell/\tau}
&=1+\frac{2e^{-1/\tau}}{1-e^{-1/\tau}}\\
&=\frac{1+e^{-1/\tau}}{1-e^{-1/\tau}}\\
&=\frac{e^{1/(2\tau)}+e^{-1/(2\tau)}}
        {e^{1/(2\tau)}-e^{-1/(2\tau)}}\\
&=\frac{\cosh(1/(2\tau))}{\sinh(1/(2\tau))}\\
&=\coth\left(\frac{1}{2\tau}\right).
\end{aligned}
\end{equation}
The exponential ratio follows by multiplying its numerator and
denominator by $e^{1/(2\tau)}$; the last two equalities use the
definitions of the hyperbolic functions.
The terms are nonnegative, so the sum and the integral can be
exchanged. Since $\coth(1/(2\tau))$ is bounded for small~$\tau$ and
asymptotic to~$2\tau$ for large~$\tau$, the integral is finite if and
only if $\int_0^\infty\tau\,p_\infty(\tau)\,d\tau$ is finite.
Under the stated tail, this requires~$\beta>1$.

(iv) In the time-scale coordinate, both canonical families have
density $p_\beta(\tau)=Z(\beta)^{-1}\tau^{-1-\beta}$ on a support
$S$ independent of~$\beta$, where
$Z(\beta)=\int_S\tau^{-1-\beta}\,d\tau$. The support is
$S=[1,\infty)$ for the canonical law and
$S=[\tau_{\min},\tau_{\max}]$ for the conditional law, with
$0<\tau_{\min}<\tau_{\max}<\infty$ fixed.
For any fixed lag~$\ell\ge1$, set $g_\ell(\tau)=e^{-\ell/\tau}$
and write $\bar\phi_\beta(\ell)=\mathbb E_\beta[g_\ell(\tau)]$
to make the dependence on~$\beta$ explicit.
Both the density factor $\tau^{-1-\beta}$ and its normalizer depend
on~$\beta$. Since
$\partial_\beta\tau^{-1-\beta}=-(\log\tau)\tau^{-1-\beta}$,
the normalizer satisfies
\[
Z'(\beta)
=-\int_S(\log\tau)\tau^{-1-\beta}\,d\tau
=-Z(\beta)\,\mathbb E_\beta[\log\tau].
\]
Differentiation under the integrals is justified because
$0<g_\ell\le1$ and $\tau^{-1-\beta}(1+|\log\tau|)$ is integrable
on~$S$, locally uniformly for~$\beta>0$.
Applying the quotient rule to the normalized expectation gives
\begin{equation}
\label{eq:autocorrelation_beta_derivative}
\begin{aligned}
\partial_\beta\bar\phi_\beta(\ell)
&=\partial_\beta\left[
  \frac{1}{Z(\beta)}
  \int_S g_\ell(\tau)\tau^{-1-\beta}\,d\tau\right]\\
&=-\frac{Z'(\beta)}{Z(\beta)^2}
  \int_S g_\ell(\tau)\tau^{-1-\beta}\,d\tau\\
&\quad-\frac{1}{Z(\beta)}
  \int_S g_\ell(\tau)(\log\tau)\tau^{-1-\beta}\,d\tau\\
&=-\frac{Z'(\beta)}{Z(\beta)}\,
  \mathbb E_\beta[g_\ell(\tau)]
  -\mathbb E_\beta[g_\ell(\tau)\log\tau]\\
&=-\mathbb E_\beta[g_\ell(\tau)\log\tau]
  +\mathbb E_\beta[g_\ell(\tau)]\,\mathbb E_\beta[\log\tau]\\
&=-\operatorname{Cov}_\beta(g_\ell(\tau),\log\tau).
\end{aligned}
\end{equation}
To determine the sign, let $X,X'$ be independent draws
from~$p_\beta$; expectations involving both variables are taken
under their joint law. Expanding the product gives
\begin{equation}
\label{eq:autocorrelation_covariance_positivity}
\begin{aligned}
\mathbb E_\beta\!\left[
  (g_\ell(X)-g_\ell(X'))\log\frac{X}{X'}\right]
&=\mathbb E_\beta\!\left[
  (g_\ell(X)-g_\ell(X'))(\log X-\log X')\right]\\
&=\mathbb E_\beta[g_\ell(X)\log X]
  +\mathbb E_\beta[g_\ell(X')\log X']\\
&\quad-\mathbb E_\beta[g_\ell(X)\log X']
  -\mathbb E_\beta[g_\ell(X')\log X]\\
&=2\mathbb E_\beta[g_\ell(X)\log X]
  -2\mathbb E_\beta[g_\ell(X)]\,\mathbb E_\beta[\log X]\\
&=2\operatorname{Cov}_\beta(g_\ell(X),\log X)>0.
\end{aligned}
\end{equation}
The two terms using the same draw are equal because $X$ and~$X'$
have the same distribution. Independence factors each cross term
into $\mathbb E_\beta[g_\ell(X)]\,\mathbb E_\beta[\log X]$.
For strict positivity, note that
\[
g_\ell'(\tau)=\frac{\ell}{\tau^2}e^{-\ell/\tau}>0,
\qquad
\frac{\mathrm d}{\mathrm d\tau}\log\tau=\frac1\tau>0.
\]
Thus $g_\ell(X)-g_\ell(X')$ and $\log X-\log X'$ have the same
sign whenever $X\ne X'$, so their product is positive.
The draws are distinct almost surely for these continuous laws,
and the expectation in
Eq.~\eqref{eq:autocorrelation_covariance_positivity} is therefore
strictly positive. Consequently,
$\partial_\beta\bar\phi_\beta(\ell)<0$ for every~$\beta>0$ and
every integer lag~$\ell\ge1$.
\end{proof}

Part~(i) gives each gate time scale a direct memory interpretation:
it is exactly the decay time of the neuron's autocorrelation.
Parts~(ii) and~(iii) then recover a classical mechanism: aggregating
first-order autoregressive units with broadly distributed
coefficients can produce slowly decaying, non-summable
autocorrelations~\citep{granger1980long,beran1994statistics}.
In the continuum description here, the gate time-scale spectrum
fixes the decay exponent~$\beta$ of the averaged autocorrelation.
Under the stated power-law tail, part~(iii) gives the moment
transition~$\beta=1$ a standard memory interpretation: the
autocorrelation is non-summable for $0<\beta\le1$, so this range
is the long-memory regime in the sense recalled above.

Part~(iv) adds an ordering of the full autocorrelation profiles
within the canonical families: decreasing~$\beta$ increases the
averaged autocorrelation at every positive lag. This ordering also
holds on a common fixed observation window, where the
autocorrelation remains summable.

\begin{remark}[Temporal autocorrelation and correlations between neurons]
The constant positive retention coefficients, absence of recurrent coupling
and temporally independent drives imply nonnegative temporal
autocorrelations for each neuron in this solvable case. Correlations
between different neurons may have either sign. The population
quantity~$\bar\phi_H$ averages the individual normalized
autocorrelations; it need not equal the autocorrelation of the population
mean or of an arbitrary readout. Recurrent interactions can produce
signed or oscillatory temporal correlations, for which identifying
the coupling envelope with the autocorrelation requires further
analysis.
\end{remark}

\paragraph{Relation to temporal reach.}
In the solvable case just discussed, the autocorrelation of a neuron coincides with its transport factor, the quantity from which the coupling envelope~\eqref{eq:coupling_envelope} is built.
As discussed in our previous research \citep{livi_anticollapse,livi2026learnability}, the Rayleigh projection satisfies $0<\underline\Lambda\le\Lambda^{(q)}_{r,\ell}\le\overline\Lambda<\infty$ uniformly over neurons and lags.
The envelope then satisfies
\begin{equation}
\label{eq:envelope_autocorrelation_sandwich}
\underline\Lambda\,\bar\phi_H(\ell)
\le f(\ell)\le
\overline\Lambda\,\bar\phi_H(\ell),
\end{equation}
with $f(\ell)=\eta_{\mathrm{sgd}}\bar\phi_H(\ell)$ under plain SGD.
The same bounds hold for the continuum mixture when the optimizer bounds are uniform in the population limit.
The decay profile that sets the sample requirement~\eqref{eq:envelope_sample_complexity} is thus, up to bounded factors, the average neuronal autocorrelation.
To relate autocorrelation decay to the learnability window, consider the continuum spectrum of Eq.~\eqref{eq:autocorrelation_power_law}, with the spectrum and~$\beta>0$ fixed.
For a prescribed retention threshold~$0<u<1$, define the autocorrelation horizon by
\begin{equation}
\label{eq:autocorrelation_horizon_definition}
\mathcal H_{\mathrm{corr}}(u)
=\max\{\ell\in\mathbb Z_{\ge0}:\bar\phi(\ell)\ge u\}.
\end{equation}
Since $\bar\phi$ strictly decreases to zero, this is the last lag before the autocorrelation falls below~$u$, and it satisfies
$\bar\phi(\mathcal H_{\mathrm{corr}}(u))\ge u>
\bar\phi(\mathcal H_{\mathrm{corr}}(u)+1)$.
Write $A=C\Gamma(\beta)>0$, so that $\bar\phi(\ell)\sim A\ell^{-\beta}$. As~$u\downarrow0$, the horizon diverges and the one-step difference in these bounds becomes negligible.
Inverting the power law at the crossing therefore gives
\begin{equation}
\label{eq:autocorrelation_horizon_asymptotic}
u\sim A\,\mathcal H_{\mathrm{corr}}(u)^{-\beta},
\qquad
\mathcal H_{\mathrm{corr}}(u)
\sim\left(\frac{A}{u}\right)^{1/\beta}.
\end{equation}

The sample budget selects the threshold relevant to learning.
Combining the envelope comparison above with Eq.~\eqref{eq:envelope_sample_complexity} gives
\begin{equation}
\label{eq:autocorrelation_sample_complexity}
N(\ell)\asymp f(\ell)^{-\kappa_\alpha}
\asymp\bar\phi(\ell)^{-\kappa_\alpha}
\asymp A^{-\kappa_\alpha}\ell^{\kappa_\alpha\beta}.
\end{equation}
At the limiting detectable lag, the required sample size is of the order of the available budget~$N$.
The corresponding autocorrelation threshold~$u_N$ therefore satisfies $u_N^{-\kappa_\alpha}\asymp N$, or $u_N\asymp N^{-1/\kappa_\alpha}$.
Applying this inversion at this threshold yields
\begin{equation}
\label{eq:autocorrelation_learnability_horizon}
\mathcal H_N\asymp\mathcal H_{\mathrm{corr}}(u_N)
\asymp\left(\frac{A}{u_N}\right)^{1/\beta}
\asymp N^{1/(\kappa_\alpha\beta)},
\qquad N\to\infty,
\end{equation}
which recovers Eq.~\eqref{eq:learnability_horizon}.
Here the spectrum, optimizer bounds, and fluctuation parameters are held fixed, so the comparison constants are independent of~$N$.

The two quantities thus share the same inverse-$\beta$ dependence.
For the canonical family, part~(iv) orders the autocorrelation horizon at every threshold.
The ordering of learnability windows at a fixed sample budget depends in addition on the optimizer factor and on the comparison constants of Eq.~\eqref{eq:learnability_horizon}, as discussed after Eq.~\eqref{eq:log_reach_objective}.

\paragraph{Auto-mutual information extension.}
A possible extension would connect the time-scale spectrum to auto-mutual information, which can capture nonlinear temporal dependence~\citep{fraser1986independent}.
A tractable starting point would be a stationary linear-Gaussian counterpart of Eq.~\eqref{eq:solvable_recursion}, retaining constant gates and no recurrent coupling in the candidate state while replacing the $\tanh$ drives by Gaussian innovations of positive variance that are independent and identically distributed in time.
The lagged state pairs would then be jointly Gaussian, so each neuron's auto-mutual information could be obtained from its autocorrelation and averaged over the time-scale spectrum.
This would permit studying how spectral broadening affects an information-theoretic measure of memory.
Such an analysis should distinguish the mean neuronal auto-mutual information from the auto-mutual information of
a population readout, since their decay need not coincide. We leave
this extension undeveloped here.

\paragraph{Limits of the solvable case.}
The proposition isolates the retention mechanism in a setting where
its contribution can be evaluated exactly. Three limits separate this
setting from the trained networks considered in our study Eq.~\eqref{eq:multi_gate_update}.

The first concerns the gates. In the recurrent model considered
here, they vary in time and depend on both the input and the state.
These dependencies make the relation between transport time scales
and state autocorrelation more complex. Establishing that relation
for time-varying gates requires further analysis beyond the
constant-gate solvable case of
Proposition~\ref{prop:state_autocorrelation}.

The second concerns the recurrent coupling. In the solvable case, the
diagonal recursion and the temporally independent drives make the
normalized autocorrelation of each neuron depend only on its time
scale. This need not hold for other memory measures, or with neuron coupling active.
For stable linear networks with additive isotropic Gaussian
state noise, \citet{ganguli2008memory} show that under normal
connectivity the total Fisher memory, measured relative to the
signal-to-noise ratio of the input, is fixed: a multiplicity of long
time scales makes this memory decay algebraically in the lag but does
not increase its total. Non-normal connectivity, with suitably
aligned input weights, can retain more. This Fisher memory refers to
past inputs and is distinct from the Fisher information about~$\beta$
of Definition~\ref{def:distributional_sensitivity}. The trained networks
have recurrent coupling in the candidate state and state-dependent
gates, so their Jacobians are not normal in general. The additional
contributions are not quantified here, and the solvable case provides
a reference for the mechanism without an error bound for the full
model.

The third concerns the range of time scales. Under the proposition's
assumptions, the finite-neuron
mixture~\eqref{eq:population_autocorrelation} is exact and eventually
decays exponentially, at a rate set by the largest realized time
scale. For the finite-window canonical model on a common fixed
window $[\tau_{\min},\tau_{\max}]$, the continuum mixture and the
ordering in part~(iv) also remain exact. A power-law range, however,
requires lags with $\ell/\tau_{\min}\gg1$ and
$(\ell/\tau_{\max})^\beta\ll1$, for $\beta$ of order one or smaller.
At fixed window, such lags become fewer as~$\beta\downarrow0$ and need
not exist. A fitted exponent therefore does not by itself imply an
autocorrelation slope of~$-\beta$, nor does a fit on a window
determine the autocorrelation of the whole population.

\paragraph{Empirical evidence from memory tasks.}
In Section~\ref{sec:regime_maintenance}, the Fisher-selected networks have broader time-scale spectra than the band-selected networks.
Under the same readout-fitting budget, the Fisher-selected network reconstructs the filtered input more accurately in 23 of 24 pairs at each of the two pre-specified time constants, 1000 and 3000 input steps (Fig.~\ref{fig:exp2_reach}).
At 30 and 100 steps, both groups have median scores above $0.99$, and the median paired score difference (Fisher-selected minus band-selected) is below $0.001$ in magnitude.
At 300, 1000, 3000 and 10000 steps, the median paired differences are $0.003$, $0.081$, $0.257$ and $0.246$, respectively.
In a post hoc comparison, the score advantage increases from 1000 to 3000 steps in 23 of 24 pairs (median increase $0.180$, exact two-sided sign test, unadjusted $p=2.98\times10^{-6}$).

On the Dyck-2 task, \citet{mahto2021multitimescale} found that imposing a distribution with more long time scales in LSTMs improved prediction, particularly when matching parentheses were separated by longer intervals.

\section{Additional experimental details}
\label{app:experimental_details}
This appendix first gives the setup and the measurement definitions shared by the three experiments in Section~\ref{sec:experiments}, and then the protocol of each experiment.

\subsection{Common setup and measurements}
\label{app:common_definitions}
The three experiments use the same network model and training conventions, the same actuator for the controls, and the same measurements of the time scales and of the order parameter.
They are defined here once; the following subsections give only what is specific to each experiment.

\paragraph{Notation for models and measurements.}
Table~\ref{tab:experimental_notation} distinguishes theoretical quantities, their forms under the finite-window canonical model, and their measured counterparts.
A hat marks a measured counterpart: it can denote a fitted estimate, a memory-based proxy, or a finite-time directional response, and does not assert that these are identical to the corresponding stationary quantities.
For fitted Fisher information, the hat remains on the fitted argument in~$\mathcal I_c(\widehat\beta_T)$.
The tilde retains its separate uses for transformed coordinates, the theoretical reach proxy, and filtered targets.

\begin{table}[!tbp]
\centering
\small
\setlength{\tabcolsep}{4pt}
\renewcommand{\arraystretch}{1.2}
\begin{tabularx}{\linewidth}{@{}>{\raggedright\arraybackslash}p{0.19\linewidth}>{\raggedright\arraybackslash}p{0.16\linewidth}>{\raggedright\arraybackslash}p{0.26\linewidth}>{\raggedright\arraybackslash}X@{}}
\toprule
Quantity & Theory & Finite-window model & Measured counterpart \\
\midrule
Order parameter & $\beta$ & $\beta$ & $\widehat\beta_T$ \\
Tail-channel Fisher information & $\mathcal I(\beta)$ & $\mathcal I_c(\beta)$ & $\mathcal I_c(\widehat\beta_T)$ (fitted) \\
Tail variance & --- & $\operatorname{Var}_{\beta,c}(y)=\mathcal I_c(\beta)$ & $\widehat V$ (empirical) \\
Fisher stability & $\mathcal S_{\mathrm F}$ & $\mathcal S_{\mathrm F,c}=1/\mathcal I_c$ & $\widehat{\mathcal S}_{\mathrm F,c}=1/\mathcal I_c(\widehat\beta_T)$ \\
Steerability & $\mathcal G$ & $\|\nabla_z\beta\|$ & $\widehat g_z$ or $\widehat{\boldsymbol g}_z$;\newline lower bound $\widehat{\mathcal G}_{\rm low}$ \\
Pullback response & $e_\beta$ & $e_{\beta,c}=\mathcal I_c\|\nabla_z\beta\|^2$ & $\widehat e_{\beta,c}=\mathcal I_c(\widehat\beta_T)\|\widehat{\boldsymbol g}_z\|^2$ \\
Logarithmic reach & $\mathcal R_N$ & $\mathcal R_N=A_N/\beta$ & $\widehat{\mathcal R}_N=\log\widehat{\mathcal H}_N$ \\
Relative exchange rate & $-1/\gamma$ & $-1/\gamma_c$ & $\widehat{\mathcal E}_{ab}$ \\
Lyapunov exponent & $\chi_{\max}$ & --- & $\widehat\chi_{\max}$ \\
\bottomrule
\end{tabularx}
\caption{Notation for theoretical and measured quantities. The window width is $c=\log(\tau_{\max}/\tau_{\min})$; $T$ marks the truncated-tail fit.
Fitted Fisher information is evaluated under the finite-window canonical model at~$\widehat\beta_T$; empirical tail variance~$\widehat V$ is computed directly from the retained log time scales.
In one control direction, the measured pullback response uses $\widehat g_z^{\,2}$, where $\widehat g_z$ is the finite-time response~\eqref{eq:response_main}.
Its information and response are evaluated at the stages specified by each protocol.
The lower bound concerns the norm of the mean signed response over the networks of a control, not the mean of individual norms.
The interpolated reach estimate $\widehat{\mathcal H}_N$ may be censored; the finite-window reach and exchange entries retain the theoretical reach proxy.
The measured relative exchange rate compares neighboring controls $a,b$, as defined in Eq.~\eqref{eq:experimental_window_exchange}.}
\label{tab:experimental_notation}
\end{table}

\paragraph{Network and training.}
The network follows Eq.~\eqref{eq:multi_gate_update}, and its input~$x_t$ is a scalar, independent and standard Gaussian at every step.
A task is to predict a filtered version of the input, $\tilde x_t=a\,\tilde x_{t-1}+(1-a)\tanh x_t$, where $a=e^{-1/\tilde\tau}$ sets a time constant of $\tilde\tau$~input steps: the target is the recent values of $\tanh x_t$, averaged over that time constant.
Training uses AdamW~\citep{loshchilov2019decoupled} with learning rate $0.003$ and weight decay $0.01$.
Each optimizer update draws a new minibatch of eight input sequences.
Each sequence has a burn-in of ten times the longest target time constant, which lets the transient from the initial state decay and does not enter the loss, followed by 128 scored steps.
The update takes one AdamW step on the squared prediction error over the scored steps, and is followed by one step of the actuator described next.
Training and response times are therefore counted in optimizer updates, whereas input time~$t$, lag~$\ell$, the time scales~$\tau_q$ and the target time constants~$\tilde\tau$ count input steps within a sequence.

\paragraph{Drift--diffusion actuator.}
An actuator is the mechanism through which chosen control values act on the behaviour of a system.
Here, the actuator directly modifies the gate biases~$b_s$ in Eq.~\eqref{eq:multi_gate_update} after every optimizer update.
For a fixed input and previous state, decreasing~$b_{s,q}$ lowers the gate~$s_{t,q}$ and increases the retained fraction~$1-s_{t,q}$, so neuron~$q$ preserves more of its previous state.
Increasing the bias has the opposite effect.
The actuator therefore influences the network's time scales through the gates that govern its state evolution.

In our formulation, it has two settings: the restoring-drift strength~$\kappa_{\mathrm{act}}$ and the diffusion intensity~$\eta_G$, which are the experimental counterparts of the drift and Gaussian-diffusion parameters in Eq.~\eqref{eq:control_vector}.
To keep the notation simple, we retain $\eta_G$ for the actuator diffusion setting as well as for the model diffusion; the experimental context always specifies the former, without identifying its value with an effective diffusion for the control parameters~\eqref{eq:control_vector}.
Each experiment states the values of these settings that it uses.
The first two experiments vary log diffusion at fixed actuator drift, and the third uses both log drift and log diffusion as control coordinates.
The choice matters because a control response is a change of the order parameter per unit displacement in the chart, not a coordinate-independent quantity (Appendix~\ref{app:band_pointwise}).

The gate of neuron~$q$ in Eq.~\eqref{eq:multi_gate_update} is $s_{t,q}=\sigma(z_{t,q})$, with $z_{t,q}=(W_sx_t+U_sh_{t-1})_q+b_{s,q}$.
For the actuator, we define the bias-only gate value $s_q^{\mathrm{bias}}=\sigma(b_{s,q})$, obtained by retaining only the bias contribution to the gate preactivation.
Its associated log decay rate and time scale are
\begin{equation}
\zeta_q^{\mathrm{bias}}
=\log[-\log(1-s_q^{\mathrm{bias}})],
\qquad
\tau_q^{\mathrm{bias}}=e^{-\zeta_q^{\mathrm{bias}}}.
\end{equation}
After each optimizer update, the actuator computes $\zeta_q^{\mathrm{bias}}$ from the updated bias and applies
\begin{equation}
\label{eq:actuator_step}
\zeta_q^{\mathrm{bias}}\leftarrow\zeta_q^{\mathrm{bias}}
-\kappa_{\mathrm{act}}\tanh\!\left[
\frac{\zeta_q^{\mathrm{bias}}-\zeta^*}{w}\right]
+\sqrt{2\eta_G}\,\xi_q,
\end{equation}
where $\xi_q\sim\mathcal N(0,1)$ are drawn independently across neurons and optimizer updates.

The drift term pulls the log-decay rate toward $\zeta^*=-3.107$, corresponding to a bias-only time scale of about 22 input steps. Its magnitude approaches $\kappa_{\mathrm{act}}$ away from this level, with $w=0.5$ setting the transition scale.
The diffusion term adds random displacements with variance $2\eta_G$ per update.

After Eq.~\eqref{eq:actuator_step}, the updated log-decay rate is clipped to $-\log(10^4)\le\zeta_q^{\mathrm{bias}}\le0$, equivalently enforcing $1\le\tau_q^{\mathrm{bias}}\le10^4$.
We then recover the bias-only gate value and overwrite the network's gate bias:
\begin{equation}
s_q^{\mathrm{bias}}
\leftarrow 1-\exp[-e^{\zeta_q^{\mathrm{bias}}}],
\qquad
b_{s,q}\leftarrow
\log\frac{s_q^{\mathrm{bias}}}{1-s_q^{\mathrm{bias}}}.
\end{equation}
Subsequent forward passes and task-gradient updates use these modified biases.
Repeating this procedure couples the actuator's drift and diffusion to the network's state dynamics while the optimizer continues to learn the task.
The effective time scales~$\tau_q$ are measured from the actual gates~$s_{t,q}$, which also depend on the input and recurrent state, and are not confined by these bounds.

We probe spectral broadening by varying the Gaussian diffusion applied to the log rates derived from the gate biases.
In the idealized diffusion-only model with saturated restoring drift, $\beta=\kappa/\eta_G$ \citep{livi_anticollapse}.
The effective mesoscopic dynamics during training may also contain jumps.
On~$\mathcal A$, increasing either $\eta_G$ or $\eta_J$ with the other controls fixed strictly lowers~$\beta$ and broadens the spectrum (Eqs.~\eqref{eq:sensitivity_etaG} and~\eqref{eq:sensitivity_etaJ}).
An alternative actuator could therefore probe broadening by varying the intensity of tempered jumps applied to the same log rates.

\paragraph{Time scales from gate retention.}
The time scale of a neuron is read from its gate.
At each step, neuron~$q$ retains the fraction $1-s_{t,q}$ of its state, so its average log retention per step defines a decay rate, and the reciprocal of that rate a time scale:
\begin{equation}
\label{eq:experimental_timescale}
\widehat{\bar\mu}_q=-\widehat{\mathbb{E}}_{\mathrm{probe}}[\log(1-s_{t,q})],
\qquad
\tau_q=\frac{1}{\widehat{\bar\mu}_q},
\end{equation}
where $\widehat{\mathbb{E}}_{\mathrm{probe}}$ averages over the sequences and steps of a probe input.

This quantity estimates the effective time scale of Section~\ref{sec:stationary_model}, which is defined there from the effective learning rate, for two reasons.
First, the optimizer does not change the decay rate.
The effective learning rate of neuron~$q$ at lag~$\ell$ is the product $\mu^{(q)}_{t,\ell}=\Lambda^{(q)}_{r,\ell}\Gamma^{(q)}_{t,\ell}$ of Eq.~\eqref{eq:GELR}, an optimizer factor times a transport factor; the product structure and its perturbative expansion are derived in~\citet{livi_anticollapse,livi2026learnability}.
The effective time scale of the neuron is the reciprocal of the rate at which this product decays in~$\ell$, and the optimizer factor does not affect that rate~\citep{livi2026learnability}: at a fixed checkpoint, the Rayleigh projection satisfies $0<\underline\Lambda\le\Lambda^{(q)}_{r,\ell}\le\overline\Lambda<\infty$ uniformly in~$\ell$, so $\ell^{-1}\log\Lambda^{(q)}_{r,\ell}\to0$ and, whenever the limits exist,
\begin{equation}
\label{eq:experimental_gelr_decay}
-\lim_{\ell\to\infty}\frac{\log|\mu^{(q)}_{t,\ell}|}{\ell}
=-\lim_{\ell\to\infty}\frac{\log|\Gamma^{(q)}_{t,\ell}|}{\ell}.
\end{equation}
Second, we use gate retention as a proxy for the decay of the transport factor.
For the multi-gate model~\eqref{eq:multi_gate_update}, write $\Gamma^{(q)}_{t,\ell}=\gamma^{(0,q)}_{t,\ell}C^{(q)}_{t,\ell}$, where $\gamma^{(0,q)}_{t,\ell}=\prod_{j=0}^{\ell-1}(1-s_{t-j,q})$ is the gate-retention product and $C^{(q)}_{t,\ell}$ is the complete relative correction.
When the perturbation terms are bounded and the retention factors stay away from zero, the first-order relative correction grows at most linearly with lag~\citep{livi_anticollapse}.
This gives a perturbative motivation for the proxy at fixed lag.
To identify the long-lag decay rates, we assume that the complete correction satisfies $\log|C^{(q)}_{t,\ell}|=o(\ell)$ as $\ell\to\infty$.
Under this assumption, the gate-retention product and the full transport factor have the same asymptotic decay rate whenever the gate-retention rate exists.
Equation~\eqref{eq:experimental_timescale} estimates this rate by averaging $-\log(1-s_{t,q})$ over the probe sequences and time steps.

\paragraph{Observations and branches.}
A snapshot contains one time-scale estimate per neuron, computed from the gates using Eq.~\eqref{eq:experimental_timescale}.
We form one observation by pooling four snapshots taken eight optimizer updates apart within a 32-update window.
Training continues between snapshots, and neuron labels identify repeated measurements of the same neuron.

To compare control settings, we create branches by copying the same trained network, including its optimizer state and the state of the actuator's random-number generator.
Each branch continues training under its assigned control, using the same minibatches and Gaussian draws as the other branches.
This keeps the training randomness matched when comparing the effects of different controls.

\paragraph{Fitted exponent.}
\label{app:fitted_exponent}
In all experiments, the order parameter $\beta$ of a trained network is estimated from one observation as the fitted exponent~$\widehat\beta_T$, where the subscript $T$ denotes the truncated-tail fit on the declared window, not a duration.
The computation has four steps.
First, the pooled values in the common window $\tau_{\min}<\tau<\tau_{\max}$ are retained, with $\tau_{\min}=10$ and $\tau_{\max}=1.2\times10^5$ input steps.
Second, each retained value is written as the log time scale $y=\log(\tau/\tau_{\min})$, which lies between $0$ and $c=\log(\tau_{\max}/\tau_{\min})=9.39$, and the sample mean~$\overline y$ is computed.
Third, the finite-window canonical model~\eqref{eq:finite_window_tail_density}, a power law in~$\tau$ restricted to the window, is fitted by maximum likelihood.
For this model, the fit reduces to matching the mean: $\widehat\beta_T$ is the unique solution of $m_c(\widehat\beta_T)=\overline y$ (Eq.~\eqref{eq:tail_mean_matching}), found by bisection.
A larger mean log time scale therefore gives a smaller exponent, and if $\overline y\ge c/2$ the fit lies at the boundary $\widehat\beta_T=0$.
Fourth, a fit is recorded as resolved only if $0.02<\widehat\beta_T<2$ and the window contains values from at least 16 neurons; an unresolved fit is reported as such and is never replaced.
The fitted exponent estimates the order parameter within the finite-window canonical model of Appendix~\ref{app:finite_window_fisher}, and depends on the window limits.
The window is the same for all controls: adapting it to each spectrum would mix changes in spectral shape with changes in the observation range.

\paragraph{Fitted tail-channel Fisher information and stability.}
The fitted Fisher information of a network is $\mathcal I_c(\widehat\beta_T)$, computed from Eq.~\eqref{eq:finite_window_information}.
It is the Fisher information about~$\beta$ of the fitted finite-window canonical model, which equals the model variance of the log time scale~$y$ (Eq.~\eqref{eq:empirical_fisher_variance}).
Its reciprocal is the finite-window Fisher stability $\widehat{\mathcal S}_{\mathrm F,c}=1/\mathcal I_c(\widehat\beta_T)$, which applies Eq.~\eqref{eq:fisher_stability} on the window.

\paragraph{Goodness of fit on the retained window.}
We assess the fit by the Kolmogorov--Smirnov distance between the
empirical distribution function of the retained log time scales and
the distribution function of the fitted model~\citep{lehmann2022testing}.
We report this distance for resolved fits and retain them regardless of its value.

\paragraph{Memory-probe score.}
The memory probes in the second and third experiments reconstruct the filtered target~$\tilde x_t$ at time constant~$\tilde\tau$ from the state of a frozen network.
We evaluate each fitted readout by its reconstruction score
\begin{equation}
\label{eq:memory_probe_score}
q_{\tilde\tau}=1-\frac{\mathrm{MSE}_{\tilde\tau}}{V_{\tilde\tau}},
\end{equation}
where $\mathrm{MSE}_{\tilde\tau}$ is the mean squared reconstruction error on held-out input streams and $V_{\tilde\tau}$ is the stationary variance of the target.
The score equals one for perfect reconstruction and zero for predicting the target mean.
Each experiment specifies its readout fit and evaluation streams.

\subsection{Sensitivity decoupling}
\label{app:decoupling_details}
This appendix gives the experimental protocol behind Section~\ref{sec:empirical_decoupling}.
This experiment tests the predicted sensitivity decoupling: broadening the time-scale spectrum increases distributional sensitivity while weakening the response of the fitted tail exponent to control perturbations.

\paragraph{Network, task, and controls.}
The network has $H=1024$ neurons and learns the filtered-input task defined in Appendix~\ref{app:common_definitions}.
At each input step, a trainable linear readout of the recurrent state predicts an exponentially weighted average of the current and past values of~$\tanh x_t$.
The target time constant is $\tilde\tau=3$ input steps ($a=e^{-1/3}$), so the task requires memory of recent inputs.
The network and readout are trained jointly to minimize the mean squared prediction error, excluding the initial 30-step burn-in of each sequence.

We vary the diffusion intensity~$\eta_G$ in Eq.~\eqref{eq:actuator_step} over $\{0.003,0.009,0.027,0.081\}$, at fixed restoring-drift strength $\kappa_{\mathrm{act}}=0.0025$.
These four controls form the broadening path, ordered from the narrowest time-scale spectrum to the broadest.
For each of 32 random seeds, one network is trained at every control from the same initialization and on the same input sequences, giving 128 networks whose comparisons across controls are paired.
Each network is trained for 1800 updates before it is observed.
This task is identical across all four diffusion settings.

\paragraph{Perturbations.}
Two baseline observations follow the 1800 training updates.
The network is then copied into branches.
In each perturbed branch, the diffusion intensity is changed once, at the branching point, and then held fixed.
The perturbations are open-loop: each change is fixed in advance and is not adjusted in response to the measurements, so no feedback controller is involved.

The reported responses compare the two branches moved to $\log\eta_G\pm0.04$, each observed in the window ending 800 updates after the perturbation.
An unperturbed branch, observed in the same window, gives the spectrum at that control after the same number of updates.
A branch moved by $10^{-6}$, two branches moved by $\pm0.08$, and observations at 200 and 2400 updates serve as checks.

\paragraph{Spectral quantities.}
The spectral quantities reported for a network come from its unperturbed branch, observed over the window that ends 800 updates after the branching point.
This observation contains 4096 time-scale values, from 1024 neurons at four snapshots.
Breadth is the 95th percentile of all these values, $\tau_{0.95}$ (Fig.~\ref{fig:decoupling_spectrum}).

The tail is the part of the spectrum in the common window of Appendix~\ref{app:common_definitions}, $10<\tau<1.2\times10^5$.
On average, 83--86\% of the values fall in the window, with no systematic dependence on the control.
The lower limit excludes the fastest neurons, 13--17\% of the values: they lie within a decade of the input step and close to the task time constant of three steps, so the task shapes them rather than the actuator.
The upper limit gives the model a finite information ceiling; at most 1.8\% of the values exceed it, on average, at the broadest control.

Raising the lower cutoff to values between 30 and 1000 input steps increases the median fitted exponent at every control, but preserves the ordering of the four controls at every tested cutoff.

Agreement with the finite-window canonical model improves along the broadening path.
From the narrowest to the broadest control, the mean Kolmogorov--Smirnov distance decreases through $0.13$, $0.08$, $0.06$ and $0.05$, while the mean ratio $\widehat V/\mathcal I_c(\widehat\beta_T)$ increases through $0.53$, $0.67$, $0.76$ and $0.83$.
Thus the empirical tail variance approaches the fitted Fisher information but remains lower on average (Fig.~\ref{fig:decoupling_information}).

\begin{figure}[!tbp]
\centering
\includegraphics[width=0.97\linewidth]{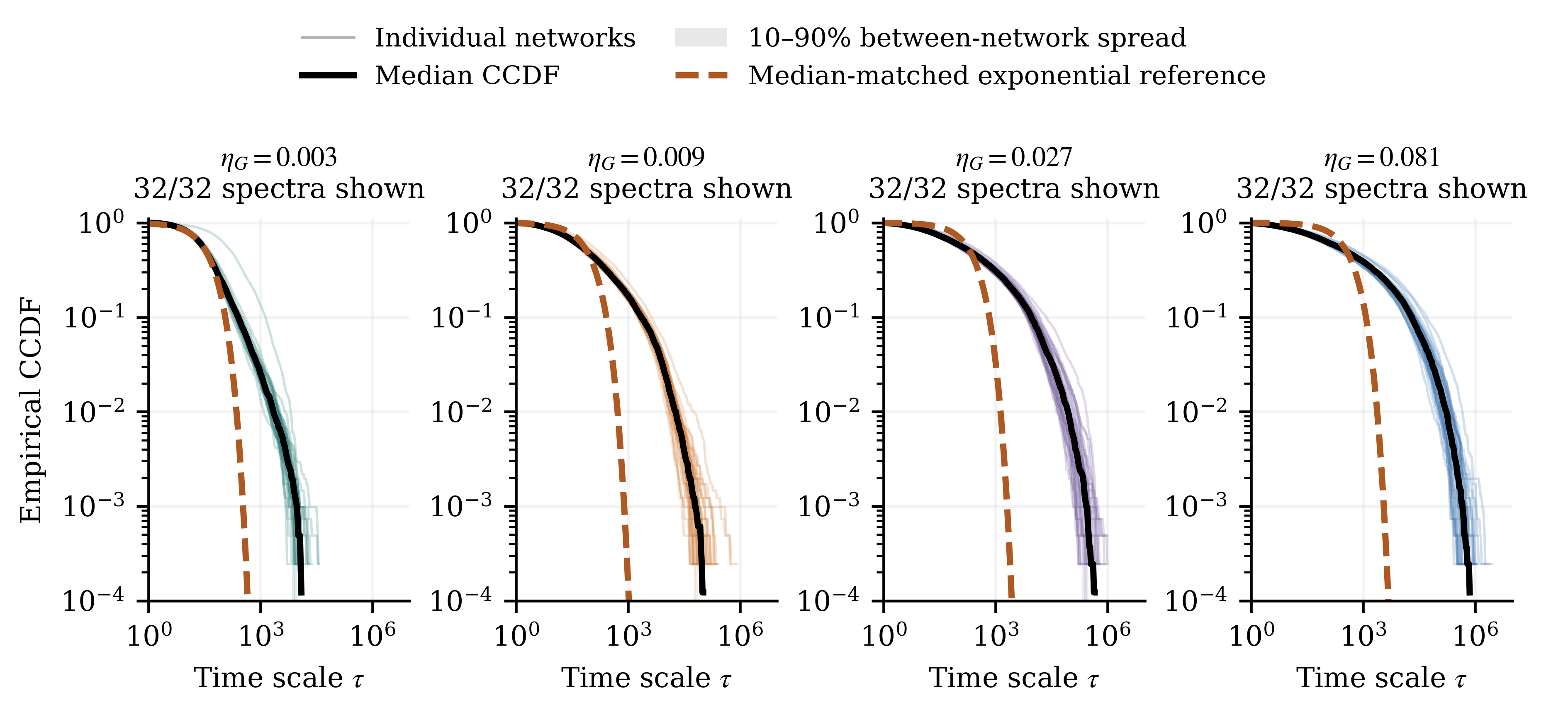}
\captionsetup{width=\linewidth}
\caption{Full time-scale spectra in the decoupling experiment.
Thin curves show empirical CCDFs of individual networks; black curves and shading show
pointwise medians and 10th--90th percentiles across networks.
The shading describes dispersion, not confidence intervals.
Dashed curves are median-matched exponential references.
The full spectra, including observations outside the fitting window,
show extended tails and broadening with $\eta_G$ without a spectral fit.}
\label{fig:exp1_spectral_ccdf}
\end{figure}

\paragraph{Evidence for anti-collapse from time-scale CCDFs.}
For each of the 32 networks at every control, Figure~\ref{fig:exp1_spectral_ccdf} plots the complementary cumulative distribution function (CCDF) of the time-scale density, for the values pooled from all 1024 neurons over four snapshots.
The spectra extend across several decades and place more mass at long time scales as $\eta_G$ grows.
To make the contrast with a light-tailed spectrum visible, each panel also shows the CCDF of an exponential distribution.
Its median is set to the median of the network-level median time scales at that control.
Matching the median makes the comparison concern the shape of the tail and not the central scale.
At all four diffusion settings, the median empirical CCDF extends well beyond this reference at long time scales.
This provides evidence of anti-collapse along the broadening path independently of the fitted exponent.

\paragraph{Responses.}
A response is the change of a tail quantity between the two branches moved to $\log\eta_G\pm h$, divided by the control difference~$2h$, with $h=0.04$ and both branches observed after 800 updates.
It estimates the derivative of that quantity with respect to the control at that training time.
For $z=\log\eta_G$, the fitted exponents in the two perturbed branches define the signed finite-time response
\begin{equation}
\label{eq:response_main}
\widehat g_z = \frac{\widehat\beta_{T,+}-\widehat\beta_{T,-}}{2h}.
\end{equation}
A negative value means that increased diffusion lowers the fitted exponent; its magnitude measures the response strength (Fig.~\ref{fig:decoupling_response}).

Steerability in Definition~\ref{def:steerability} measures the largest local response of~$\beta$ across unit control perturbations.
Here, we vary only log diffusion and observe the response after 800 optimizer updates.
Thus $|\widehat g_z|$ measures finite-time responsiveness along this single control coordinate; it does not estimate the full stationary gradient norm~$\mathcal G=\|\nabla_\omega\beta\|$.

Because $\widehat\beta_T$ is a fitted quantity, we also measure two responses that involve no fit, shown in Fig.~\ref{fig:decoupling_law_motion}:
\begin{equation}
\label{eq:response_definition}
\widehat r_\mu=\frac{|\overline y_+-\overline y_-|}{2h},\qquad
\widehat r_W=\frac{W_1(\widehat P_+,\widehat P_-)}{2h}.
\end{equation}
Here, $\overline y_\pm$ are the mean log time scales on the window in the two branches, $\widehat P_\pm$ are their empirical tail laws of~$y$, and $W_1$ is the Wasserstein distance of order one.
We compute $W_1$ directly from the two samples. Let $u_1<\cdots<u_m$ be the distinct log time scales in their pooled sample, and let $\widehat F_\pm(u_j)$ be the fraction of observations in branch~$\pm$ that are at or below~$u_j$.
The empirical distribution functions are constant between successive values, so
\begin{equation}
W_1(\widehat P_+,\widehat P_-)
=\sum_{j=1}^{m-1}
\bigl|\widehat F_+(u_j)-\widehat F_-(u_j)\bigr|
(u_{j+1}-u_j).
\end{equation}
This exactly evaluates the area between the empirical distribution functions~\citep{vallender1974calculation,villani2009optimal}.
It measures the minimum average displacement in log time scale needed to match the two empirical distributions, without matching individual neurons between branches.

The mean-shift response is linked to the exponent response because the fit matches the empirical mean log time scale.
For each network with interior fits, the two branches satisfy $\overline y_\pm=m_c(\widehat\beta_{T,\pm})$.
Using $m_c'(\beta)=-\mathcal I_c(\beta)$ (Eq.~\eqref{eq:finite_window_mean_response}), small control perturbations therefore give
\begin{equation}
\widehat r_\mu
\simeq \mathcal I_c(\widehat\beta_T)\,|\widehat g_z|,
\end{equation}
where $\widehat\beta_T$ is the fitted exponent of the unperturbed branch.
Along the broadening path, fitted information increases while the exponent response weakens.
Their product can therefore rise before falling, so the mean-shift response need not decrease monotonically.

Table~\ref{tab:decoupling_path} collects the numerical summaries shown in Fig.~\ref{fig:empirical_decoupling}.

\begin{table}[htb!]
\centering
\begin{tabular}{rrrrrrr}
\toprule
$\eta_G$ & $\widehat\beta_T$ & $\tau_{0.95}$ & $\widehat V$
& $\widehat g_z$ & $\widehat r_\mu$ & $\widehat r_W$ \\
\midrule
0.003 & 0.542 & 573   & 1.51 & $-0.215$ & 0.614 & 0.624 \\
0.009 & 0.267 & 5930  & 3.68 & $-0.134$ & 0.750 & 0.765 \\
0.027 & 0.134 & 22725 & 5.15 & $-0.075$ & 0.610 & 0.626 \\
0.081 & 0.072 & 50241 & 5.94 & $-0.035$ & 0.297 & 0.349 \\
\bottomrule
\end{tabular}
\captionsetup{width=\linewidth}
\caption{Measurements from narrowest to broadest spectrum.
The fitted exponent $\widehat\beta_T$, spectral breadth $\tau_{0.95}$
and tail variance $\widehat V$ are means over seeds; the
order-parameter response $\widehat g_z$, mean-shift response
$\widehat r_\mu$ and Wasserstein response $\widehat r_W$ are medians.
Responses are per unit log diffusion, measured after 800 updates.}
\label{tab:decoupling_path}
\end{table}

\paragraph{Checks on the response measurements.}
We examine how the estimated responses depend on the perturbation size and the time elapsed after the perturbation.
We also compare the observed spectral displacement with that produced by a much smaller control change.

First, we recompute Eq.~\eqref{eq:response_main} with $h=0.08$ instead of $h=0.04$, dividing each exponent difference by its corresponding control difference~$2h$.
A locally linear response would give similar estimates at both perturbation sizes.
From the narrowest to the broadest control, the ratios of the median response at $h=0.08$ to that at $h=0.04$ are 1.09, 0.99, 0.82 and 1.15.
Computing the ratio within each seed before taking the median gives 1.01, 0.93, 0.75 and 0.73.
The estimates show greater dependence on perturbation size at the broader controls, where the response is small.

Second, we compare responses measured after 200, 800 and 2400 updates.
At the narrowest control, the median response is $-0.09$, $-0.21$ and $-0.29$, respectively: its magnitude continues to grow with time.
The 800-update measurements therefore describe a finite-time response rather than an established stationary derivative.
The narrowest control remains more responsive than the broadest at all three times, with ratios of median response magnitudes 2.9, 6.1 and 4.4.
At 2400 updates, the comparison uses only the 12 seeds whose broad-control fits remain resolved; in the other 20, the fitted exponent has fallen below the resolution threshold of 0.02.

Third, we compare the spectral displacement between the two perturbed branches with that produced by a change of only $10^{-6}$ in~$z$.
The $W_1$ distance between this additional branch and the unperturbed branch, measured at the same observation time, is called the twin distance.
It records how much the spectra separate after a very small control change during continued training.
The median ratio of $W_1(\widehat P_+,\widehat P_-)$ to the twin distance is $10^4$, $4\times10^2$, 18 and 42 from the narrowest to the broadest control, and the larger perturbations produce a greater distance in 125 of the 128 networks.
This comparison does not isolate control-independent drift, since the twin branch also receives a control perturbation.
The twin distance is reported separately and is not subtracted from the measured displacements.

\paragraph{Paired inference and supplementary results.}
We compare the narrowest and broadest controls within each seed to test the predicted increases in spectral breadth and tail variance, together with a weaker exponent response.
With subscripts $\mathrm n$ and $\mathrm b$ for these controls, the three pre-specified contrasts are $\log(\tau_{0.95,\mathrm b}/\tau_{0.95,\mathrm n})$, $\widehat V_{\mathrm b}-\widehat V_{\mathrm n}$ and $\widehat g_{z,\mathrm b}-\widehat g_{z,\mathrm n}$.
The comparison time, perturbation size and tail window were also fixed before the simulation.
For the third contrast, a positive difference means a weaker response at the broadest control when both responses are negative.

Each contrast uses an exact two-sided sign test, with Holm correction over the three tests~\citep{lehmann2022testing}.
These tests assess the direction of the changes across seeds.
Unresolved measurements would count against the prediction, and at least 29 of 32 seeds had to resolve; all 32 did.
Intervals are 95\% percentile bootstrap intervals from 3000 resamples of whole paired seeds~\citep{lehmann2022testing}, preserving the dependence among neurons and snapshots within each seed.

Breadth and tail variance increase in all 32 pairs (adjusted $p=1.40\times10^{-9}$ each), and the signed exponent-response contrast is positive in 29 pairs (adjusted $p=2.56\times10^{-6}$).
Descriptively, response magnitude decreases in all 32 pairs (Fig.~\ref{fig:decoupling_response}).
The discrepancy comes from three seeds with a positive narrow-control response: their magnitude falls, but their signed contrast is negative.
The magnitude comparison was not pre-specified.

Attenuation of a negative mean response remains unresolved.
At the narrowest control, one large positive response shifts the mean to $-0.068$ with interval $[-0.225,0.221]$, so a negative mean is not established at both endpoints.
The broad-minus-narrow mean contrast is $0.031$ $[-0.257,0.191]$.
At the other three controls, the means are $-0.109$, $-0.069$ and $-0.037$, with intervals excluding zero.
The medians and paired sign tests therefore support the ordering of typical responses without establishing attenuation of the mean.

The fit-free responses in Fig.~\ref{fig:decoupling_law_motion} use supplementary sign tests of the narrow-minus-broad differences in $\widehat r_\mu$ and $\widehat r_W$, with a separate two-test Holm correction.
Each response decreases in 26 of 32 pairs (adjusted $p=0.0011$ each).
Endpoint ratio intervals use the ratio of the two medians in each paired-seed resample.
The median within-network ratio $\widehat r_W/\widehat r_\mu$ rises from 1.01 to 1.18, indicating that the mean shift accounts for most, but at the broad endpoint not all, of the measured displacement of the tail law.

Finally, the measured pullback response (Table~\ref{tab:experimental_notation}) has medians $0.131$, $0.101$, $0.056$ and $0.012$ from the narrowest to the broadest control.
The median falls by a factor of 10.9 (95\% paired-bootstrap interval $[4.7,48.8]$), with a decrease in 30 of 32 pairs, consistent with the finite-window attenuation in Eq.~\eqref{eq:finite_support_pullback_attenuation}.

\subsection{Regime acquisition and maintenance}
\label{app:regime_maintenance_details}
This appendix gives the setup and supplementary results for Section~\ref{sec:regime_maintenance}.
The experiment compares how networks trained at band-selected and Fisher-selected control settings acquire and maintain a commanded dynamical regime during continued learning, under the same feedback rule and control budgets.

\paragraph{Network, task, and controls.}
The network has $H=2048$ neurons and extends the decoupling task to two memory demands.
Two trainable linear readouts of its recurrent state predict exponentially weighted averages of current and past values of~$\tanh x_t$, with time constants $\tilde\tau=3$ and $30$ input steps.
The network and both readouts are trained jointly using AdamW (Appendix~\ref{app:common_definitions}); gradients are clipped at a global norm of $10^6$ before the AdamW update.
The loss averages the two mean squared prediction errors, each normalized by the stationary variance~$V_{\tilde\tau}$ of its target.
Learning continues throughout acquisition and maintenance.

Initial training uses the actuator of Eq.~\eqref{eq:actuator_step} at diffusion settings $\eta_G\in\{0.003,0.009,0.027,0.081\}$, with fixed restoring-drift strength $\kappa_{\mathrm{act}}=0.0025$.
During feedback, $\eta_G$ is adjusted while $\kappa_{\mathrm{act}}$ remains fixed.
A lower bound on the gates limits time scales to $120000$ input steps, the upper endpoint of the measurement window; we call this the time-scale ceiling.

Four selection seeds per control determine the two selected settings, the response model, and the secondary budget.
These choices and their acquisition-time forecasts are fixed before evaluation on a disjoint set of 24 validation seeds.
Initializations and input sequences are shared across controls within each seed, so the two networks at the selected settings form a pair.
After initial training and baseline observations, each validation network defines the origin from which controlled and uncontrolled branches continue learning (Appendix~\ref{app:common_definitions}).

\paragraph{Selection of the initial control settings.}
Before applying feedback, we select two initial values of gate diffusion~$\eta_G$, one by the band prescription and one by Fisher-only selection.
Networks trained at these settings provide the starting dynamical regimes for the acquisition and maintenance comparison.
Selection uses the four training runs at each control (Table~\ref{tab:exp2_selection}).

Candidates must have resolved fits in all four runs, a mean fitted exponent strictly between $0$ and $1$, and a mean score of at least $0.5$ on the 3-step task.
Fisher-only selection maximizes the mean fitted Fisher information $\mathcal I_c(\widehat\beta_T)$.
The band prescription selects the smallest mean fitted exponent subject to mean fitted information at most $3.5$, a lower bound on the directional response magnitude of at least $0.04$, and a mean fitted exponent at most $0.8$.
These are measured counterparts of the requirements in Definition~\ref{def:rsb}, using the finite-window canonical model and the control direction $z=\log\eta_G$.

All four controls satisfy the eligibility conditions, response floor and exponent cap.
Only the information cap excludes candidates from the band selection, eliminating the three broader controls.
The band therefore selects $\eta_G=0.003$, while Fisher-only selection chooses $\eta_G=0.081$, the two ends of the tested grid.

\begin{table}[!tbp]
\centering
\begin{tabular}{rrrrrl}
\toprule
$\eta_G$ & $\widehat\beta_T$ & $\mathcal I_c(\widehat\beta_T)$ & Response bound & 3-step score & Selected by \\
\midrule
0.003 & 0.4929 & 3.249 & 0.2238 & 0.9990 & Band \\
0.009 & 0.2766 & 5.406 & 0.1760 & 0.9956 & --- \\
0.027 & 0.1543 & 6.636 & 0.0835 & 0.9923 & --- \\
0.081 & 0.0949 & 7.065 & 0.0515 & 0.9860 & Fisher-only \\
\bottomrule
\end{tabular}
\captionsetup{width=\linewidth}
\caption{Selection of the initial diffusion settings for regime acquisition and maintenance.
Rows are ordered from narrowest to broadest spectrum.
The fitted exponent $\widehat\beta_T$, fitted Fisher information $\mathcal I_c(\widehat\beta_T)$, and 3-step task score are means over four selection seeds, computed before validation.
The response bound is a one-sided 95\% lower confidence bound on the magnitude of the median response of~$\widehat\beta_T$ to $z=\log\eta_G$, measured after 3200 optimizer updates.
The band prescription selects the narrowest setting, while Fisher-only selection chooses the broadest.}
\label{tab:exp2_selection}
\end{table}

\paragraph{Command and control protocol.}
The command asks each network to narrow its fitted tail law by the same symmetric KL divergence.
For the finite-window canonical model~\eqref{eq:finite_window_tail_density}, with mean~$m_c$ given by Eq.~\eqref{eq:finite_window_mean},
\begin{equation}
\label{eq:exp1_symmetric_kl}
D_{\mathrm{sym}}(\beta,\beta')
=\tfrac12\{D_{\mathrm{KL}}(\rho_{\beta,c}\|\rho_{\beta',c})
            +D_{\mathrm{KL}}(\rho_{\beta',c}\|\rho_{\beta,c})\}
=\tfrac12(\beta'-\beta)\{m_c(\beta)-m_c(\beta')\}.
\end{equation}
Each resolved origin receives a target $\beta^{\star}>\widehat\beta_{T,0}$ satisfying $D_{\mathrm{sym}}(\widehat\beta_{T,0},\beta^{\star})=0.05$, with $\beta^{\star}\le0.95$.
Tolerance is $D_{\mathrm{sym}}\le\varepsilon_{\mathrm{KL}}=0.01$, so both selections start five tolerances from their targets.
The command concerns the fitted law; variation of the empirical spectrum is assessed separately below.

Each origin is copied into a controlled branch for each budget and one shared uncontrolled branch, which retains the initial diffusion setting.
Training blocks~$b$ contain 200 optimizer updates, including the final 32-update observation.
At the start of each block, the controller proposes an adjustment $0.5\log(\widehat\beta_{T,b-1}/\beta^{\star})$ to $z=\log\eta_G$, or zero if the preceding observation is within tolerance.
The applied adjustment~$\Delta z_b$ respects the control budget and $0.0005\le\eta_G\le0.12$; diffusion then stays fixed throughout the block.
The primary budget requires $|\Delta z_b|\le u_{\max}=0.08$ and $\sum_b(\Delta z_b)^2\le0.1792$.
The acquisition deadline is block 16, followed by the hold at blocks 17--28, with the target and feedback rule unchanged.

Forecasts use new response measurements on the selection networks of this experiment, following the procedure described in Appendix~\ref{app:decoupling_details}.
Each network is continued in an unperturbed branch and two branches perturbed by $\pm0.08$ in~$z$, with observations up to 3200 optimizer updates.
At each measurement time, medians across the selection seeds give the signed response and the unperturbed drift.
The model superposes the responses to successive control adjustments and adds the drift.
At 3200 updates, the median responses are approximately $-0.28$ and $-0.07$ for the band-selected and Fisher-selected settings.
The response bound in Table~\ref{tab:exp2_selection} is minus the 95th percentile of the bootstrap medians of the signed response at that time.
These finite-time forecasts are local approximations, fixed before validation; their accuracy is assessed below.

The secondary budget uses the smallest predeclared multiplier of the maximum adjustment that predicts acquisition by block 14 for both selections.
The selected multiplier is $2$, with predicted acquisition at blocks 6 and 14 for the band-selected and Fisher-selected settings.
It gives $|\Delta z_b|\le2u_{\max}=0.16$ and $\sum_b(\Delta z_b)^2\le0.7168$, with the same block duration, deadline and hold.
In both budgets, the cumulative allowance accommodates 28 maximal adjustments, so the operative restriction is the maximum adjustment per block.

\paragraph{Outcomes and statistical analysis.}
Acquisition requires two consecutive observations within tolerance by block 16; its time~$T$ is the block of the second observation.
Maintenance requires all twelve hold observations to be within tolerance while retaining the task.
Let $S_b$ denote the score of Eq.~\eqref{eq:memory_probe_score} for the trained 3-step readout at block~$b$, with $S_0$ its score at the origin.
Task retention requires $S_0\ge0.5$ and $S_b\ge\max(0.5,S_0-0.05)$ throughout the hold.
Acquisition followed by maintenance defines the joint outcome reported in Table~\ref{tab:exp2_joint}; the 30-step task score is secondary.

Outcome counts retain all 24 planned pairs, with the seed as the unit of independent replication.
An observed violation establishes failure even if another component is unknown, whereas a numerical interruption alone does not establish failure or erase an observed acquisition.
Unresolved fits follow Appendix~\ref{app:fitted_exponent}; undefined targets give unknown acquisition outcomes.
No seed is replaced, and an acquisition outcome that cannot be determined remains unknown rather than being counted as a missed deadline.

The primary comparison uses an exact two-sided paired test on discordant joint outcomes, assigning unknown outcomes in every admissible way.
Its pre-specified criterion requires at least 22 resolved pairs, an advantage for band selection under every assignment, and a worst-case $p<0.05$.
Binary-outcome intervals are exact Clopper--Pearson bounds over the assignments of unknown outcomes~\citep{lehmann2022testing}.
Continuous summaries use 95\% intervals from 3000 bootstrap draws of whole seeds, preserving all paired branches.
The primary-budget joint comparison is the pre-specified acquisition-and-maintenance test; component outcomes, timing and secondary-budget comparisons are descriptive.
The memory probe has separate pre-specified secondary contrasts, described below.

Under the primary budget, band selection achieves acquisition followed by maintenance significantly more often than Fisher-only selection.
The advantage remains significant when the two unknown outcomes are assigned least favourably to band selection ($p=3.8147\times10^{-6}$ for both the observed outcomes and this assignment).
Under the secondary budget, only the band-selected network succeeds in six pairs, and only the Fisher-selected network succeeds in two.
This difference is not significant: $p=0.289$ for the observed outcomes and $p=0.754$ under the least favourable assignment of unknown outcomes.

\begin{table}[!tbp]
\centering
\begin{tabular}{llrrr}
\toprule
Budget & Selection & Met & Unknown & 95\% interval \\
\midrule
Primary & Band-selected & $19/24$ & 2 & $[0.578,0.973]$ \\
Primary & Fisher-selected & $0/24$ & 0 & $[0,0.142]$ \\
Secondary & Band-selected & $17/24$ & 2 & $[0.489,0.929]$ \\
Secondary & Fisher-selected & $15/24$ & 0 & $[0.406,0.812]$ \\
\bottomrule
\end{tabular}
\captionsetup{width=\linewidth}
\caption{Joint outcome (acquisition by the deadline, twelve hold
observations within tolerance, task retained) over all 24 planned
networks per selection. Counts distinguish observed success from
unknown outcomes; the remainder are observed misses. Exact binomial
95\% intervals cover both assignments of unknown outcomes.
Paired tests are reported in the text.}
\label{tab:exp2_joint}
\end{table}

\paragraph{Acquisition and maintenance.}
The forecasts can be assessed quantitatively against the acquisition times in Fig.~\ref{fig:exp2_acquisition_times}.
For the 21 observed band-selected acquisitions under the primary budget, the mean timing error, observed minus predicted, is zero blocks, with 95\% interval $[-0.286,0.286]$.
Under the secondary budget, it is $0.35$ $[0.099,0.650]$ blocks for band selection ($n=20$) and $-2.00$ $[-2.348,-1.652]$ for Fisher-only selection ($n=23$).
The Fisher-selected network is slower in all 20 pairs with both acquisition times observed under the secondary budget: the median Fisher-selected to band-selected time ratio is $2.0$, with 95\% paired-bootstrap interval $[1.83,2.17]$.
This ratio is conditional on those complete pairs.
The later primary-budget arrivals shown in the figure come from a post hoc extension through block 28, which does not change the acquisition deadline.

Across the 228 sampled hold observations of the 19 primary band-selected successes, the largest target distance is $0.63$ of the tolerance.
The controls remain fixed throughout these holds while learning and actuator noise continue.
Among primary band-selected acquisitions, one network fails maintenance through saturation at the time-scale ceiling and loss of the task, and one hold is interrupted by a numerical failure.
For the secondary budget, an exploratory comparison among the 20 pairs in which both networks acquire finds maintenance in 17 band-selected and 12 Fisher-selected networks (paired $p=0.125$).
Conditioning on acquisition prevents this comparison from isolating an intrinsic maintenance advantage.

In the uncontrolled branches, loss of a resolved tail fit can occur while task performance is retained.
The fitted exponent reaches the resolution floor in 20 of 23 initially resolved Fisher-selected networks and five of 22 band-selected networks.
At those observations, the Fisher-selected networks retain the 3-step task without saturation at the time-scale ceiling, whereas the band-selected networks show saturation and poor task performance.
For the reduction in area under the distance-to-target curve produced by feedback, the between-selection mean contrasts are $0.0224$ $[-0.0202,0.0748]$ under the primary budget and $0.0063$ $[-0.0340,0.0550]$ under the secondary budget, each based on 20 complete pairs.
These continuous summaries do not resolve an advantage between selections.

\begin{figure}[!tbp]
\centering
\includegraphics[width=0.97\linewidth]{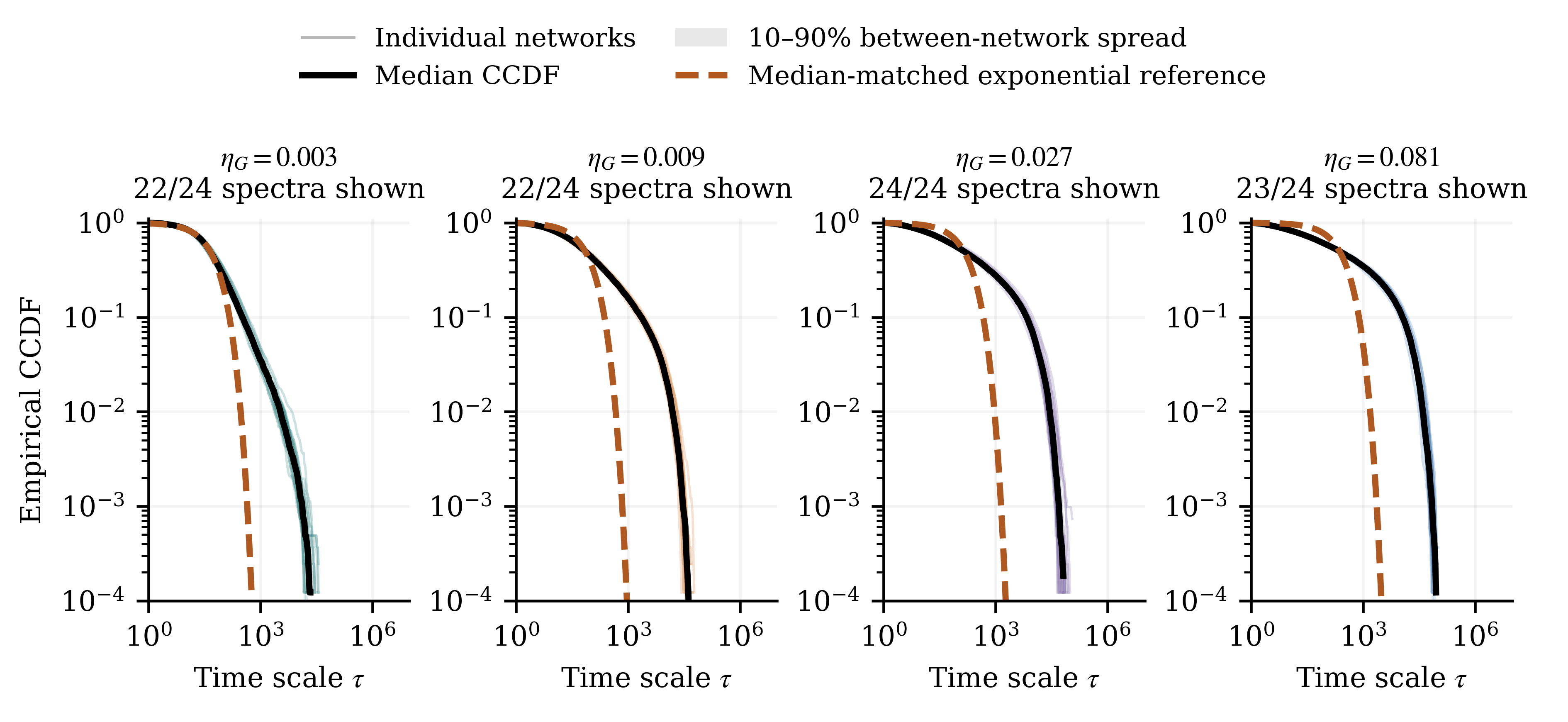}
\captionsetup{width=\linewidth}
\caption{Full time-scale spectra at the validation origins.
Individual empirical CCDFs, pointwise medians, percentile bands and median-matched exponential references follow Fig.~\ref{fig:exp1_spectral_ccdf}, using the full spectrum.}
\label{fig:exp2_spectral_ccdf}
\end{figure}

\paragraph{Time-scale spectra and model adequacy.}
Figure~\ref{fig:exp2_spectral_ccdf} shows the full time-scale spectra at the validation origins, before any command.
Extended tails occur at all four controls, with more mass at long time scales under broader settings than in the median-matched exponential reference.
These spectra provide empirical evidence of anti-collapse in the validation networks.

\begin{figure}[!tbp]
\centering
\includegraphics[width=0.97\linewidth]{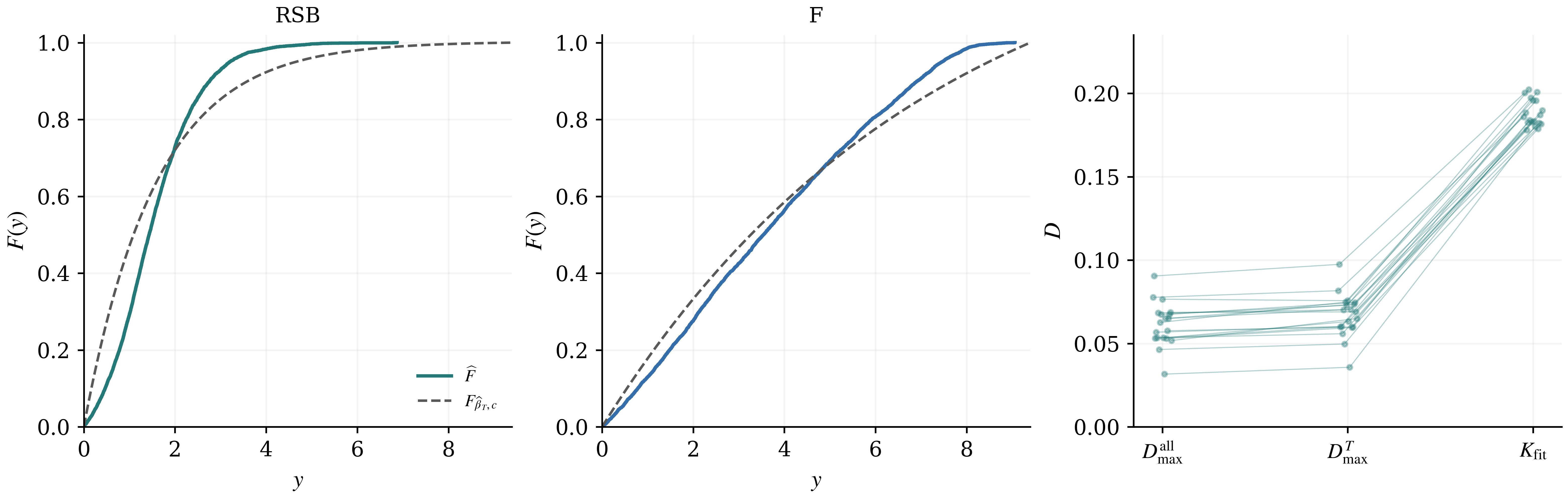}
\captionsetup{width=\linewidth}
\caption{Model discrepancy and spectral variation during the hold.
Left and center: empirical CDFs~$\widehat F$ (solid) and
mean-matched canonical CDFs~$F_{\widehat\beta_T,c}$ (dashed) for the
example selected in advance (seed~$i=1$, block 17) in the
band-selected (RSB) and Fisher-selected (F) networks.
Both distributions describe~$y$ on the common tail window.
Right: for each of the 19 primary band successes, the largest pairwise CDF distance during
the hold over the full spectrum ($D_{\max}^{\rm all}$) and tail
window ($D_{\max}^{T}$), compared with median discrepancy from the
fitted law ($K_{\rm fit}$). Connected values belong to one network.
The right-panel summaries are post hoc and conditional on success.}
\label{fig:exp2_spectral_diagnostics}
\end{figure}

We check whether maintaining the fitted regime also preserves the observed time-scale spectrum (Fig.~\ref{fig:exp2_spectral_diagnostics}).
For the 19 successful band-selected networks, we first compare each observed tail with its fitted canonical law.
Across the 228 hold observations, their Kolmogorov--Smirnov distance ranges from approximately $0.162$ to $0.212$, with median $0.187$.

We then measure how much the observed spectra themselves change.
For each network, we take the largest distance between any two empirical CDFs recorded during its hold.
The median of these largest distances is $0.06262$ for the full spectrum and $0.06895$ for the tail window.
The fraction of time scales inside that window also changes little: its largest-minus-smallest value during the hold has a median of $1.892$ percentage points across networks.
The observed spectra therefore change substantially less over the hold than they differ from the fitted model.
This supports their persistence despite the imperfect fit; the check is post hoc and restricted to networks that successfully acquire and maintain the target.

\paragraph{Temporal-reach probe.}
With the network frozen, a ridge readout reconstructs the exponentially filtered input at time constants $30$, $100$, $300$, $1000$, $3000$, and $10000$ input steps, using separate fitting and held-out evaluation streams matched across selections.
The score is given by Eq.~\eqref{eq:memory_probe_score}, and its interpretation as a proxy for temporal reach is discussed in Appendix~\ref{app:memory_reach}.
The pre-specified secondary contrasts are paired score differences, Fisher-selected minus band-selected, at 1000 and 3000 input steps.
Exact two-sided sign tests, corrected together by Holm's method~\citep{lehmann2022testing}, give adjusted $p=5.96\times10^{-6}$ for each.

The corresponding paired mean differences are $-6.06$ $[-19.30,1.02]$ and $-22.47$ $[-69.20,1.47]$.
One pair with very poor reconstruction dominates these means; its negative scores are retained as measured outcomes.
The sign tests concern the direction of paired differences, whereas these intervals concern their mean, which remains unresolved.

\subsection{Pareto navigation}
\label{app:pareto_navigation_details}
This appendix gives the protocol and supplementary results for selection by reach and stability requirements and for the exchange rates between adjacent controls on the empirical Pareto front (Section~\ref{sec:empirical_pareto_navigation}).
We also report the Fisher cap sweep and the Lyapunov measurements across the control chart.

\paragraph{Network, task, and controls.}
The architecture, training, and time-scale ceiling are those of Appendix~\ref{app:regime_maintenance_details}: $H=2048$ neurons learn to predict filtered versions of~$\tanh x_t$ at time constants 3 and 30.
Measurements follow 1800 training updates and two 32-update observation windows.
The control chart is the tested grid of actuator settings: three restoring drifts, $\kappa_{\rm act}\in\{0.00125,0.0025,0.005\}$, crossed with seven diffusion intensities from $0.003$ to $0.081$ in successive ratios~$\sqrt3$, plus $(0.0025,0.00490)$.
Each control uses ten selection seeds and a disjoint set of 24 evaluation seeds; 525 of the 528 planned evaluation networks are available, with three training failures.
Initializations and input streams are paired across controls within each seed, which is the independent replicate.
We use $i$ for seeds, $a,b$ for controls and $j=1,2$ for control coordinates.

\paragraph{Reach and stability measurements.}
With network weights fixed, the chart spectrum is measured on input batches restarted from the initial state, with the 300-step burn-in used in training.
Its fitted Fisher information $\mathcal I_c(\widehat\beta_T)$ and measured Fisher stability $\widehat{\mathcal S}_{\mathrm F,c}$ follow Appendix~\ref{app:common_definitions}.
Reach and the Lyapunov diagnostic instead use long continuous driving; spectra measured under those same conditions are recorded separately and do not replace the chart spectrum.

The reach probe fits a linear readout of the states generated by the fixed RNN to each filtered-input target, using Eq.~\eqref{eq:memory_probe_score}.
One ridge fit pools three independent histories of 16384 scored steps, giving $N=49152$; its weight penalty is $N\times10^{-4}$, with an unpenalized intercept.
For navigation by requirements, the network burn-in is $100300$ steps and the target history is $300300$ steps.
Eight independent evaluation streams of 200000 scored steps, paired across controls, give scores at
\[
\mathcal T=\{30,100,300,1000,1780,3000,5620,10000,17800,31600\}.
\]
For each network, variation across the eight independent input streams quantifies uncertainty in its mean reconstruction score.
We use approximate Student's~$t$ confidence intervals, with a Bonferroni correction for nominal $95\%$ simultaneous coverage across the ten target time constants~\citep{lehmann2022testing}.
When assessing the predicted unavailable request during selection, we increase the number of streams to 32 for each selection network at the narrowest control setting.
All new neural networks used for the final evaluation are scored on eight streams each.

For the six controls used to construct the empirical Pareto front, we measure reach at $\mathcal T\cup\{56200,100000\}$ with the same fitting budget.
The network burn-in is $400000$ steps and the target history is $1000000$ steps.
Each of the eight evaluation streams, paired across controls, supplies $800000$ scored steps.
Appendix~\ref{app:empirical_front_exchange} describes how we estimate $\widehat{\mathcal R}_N$ from the mean reconstruction scores and compute uncertainty intervals for the paired relative exchange rates.

\paragraph{Control response.}
In the logarithmic coordinates $z=(\log(\kappa_{\rm act}/0.0025),\log(\eta_G/0.009))$, each trained network is copied into an unperturbed branch and four branches perturbed by $\pm0.08$ along either coordinate.
After 800 further updates, Eq.~\eqref{eq:response_main} gives the components of~$\widehat{\boldsymbol g}_z^{(i)}$.
This is a finite-time response within the two-control chart, measured at every selection control and a pre-specified subset of evaluation controls.
At each control, we average the networks' response vectors $\widehat{\boldsymbol g}_z^{(i)}$ componentwise to obtain $\overline{\widehat{\boldsymbol g}}_z$.
We resample whole paired seeds 2000 times and recompute this mean for each resample.
The uncertainty radius~$r_{0.95}$ is the 95th percentile of the Euclidean distances between these bootstrap mean vectors and the original mean vector.
The response lower bound is then $\widehat{\mathcal G}_{\rm low} =\max\{0,\|\overline{\widehat{\boldsymbol g}}_z\|-r_{0.95}\}$.
This bound concerns the mean vector; individual response norms are retained for the pullback diagnostics.

\begin{figure}[!tbp]
\centering
\includegraphics[width=0.97\linewidth]{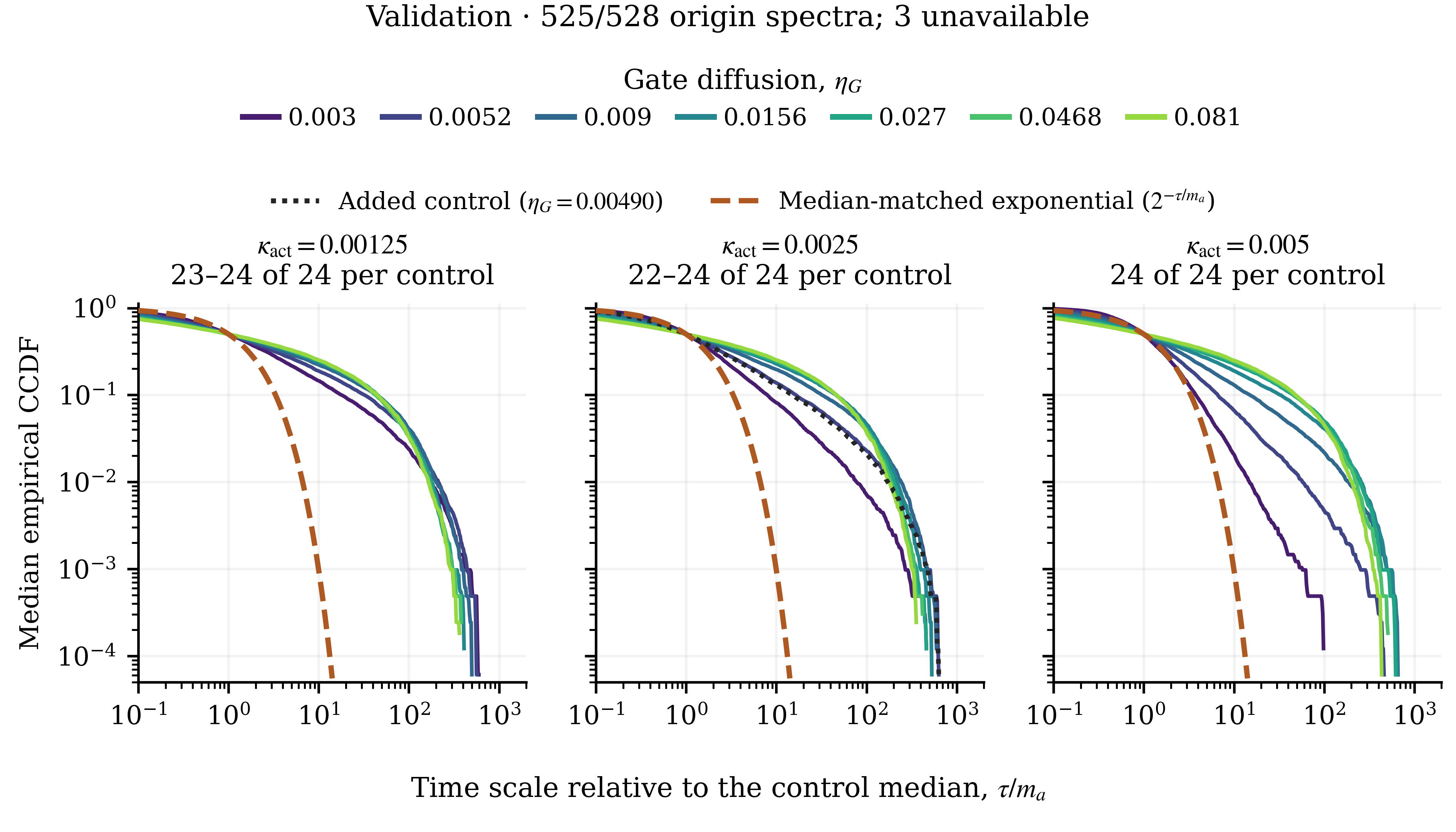}
\captionsetup{width=\linewidth}
\caption{Full time-scale CCDFs across the control chart, measured in the late-training phase.
Each panel holds the restoring drift fixed; curves are medians over available networks at each control, with counts in the figure.
The scale~$m_a$ is the median of the network median time scales at control~$a$.
Scaling by~$m_a$ gives the common median-matched exponential reference $2^{-\tau/m_a}$.
The middle panel includes the added diffusion setting $0.00490$.}
\label{fig:exp3_spectral_ccdf}
\end{figure}

\paragraph{Evidence for anti-collapse from time-scale CCDFs.}
Figure~\ref{fig:exp3_spectral_ccdf} shows time-scale spectra across the chart.
At ten times each control's median scale, the fraction of time scales remaining ranges from $2.08\%$ to $25.29\%$, compared with $0.098\%$ for the median-matched exponential reference.
These spectra provide empirical evidence of anti-collapse across the dynamical regimes sampled here.

\subsubsection{Navigation by requirements}
\label{app:pareto_navigation_results}

\paragraph{Requests and selection.}
Common eligibility requires a resolved $\widehat\beta_T>0.02$, a 3-step task score of at least $0.5$, time scales respecting the ceiling, and Kolmogorov--Smirnov checks of spectral variation within and between baseline windows at tolerance $0.05$.
At least $90\%$ of the planned measurements at a control must resolve.
The band additionally requires $\widehat\beta_T\le0.8$ and $\widehat{\mathcal G}_{\rm low}\ge0.04$; the latter is a condition across networks at that control, not on each network individually.
Goodness of fit to the canonical family and performance on the 30-step task are reported as diagnostics.

The four requests in Table~\ref{tab:exp3_navigation_requests} are fixed from the selection sample.
The labels comfortable, interior, and near-boundary describe the requested reach--stability compromise.
Selection uses empirical prediction bounds for a new seed: 2000 whole-seed bootstrap resamples preserve pairing, and a seed drawn from each resample supplies its coordinate bounds.
These differ from confidence intervals for control means; ten selection seeds do not establish nominal population coverage.
For a positive request, the lower prediction bound must be at least $0.51$ at every measured time constant up to the requested reach~$L$, and exceed the requested stability by $2\%$.
Each positive request has at least two feasible candidates; the near-boundary request has at most $15\%$ relative slack on at least one objective.
The stability-first rule maximizes the lower stability bound, preferring controls with all planned measurements resolved when available; ties favor longer supported reach and then a fixed control identifier.
Fisher-only maximizes mean fitted Fisher information under the common requirements; reach-only maximizes supported reach without stability or response constraints, with identifier-based ties.

\begin{table}[!tbp]
\centering
\begin{tabular}{lrr}
\toprule
Request & Reach $L$ & Stability $s_{\rm req}$ \\
\midrule
Comfortable & 1780 & 0.17 \\
Interior & 5620 & 0.19 \\
Near-boundary & 10000 & 0.19 \\
Predicted unavailable & 31600 & 0.40 \\
\bottomrule
\end{tabular}
\caption{Requests fixed before evaluation.
Reach requires attainment at every measured time constant up to~$L$; stability is the reciprocal of fitted Fisher information.
The predicted unavailability concerns the tested chart under the common requirements.}
\label{tab:exp3_navigation_requests}
\end{table}

The selected controls P1--P3 have $\kappa_{\rm act}=0.005$ and $\eta_G=0.003,\,0.003\sqrt3,\,0.009$, respectively.
They lie on the front constructed from the selection prediction bounds; evaluation does not reselect them.
For the predicted unavailable request, selection excludes every eligible control.
Its nearest candidate minimizes the sum of squared relative shortfalls, from the requested thresholds, of the selection-sample means of the minimum score bound up to~$L$ and of stability.
The test at that candidate is distinguished from the supplementary assessment over all controls.

\paragraph{Choice of realization.}
Once a regime has been selected, we search the control grid for the most responsive way to realize it while preserving its reach and stability.
We compare each candidate with the first-stage control: it must retain the prediction margins, have overlapping reach and stability prediction intervals, and have its paired mean exponent-difference interval inside $[-0.02,0.02]$.
The paired intervals must also rule out losses exceeding $0.01$ in the mean minimum reconstruction score over time constants up to~$L$, or $2\%$ in mean paired relative stability.
These conditions approximate the control fiber of Eq.~\eqref{eq:pareto_control_fiber}.
Among the qualifying controls, the second stage selects the one with the largest response lower bound~$\widehat{\mathcal G}_{\rm low}$.

Here, the second stage retains the first-stage control for all three requests.
For P3, we test this choice on new neural networks by comparing it with the reach-only control, identified in the selection sample as a less responsive alternative realization.
This pre-specified comparison tests whether P3's response advantage is reproduced while satisfying the same equivalence and retention criteria.

\paragraph{Meeting the requirements and statistical analysis.}
A reach requirement is met when every score interval up to~$L$ has a lower bound of at least $0.5$.
An upper bound below $0.5$ at any time constant establishes failure; otherwise, the outcome is unresolved.
Meeting a request also requires the requested stability and the measurement, task and band conditions.
Task retention requires the unperturbed branch's score to be at least $0.5$ and no more than $0.05$ below baseline.
The pre-specified primary analysis tests whether each of two events has probability greater than $0.5$: meeting all three positive requests and failing to meet the predicted unavailable request at its nearest candidate.
Both one-sided exact binomial tests must reject (intersection--union test), with all 24 seeds included and unresolved outcomes counted against the prediction.

The selected networks meet all three positive requests in 23 seeds; one outcome at P3 remains unresolved.
The predicted unavailable request is not met at its nearest candidate in any of the 24 seeds.
The corresponding $95\%$ probability intervals are $[0.789,1]$ and $[0.858,1]$, and the overall $p$-value is $1.49\times10^{-6}$.
Across the full control chart, that request is ruled out for seven seeds and remains unresolved for 17.
Reversing the reach and stability priorities leaves unchanged the number of networks meeting each positive request.
All selected controls satisfy the response floor, and all selected networks retain the short task.

\paragraph{Supplementary navigation results.}
Table~\ref{tab:exp3_achieved_contrasts} compares P1--P3 with both single-objective selections.
All three provide greater Fisher stability and a stronger control response than Fisher-only selection.
Relative to reach-only, P1 and P2 provide greater stability, while P2 and P3 respond more strongly; P1's response difference remains unresolved, and P3 has slightly lower stability.
The pointwise $95\%$ intervals use 2000 bootstrap resamples of whole paired seeds.
The P3--reach-only comparison was pre-specified; the remaining contrasts were added after evaluation.

For P3, we additionally test whether the response gain preserves the selected regime within the allowed differences.
The mean exponent difference is $-0.00530$ ($95\%$ interval $[-0.00866,-0.00176]$), with the entire interval inside the equivalence tolerance $[-0.02,0.02]$.
However, the difference in minimum reconstruction score up to the requested reach is $-0.01235$ ($[-0.02187,-0.00324]$): the interval does not rule out a loss exceeding $0.01$.
Likewise, the stability interval does not rule out a loss exceeding $2\%$.
The response gain is therefore clear, while preservation of reach performance and stability within the allowed losses remains unresolved.

\begin{table}[!tbp]
\centering
\small
\begin{tabular}{llrr}
\toprule
Selected & Comparator & Stability change (\%) & Response difference \\
\midrule
P1 & Reach-only & $85.89\ [81.28,90.79]$ & $0.0251\ [-0.0032,0.0534]$ \\
P2 & Reach-only & $36.44\ [34.72,38.25]$ & $0.0900\ [0.0650,0.1165]$ \\
P3 & Reach-only & $-1.26\ [-2.05,-0.41]$ & $0.0518\ [0.0337,0.0700]$ \\
\midrule
P1 & Fisher-only & $214.60\ [203.70,225.57]$ & $0.2112\ [0.1791,0.2442]$ \\
P2 & Fisher-only & $130.77\ [125.23,136.13]$ & $0.2762\ [0.2519,0.3019]$ \\
P3 & Fisher-only & $66.88\ [64.43,69.14]$ & $0.2379\ [0.2155,0.2617]$ \\
\bottomrule
\end{tabular}
\caption{Paired comparisons at the fixed selected controls, using 24 evaluation seeds and pointwise $95\%$ bootstrap intervals.
Positive values favor the selected control.
Reach-only uses $(\kappa_{\rm act},\eta_G)=(0.0025,0.00490)$ and Fisher-only uses $(0.00125,0.081)$.
Stability percentages average within-seed relative changes; response differences compare norms of mean signed vectors.}
\label{tab:exp3_achieved_contrasts}
\end{table}

\subsubsection{Empirical Pareto front and relative exchange rates}
\label{app:empirical_front_exchange}

\paragraph{Construction of the empirical front.}
For Figure~\ref{fig:exp3_front_map}, each network's reach estimate~$\widehat{\mathcal H}_N$ is the time constant at which its mean reconstruction score crosses the threshold~$0.5$, interpolated linearly in log time constant.
A curve still above the threshold at the largest time constant gives a lower bound; nonmonotone crossings and unavailable measurements remain unresolved.
This estimate differs from attainment based on confidence bounds at every time constant up to a request.
Control summaries take medians of the log coordinates and transform them back to the displayed axes.
A boundary vertex must have identified coordinates and exclude domination by other controls within their coordinate bounds, including censored controls; this is a descriptive comparison, not simultaneous population inference.

All six controls used for the Pareto analysis met the admissibility criteria in the selection sample.
The mean reconstruction score crossed $0.5$ in 143 of the 144 networks.
The remaining network, at F, met the threshold through $100000$ steps and therefore contributed a lower bound on $\widehat{\mathcal H}_N$.
With this bound retained, all six control medians are identified and non-dominated within the measured set.
In order of increasing $\widehat{\mathcal R}_N$, they form the six vertices A--F in Fig.~\ref{fig:exp3_front_map}.
We chose to report relative exchange rates for every adjacent pair after inspecting the validation coordinates, so the five segment comparisons are descriptive.

\paragraph{Relative exchange rates and uncertainty.}
For each pair of adjacent controls $a$ and $b$ on the front, let $\Delta$ denote the difference from $a$ to $b$ within one paired validation seed.
Suppressing the seed index, we compute
\begin{equation}
\label{eq:experimental_window_exchange}
\begin{aligned}
r_H&=-\frac{\Delta\log\widehat{\mathcal R}_N}
               {\Delta\log\widehat\beta_T},
&\gamma_{c,\rm sec}
&=\frac{\Delta\log\widehat{\mathcal S}_{\mathrm F,c}}
        {\Delta\log\widehat\beta_T},\\
\widehat{\mathcal E}_{ab}
&=\frac{\Delta\log\widehat{\mathcal R}_N}
        {\Delta\log\widehat{\mathcal S}_{\mathrm F,c}}
=-\frac{r_H}{\gamma_{c,\rm sec}}.
\end{aligned}
\end{equation}
The measured relative exchange rate~$\widehat{\mathcal E}_{ab}$ expresses the relative change in logarithmic reach per relative change in Fisher stability; a negative value indicates that greater reach costs stability.
The factor~$r_H$ measures the relative gain in logarithmic reach per relative decrease in the fitted exponent.
The Fisher stability elasticity~$\gamma_{c,\rm sec}$ measures the relative change in stability per relative change in that exponent.
The theoretical reach proxy of Eq.~\eqref{eq:log_reach_objective} gives $r_H=1$, yielding the finite-window reference $-1/\gamma_{c,\rm sec}$ (Appendix~\ref{app:finite_window_quality}).
Departures from this reference can therefore reflect the measured reach response; they do not estimate a generalized Fisher exponent.

For each of the five segments, Table~\ref{tab:exp3_front_exchange_summary} reports the median of the 24 within-seed relative exchange rates and the median of the corresponding finite-window references.
When a reach estimate is censored, we carry its bounds through the rate calculation.
We take the median lower and upper rate bounds separately across all 24 seeds. The two medians coincide on every segment.

For the pointwise $95\%$ intervals, we use 2000 nested bootstrap resamples.
We resample whole seeds across controls and, within each sampled seed, resample the eight evaluation streams.
Both draws use replacement, and the same stream indices apply across controls and target time constants.
We recompute the mean-score crossings and median rate bounds in each resample, holding the fitted readouts and the segment endpoints fixed.
The interval runs from the $0.025$ quantile of the lower bounds to the $0.975$ quantile of the upper bounds.

\begin{table}[!tbp]
\centering
\small
\begin{tabular}{lrrr}
\toprule
Segment & Median rate & $95\%$ interval & Finite-window reference \\
\midrule
A$\to$B & $-0.309$ & $[-0.381,-0.258]$ & $-0.680$ \\
B$\to$C & $-0.310$ & $[-0.476,-0.184]$ & $-0.770$ \\
C$\to$D & $-0.163$ & $[-0.211,-0.093]$ & $-0.906$ \\
D$\to$E & $-0.131$ & $[-0.371,0.167]$  & $-1.086$ \\
E$\to$F & $-0.113$ & $[-0.150,-0.080]$ & $-1.367$ \\
\bottomrule
\end{tabular}
\caption{Relative exchange rates between adjacent controls on the empirical Pareto front.
The measured rate and its finite-window reference are each computed within seed and summarized by the median across 24 paired seeds.
The pointwise $95\%$ intervals apply to the measured median rates.}
\label{tab:exp3_front_exchange_summary}
\end{table}

\subsubsection{Fisher-cap selection and Lyapunov diagnostics}
\label{app:pareto_reduction_details}

\paragraph{Fisher reduction and supporting diagnostics.}
The descriptive cap sweep added after evaluation tests access to Fisher-only selection (Proposition~\ref{prop:fisher_reduction}).
At each cap, it maximizes mean fitted Fisher information among controls satisfying the common requirements and the information cap, first without and then with the response floor $\widehat{\mathcal G}_{\rm low}\ge0.04$.
This selection leaves the navigation choices unchanged.
The endpoints in Fig.~\ref{fig:exp3_fisher_cap}, expressed as $(\kappa_{\rm act},\eta_G)$, are $(0.00125,0.081)$ without the response floor and $(0.005,0.027\sqrt3)$ with it.
Their response lower bounds are $0.0071$ and $0.0702$, respectively: the floor excludes the Fisher-only control.

\begin{figure}[!htbp]
\centering
\begin{subfigure}[t]{0.49\linewidth}
\centering
\includegraphics[width=\linewidth]{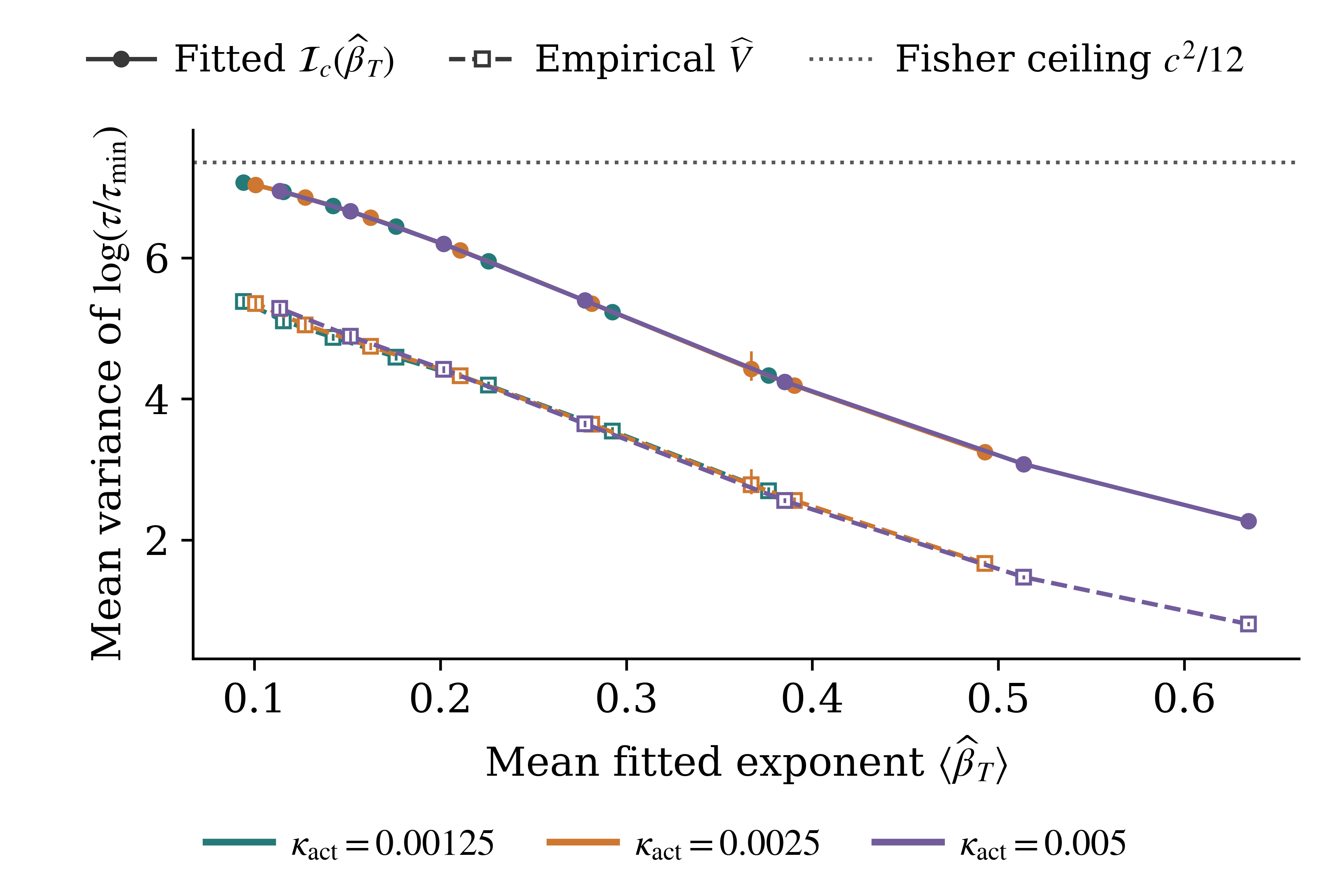}
\caption{Fitted and empirical variances.}
\label{fig:exp3_fisher_information_variance}
\end{subfigure}\hfill
\begin{subfigure}[t]{0.49\linewidth}
\centering
\includegraphics[width=\linewidth]{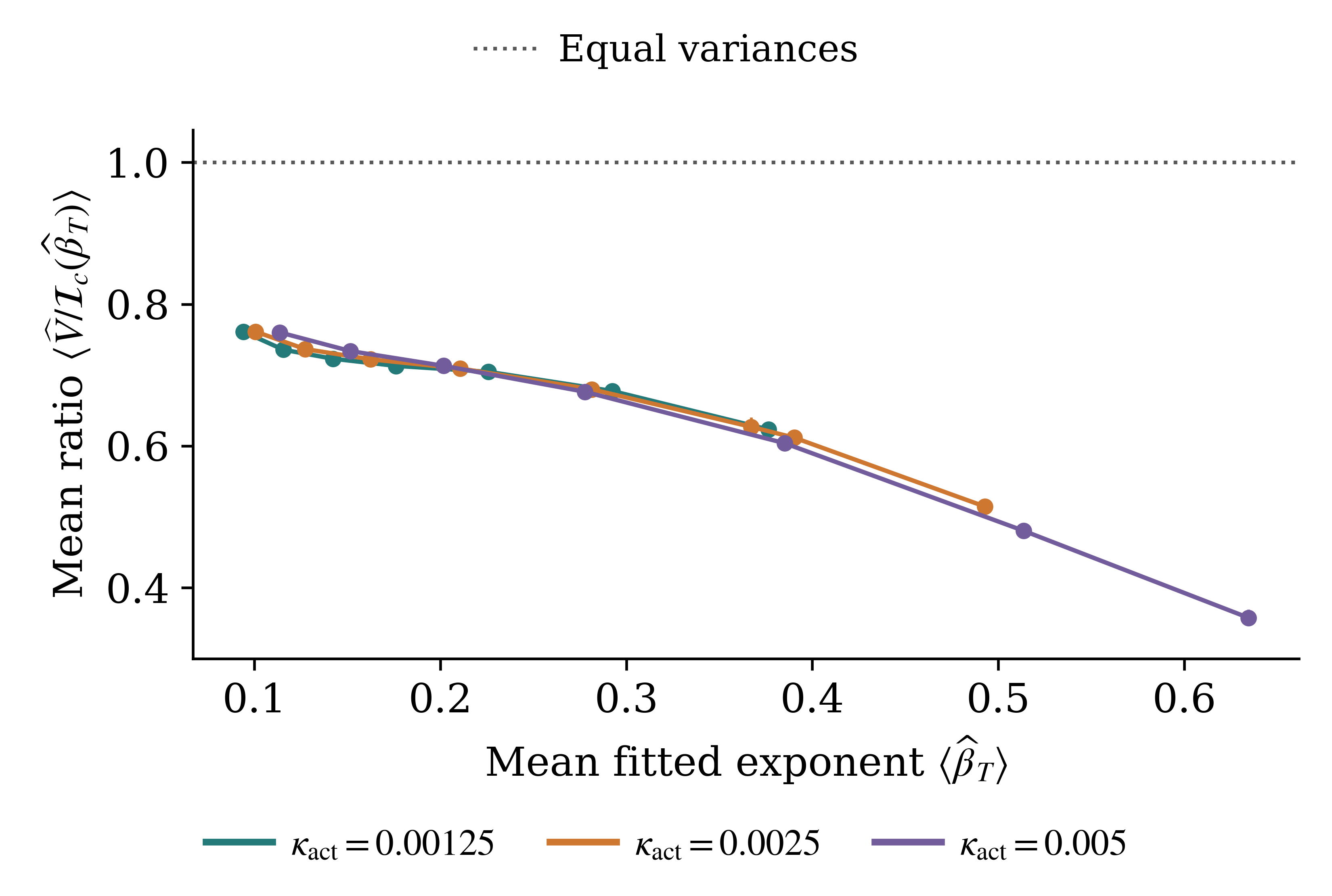}
\caption{Empirical-to-fitted variance ratio.}
\label{fig:exp3_fisher_variance_ratio}
\end{subfigure}

\medskip

\begin{subfigure}[t]{0.49\linewidth}
\centering
\includegraphics[width=\linewidth]{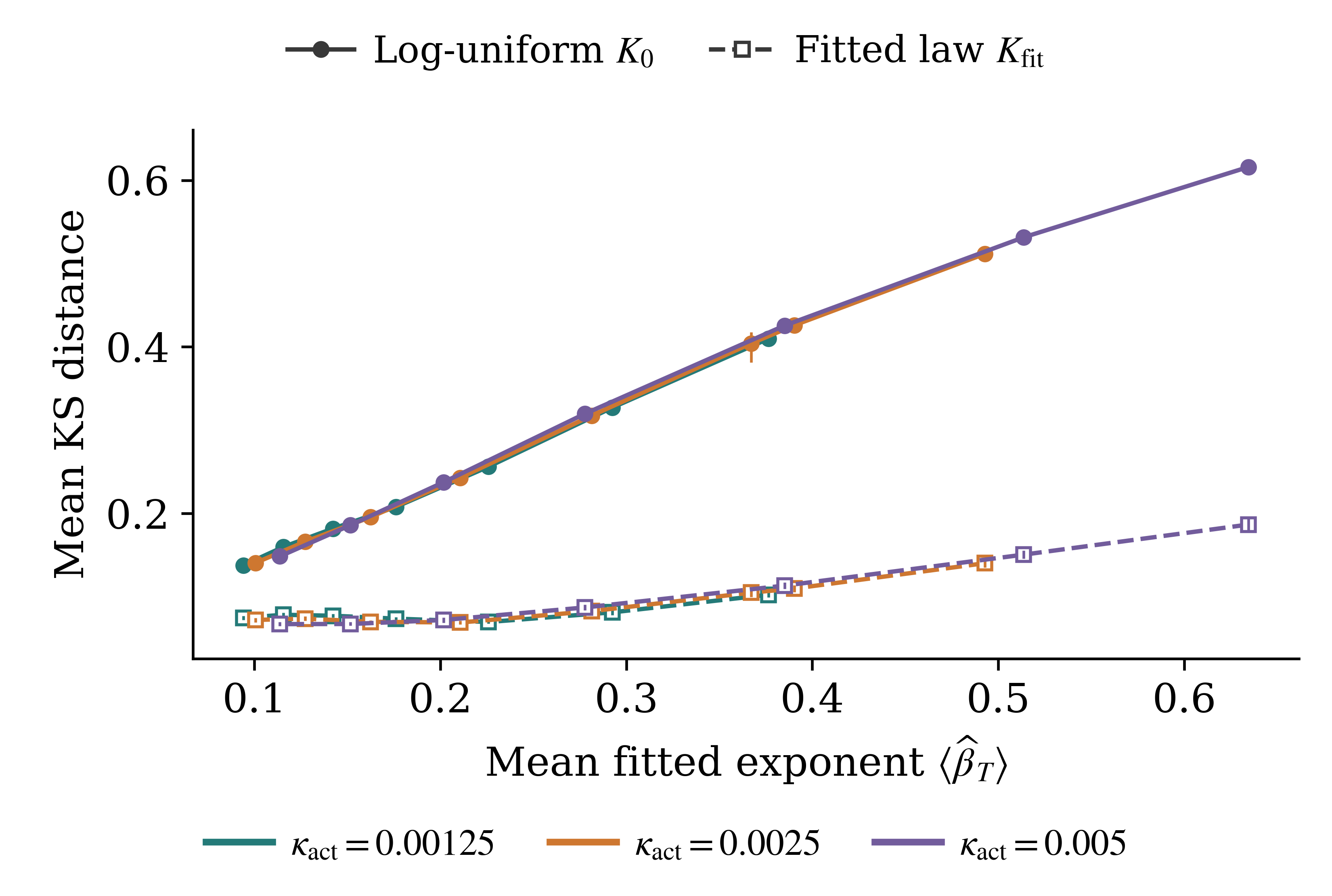}
\caption{Agreement of distribution shapes.}
\label{fig:exp3_fisher_ks_distances}
\end{subfigure}

\captionsetup{width=0.90\linewidth}
\caption{Spectral diagnostics over the finite observation window.
(\subref{fig:exp3_fisher_information_variance})~Fitted Fisher information $\mathcal I_c(\widehat\beta_T)$, the log-time-scale variance predicted by the finite-window canonical model (filled circles, solid lines), and empirical variance $\widehat V$ (open squares, dashed lines).
The dotted line marks the fitted information ceiling $c^2/12$.
(\subref{fig:exp3_fisher_variance_ratio})~The ratio $\widehat V/\mathcal I_c(\widehat\beta_T)$, computed within each network and then averaged; the dotted line marks equality.
(\subref{fig:exp3_fisher_ks_distances})~Kolmogorov--Smirnov distances to the log-uniform reference, $K_0$ (filled circles, solid lines), and the fitted model, $K_{\rm fit}$ (open squares, dashed lines).
Smaller distances indicate closer agreement.
Throughout, points show control means against the mean fitted exponent; colors distinguish restoring drift, and lines connect successive diffusion settings.
Bars are pointwise $95\%$ whole-seed bootstrap intervals. Broadening runs right to left.}
\label{fig:exp3_fisher_quality}
\end{figure}

We then check how closely the fitted finite-window canonical model describes the measured spectra.
The empirical log-time-scale variance increases with broadening but remains below the variance predicted by the fitted model (Fig.~\ref{fig:exp3_fisher_information_variance}).
At Fisher-only, the fitted and empirical variances average $7.070$ and $5.382$, respectively.
The mean within-network ratio of empirical to fitted variance is $0.761$ (Fig.~\ref{fig:exp3_fisher_variance_ratio}).

The distribution shapes also become closer to the log-uniform reference as the spectra broaden (Fig.~\ref{fig:exp3_fisher_ks_distances}).
Along the low-drift path, the mean Kolmogorov--Smirnov distance to this reference decreases from $0.410$ to $0.138$; at the broad endpoint, the distance to the fitted model is $0.075$.
The spectra therefore remain closer to the fitted model: near-ceiling fitted information alone does not establish agreement with the log-uniform limit.

Finally, we compute the measured pullback response for each network by multiplying its fitted Fisher information by the squared norm of its two-control exponent response (Table~\ref{tab:experimental_notation}).
From the narrowest to the broadest control on the low-drift path, its mean paired log change is $-2.702$ ($95\%$ interval $[-3.299,-2.119]$), using all 24 seeds, despite increasing fitted information.
This endpoint decrease supports the finite-window attenuation predicted by Eq.~\eqref{eq:finite_support_pullback_attenuation} (Corollary~\ref{cor:finite_support_passive_attenuation}).

\paragraph{Lyapunov estimates and convergence checks.}
We ask whether the drift--diffusion chart samples a zero crossing of the maximal conditional Lyapunov exponent and how closely the matched spectra approach~$\beta=1$.
The estimator of Appendix~\ref{app:lyapunov_estimation} uses fixed weights under Gaussian driving, with four trajectories and two tangent orientations per trajectory, 8192 steps each for state and tangent warm-up, and 524288 scored steps.
Spectra measured over the same late windows supply matched fitted exponents.
The cumulative-doubling check retains early transients.

All 525 late point estimates are negative, so no zero crossing is observed on the sampled chart.
The final-block, late-window, cumulative-doubling and orientation checks pass for 517, 478, 33 and 356 networks, respectively; only 33 pass all four, and only five also pass the adequacy checks for every matched spectrum.
No seed qualifies across the whole chart.
A longer measurement on nine selection networks, three at each of the broadest corner, the narrowest corner and a central control, with eight trajectories, four tangent orientations and 1048576 scored steps in double precision, does not change this assessment: all nine estimates are negative, four pass every convergence check, and none of these four has adequate matched spectra.

The magnitudes of the estimates are close to the retention rate of the slowest neuron: with~$\tau_{\mathrm{slow}}$ the longest time scale of a network over the same late windows, the ratio of the estimate to~$-1/\tau_{\mathrm{slow}}$ has median $1.09$ over the 525 networks and lies between $0.975$ and $1.041$ for the 33 that pass all checks.
This comparison does not isolate the recurrent candidate feedback and gate feedback terms of Eq.~\eqref{eq:lyapunov_full_tangent_product}.
Nor does the time-scale ceiling, which limits gate retention to 120000 input steps, bound the exponent: one converged estimate of the longer measurement, $-7.84\times10^{-6}$, is less negative than~$-1/120000$.
In all 32 adjacent comparisons on the $3\times7$ grid, the control-mean estimate becomes less negative as the mean matched~$\widehat\beta_T$ decreases.
The largest control mean of the matched~$\widehat\beta_T$ is about $0.62$, so the neighborhood of~$\beta=1$ is not sampled.
These adjacent comparisons use all available estimates, including those that fail convergence checks.
Testing the conjecture would require a chart spanning a Lyapunov zero crossing, for instance near the onset of chaos in recurrent networks~\citep{kadmon2015transition,engelken2023lyapunov}.
Converged Lyapunov estimates and adequate matched spectral fits would then allow the locations of the two boundaries to be compared across independent control directions.

\clearpage
\section{Code availability}
\label{app:code}

Code and instructions for reproducing the experiments are available at
\begin{center}
\url{https://github.com/lorenzolivi/reach-sensitivity_tradeoff}
\end{center}

\end{document}